%% file: main.tex
\documentclass[10pt,twocolumn,letterpaper]{article}

\usepackage[pagenumbers]{cvpr}      

\usepackage[T1]{fontenc}
\input{preamble}

\definecolor{cvprblue}{rgb}{0.21,0.49,0.74}
\usepackage[pagebackref,hypertexnames=false,breaklinks,colorlinks,allcolors=cvprblue]{hyperref}
\usepackage[capitalize]{cleveref}

\def\confName{CVPR}
\def\confYear{2027}

\title{\texorpdfstring{\tgicon}{}BEYOND: A Dataset for Seven Layers of Human Interaction Understanding\\beyond Action Recognition}

\author{\begin{minipage}{\dimexpr\textwidth-2\tabcolsep\relax}
\centering\normalsize
Bishoy Galoaa\textsuperscript{1}\quad Oliver Fritsche\textsuperscript{1}\quad Shahid Kamal\textsuperscript{1}\quad Shayda Moezzi\textsuperscript{1}\\[0.25em]
Angshuman Basu\textsuperscript{1}\quad Dhairya Bhatia\textsuperscript{1}\quad Jack Gladowsky\textsuperscript{1}\quad Darshan Kedari\textsuperscript{1}\\[0.25em]
Avika Khemuka\textsuperscript{1}\quad Aidan Syrgak Uulu\textsuperscript{1}\quad Jacob Berman\textsuperscript{1}\quad Jackson Connolly\textsuperscript{1}\\[0.25em]
Ayeisha Mae Gener\textsuperscript{1}\quad Noah Goodman\textsuperscript{1}\quad Rishil Patel\textsuperscript{1}\quad Kurosh Kavoosi\textsuperscript{1}\\[0.25em]
Nyasa Luharuka\textsuperscript{2}\quad Arin Shinde\textsuperscript{3}\quad Shuangjun Liu\textsuperscript{4}\quad Ameya Patil\textsuperscript{5}\\[0.25em]
Shuai Zhang\textsuperscript{4}\quad Sarah Ostadabbas\textsuperscript{1}\\[0.6em]
{\small\textsuperscript{1}Northeastern University\quad\textsuperscript{2}Lexington High School\\
\textsuperscript{3}Shrewsbury High School\quad\textsuperscript{4}Qualcomm\quad\textsuperscript{5}Amazon}
\\[0.5em]
{\small\url{https://ostadabbas.github.io/BEYOND/}}
\end{minipage}}

\begin{document}
\twocolumn[{%
\renewcommand\twocolumn[1][]{#1}%
\maketitle

\begin{center}
  \includegraphics[width=\textwidth]{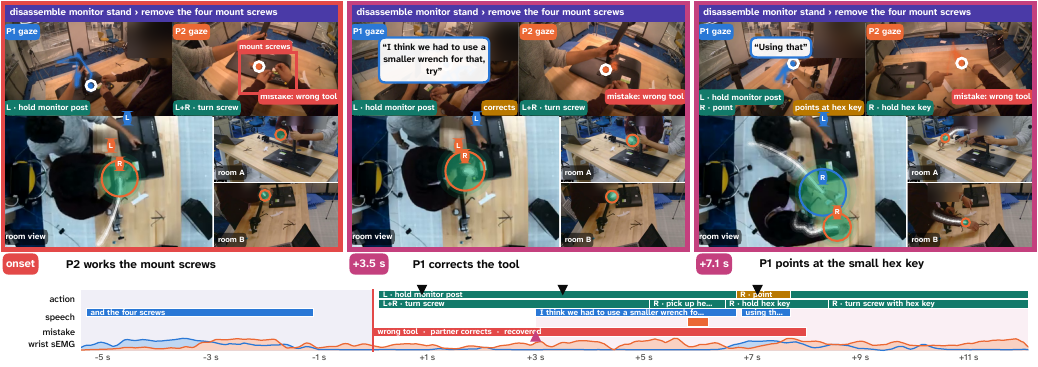}
  \captionsetup{hypcap=false}
  \captionof{figure}{
  \textbf{\tg{}: Connecting human actions, intentions,
  consequences, and corrections across seven layers.}
  While disassembling a monitor stand, P2 uses the wrong
  tool to turn the mount screws. Three seconds later,
  P1 suggests a smaller wrench and points to the hex key,
  which P2 then uses to continue the task.
  \textbf{Top:} Three moments captured by synchronized
  egocentric and exocentric cameras, with gaze, hand-level
  action labels, and wrist sEMG visualizations.
  \textbf{Bottom:} Temporally aligned annotations of
  actions, speech, mistakes, and wrist sEMG, illustrating
  how the interaction unfolds from the initial mistake
  through feedback and correction.
  }
  \label{fig:teaser}
\end{center}

\vspace{0.6em}
}]
\input{sec/0_abstract}

\input{sec/1_introduction}

\input{sec/2_related}

\input{sec/3_dataset}

\input{sec/4_annotation}

\input{sec/5_benchmarks}
\input{sec/6_experiments}

\input{sec/7_conclusion}
\input{sec/8_llm_usage}
{
    \small
    \bibliographystyle{ieeenat_fullname}
    \bibliography{main}
}

\newif\ifwithsuppl
\withsuppltrue
\ifwithsuppl
  \input{sec/X_suppl}

\fi

\end{document}

%% file: preamble.tex
\usepackage{xspace}
\newcommand{\tg}{{\upshape\textsc{Beyond}}\xspace}

\newcommand{\benchname}{\mbox{\upshape\textsc{Beyond-Mistake}}\xspace}   
\newcommand{\tgicon}{\raisebox{-0.22\height}{\includegraphics[height=1.45em]{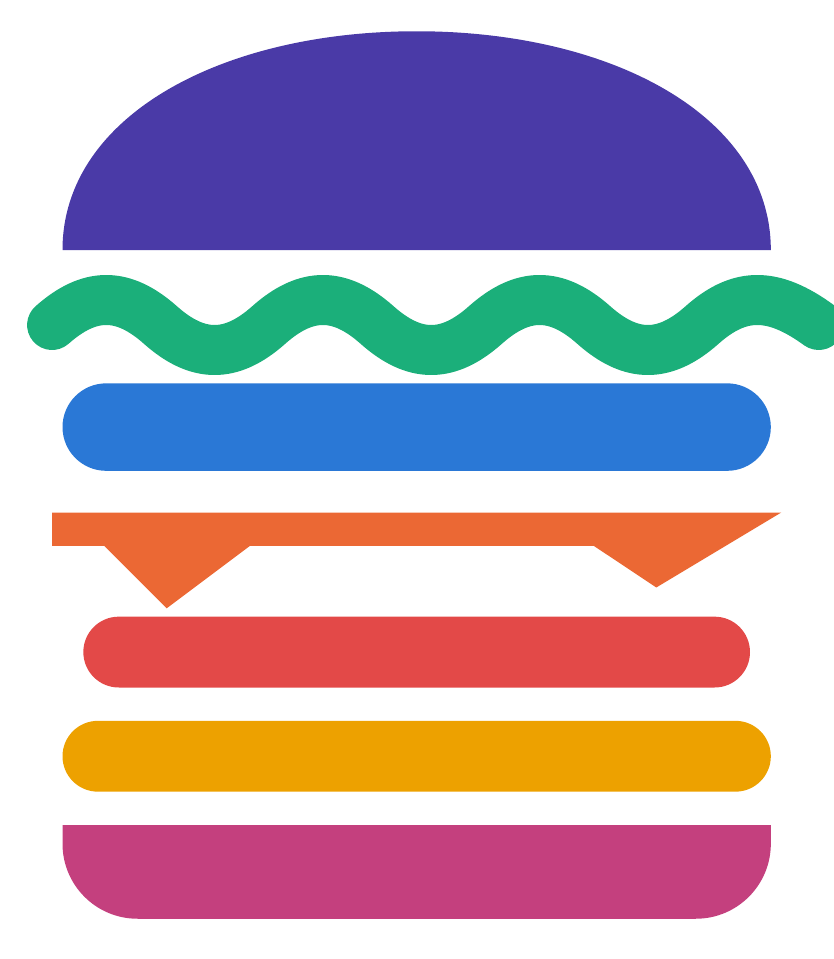}}\hspace{0.35em}}

\newcommand{\omniicon}{\raisebox{-0.17em}{\includegraphics[height=0.95em]{figures/beyond_glyph.pdf}}}
\newcommand{\omnisense}{{\upshape\textsc{Omni-Beyond}}\,\omniicon\xspace}

\input{sec/auto/numbers}
\input{sec/auto/sec56_values}  
\input{sec/auto/omb_values}
\input{sec/auto/omb_pred_values}   
\input{sec/auto/omb_ft_values}

\input{sec/auto/omb_two_values}
\input{sec/auto/agent_code_required_values}
\input{sec/auto/agent_paired_values}
\input{sec/auto/agent_paired_all_values}
\input{sec/auto/bench_vs_dataset}
\input{sec/auto/rigs_values}
\input{sec/auto/reframe_values}   
\input{sec/auto/freeze_consistency_values}
\input{sec/auto/review_wording_values}
\input{sec/auto/freeze_ci_values}
\input{sec/auto/human_values}

\usepackage{listings}
\input{sec/auto/supp_agent_tools_styles}   
\input{sec/auto/dump_methods}

\input{sec/auto/symbols}

\newcommand{\symT}[1]{\scalebox{1.9}{#1}}
\usepackage{placeins}
\usepackage{adjustbox}  
\usepackage{colortbl}   

%% file: sec/auto/numbers.tex
\newcommand{\nSessions}{86}
\newcommand{\nEpisodes}{102}

\newcommand{\hoursTotal}{13.8}

\newcommand{\nLabels}{31{,}126}
\newcommand{\labelRate}{37.5}
\newcommand{\labelMinutes}{830}
\newcommand{\nMistakes}{560}
\newcommand{\nMistakesPOne}{277}
\newcommand{\nMistakesPTwo}{258}
\newcommand{\nMistakesTeam}{25}

\newcommand{\nAuditEpisodes}{84}
\newcommand{\nLabKeystep}{6{,}824}
\newcommand{\labelRateKeystep}{8.2}
\newcommand{\nKeptKeystep}{4{,}954}
\newcommand{\nEditedKeystep}{1{,}655}
\newcommand{\nRejectedKeystep}{1{,}238}
\newcommand{\nAddedKeystep}{141}

\newcommand{\nLabAction}{8{,}833}
\newcommand{\labelRateAction}{10.6}
\newcommand{\nKeptAction}{5{,}554}
\newcommand{\nEditedAction}{2{,}520}
\newcommand{\nRejectedAction}{2{,}632}
\newcommand{\nAddedAction}{484}

\newcommand{\nLabPhase}{810}
\newcommand{\labelRatePhase}{1.0}
\newcommand{\nKeptPhase}{337}
\newcommand{\nEditedPhase}{124}
\newcommand{\nRejectedPhase}{22}
\newcommand{\nAddedPhase}{363}

\newcommand{\nLabMistake}{560}
\newcommand{\labelRateMistake}{0.7}
\newcommand{\nKeptMistake}{365}
\newcommand{\nEditedMistake}{113}
\newcommand{\nRejectedMistake}{320}
\newcommand{\nAddedMistake}{9}

\newcommand{\nLabState}{1{,}165}
\newcommand{\labelRateState}{1.4}
\newcommand{\nKeptState}{866}
\newcommand{\nEditedState}{226}
\newcommand{\nRejectedState}{272}
\newcommand{\nAddedState}{29}

\newcommand{\nLabInteraction}{2{,}648}
\newcommand{\labelRateInteraction}{3.2}
\newcommand{\nKeptInteraction}{2{,}094}
\newcommand{\nEditedInteraction}{384}
\newcommand{\nRejectedInteraction}{449}
\newcommand{\nAddedInteraction}{109}

\newcommand{\nLabSpeech}{9{,}330}
\newcommand{\labelRateSpeech}{11.2}
\newcommand{\nKeptSpeech}{6{,}026}
\newcommand{\nEditedSpeech}{2{,}435}
\newcommand{\nRejectedSpeech}{1{,}581}
\newcommand{\nAddedSpeech}{666}

\newcommand{\nLabFlag}{956}
\newcommand{\labelRateFlag}{1.2}
\newcommand{\nKeptFlag}{850}
\newcommand{\nEditedFlag}{55}
\newcommand{\nRejectedFlag}{177}
\newcommand{\nAddedFlag}{23}

\newcommand{\nEpAssembly}{50}

\newcommand{\nEpCooking}{14}

\newcommand{\nEpGames}{17}

\newcommand{\nEpFitness}{21}

\newcommand{\nEpHHA}{6}
\newcommand{\hoursHHA}{1.95}

\newcommand{\auditPersonHours}{186}
\newcommand{\auditVideoHours}{18.3}
\newcommand{\auditRealtime}{10.2}
\newcommand{\auditRealtimeMedian}{9.8}
\newcommand{\nAgreementEpisodes}{10}
\newcommand{\nAgreementAuditors}{3}
\newcommand{\nAgreementPairs}{30}
\newcommand{\agreeRaw}{0.76}
\newcommand{\agreeFolded}{0.80}
\newcommand{\pctVisibleAny}{46}
\newcommand{\pctBestAny}{21}
\newcommand{\nVisibleExo}{28{,}388}
\newcommand{\nBestExo}{210}
\newcommand{\meanVisibleViews}{3.8}
\newcommand{\labelRateEpMedian}{37.8}
\newcommand{\labelRateEpPten}{21.0}
\newcommand{\labelRateEpPninety}{55.7}
\newcommand{\labelRateGames}{47.2}
\newcommand{\labelRateSports}{24.5}

\newcommand{\hoursSessionPrecise}{13.84}
\newcommand{\videoHoursViews}{67.2}

\newcommand{\nSessionsTwoHeadCameras}{80}
\newcommand{\nSessionsOneHeadCamera}{6}

\newcommand{\nSplitSessions}{14}
\newcommand{\nSplitExtra}{16}
\newcommand{\nRecordsAccepted}{22{,}670}
\newcommand{\nRecordsEdited}{6{,}689}
\newcommand{\nRecordsAdded}{1{,}767}
\newcommand{\nRecordsTombstoned}{7{,}576}
\newcommand{\nLabHHA}{3{,}945}
\newcommand{\auditPersonHoursPrecise}{186.3}
\newcommand{\auditRealtimePrecise}{10.21}
\newcommand{\nAuditUploads}{108}
\newcommand{\agreeRawPrecise}{0.764}

\newcommand{\nBarSessions}{17}
\newcommand{\nBarBothBoards}{11}
\newcommand{\nBarOneBoard}{6}
\newcommand{\nBarSecondBoardEmpty}{2}
\newcommand{\barImuRate}{200}

%% file: sec/auto/sec56_values.tex
\newcommand{\benchMistakes}{260}

\newcommand{\benchActionMistakes}{215}
\newcommand{\benchSpokenMistakes}{45}

\newcommand{\benchHumanPeople}{2}

\newcommand{\benchGroups}{23}
\newcommand{\benchGeminiDrafted}{249}

\newcommand{\finalHumanAntBA}{73.9}
\newcommand{\finalHumanDetectBA}{79.2}
\newcommand{\finalHumanSourceBA}{84.7}
\newcommand{\finalHumanRecoveredBA}{70.0}
\newcommand{\finalHumanDetectCaught}{58.3}
\newcommand{\finalHumanDetectFalse}{0.0}
\newcommand{\finalClaudeSourceBA}{75.5}
\newcommand{\finalClaudeRecoveredBA}{55.9}
\newcommand{\finalFlashSourceBA}{72.5}
\newcommand{\finalFlashRecoveredBA}{66.1}
\newcommand{\finalGPTSourceBA}{66.8}
\newcommand{\finalGPTRecoveredBA}{66.6}

\newcommand{\metricPerfect}{100}
\newcommand{\metricChance}{50}
\newcommand{\benchClipSeconds}{8}
\newcommand{\finalStepChance}{25}

\newcommand{\finalModelCaughtMin}{0.0}
\newcommand{\finalModelCaughtMax}{18.5}
\newcommand{\finalEvaluatedModelCount}{12}

\newcommand{\finalHumanAgreement}{67.9}
\newcommand{\finalHumanKappa}{0.36}
\newcommand{\finalProbeEarlyAUC}{55.5}
\newcommand{\finalProbeReactionAUC}{71.7}
\newcommand{\finalStepAccuracy}{48.4}
\newcommand{\finalVisibilityLag}{3.5}
\newcommand{\finalTimingTolerance}{1}
\newcommand{\finalTimingAgreement}{50}
\newcommand{\benchContextSeconds}{38}
\newcommand{\FinalHumanPeople}{Two}
\newcommand{\agentQuestions}{212}
\newcommand{\agentMeanCalls}{1.18}
\newcommand{\agentMedianCalls}{1}
\newcommand{\agentMaxCallsObserved}{4}
\newcommand{\agentCallBudget}{8}
\newcommand{\agentHistoryPct}{7.5}

\newcommand{\agentCostPerQuestion}{0.057}

\newcommand{\agentLookPct}{95.8}
\newcommand{\agentZoomPct}{9.0}
\newcommand{\agentSensorsPct}{0.5}

\newcommand{\agentOverviewFrames}{6}
\newcommand{\agentHistoryOverviewFrames}{2}
\newcommand{\agentClipOverviewFrames}{4}

\newcommand{\agentRecoveredBA}{76.7}
\newcommand{\agentGuidedMeanCalls}{3.64}
\newcommand{\agentGuidedMedianCalls}{4}
\newcommand{\agentGuidedMaxCallsObserved}{7}
\newcommand{\agentGuidedLookPct}{100.0}
\newcommand{\agentGuidedZoomPct}{25.9}
\newcommand{\agentGuidedSensorsPct}{16.5}
\newcommand{\agentGuidedHeardPct}{97.6}
\newcommand{\agentGuidedHistoryPct}{99.5}
\newcommand{\agentGuidedCostPerQuestion}{0.096}

\newcommand{\agentGuidedRecoveredBA}{63.3}
\newcommand{\agentCaught}{0.0}
\newcommand{\nsTotal}{3{,}475}
\newcommand{\nsPartly}{181}
\newcommand{\nsFully}{92}
\newcommand{\nsPartlyPct}{5.2}
\newcommand{\nsFullyPct}{2.6}
\newcommand{\nsOwnFully}{2}
\newcommand{\nsOwnPartly}{32}
\newcommand{\agentCodeMeanCalls}{3.81}
\newcommand{\agentCodeMedianCalls}{4}
\newcommand{\agentCodeMaxCallsObserved}{6}
\newcommand{\agentCodeHistoryPct}{80.2}
\newcommand{\agentCodePythonCalls}{6}
\newcommand{\agentCodePythonSnippetExceptions}{1}
\newcommand{\agentCodeLookPct}{100.0}
\newcommand{\agentCodeZoomPct}{31.1}
\newcommand{\agentCodeSensorsPct}{19.3}
\newcommand{\agentCodeHeardPct}{99.1}
\newcommand{\agentCodePythonPct}{2.4}
\newcommand{\agentCodePythonQuestions}{5}
\newcommand{\agentCodeCostPerQuestion}{0.114}

\newcommand{\agentCodeRecoveredBA}{70.0}
\newcommand{\ombVoiceSourceBAGain}{17.8}
\newcommand{\ombVoiceSourceBAGainLo}{8.9}
\newcommand{\ombVoiceSourceBAGainHi}{25.0}
\newcommand{\nRecordingParticipants}{twelve}
\newcommand{\agentPerceptionQuestions}{212}
\newcommand{\agentPerceptionMeanCalls}{1.12}
\newcommand{\agentPerceptionMedianCalls}{1}
\newcommand{\agentPerceptionMaxCallsObserved}{4}
\newcommand{\agentPerceptionHistoryPct}{6.6}
\newcommand{\agentPerceptionCostPerQuestion}{0.058}
\newcommand{\agentPerceptionDetectUsedN}{0}
\newcommand{\agentPerceptionLookPct}{89.6}
\newcommand{\agentPerceptionZoomPct}{9.9}
\newcommand{\agentPerceptionSensorsPct}{0.0}
\newcommand{\agentPerceptionRequiredQuestions}{212}
\newcommand{\agentPerceptionRequiredMeanCalls}{2.28}
\newcommand{\agentPerceptionRequiredMedianCalls}{2}
\newcommand{\agentPerceptionRequiredMaxCallsObserved}{6}
\newcommand{\agentPerceptionRequiredHistoryPct}{8.0}
\newcommand{\agentPerceptionRequiredCostPerQuestion}{0.071}
\newcommand{\agentPerceptionRequiredLookPct}{94.3}
\newcommand{\agentPerceptionRequiredZoomPct}{11.8}
\newcommand{\agentPerceptionRequiredSensorsPct}{0.0}
\newcommand{\agentPerceptionRequiredHandsUsedN}{210}
\newcommand{\agentPerceptionRequiredDetectCalls}{10}

%% file: sec/auto/omb_values.tex
\providecommand{\ombRepeatRuns}{5}
\providecommand{\ombControlSourceBA}{50.4}
\providecommand{\ombControlAntBA}{53.1}
\providecommand{\ombControlDetectBA}{47.9}
\providecommand{\ombVoiceSourceBA}{68.1}
\providecommand{\ombVoiceAntBA}{48.7}
\providecommand{\ombVoiceDetectBA}{45.2}

\providecommand{\ombVoiceSourceBAGain}{17.8}
\providecommand{\ombVoiceSourceBAGainLo}{8.9}
\providecommand{\ombVoiceSourceBAGainHi}{25.0}
\providecommand{\ombAllSensorsSourceBAGain}{12.4}
\providecommand{\ombAllSensorsSourceBAGainLo}{2.1}
\providecommand{\ombAllSensorsSourceBAGainHi}{21.1}
\providecommand{\ombOracleDetectAUCGain}{10.3}
\providecommand{\ombOracleSourceAUCGain}{17.8}
\providecommand{\ombOracleRecoveredAUCGain}{10.9}

%% file: sec/auto/omb_pred_values.tex
\providecommand{\ombRepeatRuns}{5}
\providecommand{\ombPredDetectAUC}{59.4}
\providecommand{\ombPredDetectAUCGain}{11.4}

%% file: sec/auto/omb_ft_values.tex
\providecommand{\ombFtDays}{7}
\providecommand{\ombFtGroups}{9}

%% file: sec/auto/omb_two_values.tex
\providecommand{\ombTwoSplits}{2}
\providecommand{\ombTwoQuestions}{2869}
\providecommand{\ombTwoDates}{18}
\providecommand{\ombTwoRunsWord}{one}
\providecommand{\ombTwoAUntrainedAntAUC}{56.6}
\providecommand{\ombTwoAUntrainedAntAUCLo}{49.2}
\providecommand{\ombTwoAUntrainedAntAUCHi}{67.6}
\providecommand{\ombTwoAUntrainedAntBA}{49.2}
\providecommand{\ombTwoAUntrainedAntBALo}{47.5}
\providecommand{\ombTwoAUntrainedAntBAHi}{50.7}
\providecommand{\ombTwoAControlAntAUC}{59.0}
\providecommand{\ombTwoAControlAntAUCLo}{51.3}
\providecommand{\ombTwoAControlAntAUCHi}{68.5}
\providecommand{\ombTwoAControlAntBA}{54.2}
\providecommand{\ombTwoAControlAntBALo}{47.2}
\providecommand{\ombTwoAControlAntBAHi}{61.2}
\providecommand{\ombTwoASensorsAntAUC}{63.1}
\providecommand{\ombTwoASensorsAntAUCLo}{55.4}
\providecommand{\ombTwoASensorsAntAUCHi}{73.0}
\providecommand{\ombTwoASensorsAntBA}{55.8}
\providecommand{\ombTwoASensorsAntBALo}{49.9}
\providecommand{\ombTwoASensorsAntBAHi}{62.4}
\providecommand{\ombTwoAOffAntAUC}{61.6}
\providecommand{\ombTwoAOffAntAUCLo}{54.8}
\providecommand{\ombTwoAOffAntAUCHi}{70.9}
\providecommand{\ombTwoAOffAntBA}{55.0}
\providecommand{\ombTwoAOffAntBALo}{49.0}
\providecommand{\ombTwoAOffAntBAHi}{60.6}
\providecommand{\ombTwoBUntrainedAntAUC}{55.8}
\providecommand{\ombTwoBUntrainedAntAUCLo}{47.7}
\providecommand{\ombTwoBUntrainedAntAUCHi}{66.3}
\providecommand{\ombTwoBUntrainedAntBA}{53.6}
\providecommand{\ombTwoBUntrainedAntBALo}{51.8}
\providecommand{\ombTwoBUntrainedAntBAHi}{56.4}
\providecommand{\ombTwoBControlAntAUC}{59.8}
\providecommand{\ombTwoBControlAntAUCLo}{53.1}
\providecommand{\ombTwoBControlAntAUCHi}{69.6}
\providecommand{\ombTwoBControlAntBA}{52.6}
\providecommand{\ombTwoBControlAntBALo}{49.1}
\providecommand{\ombTwoBControlAntBAHi}{55.6}
\providecommand{\ombTwoBSensorsAntAUC}{59.6}
\providecommand{\ombTwoBSensorsAntAUCLo}{52.5}
\providecommand{\ombTwoBSensorsAntAUCHi}{68.6}
\providecommand{\ombTwoBSensorsAntBA}{51.5}
\providecommand{\ombTwoBSensorsAntBALo}{50.2}
\providecommand{\ombTwoBSensorsAntBAHi}{53.5}
\providecommand{\ombTwoBOffAntAUC}{60.6}
\providecommand{\ombTwoBOffAntAUCLo}{50.4}
\providecommand{\ombTwoBOffAntAUCHi}{71.3}
\providecommand{\ombTwoBOffAntBA}{53.2}
\providecommand{\ombTwoBOffAntBALo}{49.5}
\providecommand{\ombTwoBOffAntBAHi}{55.5}
\providecommand{\ombTwoMeanUntrainedAntAUC}{56.2}
\providecommand{\ombTwoMeanUntrainedAntAUCLo}{50.5}
\providecommand{\ombTwoMeanUntrainedAntAUCHi}{63.3}
\providecommand{\ombTwoMeanUntrainedAntBA}{51.4}
\providecommand{\ombTwoMeanUntrainedAntBALo}{50.1}
\providecommand{\ombTwoMeanUntrainedAntBAHi}{52.9}
\providecommand{\ombTwoMeanControlAntAUC}{59.4}
\providecommand{\ombTwoMeanControlAntAUCLo}{54.0}
\providecommand{\ombTwoMeanControlAntAUCHi}{66.1}
\providecommand{\ombTwoMeanControlAntBA}{53.4}
\providecommand{\ombTwoMeanControlAntBALo}{49.4}
\providecommand{\ombTwoMeanControlAntBAHi}{57.1}
\providecommand{\ombTwoMeanSensorsAntAUC}{61.3}
\providecommand{\ombTwoMeanSensorsAntAUCLo}{55.7}
\providecommand{\ombTwoMeanSensorsAntAUCHi}{67.8}
\providecommand{\ombTwoMeanSensorsAntBA}{53.6}
\providecommand{\ombTwoMeanSensorsAntBALo}{50.6}
\providecommand{\ombTwoMeanSensorsAntBAHi}{57.1}
\providecommand{\ombTwoMeanOffAntAUC}{61.1}
\providecommand{\ombTwoMeanOffAntAUCLo}{54.6}
\providecommand{\ombTwoMeanOffAntAUCHi}{68.2}
\providecommand{\ombTwoMeanOffAntBA}{54.1}
\providecommand{\ombTwoMeanOffAntBALo}{50.3}
\providecommand{\ombTwoMeanOffAntBAHi}{57.1}
\providecommand{\ombTwoAAntN}{715}
\providecommand{\ombTwoBAntN}{630}

\providecommand{\ombTwoAVsUntrainedAntAUC}{6.5}
\providecommand{\ombTwoAVsUntrainedAntAUCLo}{1.1}
\providecommand{\ombTwoAVsUntrainedAntAUCHi}{11.6}
\providecommand{\ombTwoAVsUntrainedAntBA}{6.5}
\providecommand{\ombTwoAVsUntrainedAntBALo}{0.9}
\providecommand{\ombTwoAVsUntrainedAntBAHi}{13.8}
\providecommand{\ombTwoBVsUntrainedAntAUC}{3.7}
\providecommand{\ombTwoBVsUntrainedAntAUCLo}{-0.1}
\providecommand{\ombTwoBVsUntrainedAntAUCHi}{7.4}
\providecommand{\ombTwoBVsUntrainedAntBA}{-2.1}
\providecommand{\ombTwoBVsUntrainedAntBALo}{-4.5}
\providecommand{\ombTwoBVsUntrainedAntBAHi}{-0.4}
\providecommand{\ombTwoMeanVsUntrainedAntAUC}{5.1}
\providecommand{\ombTwoMeanVsUntrainedAntAUCLo}{1.8}
\providecommand{\ombTwoMeanVsUntrainedAntAUCHi}{8.4}
\providecommand{\ombTwoMeanVsUntrainedAntBA}{2.2}
\providecommand{\ombTwoMeanVsUntrainedAntBALo}{-0.9}
\providecommand{\ombTwoMeanVsUntrainedAntBAHi}{5.9}
\providecommand{\ombTwoAControlVsUntrainedAntAUC}{2.4}
\providecommand{\ombTwoAControlVsUntrainedAntAUCLo}{-2.1}
\providecommand{\ombTwoAControlVsUntrainedAntAUCHi}{6.0}
\providecommand{\ombTwoAControlVsUntrainedAntBA}{5.0}
\providecommand{\ombTwoAControlVsUntrainedAntBALo}{-2.6}
\providecommand{\ombTwoAControlVsUntrainedAntBAHi}{13.0}
\providecommand{\ombTwoBControlVsUntrainedAntAUC}{3.9}
\providecommand{\ombTwoBControlVsUntrainedAntAUCLo}{-0.5}
\providecommand{\ombTwoBControlVsUntrainedAntAUCHi}{8.7}
\providecommand{\ombTwoBControlVsUntrainedAntBA}{-0.9}
\providecommand{\ombTwoBControlVsUntrainedAntBALo}{-5.0}
\providecommand{\ombTwoBControlVsUntrainedAntBAHi}{1.3}
\providecommand{\ombTwoMeanControlVsUntrainedAntAUC}{3.2}
\providecommand{\ombTwoMeanControlVsUntrainedAntAUCLo}{0.1}
\providecommand{\ombTwoMeanControlVsUntrainedAntAUCHi}{6.1}
\providecommand{\ombTwoMeanControlVsUntrainedAntBA}{2.0}
\providecommand{\ombTwoMeanControlVsUntrainedAntBALo}{-2.3}
\providecommand{\ombTwoMeanControlVsUntrainedAntBAHi}{6.1}
\providecommand{\ombTwoAVsControlAntAUC}{4.1}
\providecommand{\ombTwoAVsControlAntAUCLo}{1.8}
\providecommand{\ombTwoAVsControlAntAUCHi}{7.1}
\providecommand{\ombTwoAVsControlAntBA}{1.6}
\providecommand{\ombTwoAVsControlAntBALo}{-3.6}
\providecommand{\ombTwoAVsControlAntBAHi}{6.0}
\providecommand{\ombTwoBVsControlAntAUC}{-0.2}
\providecommand{\ombTwoBVsControlAntAUCLo}{-5.7}
\providecommand{\ombTwoBVsControlAntAUCHi}{4.0}
\providecommand{\ombTwoBVsControlAntBA}{-1.2}
\providecommand{\ombTwoBVsControlAntBALo}{-4.0}
\providecommand{\ombTwoBVsControlAntBAHi}{2.8}
\providecommand{\ombTwoMeanVsControlAntAUC}{2.0}
\providecommand{\ombTwoMeanVsControlAntAUCLo}{-1.0}
\providecommand{\ombTwoMeanVsControlAntAUCHi}{4.6}
\providecommand{\ombTwoMeanVsControlAntBA}{0.2}
\providecommand{\ombTwoMeanVsControlAntBALo}{-2.6}
\providecommand{\ombTwoMeanVsControlAntBAHi}{3.2}
\providecommand{\ombTwoAVsOffAntAUC}{1.5}
\providecommand{\ombTwoAVsOffAntAUCLo}{-0.8}
\providecommand{\ombTwoAVsOffAntAUCHi}{3.6}
\providecommand{\ombTwoAVsOffAntBA}{0.7}
\providecommand{\ombTwoAVsOffAntBALo}{-1.4}
\providecommand{\ombTwoAVsOffAntBAHi}{3.1}
\providecommand{\ombTwoBVsOffAntAUC}{-1.0}
\providecommand{\ombTwoBVsOffAntAUCLo}{-4.9}
\providecommand{\ombTwoBVsOffAntAUCHi}{3.2}
\providecommand{\ombTwoBVsOffAntBA}{-1.7}
\providecommand{\ombTwoBVsOffAntBALo}{-4.3}
\providecommand{\ombTwoBVsOffAntBAHi}{3.7}
\providecommand{\ombTwoMeanVsOffAntAUC}{0.3}
\providecommand{\ombTwoMeanVsOffAntAUCLo}{-2.0}
\providecommand{\ombTwoMeanVsOffAntAUCHi}{2.6}
\providecommand{\ombTwoMeanVsOffAntBA}{-0.5}
\providecommand{\ombTwoMeanVsOffAntBALo}{-2.2}
\providecommand{\ombTwoMeanVsOffAntBAHi}{2.6}
\providecommand{\ombTwoAUntrainedLateAUC}{56.9}
\providecommand{\ombTwoAUntrainedLateAUCLo}{51.3}
\providecommand{\ombTwoAUntrainedLateAUCHi}{66.4}
\providecommand{\ombTwoAUntrainedLateBA}{50.6}
\providecommand{\ombTwoAUntrainedLateBALo}{50.0}
\providecommand{\ombTwoAUntrainedLateBAHi}{52.2}
\providecommand{\ombTwoAControlLateAUC}{63.0}
\providecommand{\ombTwoAControlLateAUCLo}{57.4}
\providecommand{\ombTwoAControlLateAUCHi}{74.9}
\providecommand{\ombTwoAControlLateBA}{58.9}
\providecommand{\ombTwoAControlLateBALo}{52.8}
\providecommand{\ombTwoAControlLateBAHi}{67.2}
\providecommand{\ombTwoASensorsLateAUC}{67.5}
\providecommand{\ombTwoASensorsLateAUCLo}{61.0}
\providecommand{\ombTwoASensorsLateAUCHi}{78.8}
\providecommand{\ombTwoASensorsLateBA}{56.6}
\providecommand{\ombTwoASensorsLateBALo}{50.7}
\providecommand{\ombTwoASensorsLateBAHi}{64.6}
\providecommand{\ombTwoAOffLateAUC}{63.3}
\providecommand{\ombTwoAOffLateAUCLo}{57.7}
\providecommand{\ombTwoAOffLateAUCHi}{73.9}
\providecommand{\ombTwoAOffLateBA}{56.6}
\providecommand{\ombTwoAOffLateBALo}{52.1}
\providecommand{\ombTwoAOffLateBAHi}{63.4}
\providecommand{\ombTwoBUntrainedLateAUC}{65.2}
\providecommand{\ombTwoBUntrainedLateAUCLo}{59.2}
\providecommand{\ombTwoBUntrainedLateAUCHi}{74.9}
\providecommand{\ombTwoBUntrainedLateBA}{51.7}
\providecommand{\ombTwoBUntrainedLateBALo}{50.6}
\providecommand{\ombTwoBUntrainedLateBAHi}{53.2}
\providecommand{\ombTwoBControlLateAUC}{62.1}
\providecommand{\ombTwoBControlLateAUCLo}{55.5}
\providecommand{\ombTwoBControlLateAUCHi}{70.6}
\providecommand{\ombTwoBControlLateBA}{58.8}
\providecommand{\ombTwoBControlLateBALo}{54.0}
\providecommand{\ombTwoBControlLateBAHi}{65.3}
\providecommand{\ombTwoBSensorsLateAUC}{63.6}
\providecommand{\ombTwoBSensorsLateAUCLo}{55.4}
\providecommand{\ombTwoBSensorsLateAUCHi}{72.1}
\providecommand{\ombTwoBSensorsLateBA}{57.7}
\providecommand{\ombTwoBSensorsLateBALo}{53.6}
\providecommand{\ombTwoBSensorsLateBAHi}{61.3}
\providecommand{\ombTwoBOffLateAUC}{64.6}
\providecommand{\ombTwoBOffLateAUCLo}{57.0}
\providecommand{\ombTwoBOffLateAUCHi}{74.2}
\providecommand{\ombTwoBOffLateBA}{53.9}
\providecommand{\ombTwoBOffLateBALo}{50.4}
\providecommand{\ombTwoBOffLateBAHi}{59.2}
\providecommand{\ombTwoMeanUntrainedLateAUC}{61.1}
\providecommand{\ombTwoMeanUntrainedLateAUCLo}{57.0}
\providecommand{\ombTwoMeanUntrainedLateAUCHi}{67.6}
\providecommand{\ombTwoMeanUntrainedLateBA}{51.2}
\providecommand{\ombTwoMeanUntrainedLateBALo}{50.4}
\providecommand{\ombTwoMeanUntrainedLateBAHi}{52.2}
\providecommand{\ombTwoMeanControlLateAUC}{62.6}
\providecommand{\ombTwoMeanControlLateAUCLo}{57.8}
\providecommand{\ombTwoMeanControlLateAUCHi}{69.6}
\providecommand{\ombTwoMeanControlLateBA}{58.8}
\providecommand{\ombTwoMeanControlLateBALo}{54.9}
\providecommand{\ombTwoMeanControlLateBAHi}{64.2}
\providecommand{\ombTwoMeanSensorsLateAUC}{65.5}
\providecommand{\ombTwoMeanSensorsLateAUCLo}{60.1}
\providecommand{\ombTwoMeanSensorsLateAUCHi}{72.1}
\providecommand{\ombTwoMeanSensorsLateBA}{57.1}
\providecommand{\ombTwoMeanSensorsLateBALo}{53.4}
\providecommand{\ombTwoMeanSensorsLateBAHi}{61.3}
\providecommand{\ombTwoMeanOffLateAUC}{63.9}
\providecommand{\ombTwoMeanOffLateAUCLo}{59.0}
\providecommand{\ombTwoMeanOffLateAUCHi}{71.0}
\providecommand{\ombTwoMeanOffLateBA}{55.3}
\providecommand{\ombTwoMeanOffLateBALo}{52.3}
\providecommand{\ombTwoMeanOffLateBAHi}{59.5}
\providecommand{\ombTwoALateN}{237}
\providecommand{\ombTwoBLateN}{393}

\providecommand{\ombTwoAVsUntrainedLateAUC}{10.6}
\providecommand{\ombTwoAVsUntrainedLateAUCLo}{4.0}
\providecommand{\ombTwoAVsUntrainedLateAUCHi}{16.1}
\providecommand{\ombTwoAVsUntrainedLateBA}{6.0}
\providecommand{\ombTwoAVsUntrainedLateBALo}{0.6}
\providecommand{\ombTwoAVsUntrainedLateBAHi}{12.7}
\providecommand{\ombTwoBVsUntrainedLateAUC}{-1.6}
\providecommand{\ombTwoBVsUntrainedLateAUCLo}{-11.9}
\providecommand{\ombTwoBVsUntrainedLateAUCHi}{4.5}
\providecommand{\ombTwoBVsUntrainedLateBA}{6.0}
\providecommand{\ombTwoBVsUntrainedLateBALo}{1.3}
\providecommand{\ombTwoBVsUntrainedLateBAHi}{9.7}
\providecommand{\ombTwoMeanVsUntrainedLateAUC}{4.5}
\providecommand{\ombTwoMeanVsUntrainedLateAUCLo}{-1.6}
\providecommand{\ombTwoMeanVsUntrainedLateAUCHi}{8.7}
\providecommand{\ombTwoMeanVsUntrainedLateBA}{6.0}
\providecommand{\ombTwoMeanVsUntrainedLateBALo}{2.5}
\providecommand{\ombTwoMeanVsUntrainedLateBAHi}{9.7}
\providecommand{\ombTwoAControlVsUntrainedLateAUC}{6.1}
\providecommand{\ombTwoAControlVsUntrainedLateAUCLo}{1.3}
\providecommand{\ombTwoAControlVsUntrainedLateAUCHi}{11.8}
\providecommand{\ombTwoAControlVsUntrainedLateBA}{8.2}
\providecommand{\ombTwoAControlVsUntrainedLateBALo}{2.0}
\providecommand{\ombTwoAControlVsUntrainedLateBAHi}{16.6}
\providecommand{\ombTwoBControlVsUntrainedLateAUC}{-3.1}
\providecommand{\ombTwoBControlVsUntrainedLateAUCLo}{-13.1}
\providecommand{\ombTwoBControlVsUntrainedLateAUCHi}{3.7}
\providecommand{\ombTwoBControlVsUntrainedLateBA}{7.1}
\providecommand{\ombTwoBControlVsUntrainedLateBALo}{1.5}
\providecommand{\ombTwoBControlVsUntrainedLateBAHi}{14.1}
\providecommand{\ombTwoMeanControlVsUntrainedLateAUC}{1.5}
\providecommand{\ombTwoMeanControlVsUntrainedLateAUCLo}{-4.4}
\providecommand{\ombTwoMeanControlVsUntrainedLateAUCHi}{5.9}
\providecommand{\ombTwoMeanControlVsUntrainedLateBA}{7.7}
\providecommand{\ombTwoMeanControlVsUntrainedLateBALo}{3.5}
\providecommand{\ombTwoMeanControlVsUntrainedLateBAHi}{13.3}
\providecommand{\ombTwoAVsControlLateAUC}{4.5}
\providecommand{\ombTwoAVsControlLateAUCLo}{-0.5}
\providecommand{\ombTwoAVsControlLateAUCHi}{7.3}
\providecommand{\ombTwoAVsControlLateBA}{-2.2}
\providecommand{\ombTwoAVsControlLateBALo}{-12.4}
\providecommand{\ombTwoAVsControlLateBAHi}{3.1}
\providecommand{\ombTwoBVsControlLateAUC}{1.4}
\providecommand{\ombTwoBVsControlLateAUCLo}{-4.4}
\providecommand{\ombTwoBVsControlLateAUCHi}{7.7}
\providecommand{\ombTwoBVsControlLateBA}{-1.2}
\providecommand{\ombTwoBVsControlLateBALo}{-7.7}
\providecommand{\ombTwoBVsControlLateBAHi}{2.8}
\providecommand{\ombTwoMeanVsControlLateAUC}{3.0}
\providecommand{\ombTwoMeanVsControlLateAUCLo}{-0.7}
\providecommand{\ombTwoMeanVsControlLateAUCHi}{6.4}
\providecommand{\ombTwoMeanVsControlLateBA}{-1.7}
\providecommand{\ombTwoMeanVsControlLateBALo}{-7.4}
\providecommand{\ombTwoMeanVsControlLateBAHi}{1.8}
\providecommand{\ombTwoAVsOffLateAUC}{4.2}
\providecommand{\ombTwoAVsOffLateAUCLo}{0.9}
\providecommand{\ombTwoAVsOffLateAUCHi}{6.5}
\providecommand{\ombTwoAVsOffLateBA}{-0.0}
\providecommand{\ombTwoAVsOffLateBALo}{-7.2}
\providecommand{\ombTwoAVsOffLateBAHi}{5.0}
\providecommand{\ombTwoBVsOffLateAUC}{-1.0}
\providecommand{\ombTwoBVsOffLateAUCLo}{-6.0}
\providecommand{\ombTwoBVsOffLateAUCHi}{1.7}
\providecommand{\ombTwoBVsOffLateBA}{3.8}
\providecommand{\ombTwoBVsOffLateBALo}{-2.7}
\providecommand{\ombTwoBVsOffLateBAHi}{7.8}
\providecommand{\ombTwoMeanVsOffLateAUC}{1.6}
\providecommand{\ombTwoMeanVsOffLateAUCLo}{-1.3}
\providecommand{\ombTwoMeanVsOffLateAUCHi}{3.5}
\providecommand{\ombTwoMeanVsOffLateBA}{1.9}
\providecommand{\ombTwoMeanVsOffLateBALo}{-2.6}
\providecommand{\ombTwoMeanVsOffLateBAHi}{5.1}
\providecommand{\ombTwoAUntrainedFutureAUC}{49.2}
\providecommand{\ombTwoAUntrainedFutureAUCLo}{24.3}
\providecommand{\ombTwoAUntrainedFutureAUCHi}{69.9}
\providecommand{\ombTwoAUntrainedFutureBA}{50.4}
\providecommand{\ombTwoAUntrainedFutureBALo}{42.3}
\providecommand{\ombTwoAUntrainedFutureBAHi}{68.0}
\providecommand{\ombTwoAControlFutureAUC}{55.7}
\providecommand{\ombTwoAControlFutureAUCLo}{32.7}
\providecommand{\ombTwoAControlFutureAUCHi}{67.9}
\providecommand{\ombTwoAControlFutureBA}{51.3}
\providecommand{\ombTwoAControlFutureBALo}{46.7}
\providecommand{\ombTwoAControlFutureBAHi}{60.0}
\providecommand{\ombTwoASensorsFutureAUC}{54.3}
\providecommand{\ombTwoASensorsFutureAUCLo}{25.3}
\providecommand{\ombTwoASensorsFutureAUCHi}{69.4}
\providecommand{\ombTwoASensorsFutureBA}{51.5}
\providecommand{\ombTwoASensorsFutureBALo}{45.2}
\providecommand{\ombTwoASensorsFutureBAHi}{56.3}
\providecommand{\ombTwoAOffFutureAUC}{53.9}
\providecommand{\ombTwoAOffFutureAUCLo}{29.9}
\providecommand{\ombTwoAOffFutureAUCHi}{69.6}
\providecommand{\ombTwoAOffFutureBA}{49.9}
\providecommand{\ombTwoAOffFutureBALo}{44.4}
\providecommand{\ombTwoAOffFutureBAHi}{65.3}
\providecommand{\ombTwoBUntrainedFutureAUC}{50.7}
\providecommand{\ombTwoBUntrainedFutureAUCLo}{29.1}
\providecommand{\ombTwoBUntrainedFutureAUCHi}{64.6}
\providecommand{\ombTwoBUntrainedFutureBA}{48.5}
\providecommand{\ombTwoBUntrainedFutureBALo}{42.3}
\providecommand{\ombTwoBUntrainedFutureBAHi}{52.4}
\providecommand{\ombTwoBControlFutureAUC}{56.9}
\providecommand{\ombTwoBControlFutureAUCLo}{44.1}
\providecommand{\ombTwoBControlFutureAUCHi}{68.3}
\providecommand{\ombTwoBControlFutureBA}{53.0}
\providecommand{\ombTwoBControlFutureBALo}{42.5}
\providecommand{\ombTwoBControlFutureBAHi}{61.3}
\providecommand{\ombTwoBSensorsFutureAUC}{58.5}
\providecommand{\ombTwoBSensorsFutureAUCLo}{38.6}
\providecommand{\ombTwoBSensorsFutureAUCHi}{72.0}
\providecommand{\ombTwoBSensorsFutureBA}{53.9}
\providecommand{\ombTwoBSensorsFutureBALo}{38.3}
\providecommand{\ombTwoBSensorsFutureBAHi}{67.5}
\providecommand{\ombTwoBOffFutureAUC}{54.8}
\providecommand{\ombTwoBOffFutureAUCLo}{37.1}
\providecommand{\ombTwoBOffFutureAUCHi}{61.5}
\providecommand{\ombTwoBOffFutureBA}{50.1}
\providecommand{\ombTwoBOffFutureBALo}{45.9}
\providecommand{\ombTwoBOffFutureBAHi}{53.3}
\providecommand{\ombTwoMeanUntrainedFutureAUC}{49.9}
\providecommand{\ombTwoMeanUntrainedFutureAUCLo}{33.5}
\providecommand{\ombTwoMeanUntrainedFutureAUCHi}{63.0}
\providecommand{\ombTwoMeanUntrainedFutureBA}{49.4}
\providecommand{\ombTwoMeanUntrainedFutureBALo}{44.4}
\providecommand{\ombTwoMeanUntrainedFutureBAHi}{57.7}
\providecommand{\ombTwoMeanControlFutureAUC}{56.3}
\providecommand{\ombTwoMeanControlFutureAUCLo}{43.7}
\providecommand{\ombTwoMeanControlFutureAUCHi}{64.7}
\providecommand{\ombTwoMeanControlFutureBA}{52.1}
\providecommand{\ombTwoMeanControlFutureBALo}{46.7}
\providecommand{\ombTwoMeanControlFutureBAHi}{58.1}
\providecommand{\ombTwoMeanSensorsFutureAUC}{56.4}
\providecommand{\ombTwoMeanSensorsFutureAUCLo}{39.4}
\providecommand{\ombTwoMeanSensorsFutureAUCHi}{67.7}
\providecommand{\ombTwoMeanSensorsFutureBA}{52.7}
\providecommand{\ombTwoMeanSensorsFutureBALo}{44.4}
\providecommand{\ombTwoMeanSensorsFutureBAHi}{60.1}
\providecommand{\ombTwoMeanOffFutureAUC}{54.3}
\providecommand{\ombTwoMeanOffFutureAUCLo}{39.5}
\providecommand{\ombTwoMeanOffFutureAUCHi}{63.0}
\providecommand{\ombTwoMeanOffFutureBA}{50.0}
\providecommand{\ombTwoMeanOffFutureBALo}{46.5}
\providecommand{\ombTwoMeanOffFutureBAHi}{57.7}
\providecommand{\ombTwoAFutureN}{80}
\providecommand{\ombTwoBFutureN}{136}

\providecommand{\ombTwoAVsUntrainedFutureAUC}{5.1}
\providecommand{\ombTwoAVsUntrainedFutureAUCLo}{-9.2}
\providecommand{\ombTwoAVsUntrainedFutureAUCHi}{13.7}
\providecommand{\ombTwoAVsUntrainedFutureBA}{1.1}
\providecommand{\ombTwoAVsUntrainedFutureBALo}{-16.0}
\providecommand{\ombTwoAVsUntrainedFutureBAHi}{8.8}
\providecommand{\ombTwoBVsUntrainedFutureAUC}{7.8}
\providecommand{\ombTwoBVsUntrainedFutureAUCLo}{-7.1}
\providecommand{\ombTwoBVsUntrainedFutureAUCHi}{31.1}
\providecommand{\ombTwoBVsUntrainedFutureBA}{5.4}
\providecommand{\ombTwoBVsUntrainedFutureBALo}{-7.0}
\providecommand{\ombTwoBVsUntrainedFutureBAHi}{18.1}
\providecommand{\ombTwoMeanVsUntrainedFutureAUC}{6.4}
\providecommand{\ombTwoMeanVsUntrainedFutureAUCLo}{-4.2}
\providecommand{\ombTwoMeanVsUntrainedFutureAUCHi}{18.1}
\providecommand{\ombTwoMeanVsUntrainedFutureBA}{3.3}
\providecommand{\ombTwoMeanVsUntrainedFutureBALo}{-7.2}
\providecommand{\ombTwoMeanVsUntrainedFutureBAHi}{10.6}
\providecommand{\ombTwoAControlVsUntrainedFutureAUC}{6.6}
\providecommand{\ombTwoAControlVsUntrainedFutureAUCLo}{-7.5}
\providecommand{\ombTwoAControlVsUntrainedFutureAUCHi}{13.3}
\providecommand{\ombTwoAControlVsUntrainedFutureBA}{0.9}
\providecommand{\ombTwoAControlVsUntrainedFutureBALo}{-8.5}
\providecommand{\ombTwoAControlVsUntrainedFutureBAHi}{7.3}
\providecommand{\ombTwoBControlVsUntrainedFutureAUC}{6.2}
\providecommand{\ombTwoBControlVsUntrainedFutureAUCLo}{-6.9}
\providecommand{\ombTwoBControlVsUntrainedFutureAUCHi}{26.6}
\providecommand{\ombTwoBControlVsUntrainedFutureBA}{4.5}
\providecommand{\ombTwoBControlVsUntrainedFutureBALo}{-1.4}
\providecommand{\ombTwoBControlVsUntrainedFutureBAHi}{10.7}
\providecommand{\ombTwoMeanControlVsUntrainedFutureAUC}{6.4}
\providecommand{\ombTwoMeanControlVsUntrainedFutureAUCLo}{-3.2}
\providecommand{\ombTwoMeanControlVsUntrainedFutureAUCHi}{17.0}
\providecommand{\ombTwoMeanControlVsUntrainedFutureBA}{2.7}
\providecommand{\ombTwoMeanControlVsUntrainedFutureBALo}{-3.3}
\providecommand{\ombTwoMeanControlVsUntrainedFutureBAHi}{7.0}
\providecommand{\ombTwoAVsControlFutureAUC}{-1.5}
\providecommand{\ombTwoAVsControlFutureAUCLo}{-8.6}
\providecommand{\ombTwoAVsControlFutureAUCHi}{6.9}
\providecommand{\ombTwoAVsControlFutureBA}{0.3}
\providecommand{\ombTwoAVsControlFutureBALo}{-10.0}
\providecommand{\ombTwoAVsControlFutureBAHi}{4.4}
\providecommand{\ombTwoBVsControlFutureAUC}{1.6}
\providecommand{\ombTwoBVsControlFutureAUCLo}{-8.8}
\providecommand{\ombTwoBVsControlFutureAUCHi}{7.0}
\providecommand{\ombTwoBVsControlFutureBA}{0.9}
\providecommand{\ombTwoBVsControlFutureBALo}{-8.7}
\providecommand{\ombTwoBVsControlFutureBAHi}{9.4}
\providecommand{\ombTwoMeanVsControlFutureAUC}{0.1}
\providecommand{\ombTwoMeanVsControlFutureAUCLo}{-6.0}
\providecommand{\ombTwoMeanVsControlFutureAUCHi}{5.1}
\providecommand{\ombTwoMeanVsControlFutureBA}{0.6}
\providecommand{\ombTwoMeanVsControlFutureBALo}{-6.4}
\providecommand{\ombTwoMeanVsControlFutureBAHi}{5.4}
\providecommand{\ombTwoAVsOffFutureAUC}{0.4}
\providecommand{\ombTwoAVsOffFutureAUCLo}{-9.4}
\providecommand{\ombTwoAVsOffFutureAUCHi}{6.8}
\providecommand{\ombTwoAVsOffFutureBA}{1.6}
\providecommand{\ombTwoAVsOffFutureBALo}{-14.3}
\providecommand{\ombTwoAVsOffFutureBAHi}{6.5}
\providecommand{\ombTwoBVsOffFutureAUC}{3.7}
\providecommand{\ombTwoBVsOffFutureAUCLo}{-3.1}
\providecommand{\ombTwoBVsOffFutureAUCHi}{19.6}
\providecommand{\ombTwoBVsOffFutureBA}{3.8}
\providecommand{\ombTwoBVsOffFutureBALo}{-12.1}
\providecommand{\ombTwoBVsOffFutureBAHi}{18.1}
\providecommand{\ombTwoMeanVsOffFutureAUC}{2.1}
\providecommand{\ombTwoMeanVsOffFutureAUCLo}{-3.9}
\providecommand{\ombTwoMeanVsOffFutureAUCHi}{10.8}
\providecommand{\ombTwoMeanVsOffFutureBA}{2.7}
\providecommand{\ombTwoMeanVsOffFutureBALo}{-8.4}
\providecommand{\ombTwoMeanVsOffFutureBAHi}{10.1}
\providecommand{\ombTwoAUntrainedCorrectedAUC}{59.4}
\providecommand{\ombTwoAUntrainedCorrectedAUCLo}{49.0}
\providecommand{\ombTwoAUntrainedCorrectedAUCHi}{69.2}
\providecommand{\ombTwoAUntrainedCorrectedBA}{53.4}
\providecommand{\ombTwoAUntrainedCorrectedBALo}{49.2}
\providecommand{\ombTwoAUntrainedCorrectedBAHi}{59.0}
\providecommand{\ombTwoAControlCorrectedAUC}{75.2}
\providecommand{\ombTwoAControlCorrectedAUCLo}{65.6}
\providecommand{\ombTwoAControlCorrectedAUCHi}{82.0}
\providecommand{\ombTwoAControlCorrectedBA}{70.4}
\providecommand{\ombTwoAControlCorrectedBALo}{62.2}
\providecommand{\ombTwoAControlCorrectedBAHi}{77.1}
\providecommand{\ombTwoASensorsCorrectedAUC}{76.8}
\providecommand{\ombTwoASensorsCorrectedAUCLo}{69.3}
\providecommand{\ombTwoASensorsCorrectedAUCHi}{82.3}
\providecommand{\ombTwoASensorsCorrectedBA}{67.6}
\providecommand{\ombTwoASensorsCorrectedBALo}{58.2}
\providecommand{\ombTwoASensorsCorrectedBAHi}{72.6}
\providecommand{\ombTwoAOffCorrectedAUC}{74.7}
\providecommand{\ombTwoAOffCorrectedAUCLo}{67.7}
\providecommand{\ombTwoAOffCorrectedAUCHi}{81.4}
\providecommand{\ombTwoAOffCorrectedBA}{66.1}
\providecommand{\ombTwoAOffCorrectedBALo}{59.7}
\providecommand{\ombTwoAOffCorrectedBAHi}{70.4}
\providecommand{\ombTwoBUntrainedCorrectedAUC}{61.1}
\providecommand{\ombTwoBUntrainedCorrectedAUCLo}{56.0}
\providecommand{\ombTwoBUntrainedCorrectedAUCHi}{66.5}
\providecommand{\ombTwoBUntrainedCorrectedBA}{52.4}
\providecommand{\ombTwoBUntrainedCorrectedBALo}{51.2}
\providecommand{\ombTwoBUntrainedCorrectedBAHi}{54.5}
\providecommand{\ombTwoBControlCorrectedAUC}{69.5}
\providecommand{\ombTwoBControlCorrectedAUCLo}{62.1}
\providecommand{\ombTwoBControlCorrectedAUCHi}{73.9}
\providecommand{\ombTwoBControlCorrectedBA}{64.6}
\providecommand{\ombTwoBControlCorrectedBALo}{57.5}
\providecommand{\ombTwoBControlCorrectedBAHi}{69.4}
\providecommand{\ombTwoBSensorsCorrectedAUC}{71.6}
\providecommand{\ombTwoBSensorsCorrectedAUCLo}{67.3}
\providecommand{\ombTwoBSensorsCorrectedAUCHi}{74.8}
\providecommand{\ombTwoBSensorsCorrectedBA}{63.0}
\providecommand{\ombTwoBSensorsCorrectedBALo}{58.8}
\providecommand{\ombTwoBSensorsCorrectedBAHi}{67.2}
\providecommand{\ombTwoBOffCorrectedAUC}{69.1}
\providecommand{\ombTwoBOffCorrectedAUCLo}{65.6}
\providecommand{\ombTwoBOffCorrectedAUCHi}{72.4}
\providecommand{\ombTwoBOffCorrectedBA}{62.3}
\providecommand{\ombTwoBOffCorrectedBALo}{58.7}
\providecommand{\ombTwoBOffCorrectedBAHi}{66.5}
\providecommand{\ombTwoMeanUntrainedCorrectedAUC}{60.2}
\providecommand{\ombTwoMeanUntrainedCorrectedAUCLo}{54.5}
\providecommand{\ombTwoMeanUntrainedCorrectedAUCHi}{65.9}
\providecommand{\ombTwoMeanUntrainedCorrectedBA}{52.9}
\providecommand{\ombTwoMeanUntrainedCorrectedBALo}{50.6}
\providecommand{\ombTwoMeanUntrainedCorrectedBAHi}{55.8}
\providecommand{\ombTwoMeanControlCorrectedAUC}{72.3}
\providecommand{\ombTwoMeanControlCorrectedAUCLo}{66.2}
\providecommand{\ombTwoMeanControlCorrectedAUCHi}{76.6}
\providecommand{\ombTwoMeanControlCorrectedBA}{67.5}
\providecommand{\ombTwoMeanControlCorrectedBALo}{62.0}
\providecommand{\ombTwoMeanControlCorrectedBAHi}{71.8}
\providecommand{\ombTwoMeanSensorsCorrectedAUC}{74.2}
\providecommand{\ombTwoMeanSensorsCorrectedAUCLo}{69.8}
\providecommand{\ombTwoMeanSensorsCorrectedAUCHi}{77.3}
\providecommand{\ombTwoMeanSensorsCorrectedBA}{65.3}
\providecommand{\ombTwoMeanSensorsCorrectedBALo}{60.1}
\providecommand{\ombTwoMeanSensorsCorrectedBAHi}{68.5}
\providecommand{\ombTwoMeanOffCorrectedAUC}{71.9}
\providecommand{\ombTwoMeanOffCorrectedAUCLo}{68.0}
\providecommand{\ombTwoMeanOffCorrectedAUCHi}{75.7}
\providecommand{\ombTwoMeanOffCorrectedBA}{64.2}
\providecommand{\ombTwoMeanOffCorrectedBALo}{60.4}
\providecommand{\ombTwoMeanOffCorrectedBAHi}{67.2}
\providecommand{\ombTwoACorrectedN}{153}
\providecommand{\ombTwoBCorrectedN}{302}

\providecommand{\ombTwoAVsUntrainedCorrectedAUC}{17.4}
\providecommand{\ombTwoAVsUntrainedCorrectedAUCLo}{7.0}
\providecommand{\ombTwoAVsUntrainedCorrectedAUCHi}{24.5}
\providecommand{\ombTwoAVsUntrainedCorrectedBA}{14.3}
\providecommand{\ombTwoAVsUntrainedCorrectedBALo}{5.7}
\providecommand{\ombTwoAVsUntrainedCorrectedBAHi}{18.7}
\providecommand{\ombTwoBVsUntrainedCorrectedAUC}{10.5}
\providecommand{\ombTwoBVsUntrainedCorrectedAUCLo}{4.1}
\providecommand{\ombTwoBVsUntrainedCorrectedAUCHi}{14.2}
\providecommand{\ombTwoBVsUntrainedCorrectedBA}{10.6}
\providecommand{\ombTwoBVsUntrainedCorrectedBALo}{5.9}
\providecommand{\ombTwoBVsUntrainedCorrectedBAHi}{14.5}
\providecommand{\ombTwoMeanVsUntrainedCorrectedAUC}{13.9}
\providecommand{\ombTwoMeanVsUntrainedCorrectedAUCLo}{8.0}
\providecommand{\ombTwoMeanVsUntrainedCorrectedAUCHi}{18.0}
\providecommand{\ombTwoMeanVsUntrainedCorrectedBA}{12.4}
\providecommand{\ombTwoMeanVsUntrainedCorrectedBALo}{7.6}
\providecommand{\ombTwoMeanVsUntrainedCorrectedBAHi}{15.3}
\providecommand{\ombTwoAControlVsUntrainedCorrectedAUC}{15.7}
\providecommand{\ombTwoAControlVsUntrainedCorrectedAUCLo}{7.7}
\providecommand{\ombTwoAControlVsUntrainedCorrectedAUCHi}{20.6}
\providecommand{\ombTwoAControlVsUntrainedCorrectedBA}{17.0}
\providecommand{\ombTwoAControlVsUntrainedCorrectedBALo}{8.9}
\providecommand{\ombTwoAControlVsUntrainedCorrectedBAHi}{23.7}
\providecommand{\ombTwoBControlVsUntrainedCorrectedAUC}{8.5}
\providecommand{\ombTwoBControlVsUntrainedCorrectedAUCLo}{0.1}
\providecommand{\ombTwoBControlVsUntrainedCorrectedAUCHi}{13.3}
\providecommand{\ombTwoBControlVsUntrainedCorrectedBA}{12.3}
\providecommand{\ombTwoBControlVsUntrainedCorrectedBALo}{5.0}
\providecommand{\ombTwoBControlVsUntrainedCorrectedBAHi}{16.6}
\providecommand{\ombTwoMeanControlVsUntrainedCorrectedAUC}{12.1}
\providecommand{\ombTwoMeanControlVsUntrainedCorrectedAUCLo}{6.3}
\providecommand{\ombTwoMeanControlVsUntrainedCorrectedAUCHi}{15.6}
\providecommand{\ombTwoMeanControlVsUntrainedCorrectedBA}{14.6}
\providecommand{\ombTwoMeanControlVsUntrainedCorrectedBALo}{9.0}
\providecommand{\ombTwoMeanControlVsUntrainedCorrectedBAHi}{18.8}
\providecommand{\ombTwoAVsControlCorrectedAUC}{1.6}
\providecommand{\ombTwoAVsControlCorrectedAUCLo}{-3.7}
\providecommand{\ombTwoAVsControlCorrectedAUCHi}{6.2}
\providecommand{\ombTwoAVsControlCorrectedBA}{-2.7}
\providecommand{\ombTwoAVsControlCorrectedBALo}{-13.1}
\providecommand{\ombTwoAVsControlCorrectedBAHi}{3.1}
\providecommand{\ombTwoBVsControlCorrectedAUC}{2.0}
\providecommand{\ombTwoBVsControlCorrectedAUCLo}{-0.7}
\providecommand{\ombTwoBVsControlCorrectedAUCHi}{6.3}
\providecommand{\ombTwoBVsControlCorrectedBA}{-1.7}
\providecommand{\ombTwoBVsControlCorrectedBALo}{-4.7}
\providecommand{\ombTwoBVsControlCorrectedBAHi}{5.4}
\providecommand{\ombTwoMeanVsControlCorrectedAUC}{1.8}
\providecommand{\ombTwoMeanVsControlCorrectedAUCLo}{-1.2}
\providecommand{\ombTwoMeanVsControlCorrectedAUCHi}{4.9}
\providecommand{\ombTwoMeanVsControlCorrectedBA}{-2.2}
\providecommand{\ombTwoMeanVsControlCorrectedBALo}{-7.7}
\providecommand{\ombTwoMeanVsControlCorrectedBAHi}{2.1}
\providecommand{\ombTwoAVsOffCorrectedAUC}{2.1}
\providecommand{\ombTwoAVsOffCorrectedAUCLo}{-2.2}
\providecommand{\ombTwoAVsOffCorrectedAUCHi}{4.0}
\providecommand{\ombTwoAVsOffCorrectedBA}{1.5}
\providecommand{\ombTwoAVsOffCorrectedBALo}{-3.7}
\providecommand{\ombTwoAVsOffCorrectedBAHi}{3.5}
\providecommand{\ombTwoBVsOffCorrectedAUC}{2.5}
\providecommand{\ombTwoBVsOffCorrectedAUCLo}{-0.2}
\providecommand{\ombTwoBVsOffCorrectedAUCHi}{4.1}
\providecommand{\ombTwoBVsOffCorrectedBA}{0.6}
\providecommand{\ombTwoBVsOffCorrectedBALo}{-3.8}
\providecommand{\ombTwoBVsOffCorrectedBAHi}{4.8}
\providecommand{\ombTwoMeanVsOffCorrectedAUC}{2.3}
\providecommand{\ombTwoMeanVsOffCorrectedAUCLo}{-0.3}
\providecommand{\ombTwoMeanVsOffCorrectedAUCHi}{3.6}
\providecommand{\ombTwoMeanVsOffCorrectedBA}{1.1}
\providecommand{\ombTwoMeanVsOffCorrectedBALo}{-2.3}
\providecommand{\ombTwoMeanVsOffCorrectedBAHi}{3.4}
\providecommand{\ombTwoAUntrainedSourceAUC}{70.7}
\providecommand{\ombTwoAUntrainedSourceAUCLo}{46.8}
\providecommand{\ombTwoAUntrainedSourceAUCHi}{84.8}
\providecommand{\ombTwoAUntrainedSourceBA}{61.8}
\providecommand{\ombTwoAUntrainedSourceBALo}{52.7}
\providecommand{\ombTwoAUntrainedSourceBAHi}{69.7}
\providecommand{\ombTwoAControlSourceAUC}{78.5}
\providecommand{\ombTwoAControlSourceAUCLo}{64.7}
\providecommand{\ombTwoAControlSourceAUCHi}{89.2}
\providecommand{\ombTwoAControlSourceBA}{65.2}
\providecommand{\ombTwoAControlSourceBALo}{50.7}
\providecommand{\ombTwoAControlSourceBAHi}{81.9}
\providecommand{\ombTwoASensorsSourceAUC}{76.8}
\providecommand{\ombTwoASensorsSourceAUCLo}{54.6}
\providecommand{\ombTwoASensorsSourceAUCHi}{89.9}
\providecommand{\ombTwoASensorsSourceBA}{63.0}
\providecommand{\ombTwoASensorsSourceBALo}{51.3}
\providecommand{\ombTwoASensorsSourceBAHi}{73.8}
\providecommand{\ombTwoAOffSourceAUC}{73.3}
\providecommand{\ombTwoAOffSourceAUCLo}{51.5}
\providecommand{\ombTwoAOffSourceAUCHi}{86.9}
\providecommand{\ombTwoAOffSourceBA}{63.4}
\providecommand{\ombTwoAOffSourceBALo}{52.3}
\providecommand{\ombTwoAOffSourceBAHi}{78.6}
\providecommand{\ombTwoBUntrainedSourceAUC}{73.5}
\providecommand{\ombTwoBUntrainedSourceAUCLo}{59.6}
\providecommand{\ombTwoBUntrainedSourceAUCHi}{81.8}
\providecommand{\ombTwoBUntrainedSourceBA}{64.0}
\providecommand{\ombTwoBUntrainedSourceBALo}{50.4}
\providecommand{\ombTwoBUntrainedSourceBAHi}{73.6}
\providecommand{\ombTwoBControlSourceAUC}{85.2}
\providecommand{\ombTwoBControlSourceAUCLo}{81.7}
\providecommand{\ombTwoBControlSourceAUCHi}{89.9}
\providecommand{\ombTwoBControlSourceBA}{74.9}
\providecommand{\ombTwoBControlSourceBALo}{70.9}
\providecommand{\ombTwoBControlSourceBAHi}{80.7}
\providecommand{\ombTwoBSensorsSourceAUC}{80.8}
\providecommand{\ombTwoBSensorsSourceAUCLo}{76.6}
\providecommand{\ombTwoBSensorsSourceAUCHi}{87.1}
\providecommand{\ombTwoBSensorsSourceBA}{77.5}
\providecommand{\ombTwoBSensorsSourceBALo}{71.9}
\providecommand{\ombTwoBSensorsSourceBAHi}{84.0}
\providecommand{\ombTwoBOffSourceAUC}{76.9}
\providecommand{\ombTwoBOffSourceAUCLo}{72.4}
\providecommand{\ombTwoBOffSourceAUCHi}{84.6}
\providecommand{\ombTwoBOffSourceBA}{65.7}
\providecommand{\ombTwoBOffSourceBALo}{59.2}
\providecommand{\ombTwoBOffSourceBAHi}{73.1}
\providecommand{\ombTwoMeanUntrainedSourceAUC}{72.1}
\providecommand{\ombTwoMeanUntrainedSourceAUCLo}{59.1}
\providecommand{\ombTwoMeanUntrainedSourceAUCHi}{80.6}
\providecommand{\ombTwoMeanUntrainedSourceBA}{62.9}
\providecommand{\ombTwoMeanUntrainedSourceBALo}{54.9}
\providecommand{\ombTwoMeanUntrainedSourceBAHi}{69.2}
\providecommand{\ombTwoMeanControlSourceAUC}{81.9}
\providecommand{\ombTwoMeanControlSourceAUCLo}{75.1}
\providecommand{\ombTwoMeanControlSourceAUCHi}{88.0}
\providecommand{\ombTwoMeanControlSourceBA}{70.1}
\providecommand{\ombTwoMeanControlSourceBALo}{63.0}
\providecommand{\ombTwoMeanControlSourceBAHi}{79.2}
\providecommand{\ombTwoMeanSensorsSourceAUC}{78.8}
\providecommand{\ombTwoMeanSensorsSourceAUCLo}{68.0}
\providecommand{\ombTwoMeanSensorsSourceAUCHi}{86.3}
\providecommand{\ombTwoMeanSensorsSourceBA}{70.2}
\providecommand{\ombTwoMeanSensorsSourceBALo}{64.2}
\providecommand{\ombTwoMeanSensorsSourceBAHi}{76.7}
\providecommand{\ombTwoMeanOffSourceAUC}{75.1}
\providecommand{\ombTwoMeanOffSourceAUCLo}{64.5}
\providecommand{\ombTwoMeanOffSourceAUCHi}{83.1}
\providecommand{\ombTwoMeanOffSourceBA}{64.5}
\providecommand{\ombTwoMeanOffSourceBALo}{58.4}
\providecommand{\ombTwoMeanOffSourceBAHi}{73.4}
\providecommand{\ombTwoASourceN}{80}
\providecommand{\ombTwoBSourceN}{143}

\providecommand{\ombTwoAVsUntrainedSourceAUC}{6.1}
\providecommand{\ombTwoAVsUntrainedSourceAUCLo}{-4.8}
\providecommand{\ombTwoAVsUntrainedSourceAUCHi}{19.7}
\providecommand{\ombTwoAVsUntrainedSourceBA}{1.2}
\providecommand{\ombTwoAVsUntrainedSourceBALo}{-8.6}
\providecommand{\ombTwoAVsUntrainedSourceBAHi}{8.6}
\providecommand{\ombTwoBVsUntrainedSourceAUC}{7.2}
\providecommand{\ombTwoBVsUntrainedSourceAUCLo}{-1.7}
\providecommand{\ombTwoBVsUntrainedSourceAUCHi}{21.2}
\providecommand{\ombTwoBVsUntrainedSourceBA}{13.5}
\providecommand{\ombTwoBVsUntrainedSourceBALo}{2.7}
\providecommand{\ombTwoBVsUntrainedSourceBAHi}{28.4}
\providecommand{\ombTwoMeanVsUntrainedSourceAUC}{6.6}
\providecommand{\ombTwoMeanVsUntrainedSourceAUCLo}{-0.8}
\providecommand{\ombTwoMeanVsUntrainedSourceAUCHi}{16.6}
\providecommand{\ombTwoMeanVsUntrainedSourceBA}{7.3}
\providecommand{\ombTwoMeanVsUntrainedSourceBALo}{0.1}
\providecommand{\ombTwoMeanVsUntrainedSourceBAHi}{15.9}
\providecommand{\ombTwoAControlVsUntrainedSourceAUC}{7.8}
\providecommand{\ombTwoAControlVsUntrainedSourceAUCLo}{-7.0}
\providecommand{\ombTwoAControlVsUntrainedSourceAUCHi}{26.7}
\providecommand{\ombTwoAControlVsUntrainedSourceBA}{3.4}
\providecommand{\ombTwoAControlVsUntrainedSourceBALo}{-7.9}
\providecommand{\ombTwoAControlVsUntrainedSourceBAHi}{18.0}
\providecommand{\ombTwoBControlVsUntrainedSourceAUC}{11.7}
\providecommand{\ombTwoBControlVsUntrainedSourceAUCLo}{4.3}
\providecommand{\ombTwoBControlVsUntrainedSourceAUCHi}{24.8}
\providecommand{\ombTwoBControlVsUntrainedSourceBA}{10.9}
\providecommand{\ombTwoBControlVsUntrainedSourceBALo}{-0.2}
\providecommand{\ombTwoBControlVsUntrainedSourceBAHi}{27.5}
\providecommand{\ombTwoMeanControlVsUntrainedSourceAUC}{9.7}
\providecommand{\ombTwoMeanControlVsUntrainedSourceAUCLo}{1.5}
\providecommand{\ombTwoMeanControlVsUntrainedSourceAUCHi}{21.3}
\providecommand{\ombTwoMeanControlVsUntrainedSourceBA}{7.2}
\providecommand{\ombTwoMeanControlVsUntrainedSourceBALo}{-1.2}
\providecommand{\ombTwoMeanControlVsUntrainedSourceBAHi}{18.6}
\providecommand{\ombTwoAVsControlSourceAUC}{-1.7}
\providecommand{\ombTwoAVsControlSourceAUCLo}{-14.2}
\providecommand{\ombTwoAVsControlSourceAUCHi}{4.9}
\providecommand{\ombTwoAVsControlSourceBA}{-2.2}
\providecommand{\ombTwoAVsControlSourceBALo}{-15.5}
\providecommand{\ombTwoAVsControlSourceBAHi}{5.0}
\providecommand{\ombTwoBVsControlSourceAUC}{-4.5}
\providecommand{\ombTwoBVsControlSourceAUCLo}{-8.7}
\providecommand{\ombTwoBVsControlSourceAUCHi}{0.7}
\providecommand{\ombTwoBVsControlSourceBA}{2.5}
\providecommand{\ombTwoBVsControlSourceBALo}{-0.8}
\providecommand{\ombTwoBVsControlSourceBAHi}{6.0}
\providecommand{\ombTwoMeanVsControlSourceAUC}{-3.1}
\providecommand{\ombTwoMeanVsControlSourceAUCLo}{-9.7}
\providecommand{\ombTwoMeanVsControlSourceAUCHi}{1.0}
\providecommand{\ombTwoMeanVsControlSourceBA}{0.1}
\providecommand{\ombTwoMeanVsControlSourceBALo}{-6.6}
\providecommand{\ombTwoMeanVsControlSourceBAHi}{4.2}
\providecommand{\ombTwoAVsOffSourceAUC}{3.5}
\providecommand{\ombTwoAVsOffSourceAUCLo}{-0.7}
\providecommand{\ombTwoAVsOffSourceAUCHi}{6.7}
\providecommand{\ombTwoAVsOffSourceBA}{-0.4}
\providecommand{\ombTwoAVsOffSourceBALo}{-11.4}
\providecommand{\ombTwoAVsOffSourceBAHi}{5.4}
\providecommand{\ombTwoBVsOffSourceAUC}{3.8}
\providecommand{\ombTwoBVsOffSourceAUCLo}{-0.0}
\providecommand{\ombTwoBVsOffSourceAUCHi}{7.4}
\providecommand{\ombTwoBVsOffSourceBA}{11.8}
\providecommand{\ombTwoBVsOffSourceBALo}{6.7}
\providecommand{\ombTwoBVsOffSourceBAHi}{18.0}
\providecommand{\ombTwoMeanVsOffSourceAUC}{3.6}
\providecommand{\ombTwoMeanVsOffSourceAUCLo}{0.9}
\providecommand{\ombTwoMeanVsOffSourceAUCHi}{6.0}
\providecommand{\ombTwoMeanVsOffSourceBA}{5.7}
\providecommand{\ombTwoMeanVsOffSourceBALo}{-0.2}
\providecommand{\ombTwoMeanVsOffSourceBAHi}{9.8}
\providecommand{\ombTwoAntAUC}{5.1}
\providecommand{\ombTwoAntAUCLo}{1.8}
\providecommand{\ombTwoAntAUCHi}{8.4}
\providecommand{\ombTwoCorrectedAUC}{13.9}
\providecommand{\ombTwoCorrectedAUCLo}{8.0}
\providecommand{\ombTwoCorrectedAUCHi}{18.0}
\providecommand{\ombTwoLateBA}{6.0}
\providecommand{\ombTwoLateBALo}{2.5}
\providecommand{\ombTwoLateBAHi}{9.7}
\providecommand{\ombTwoLateAUC}{4.5}
\providecommand{\ombTwoLateAUCLo}{-1.6}
\providecommand{\ombTwoLateAUCHi}{8.7}
\providecommand{\ombTwoControlCorrectedAUC}{12.1}
\providecommand{\ombTwoControlCorrectedAUCLo}{6.3}
\providecommand{\ombTwoControlCorrectedAUCHi}{15.6}
\providecommand{\ombTwoSourceOffAUC}{3.6}
\providecommand{\ombTwoSourceOffAUCLo}{0.9}
\providecommand{\ombTwoSourceOffAUCHi}{6.0}
\providecommand{\ombTwoCorrectedOffAUC}{2.3}
\providecommand{\ombTwoCorrectedOffAUCLo}{-0.3}
\providecommand{\ombTwoCorrectedOffAUCHi}{3.6}
\providecommand{\ombTwoLateOffAUC}{1.6}
\providecommand{\ombTwoLateOffAUCLo}{-1.3}
\providecommand{\ombTwoLateOffAUCHi}{3.5}
\providecommand{\ombTwoLayerQuestions}{1604}
\providecommand{\ombTwoALayersAntAUC}{59.9}
\providecommand{\ombTwoALayersAntAUCLo}{54.1}
\providecommand{\ombTwoALayersAntAUCHi}{66.5}
\providecommand{\ombTwoALayersAntBA}{53.0}
\providecommand{\ombTwoALayersAntBALo}{48.5}
\providecommand{\ombTwoALayersAntBAHi}{55.2}
\providecommand{\ombTwoALayersLateAUC}{65.7}
\providecommand{\ombTwoALayersLateAUCLo}{57.3}
\providecommand{\ombTwoALayersLateAUCHi}{74.6}
\providecommand{\ombTwoALayersLateBA}{58.7}
\providecommand{\ombTwoALayersLateBALo}{52.4}
\providecommand{\ombTwoALayersLateBAHi}{65.5}
\providecommand{\ombTwoALayersFutureAUC}{57.4}
\providecommand{\ombTwoALayersFutureAUCLo}{32.2}
\providecommand{\ombTwoALayersFutureAUCHi}{73.2}
\providecommand{\ombTwoALayersFutureBA}{51.3}
\providecommand{\ombTwoALayersFutureBALo}{40.9}
\providecommand{\ombTwoALayersFutureBAHi}{61.5}
\providecommand{\ombTwoALayersCorrectedAUC}{74.3}
\providecommand{\ombTwoALayersCorrectedAUCLo}{67.5}
\providecommand{\ombTwoALayersCorrectedAUCHi}{81.4}
\providecommand{\ombTwoALayersCorrectedBA}{66.5}
\providecommand{\ombTwoALayersCorrectedBALo}{57.1}
\providecommand{\ombTwoALayersCorrectedBAHi}{76.7}
\providecommand{\ombTwoALayersSourceAUC}{73.0}
\providecommand{\ombTwoALayersSourceAUCLo}{57.6}
\providecommand{\ombTwoALayersSourceAUCHi}{85.2}
\providecommand{\ombTwoALayersSourceBA}{61.9}
\providecommand{\ombTwoALayersSourceBALo}{47.0}
\providecommand{\ombTwoALayersSourceBAHi}{75.0}

%% file: sec/auto/agent_code_required_values.tex
\providecommand{\agentCodeRequiredQuestions}{212}
\providecommand{\agentCodeRequiredMeanCalls}{3.81}
\providecommand{\agentCodeRequiredMedianCalls}{4}
\providecommand{\agentCodeRequiredMaxCallsObserved}{6}
\providecommand{\agentCodeRequiredHistoryPct}{63.7}
\providecommand{\agentCodeRequiredCostPerQuestion}{0.108}
\providecommand{\agentCodeRequiredPythonCalls}{222}
\providecommand{\agentCodeRequiredPythonCallsPerQuestion}{1.05}
\providecommand{\agentCodeRequiredSnippetExceptions}{5}
\providecommand{\agentCodeRequiredSandboxFailures}{0}
\providecommand{\agentCodeRequiredLookPct}{94.8}
\providecommand{\agentCodeRequiredZoomPct}{12.7}
\providecommand{\agentCodeRequiredSensorsPct}{10.4}
\providecommand{\agentCodeRequiredHeardPct}{99.1}
\providecommand{\agentCodeRequiredPythonPct}{100.0}

%% file: sec/auto/agent_paired_values.tex
\providecommand{\agentRequiredPairedIntervalCount}{20}
\providecommand{\agentRequiredPairedCIPct}{95}

%% file: sec/auto/agent_paired_all_values.tex
\providecommand{\agentPairedAllIntervalCount}{40}
\providecommand{\agentPairedAllPairCount}{eight}

%% file: sec/auto/bench_vs_dataset.tex
\providecommand{\benchMistakesReleased}{258}
\providecommand{\benchExtraRecordingMistakes}{2}

%% file: sec/auto/rigs_values.tex
\providecommand{\rigsSessions}{84}
\providecommand{\rigsDirections}{252}

%% file: sec/auto/reframe_values.tex
\providecommand{\benchSessions}{80}
\providecommand{\benchFinalRuleEpisodes}{95}
\providecommand{\benchMistakesReleased}{258}
\providecommand{\benchExtraRecordingMistakes}{2}
\providecommand{\benchFurtherSessionsWord}{one}
\providecommand{\benchGateOutsideFreeze}{70}
\providecommand{\benchGateLaterSessions}{62}
\providecommand{\benchGateInduced}{8}
\providecommand{\benchGateNoQuestion}{15}
\providecommand{\benchGateSearch}{12}
\providecommand{\benchGateOtherWording}{176}
\providecommand{\benchGateDuplicate}{21}
\providecommand{\benchGateJoint}{8}
\providecommand{\reframeAudioCorrectionDrop}{19.3}
\providecommand{\reframeAudioCorrectionDropLo}{10.9}
\providecommand{\reframeAudioCorrectionDropHi}{32.3}
\providecommand{\reframeAudioSourceDrop}{21.3}
\providecommand{\reframeAudioSourceDropLo}{4.5}
\providecommand{\reframeAudioSourceDropHi}{49.0}

\providecommand{\reframeAgentRunCount}{6}

%% file: sec/auto/freeze_consistency_values.tex
\providecommand{\benchAntLookOne}{158}
\providecommand{\benchAntLookTwo}{158}
\providecommand{\benchAntLookFour}{158}
\providecommand{\benchAntLookEight}{157}
\providecommand{\benchDetectLookalikes}{160}
\providecommand{\benchAskedMistakeSessions}{64}
\providecommand{\benchAskedMistakeEpisodes}{70}
\providecommand{\benchErrorTypeCount}{10}
\providecommand{\benchTypeOptionCount}{4}

%% file: sec/auto/review_wording_values.tex
\providecommand{\reviewOriginPro}{213}
\providecommand{\reviewOriginFlash}{36}
\providecommand{\reviewOriginClaude}{7}
\providecommand{\reviewOriginHuman}{4}
\providecommand{\reviewAccepted}{195}
\providecommand{\reviewEditedAction}{60}
\providecommand{\reviewEditNoAction}{1}
\providecommand{\reviewEdited}{61}
\providecommand{\reviewLaterShift}{4.4}

%% file: sec/auto/freeze_ci_values.tex
\providecommand{\freezeHeadIMUDetectBA}{52.9}
\providecommand{\freezeHeadIMUDetectLo}{50.3}
\providecommand{\freezeHeadIMUDetectHi}{56.0}

%% file: sec/auto/human_values.tex
\providecommand{\benchHumanPeople}{}
\renewcommand{\benchHumanPeople}{5}

\providecommand{\FinalHumanPeople}{}
\renewcommand{\FinalHumanPeople}{Five}

\providecommand{\finalHumanAntBA}{}
\renewcommand{\finalHumanAntBA}{73.4}
\providecommand{\finalHumanDetectBA}{}
\renewcommand{\finalHumanDetectBA}{78.2}
\providecommand{\finalHumanSourceBA}{}
\renewcommand{\finalHumanSourceBA}{81.0}
\providecommand{\finalHumanRecoveredBA}{}
\renewcommand{\finalHumanRecoveredBA}{78.0}
\providecommand{\finalHumanDetectCaught}{}
\renewcommand{\finalHumanDetectCaught}{71.4}
\providecommand{\finalHumanDetectFalse}{}
\renewcommand{\finalHumanDetectFalse}{15.0}
\providecommand{\finalHumanAgreement}{}
\renewcommand{\finalHumanAgreement}{72.1}
\providecommand{\finalHumanKappa}{}
\renewcommand{\finalHumanKappa}{0.44}
\providecommand{\finalVisibilityLag}{}
\renewcommand{\finalVisibilityLag}{1.4}
\providecommand{\finalTimingAgreement}{}
\renewcommand{\finalTimingAgreement}{24}
\providecommand{\finalTimingTolerance}{}
\renewcommand{\finalTimingTolerance}{1}

%% file: sec/auto/supp_agent_tools_styles.tex
\usepackage{textcomp}
\lstdefinestyle{agentcall}{basicstyle=\fontencoding{T1}\ttfamily\fontsize{7.2}{8.2}\selectfont,columns=fullflexible,keepspaces=true,breaklines=true,breakatwhitespace=false,showstringspaces=false,upquote=true,aboveskip=0pt,belowskip=0pt,frame=none,linewidth=\linewidth}
\lstdefinestyle{agentreturn}{basicstyle=\fontencoding{T1}\ttfamily\fontsize{7.2}{8.2}\selectfont,columns=fullflexible,keepspaces=true,breaklines=true,breakatwhitespace=false,showstringspaces=false,upquote=true,aboveskip=0pt,belowskip=0pt,frame=none,linewidth=\linewidth}

%% file: sec/auto/dump_methods.tex
\newcommand{\dumpCalibRuns}{19}
\newcommand{\dumpAllEpisodes}{107}
\newcommand{\dumpTaskEpisodes}{104}
\newcommand{\dumpReleasedEpisodes}{102}
\newcommand{\dumpFinalRecordings}{86}
\newcommand{\dumpAuditFiles}{108}
\newcommand{\dumpAuditRecordings}{84}
\newcommand{\dumpAuditors}{18}

\newcommand{\dumpDraftPrecisionTask}{0.85}
\newcommand{\dumpDraftPrecisionAll}{0.81}
\newcommand{\dumpMistakePrecisionTask}{0.63}

\newcommand{\dumpDraftPacks}{86}
\newcommand{\dumpVideoRate}{30}
\newcommand{\dumpSignalRate}{100}

\newcommand{\dumpCalibSingle}{30}
\newcommand{\dumpCalibShared}{60}
\newcommand{\dumpDualPacks}{80}
\newcommand{\dumpSubGHzMedianSD}{0.0093}
\newcommand{\dumpLabDelay}{60}
\newcommand{\dumpLaptopDelay}{14}
\newcommand{\dumpLabSwitches}{6}
\newcommand{\dumpLaptopSwitches}{10}
\newcommand{\dumpLabResiduals}{-4,\,+7,\,-2}
\newcommand{\dumpDraftCount}{35{,}743}
\newcommand{\dumpDraftChunk}{300}
\newcommand{\dumpDraftTemperature}{0}
\newcommand{\dumpAuditGapCap}{300}

%% file: sec/auto/symbols.tex
\newcommand{\symEgo}{\raisebox{-0.18ex}{\includegraphics[height=1.6ex]{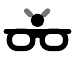}}}
\newcommand{\symExo}{\raisebox{-0.18ex}{\includegraphics[height=1.6ex]{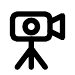}}}
\newcommand{\symAudio}{\raisebox{-0.18ex}{\includegraphics[height=1.6ex]{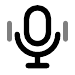}}}
\newcommand{\symSpeech}{\raisebox{-0.18ex}{\includegraphics[height=1.6ex]{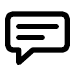}}}
\newcommand{\symGaze}{\raisebox{-0.18ex}{\includegraphics[height=1.6ex]{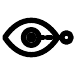}}}
\newcommand{\symIMU}{\raisebox{-0.18ex}{\includegraphics[height=1.6ex]{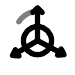}}}

\newcommand{\symEMG}{\raisebox{-0.18ex}{\includegraphics[height=1.6ex]{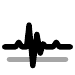}}}

\newcommand{\symPPG}{\raisebox{-0.18ex}{\includegraphics[height=1.6ex]{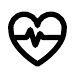}}}

%% file: sec/0_abstract.tex
\begin{abstract}
Recognizing human actions does not necessarily reveal their
intentions, consequences, or how people respond to mistakes.
We introduce \tg{}, a multimodal dataset connecting seven
layers of human interaction understanding beyond action
recognition: intention evidence, motor activity, physical
interaction, object-state change, procedural outcome,
feedback, and correction.
\tg{} contains $\nSessions{}$ two-person sessions
($\hoursSessionPrecise{}$ interaction hours;
$\videoHoursViews{}$ view-hours), with synchronized
egocentric and exocentric video, audio, gaze, motion,
and wrist neuromuscular signals, alongside $\nLabels{}$
audited annotations across eight label types.
We introduce \benchname{} to evaluate mistake anticipation,
early detection, first-response identification, and
correction completion.
On history-matched questions, humans achieve
$\finalHumanDetectBA{}\%$ balanced accuracy near annotated
onset, while $\finalEvaluatedModelCount{}$ evaluated models
show limited detection accuracy despite modest confidence
ranking signals; anticipation remains near chance.
Adding per-person voice activity improves first-response
identification by $\ombVoiceSourceBAGain{}$
balanced-accuracy points on held-out sessions.
\end{abstract}

\vspace{-.2in}

%% file: sec/1_introduction.tex
\section{Introduction}
\label{sec:intro}

A video model can recognize nearly every action in a human interaction and still fail to understand what is happening. Recognizing an action does not reveal the person's intention, whether the action is appropriate for the task, what consequences it produces, or how others respond. Advancing video AI therefore requires moving beyond isolated action recognition toward understanding the relationships among human intentions, physical execution, task outcomes, and interpersonal responses.

Consider two people disassembling a monitor stand
(\cref{fig:teaser}). One person turns the mount screws with
the wrong tool. Three seconds later, their partner suggests
a smaller wrench and points to it, and the person continues
disassembly using the suggested tool. An action-recognition
model may correctly identify \emph{turning a screw}, yet fail
to recognize that the tool is inappropriate, why the partner
intervenes, or whether the correction succeeds. Understanding
this interaction requires several complementary layers of
evidence: the task goal and its associated steps provide
\emph{intention evidence}; wrist surface electromyography
(sEMG) and inertial measurements (IMU) capture
\emph{motor activity}; video records the tool contacting
the screw (\emph{physical interaction}) and whether the
screw loosens (\emph{object-state change}); task progress
provides \emph{procedural outcome} evidence; the partner's
suggestion constitutes \emph{feedback}; and switching tools
represents a \emph{correction}. Together, these seven layers
relate intentions and actions to their physical consequences,
task outcomes, and human responses.

Existing video datasets provide important foundations for
understanding human activity, but emphasize different aspects
of this process. Ego-Exo4D~\cite{grauman2024egoexo4d}
supports multi-view understanding of skilled activity,
including procedural steps, proficiency, and expert
commentary. Assembly101~\cite{sener2022assembly101}
and CaptainCook4D~\cite{peddi2024captaincook4d}
annotate procedural mistakes, while
HoloAssist~\cite{wang2023holoassist} captures
instructor--performer interactions and corrective assistance.
More recent works study assembly-state anomalies,
co-located assistance, and proactive interventions
\cite{ajikumar2026dyad,wen2026impact,kundu2026plan,
bhattacharyya2026streaming}. Collectively, these datasets
advance our understanding of actions, mistakes, and assistance,
but their annotations and sensing modalities do not always
connect these aspects within the same interaction. Without these connections, it is difficult
to determine whether an action is a mistake, when that mistake
becomes observable, or whether a subsequent correction
successfully restores task progress.

\begin{figure}[t]
  \centering
  \includegraphics[width=\linewidth]{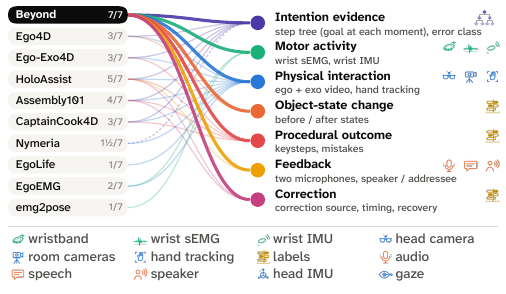}
  \caption{
  \textbf{Seven layers of human interaction understanding
  and their coverage across datasets.}
  \textbf{Left:} Existing datasets and the number of
  interaction layers each captures.
  \textbf{Middle:} The seven layers, from intention
  evidence and motor activity to feedback and correction.
  \textbf{Right:} The synchronized sensing modalities
  and annotations provided by \tg{} to support these
  layers. Intention evidence is inferred from annotated
  task goals and procedural steps rather than directly
  measured by sensors. Small modality symbols indicate
  the recorded signals and derived annotations associated
  with each layer. IMU denotes inertial measurement unit;
  sEMG, surface electromyography.
  Dataset coverage is based on the modalities and
  annotations documented in the respective works
  ~\cite{grauman2022ego4d,song2023ego4dgoalstep,
  grauman2024egoexo4d,wang2023holoassist,
  sener2022assembly101,peddi2024captaincook4d,
  ma2024nymeria,yang2025egolife,xi2026egoemg,
  salter2024emg2pose}.
  Intention coverage includes hierarchical goal--step
  or intent annotations (Ego4D through Goal-Step;
  Nymeria's free-form intent narration is indicated
  as partial coverage).
  Connections indicate documented coverage, not
  causal relationships.
  }
  \label{fig:interaction_structure}
\end{figure}

We organize these complementary sources of evidence into
\emph{seven layers of human interaction understanding}
(\cref{fig:interaction_structure}).
The layers are informed by Norman's seven-stage model of
action~\cite{norman1986user}, which decomposes a single
actor's behavior into execution and evaluation stages:
in \tg{}, the feedback and correction layers treat
evaluation as an interpersonal process, completed by a
co-present partner who perceives and responds to the mistake.
Some layers are directly observed through sensing modalities,
including movement, physical contact, and communication,
while others are established through annotations relating
observations to goals, state changes, and outcomes. In particular,
intention evidence is inferred from task goals, keysteps,
and observable instructions, rather than measured directly
by a sensor. We refer to the relationships among these
layers as the \emph{interaction chain}. The seven conceptual
layers map many-to-many onto eight annotation types
(\cref{tab:layers}).

To support research beyond isolated action recognition,
we introduce \tg{}, a multimodal dataset that
connects evidence across seven layers within shared human interactions.
Rather than focusing only on individual task execution,
\tg{} records a \emph{performer} and a co-present
\emph{partner}, allowing us to study not only what each
person does, but also how their actions, observations,
and responses relate to one another. The release contains
$\nSessions{}$ two-person sessions spanning assembly and
repair, cooking, games and puzzles, and sports and fitness.
Synchronized egocentric and exocentric video, audio, gaze,
motion, and wrist neuromuscular signals capture both
participants and their shared workspace. An agent-assisted,
human-audited annotation framework connects atomic actions
and procedural steps to object-state changes, mistakes,
feedback, correction attempts, and recovery. 

We use \emph{mistake understanding} as a challenging
test case for examining relationships among these layers. Recognizing an
action alone cannot establish whether it is correct;
this requires relating the observed behavior to the
intended task and its physical consequences. Similarly,
understanding how a mistake is addressed requires
identifying feedback, correction attempts, and subsequent
task outcomes. Our \benchname{} benchmark therefore
evaluates whether models can anticipate mistakes before
their onset, detect them near annotated onset,
identify who first responds, and determine whether a
correction has been completed. Strict observation cutoffs
separate evidence available before human intervention
from feedback that may reveal the mistake.
Because annotated onset may precede visible evidence,
the benchmark also examines how evaluation timing
affects mistake detection. 

Our evaluation reveals a substantial challenge for
current video AI. Human participants perform above
chance on these tasks, while evaluated models
show limited ability to anticipate mistakes or
identify them near annotated onset (\cref{tab:mk-main}).
These comparisons reflect the evaluated observation
conditions, and onset-based performance must be interpreted
in light of when evidence becomes observable.
Models perform better when identifying observed responses,
although no-video controls show that some answers can be
inferred from text and metadata alone. These findings identify challenges in connecting observed actions to their correctness, consequences, and recovery,
rather than establishing that models lack such
understanding altogether.
\tg{} provides the synchronized
observations and structured annotations needed to
investigate this gap and develop video models capable
of richer human interaction understanding.

Our contributions are threefold:
(1) \textbf{A multimodal human interaction dataset}
capturing co-present performer--partner activities
through synchronized egocentric and exocentric video,
wrist neuromuscular activity, gaze, audio, and
temporally linked annotations of task execution
and interpersonal responses.
(2) \textbf{Seven layers of human interaction understanding}
organizing complementary evidence across
intention evidence, motor activity, physical
interaction, object-state change, procedural outcome,
feedback, and correction through agent-drafted,
human-audited annotations.
(3) \textbf{The \benchname{} benchmark} evaluating
temporally grounded mistake anticipation, early detection,
first-response identification, and correction completion,
with history-matched and no-video controls
and analyses of observation timing.

%% file: sec/2_related.tex
\section{Related Work}
\label{sec:related}

\paragraph{From action recognition to human interaction understanding.}
Large-scale video datasets have advanced action recognition,
forecasting, and procedural understanding.
EPIC-KITCHENS-100~\cite{damen2022epic100} and
Ego4D~\cite{grauman2022ego4d} provide egocentric
activity annotations and forecasting benchmarks,
while Ego-Exo4D~\cite{grauman2024egoexo4d} and
EgoExoLearn~\cite{huang2024egoexolearn} connect
first- and third-person views of skilled activities.
HD-EPIC~\cite{perrett2025hdepic} and
HOT3D~\cite{banerjee2025hot3d} offer detailed
object and geometric grounding.
More recent datasets, including
Nymeria~\cite{ma2024nymeria},
EgoLife~\cite{yang2025egolife},
CoMind~\cite{gavryushin2026comind}, and
\cite{kong2025aria}, capture co-located participants
and their shared environments.
HoloAssist~\cite{wang2023holoassist},
EgoInstruct~\cite{sakai2025egoinstruct}, and
DYAD~\cite{ajikumar2026dyad} further document
instruction and assistance between people.
While these datasets provide complementary
views of human activity, their sensing modalities
and annotations emphasize different aspects of
task execution and interpersonal interaction.
This leaves opportunities to jointly examine
how task goals, motor execution, physical consequences,
procedural outcomes, and interpersonal responses
relate over time.
\tg{} supports this joint analysis by connecting
seven complementary layers of human interaction
understanding through temporally aligned
multimodal observations and annotations.

\paragraph{Understanding mistakes, feedback, and recovery.}
Human-error research distinguishes errors in
planning from errors in execution
\cite{reason1990human,norman1981,rasmussen1983},
as well as observable deviations in timing,
sequence, object selection, or force
\cite{hollnagel1993}.
Importantly, recognizing an error and recovering
from it are distinct processes, potentially
involving different people
\cite{sellen1994,kontogiannis1999,schegloff1977}.
Existing datasets capture different aspects
of these processes.
Assembly101~\cite{sener2022assembly101},
EPIC-Tent~\cite{jang2019epictent}, and
HoloAssist~\cite{wang2023holoassist} contain
naturally occurring procedural errors, while
CaptainCook4D~\cite{peddi2024captaincook4d}
and EgoPER~\cite{lee2024egoper} introduce
scripted mistakes.
IndustReal~\cite{schoonbeek2024industreal},
EgoOops~\cite{haneji2025egooops}, and
IndEgo~\cite{chavan2025indego} examine
procedural correctness and task deviations.
IMPACT~\cite{wen2026impact} additionally
annotates anomalous and recovery phases,
while recent approaches synthesize mistakes
and recoveries at scale
\cite{li2026matt,loginova2026mistakes}.
Assistance datasets such as WTaG~\cite{bao2023wtag},
Ego-EXTRA~\cite{ragusa2025egoextra}, and
Ego-MC-Bench~\cite{bhattacharyya2026streaming}
capture corrective feedback.
Building on these complementary efforts,
\tg{} connects naturally occurring mistakes
with their preceding actions, physical outcomes,
interpersonal feedback, correction attempts,
and recovery, while separately annotating
the first response, the correction attempt,
and whether task progress is restored.
This separation allows the response to a
mistake to be studied without assuming that
feedback necessarily leads to successful recovery.

\paragraph{Anticipating and detecting mistakes.}
Existing mistake-detection methods often compare
observed execution with expected actions,
procedural sequences, or outcomes.
These include spatial and temporal assembly
models~\cite{ding2023mistake}, learned
representations of normal execution
\cite{lee2024egoper,huang2025amnar},
task graphs~\cite{seminara2024dtgl,lee2025gtg2vid},
and action-effect reasoning~\cite{guo2026aem}.
Online approaches such as PREGO and TI-PREGO
\cite{flaborea2024prego,plini2024tiprego}
detect deviations from anticipated steps,
while gaze-based~\cite{mazzamuto2025gazing},
zero-shot~\cite{ozsoy2026zeprom}, and
early-exit~\cite{majumder2026mistexit}
methods explore alternative evidence and
earlier detection.
PROVIA~\cite{wen2026provia} emphasizes
continuous evaluation under false-alarm constraints.
Related work on action anticipation and early
recognition predicts future or ongoing actions
\cite{furnari2019what,ryoo2011activity},
while Oops!~\cite{epstein2020oops} and
PaSBench-Video~\cite{zhao2026pasbenchvideo}
consider unintentional actions and accident warnings.

Beyond identifying a deviation, understanding
a mistake requires distinguishing when it occurs,
when evidence of it becomes observable, how people
respond, and whether the task recovers.
\benchname{} evaluates these questions through
mistake anticipation, early detection,
first-response identification, and correction
completion. Observation cutoffs prevent
models from using subsequent human reactions
to answer earlier questions,
while history-matched and look-alike negatives
test whether models distinguish actual mistakes
from plausible alternatives.
Because annotated onsets may precede visible
evidence, we separately analyze the effect
of observation timing rather than treating
onset-based detection as a complete measure
of mistake understanding.

\paragraph{Multimodal evidence of human behavior.}
Understanding human interactions can benefit
from signals beyond video.
Gaze often precedes manual actions and can
indicate upcoming object interactions
\cite{land1999,land2001,johansson2001,
mennie2007,huang2015}.
Wrist surface electromyography (sEMG) captures
neuromuscular activity and supports hand-pose
and action understanding
\cite{salter2024emg2pose,xi2026egoemg,
dessalene2026motorsense}.
ActionSense~\cite{delpreto2022actionsense}
combines muscle activity, eye tracking, and
body tracking during kitchen activities.
These modalities provide complementary
measurements of movement and attention, but
their relationships to procedural correctness,
interpersonal feedback, and recovery remain
less systematically studied in synchronized
two-person interactions.
\tg{} combines egocentric and exocentric video,
gaze, wrist sEMG, IMU, and audio with
temporally aligned interaction annotations,
providing a basis for examining when
additional sensing modalities contribute
information beyond video, and which aspects
of interaction benefit from them.

%% file: sec/3_dataset.tex
\section{The \tg{} Dataset}
\label{sec:dataset}
\begin{figure}[t]
  \centering
  \includegraphics[width=\linewidth]{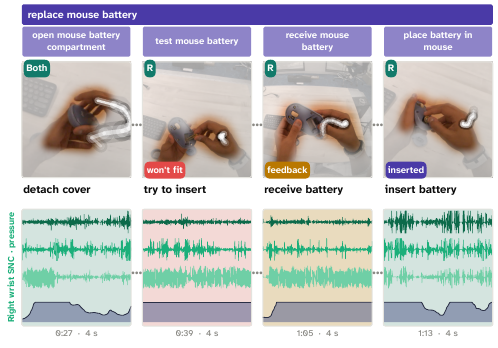}
  \caption{
  \textbf{Connecting hand-level actions, wrist signals,
  and interaction annotations.}
  During a mouse-battery replacement task,
  synchronized wrist sEMG and estimated pressure
  are aligned with hand-specific actions (teal),
  a mistake (red), and partner feedback (amber).
  A white trail shows the preceding $1.2$\,s
  of hand motion, with thickness indicating
  wrist speed. Each panel represents a $4$\,s
  window; the final marker indicates battery
  insertion, and \ldots\ denotes omitted time.
  }
  \label{fig:hands4}
\end{figure}

\tg{} is designed to support video AI research beyond isolated
action recognition by connecting human actions with
task goals, physical consequences, interpersonal feedback,
and correction. The dataset contains $\nSessions{}$
two-person sessions, totaling $\hoursSessionPrecise{}$
hours of recorded interaction and $\videoHoursViews{}$
view-hours of video. Its synchronized sensing modalities
and temporally aligned annotations provide complementary
evidence and link events across the seven layers of human interaction
understanding introduced in \cref{sec:intro}.
Across eight annotation types, the dataset averages
$\labelRate{}$ labels per recorded minute, ranging from
$\labelRateSports{}$ in sports and fitness to
$\labelRateGames{}$ in games and puzzles
(\cref{sec:suppl_density}). Data collection was approved by the Northeastern University Institutional Review Board (IRB \#26-08-01, August 26, 2026), and all participants provided written consent prior to recording.

\paragraph{Interaction scenarios.}
Each session involves two co-present participants,
a \emph{performer} and a \emph{partner}, engaged in
a shared physical task. The partner may observe,
assist, provide feedback, or intervene when
something goes wrong. The $\nEpisodes{}$ analytical
episodes span four domains: assembly and repair
($\nEpAssembly$), cooking ($\nEpCooking$),
games and puzzles ($\nEpGames$), and sports and
fitness ($\nEpFitness$). Assembly and repair
includes electronics tasks involving consultation
with an AI agent (\cref{sec:suppl_hha}), while
grocery-shopping activities are recorded using
head cameras without a fixed room-camera setup
(\cref{sec:suppl_store,sec:suppl_trip2}).
These scenarios capture both individual task execution
and interpersonal coordination, including naturally
occurring mistakes, feedback, and recovery.

\paragraph{Multimodal capture.}
To capture complementary evidence across the
different layers of an interaction,
\tg{} combines egocentric and exocentric video
with behavioral and physiological measurements.
Smart glasses record head-camera video,
eye gaze, inertial measurements (IMU),
photoplethysmography (PPG), and audio.
Instrumented wristbands capture surface
electromyography (sEMG) and wrist IMU signals,
providing measurements of neuromuscular activity
and hand motion. Fixed room cameras observe
the shared workspace when the environment
permits. Together, these modalities provide
different perspectives on movement, object
interactions, and interpersonal communication,
allowing their temporal relationships to be studied.
Participants who completed
the demographics form were 21--29 years old
and reported nine first languages
(\cref{sec:suppl-ethics}).
Hardware specifications and modality availability
are provided in
\cref{sec:suppl_hardware}, and
\cref{fig:hands4} illustrates the alignment
of hand-level actions, wrist signals,
and interaction annotations.

\paragraph{Temporal synchronization.}
Relating actions to physical outcomes and subsequent
human responses requires observations aligned on a
shared timeline. The recording laptop provides the reference
clock, while start and end claps estimate
clock offsets and drift when both are
available. Fingertip taps provide an
independent synchronization check for
wrist signals. Room cameras are calibrated
for each setup, with previously saved
calibrations reused when applicable
(\cref{sec:suppl_setup,fig:rigs}).
In $\nBarSessions$ sports recordings,
two additional inertial boards mounted
on opposite sides of a barbell capture
lifting motion (\cref{sec:suppl_bar}).
This synchronization allows annotations and
sensor observations to be compared along the same
timeline, including the ordering of actions, state
changes, feedback, and correction.

\paragraph{Dataset organization.}
A \emph{session} is a continuous synchronized
recording, while an \emph{episode} corresponds
to a contiguous task attempt with a defined
goal, workpiece, or joint activity.
An episode ends when either participant
begins the next task. This segmentation
produces $\nEpisodes{}$ episodes from
$\nSessions{}$ sessions
(\cref{sec:suppl_inventory}).
Episode boundaries are analytical:
the original recording timeline and
audited annotations remain unchanged.
The benchmark uses a separately frozen
set of evaluation items, with sessions
grouped by collection date and task domain
to reduce overlap between evaluation subsets
(\cref{sec:suppl-bench-protocol}).

\Cref{tab:datasets} compares the sensing
modalities and annotations of \tg{} with
existing datasets. Coverage reflects documented
modalities and annotations, rather than demonstrated
reasoning capabilities. Intention evidence
is derived from annotated task goals,
procedural steps, and mistake classes,
rather than directly measured by sensors.

\begin{figure}[t]
  \centering
  \includegraphics[width=\linewidth]{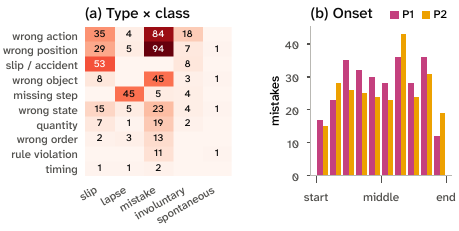}
  \caption{
  \textbf{Distribution of mistakes across
  types, classes, and episode time.}
  \textbf{Left:} Counts of audited mistakes
  by observable type and inferred error class.
  \textbf{Right:} Temporal distribution of
  mistake onsets for P1 and P2, normalized
  to episode duration.
  Additional dataset statistics are
  provided in \cref{fig:stats-full}.
  }
  \label{fig:stats}
\end{figure}

%% file: sec/4_annotation.tex
\section{Seven-Layer Annotation}
\label{sec:annotation}

To connect observations across the seven layers of human
interaction understanding, \tg{} provides temporally aligned,
participant-attributed annotations on a shared
$\dumpVideoRate$-frame-per-second timeline.
A \emph{keystep} represents an inferred procedural goal,
while an \emph{action} describes an atomic verb--object
manipulation. The seven conceptual layers are linked
through eight annotation types, rather than labeled
independently, with many-to-many relationships between
layers, recorded modalities, and labels (\cref{tab:layers}).

\begin{table*}[t]
  \centering
  \caption{\textbf{Seven layers of human interaction understanding
  and their supporting evidence.}
  Layers map many-to-many onto eight annotation types.
  Intention evidence is inferred rather than directly measured;
  $^{*}$ indicates streams available in a subset of sessions.}
  \label{tab:layers}
  \footnotesize\setlength{\tabcolsep}{4pt}
  \begin{tabular}{@{}p{1.02in}p{1.95in}p{3.45in}@{}}
    \toprule
    Layer & Recorded evidence & Annotation types and fields \\
    \midrule
    Intention evidence &
    Task context in video and audio &
    Keystep goals; action--keystep links; speech instructions;
    inferred mistake class \\
    Motor activity &
    Wrist sEMG/IMU$^{*}$; head IMU; hand tracks$^{*}$ &
    Action (hand, verb); phase (setup, active, rest, \ldots) \\
    Physical interaction &
    Head video; room video$^{*}$; hand tracks$^{*}$ &
    Action (object, tool); state (contact frame, linked action) \\
    Object-state change &
    Head video; room video$^{*}$ &
    State (before/after, transition frame, linked action) \\
    Procedural outcome &
    Video of task progress &
    Keystep (completed); mistake (recovered);
    flag (resumption, verification) \\
    Feedback &
    Headset audio and video &
    Interaction (initiator, recipient, type);
    speech (speaker, addressee, type) \\
    Correction &
    Video and audio of the response &
    Mistake (correction start/end, source);
    interaction (correct); flag (retry) \\
    \bottomrule
  \end{tabular}
\end{table*}

\paragraph{Mistakes, feedback, and recovery.}
Mistakes are annotated from the onset to the end of the
erroneous action or omission, with an inferred error class
and an observable mistake type~\cite{reason1990human}.
The annotated onset marks the beginning of the
mistake event, which may precede clearly observable
evidence of the error. Feedback, correction attempts, and recovery are recorded
separately to distinguish recognizing a mistake, responding
to it, and successfully resuming task progress.
Annotations also identify who first responded when
supported by the evidence
(\cref{sec:bench-mistakes,sec:suppl_guideline}).
\Cref{fig:interaction-graph} illustrates these relationships.

\paragraph{Agent-assisted annotation and human audit.}
An agent-assisted pipeline drafts task structure, hand actions,
state changes, procedural steps, and candidate mistakes from
transcripts and head-camera video.
Human auditors review synchronized observations, accept or
edit supported drafts, reject unsupported proposals, and
add missing annotations. The audit tool enforces decisions
on all proposals and validates timestamps, fields, and
cross-references (\cref{fig:suppl_audit_tool}).
The final $\nLabels{}$ labels include
$\nRecordsAccepted{}$ accepted drafts,
$\nRecordsEdited{}$ edited drafts, and
$\nRecordsAdded{}$ auditor additions, excluding
$\nRecordsTombstoned{}$ rejected or deleted records.
Auditing required $\auditPersonHoursPrecise{}$ person-hours
across $\nAuditUploads{}$ scored uploads
($\auditRealtimePrecise{}\times$ reviewed duration).
Median inter-auditor agreement was $\agreeRawPrecise{}$
across $\nAgreementPairs{}$ pairs in
$\nAgreementEpisodes{}$ episodes
(\cref{tab:suppl-labeltypes,sec:suppl_audit_process}).

%% file: sec/5_benchmarks.tex
\section{The \benchname{} Benchmark}
\label{sec:benchmarks}
\subsection{Benchmark Design}
\label{sec:bench-mistakes}

The \benchname{} benchmark evaluates mistake
understanding before, at, and after annotated onset:
anticipating mistakes, detecting their occurrence, and
identifying subsequent responses and recovery.
We define a mistake as an observable action,
omission, or accident that violates an established
task goal, required instruction, or game rule, or
produces an unintended task-relevant physical result.
An auditor identifies both the requirement and the deviation; searching, hesitation, verification, and permissible substitutions do not qualify by themselves. Small, immediately corrected errors count, and eventual success does not erase an error. The benchmark covers all five annotated error classes~\cite{reason1990human}, with unresolved judgments excluded.

\textbf{Anticipation and early detection.}
These tasks assess whether models can identify
mistakes at specified temporal cutoffs before any
recorded explicit reaction.
The benchmark uses audited, naturally occurring
mistakes that pass question wording and eligibility checks.
It retains $\benchMistakesReleased{}$ of the release's $\nMistakes{}$ mistakes, plus $\benchExtraRecordingMistakes{}$ from \benchFurtherSessionsWord{} further recording supplied as benchmark clips.
The benchmark spans $\benchSessions{}$ sessions ($\benchFinalRuleEpisodes{}$ task episodes) and asks about $\benchActionMistakes{}$ action events and $\benchSpokenMistakes{}$ spoken errors.
Anticipation asks whether a mistake will begin within the next $10$ seconds, at queries $1$, $2$, $4$, or $8$ seconds before its onset.
Early detection asks whether a mistake began in the last second, at onset plus $0.5$ seconds. 
Both observation windows end  at least $0.1$ seconds before the first linked reaction, when one is recorded; anticipation also requires that the relevant keystep has begun.
Clean negatives are matched within the session and actor, while look-alikes are rejected mistake drafts separated from real events.
Each query has an $8$-second target clip; the main context condition adds the preceding $30$ seconds and the session's audited step list and current step.
This list describes the recorded procedure, rather than instructions written in advance; correction-revealing step names are removed.
\Cref{tab:mk-tasks} gives eligibility, and \cref{sec:suppl-bench-protocol} specifies the timing and negative selection.

\input{sec/auto/table_mk_tasks}
\input{sec/auto/table_mk_main}

\textbf{First-response identification.}
Two questions distinguish predicting the first response from recognizing it after it occurs.
A supplementary question uses eligible detection clips to ask who will first respond after the clip ends by pointing out the mistake or starting to fix it.
First-response identification asks who first responded in this way.
The options identify the two session participants explicitly, and events without resolved attribution are excluded from these person-specific questions.
The task identifies the observed responder,
without assuming the response was necessary
or led to successful correction.

\textbf{Correction completion and mistake type.}
Correction completion asks whether a named mistake has been corrected by the observation cutoff.
Positive queries occur $2$ seconds after a correction ends and the label confirms recovery.
Negative queries occur at the midpoint of corrections lasting at least $2$ seconds, or $10$ seconds after the end of mistakes that were neither corrected nor recovered. Midpoint negatives are assigned by this
temporal rule, not by a separate judgment of
the visible correction state.
The type task uses detection clips with the
audited type and three distractors from
$\benchErrorTypeCount{}$ observable error types.

\textbf{Evaluation metrics.}
We score model-selected answers using balanced accuracy, giving the two answer classes equal weight; for anticipation and early detection, clean clips and look-alikes receive equal weight within the negative class.
We also report the percentage of mistakes detected and the mean false-alarm percentage on the two negative sets. Score-based AUROC
and threshold-calibrated performance measure
whether model confidence contains additional
discriminative information
(\cref{tab:suppl-auroc}).

\textbf{Extended tasks.}
Further questions cover the next and current keystep, the acting hand, and the speaker (\cref{sec:suppl_extended}); the annotations also support action and keystep segmentation, state-change, feedback, and speech-grounded tasks.

%% file: sec/auto/table_mk_tasks.tex
\begin{table}[t]
  \centering
  \caption{\textbf{Eligibility in the frozen mistake benchmark.}
  Anticipation and detection give eligible positives and the two negative strata.
  The common-event anticipation cohort has 119 positives at every lead; cue-free detection has 141 positives.
  Response counts are self\,/\,partner; correction completion is yes\,/\,not yet.}
  \label{tab:mk-tasks}
  \footnotesize
  \setlength{\tabcolsep}{4pt}
  \begin{tabular}{@{}lrrr@{}}
    \toprule
    Task & Positives or classes & Clean & Look-alike \\
    \midrule
    Anticipate (1\,s) & 192 & 192 & 158 \\
    Anticipate (2\,s) & 180 & 180 & 158 \\
    Anticipate (4\,s) & 156 & 156 & 158 \\
    Anticipate (8\,s) & 119 & 119 & 157 \\
    Detect & 248 & 248 & 160 \\
    Who responds first? & 88 / 128 & -- & -- \\
    Who responded first? & 88 / 135 & -- & -- \\
    Corrected? & 233 / 222 & -- & -- \\
    Type (four options) & 248 & -- & -- \\
    \bottomrule
  \end{tabular}
\end{table}

%% file: sec/auto/table_mk_main.tex
\begin{table*}[t]
  \centering
  \caption{\textbf{\benchname{} benchmark results.}
  Inputs are identified by the sensor symbols. Bold\,/\,underline: best\,/\,second-best per column among model cells with intervals above chance.
  $^{*}$ marks sampled runs, $^{\dagger}$ the model family that assisted in drafting the labels, and $^{\ddagger}$ the agentic study subset;
  guided: at least three inspections including the 30\,s before, and a tool returning what was said.}
  \label{tab:mk-main}
  \footnotesize
  \definecolor{refgrey}{HTML}{EFEFED}\definecolor{refhuman}{HTML}{E4EEFA}
  \setlength{\tabcolsep}{3pt}
  \renewcommand{\arraystretch}{0.92}
  \begin{tabular}{@{}llcccccc@{}}
    \toprule
    & & Before & \multicolumn{3}{c}{At annotated onset} & \multicolumn{2}{c}{After} \\
    \cmidrule(lr){3-3}\cmidrule(lr){4-6}\cmidrule(l){7-8}
    Model & Input & \shortstack{Anticipate\\(1--8\,s)} & Detect & \shortstack{Mistakes\\caught (\%) $\uparrow$} & \shortstack{False\\alarms (\%) $\downarrow$} & \shortstack{Who responded\\first?} & Corrected? \\
    \midrule
    \rowcolor{refgrey}Chance & -- & 50.0 & 50.0 & -- & -- & 50.0 & 50.0 \\
    \rowcolor{refgrey}No video & & & & & & & \\
    \rowcolor{refgrey}\quad text and session metadata & text & -- & -- & -- & -- & 57.6 & 53.8 \\
    \rowcolor{refgrey}\quad Qwen3-VL-235B, text only & text & 50.0 & 50.0 & 0.0 & 0.0 & 53.3 & 50.0 \\
    \cmidrule(lr){1-8}
    \rowcolor{refhuman}Human & same clips & 73.4 & 78.2 & 71.4 & 15.0 & 81.0 & 78.0 \\
    \midrule
    \multicolumn{8}{@{}l}{\textit{Open-weight models}} \\
    Qwen3-VL-8B~\cite{bai2025qwen3vl} & \symEgo\symExo & 50.0 & 50.0 & 0.0 & 0.0 & 50.6 & 50.0 \\
    Qwen3-VL-235B-A22B~\cite{bai2025qwen3vl} & \symEgo\symExo & 50.0 & 50.0 & 0.0 & 0.0 & 64.6 & 50.4 \\
    Qwen3-Omni-30B-A3B~\cite{xu2025qwen3omni} & \symEgo\symExo\symAudio & \textbf{52.2} & 50.1 & 2.1 & 1.9 & 54.5 & 50.2 \\
    InternVL3.5-8B~\cite{wang2025internvl} & \symEgo\symExo & 45.9 & 50.4 & 1.4 & 0.5 & 49.3 & 50.4 \\
    LLaVA-OneVision-7B~\cite{li2025onevision} & \symEgo\symExo & 50.0 & 50.0 & 0.0 & 0.0 & 48.1 & 51.0 \\
    OneLLM-7B~\cite{han2024onellm} & \symEgo & 50.0 & 50.0 & 0.0 & 0.0 & 52.1 & 50.0 \\
    \quad all views & \symEgo\symExo & 50.0 & 50.0 & 0.0 & 0.0 & 54.2 & 50.0 \\
    \quad audio only & \symAudio & 50.0 & 50.0 & 0.0 & 0.0 & 50.9 & 50.0 \\
    \quad head IMU only & \symIMU & 49.7 & \textbf{52.9} & 18.5 & 12.7 & 51.0 & 49.8 \\
    StreamingVLM-7B~\cite{xu2025streamingvlm} & \symEgo & 50.2 & 50.0 & 0.0 & 0.0 & 49.5 & 50.4 \\
    \quad all views & \symEgo\symExo & 51.2 & 50.0 & 0.0 & 0.0 & 49.9 & 48.7 \\
    VideoJev-4B~\cite{zhu2026videojev} & \symEgo & 52.7 & 50.7 & 3.4 & 2.1 & 49.6 & 50.8 \\
    \quad all views & \symEgo\symExo & 53.9 & 49.4 & 0.0 & 1.2 & 49.6 & 50.5 \\
    \midrule
    \multicolumn{8}{@{}l}{\textit{Hosted models}} \\
    Gemini 3.1 Pro$^{\dagger *}$~\cite{google2026gemini31pro} & \symEgo\symExo\symAudio & 52.3 & 51.6 & 9.8 & 6.6 & 60.3 & 65.8 \\
    Gemini 3.8 Flash$^{\dagger *}$~\cite{google2026gemini38flash} & \symEgo\symExo\symAudio & 51.5 & 50.8 & 4.9 & 3.2 & \underline{72.5} & 66.1 \\
    GPT-6.1 Sol$^{*}$~\cite{openai2026gpt61sol} & \symEgo\symExo & 49.1 & 50.7 & 2.4 & 1.1 & 66.8 & \underline{66.6} \\
    Claude Opus 5.5$^{*}$~\cite{anthropic2026opus55} & \symEgo\symExo & 49.9 & 50.0 & 0.0 & 0.0 & \textbf{75.5} & 55.9 \\
    \midrule
    \multicolumn{8}{@{}l}{\textit{Agent with tools}} \\
    Claude Opus 5.5$^{\ddagger}$~\cite{anthropic2026opus55} & tool-selected & 50.0 & 46.0 & 0.0 & 8.0 & -- & \textbf{76.7} \\
    Claude Opus 5.5, guided$^{\ddagger}$~\cite{anthropic2026opus55} & tool-selected + speech text & 50.0 & 47.9 & 0.0 & 4.2 & -- & 63.3 \\
    \midrule
    \multicolumn{8}{@{}l}{\textit{\omnisense: trained on \tg{}, evaluated on held-out sessions}} \\
    Frozen Qwen3-Omni features (control)~\cite{xu2025qwen3omni} & \symEgo\symExo\symAudio & 53.1 & 47.9 & 42.5 & 46.7 & 50.4 & 48.7 \\
    \omnisense{} head, + voice & \symEgo\symExo\symAudio\symSpeech & 48.7 & 45.2 & 49.3 & 59.0 & 68.1 & 50.9 \\
    \omnisense{} head, + sensors & \symEgo\symExo\symAudio\symIMU\symEMG\symGaze & 50.2 & 49.2 & 31.5 & 33.0 & 62.8 & 51.3 \\
    \bottomrule
  \end{tabular}
\end{table*}

%% file: sec/6_experiments.tex
\subsection{Before, At, and After a Mistake}
\label{sec:experiments}
\begin{figure}[!t]
  \centering
  \includegraphics[width=\linewidth]{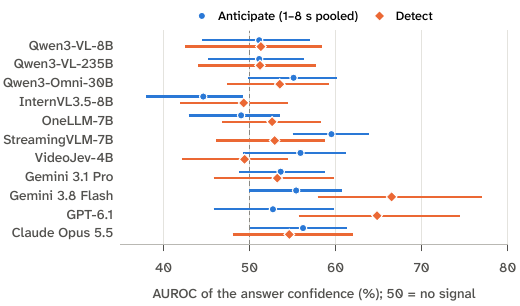}
  \caption{\textbf{Modest ranking, weak chosen answers.}
  Answer-confidence AUROC with $95\%$ intervals; some scores rank above chance while chosen answers stay near $50$ (\cref{tab:mk-main}).
  Per-lead results are in the supplement.}
  \label{fig:lead}
\end{figure}
\input{sec/auto/view_audio_main}
\begin{figure*}[!t]
  \centering
  \includegraphics[width=\textwidth]{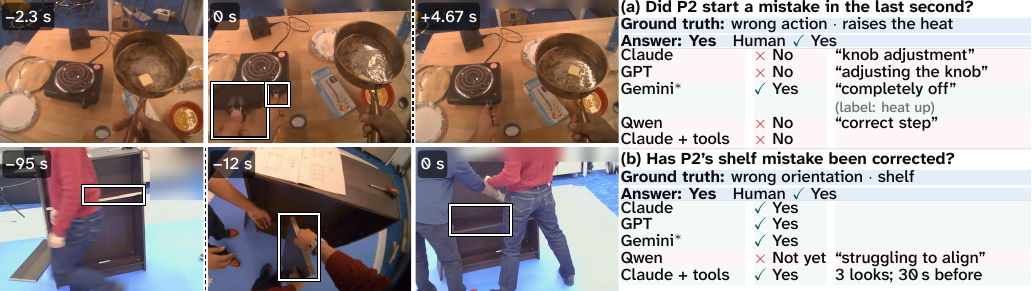}
  \caption{\textbf{Two benchmark questions with model answers.}
  Model versions as in Table~\ref{tab:mk-main}; video for all, $^{*}$ also audio.
  Ground-truth lines abbreviate audited labels and were withheld for detection; correction models received the mistake description.
  Times are seconds relative to the question; models saw only the preceding $38$ seconds.
  Boxes are for the reader; tools denotes the first run.}
  \label{fig:qual}
\end{figure*}

\Cref{tab:mk-main} follows questions before and at annotated onset, and after a response, using up to $\benchContextSeconds{}$ seconds of video.
It scores the answers chosen by models and humans using balanced accuracy (BA): $\metricPerfect{}$ is perfect and $\metricChance{}$ is chance.
\FinalHumanPeople{} humans score $\finalHumanAntBA{}\%$ for anticipation, $\finalHumanDetectBA{}\%$ for early detection, $\finalHumanSourceBA{}\%$ for first-response identification, and $\finalHumanRecoveredBA{}\%$ for correction completion.
\input{sec/auto/human_claim}\unskip

On history-matched subsets, zero-shot answers remain near chance before and at annotated onset.
They catch $\finalModelCaughtMin{}$--$\finalModelCaughtMax{}\%$ of mistakes; humans catch $\finalHumanDetectCaught{}\%$ with $\finalHumanDetectFalse{}\%$ false alarms.
Video-only BA stays near chance when detection queries move a median $\reviewLaterShift{}$ seconds later (\cref{tab:suppl-late}).

Confidence carries modest ranking signal, measured by area under the receiver operating characteristic curve (AUROC), especially for detection (\cref{fig:lead}).
Calibration remains weak (\cref{tab:suppl-auroc}).

\paragraph{What evidence helps.}
On paired Gemini Flash subsets, removing audio lowers correction-completion BA by $\reframeAudioCorrectionDrop{}$ points [$\reframeAudioCorrectionDropLo{},\reframeAudioCorrectionDropHi{}$] and first-response identification by $\reframeAudioSourceDrop{}$ [$\reframeAudioSourceDropLo{},\reframeAudioSourceDropHi{}$].
With audio, either single head view beats the five-view mosaic on first-response identification (\cref{tab:suppl-view-audio}).

\omnisense{} comprises our baselines adapting Qwen3-Omni to \tg{}: a small fusion head on frozen features with per-person voice activity or wearable sensors (\cref{tab:mk-main}), and sensor-token fine-tuning (supplement).
Voice activity adds $\ombVoiceSourceBAGain{}$ BA points [$\ombVoiceSourceBAGainLo{},\ombVoiceSourceBAGainHi{}$] to the \omnisense{} head for first-response identification over $\ombRepeatRuns{}$ runs on held-out sessions; training and test sessions share no collection date.
Oracle human label layers add $\ombOracleDetectAUCGain{}$--$\ombOracleSourceAUCGain{}$ AUROC points over shuffled inputs on early detection and after-the-fact tasks.
Across $\ombTwoSplits{}$ held-out session splits, fine-tuned \omnisense{} with sensors gains $\ombTwoAntAUC{}$ anticipation and $\ombTwoCorrectedAUC{}$ correction-completion AUROC points, plus $\ombTwoLateBA{}$ later-detection BA points over untrained Qwen3-Omni (intervals: \cref{tab:suppl-omb-finetuned}).
The no-sensor control gains similarly; differences versus that control and later-detection AUROC remain unresolved (\ombTwoRunsWord{} run per arm per split; question-based intervals).
Across $\reframeAgentRunCount{}$ agent policies, anticipation and early-detection BA show no resolved paired improvement (\cref{sec:suppl_agentic,sec:suppl_omnisense}).
Per-sensor ablations, a base-rate prompt control and label-origin strata are reported in the supplement (\cref{sec:suppl-sensor-ablation}, \cref{sec:suppl-base-rate}, \cref{tab:suppl-review-origin}).

After a mistake, hosted models identify the first responder more accurately than they detect it at annotated onset.
Claude, Gemini Flash and GPT score $\finalClaudeSourceBA{}\%$, $\finalFlashSourceBA{}\%$ and $\finalGPTSourceBA{}\%$ on first-response identification.
For correction completion, these models score $\finalClaudeRecoveredBA{}\%$, $\finalFlashRecoveredBA{}\%$ and $\finalGPTRecoveredBA{}\%$ BA.
Claude and GPT describe handling the stove yet answer no (\cref{fig:qual}).



Timing and context limit the interpretation.
For onsets labelled from video, readable evidence appears a median of about $\finalVisibilityLag{}$ seconds later.
Human onset-mark pairs agree within $\finalTimingTolerance{}$ second in $\finalTimingAgreement{}\%$ of comparisons.
Clips containing the queried mistake more often also show another mistake.
We therefore use subsets matched on this history; full-set results are supplementary.
After-the-fact prompts give the mistake's approximate age, which can help predict correction completion.
Gemini-family models drafted $\benchGeminiDrafted{}/\benchMistakes{}$ labels before human review; we see no own-draft advantage (\cref{tab:suppl-review-origin}).
Human-study participants neither recorded nor audited the episodes (\cref{sec:suppl_human}).

%% file: sec/auto/view_audio_main.tex
\begin{table}[!ht]
\centering
\caption{\textbf{What evidence helps: views and audio.} Chosen-answer BA on shared questions within each task, using Gemini 3.8 Flash. Bold/underline rank point estimates whose $95\%$ interval is above chance; differences are not necessarily resolved. Full intervals and paired comparisons: \cref{tab:suppl-view-audio}.}
\label{tab:view-audio}
\footnotesize\setlength{\tabcolsep}{3pt}
\begin{tabular}{@{}llrrr@{}}\toprule
\multicolumn{5}{@{}l}{Gemini 3.8 Flash} \\
View & Audio & \shortstack{Later\\detect\\ $n=45$} & \shortstack{Corrected?\\ $n=64$} & \shortstack{Who\\responded?\\ $n=40$} \\ \midrule
Own head & with & \textbf{66.5} & \underline{67.3} & \underline{84.0} \\
Own head & without & 50.0 & 52.4 & 70.7 \\
Partner head & with & 63.0 & \textbf{71.3} & \textbf{85.3} \\
Partner head & without & 53.6 & 56.9 & 68.0 \\
Both heads & with & \underline{64.3} & 65.0 & 82.0 \\
Both heads & without & 53.6 & 51.5 & 56.7 \\
All views & with & 53.7 & 64.4 & 70.0 \\
All views & without & 50.0 & 45.2 & 48.7 \\
\bottomrule\end{tabular}
\end{table}

%% file: sec/auto/human_claim.tex
All four point estimates and their intervals exceed chance (mean pairwise agreement $\finalHumanAgreement{}\%$; Fleiss $\kappa=\finalHumanKappa{}$).

%% file: sec/7_conclusion.tex
\section{Conclusion}
\label{sec:conclusion}

\tg{} connects evidence across seven layers of human interaction understanding through synchronized multimodal observations and temporally linked
annotations, enabling research on actions, physical
consequences, feedback, and recovery beyond \benchname{}; the dataset release is  planned by the camera-ready deadline (\cref{sec:suppl-ethics}).
\input{sec/auto/human_conclusion_claim}\unskip{} while models rarely identify mistakes near annotated
onset; audio and voice activity help identify first
responders.

\textbf{Limitations.} The recordings and human study
are small; natural mistakes unevenly cover error types.
Annotated onset may precede observable evidence,
limiting the interpretation of early detection results.
Labels are agent-drafted and human-audited;
the reported audit agreement does not establish
independent agreement on all event boundaries.

%% file: sec/auto/human_conclusion_claim.tex
Human point estimates exceed chance

%% file: sec/8_llm_usage.tex
\section*{LLM Usage Statement}
We used Qwen3-VL-235B for transcript slicing, not label drafting; it is also an evaluated model.
We used Google Gemini to draft dataset annotations, including candidate mistake events and their timing.
Human auditors checked those drafts against the recordings and could revise, reject, or add labels; benchmark ground truth uses the audited labels.
We used Anthropic Claude and OpenAI Codex to draft and revise manuscript text and to help write and debug data processing, benchmark, and figure code.
We used Google Gemini 3.1 Flash Image to generate replacement faces for some displayed frames, which are additionally blurred, and generative image tools to create device illustrations in supplementary figures.
Anthropic Claude and OpenAI Codex also assisted with experiment scripting, result analysis and literature searches and checks.
The authors are responsible for the final text, figures, annotations, code, and scientific claims.

%% file: sec/X_suppl.tex
\clearpage
\setcounter{page}{1}
\renewcommand{\textfraction}{0.12}
\renewcommand{\topfraction}{0.88}
\renewcommand{\dbltopfraction}{0.88}
\onecolumn
\makeatletter\setlength\@fptop{0pt}\setlength\@fpbot{0pt plus 1fil}\setlength\@dblfptop{0pt}\setlength\@dblfpbot{0pt plus 1fil}\makeatother  
\begin{center}
  {\Large\textbf{\thetitle}\\[0.5em]Supplementary Material}
\end{center}
\vspace{0.5em}

\section{Supplementary Material}
\label{sec:suppl}
\makeatletter\let\suppl@subsection\subsection\renewcommand\subsection{\FloatBarrier\suppl@subsection}\makeatother

This part holds additional details on capture, synchronization, annotation guidelines, and extra results.

\subsection{Recording hardware}
\label{sec:suppl_hardware}

\begin{figure*}[!htbp]
  \centering
  \includegraphics[width=\textwidth]{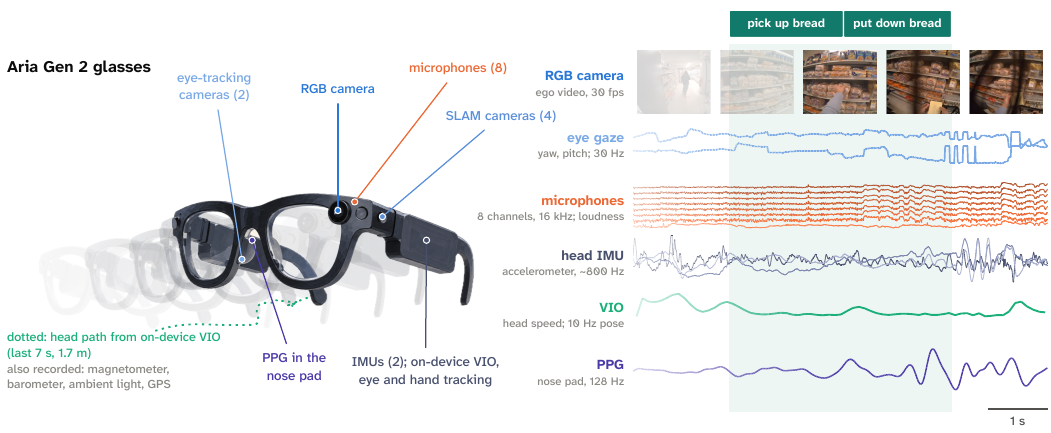}
  \caption{\textbf{The glasses and what they record.}
  \textbf{Left:} an illustration of the glasses with their sensors.
  The fading copies trail along the wearer's real head path for the window on the right, taken from on-device VIO.
  \textbf{Right:} P1 picks up the bread of \cref{fig:suppl_band}, in every head-worn stream: RGB frames, eye gaze (yaw and pitch), the eight microphones (loudness only), the accelerometer of one IMU, head speed from VIO, and the PPG waveform.
  Each stream fades in from the glasses' side.
  The teal bars are the two audited action labels.
  We do not show eye-camera images, because they show the wearer's eyes.}
  \label{fig:suppl_glasses}
\end{figure*}

\begin{figure*}[!htbp]
  \centering
  \includegraphics[width=\textwidth]{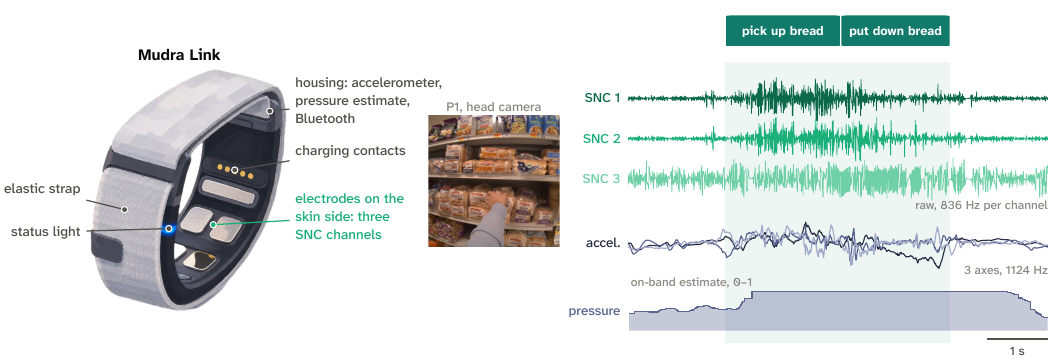}
  \caption{\textbf{The wristband and what it records.}
  \textbf{Left:} an illustration of the band, with the electrodes on its skin side (three SNC channels), its charging contacts and status light, and the housing that holds the accelerometer and Bluetooth radio and computes the pressure estimate.
  \textbf{Right:} P1 picks up a loaf of bread with the banded left hand, from the grocery episode of \cref{fig:suppl_store}.
  The teal bars are the two audited action labels.
  Below them: the three raw SNC channels (20\,Hz high-pass, as in \cref{fig:hands4}), the three accelerometer axes, and the band's pressure estimate.}
  \label{fig:suppl_band}
\end{figure*}

\paragraph{Glasses.}
Both participants wear Aria Gen~2 glasses~\cite{kong2025aria} in $\nSessionsTwoHeadCameras$ sessions; one wears them in $\nSessionsOneHeadCamera$.
They record an RGB head camera at $30$ frames per second ($2016{\times}1512$), four tracking (SLAM) cameras at $30$\,Hz, two eye-tracking cameras, an array of eight microphones at $16$\,kHz, two IMUs at about $800$\,Hz, and a PPG sensor in the nose pad at $128$\,Hz, along with a magnetometer, barometer, ambient-light sensor and GPS.
On the glasses themselves, three models run while recording and store their outputs with the raw streams: eye gaze and hand tracking at $30$\,Hz, and visual--inertial odometry (VIO), a $6$-degree-of-freedom head pose at $10$\,Hz.
Where we use heart rate, it is an estimate derived from the PPG signal.
\Cref{fig:suppl_glasses} shows one moment of every head-worn stream; it is the moment of \cref{fig:suppl_band}, seen from the head.

\paragraph{Wristband.}
\label{sec:suppl_band}

Each instrumented wrist wears a Mudra Link wristband~\cite{mudralink}.
Three electrodes press against the palm side of the wrist and record what the vendor calls surface nerve conductance (SNC); elsewhere in the paper we call this signal wrist sEMG.
The band also carries an accelerometer and computes a continuous fingertip-pressure estimate on board, and it streams all three to the recording laptop over Bluetooth.
In the episode of \cref{fig:suppl_band}, raw SNC arrives at $836$\,Hz per channel and the accelerometer at $1{,}124$\,Hz per axis.
We do not record the band's gesture outputs, and its gyroscope stays off because the Bluetooth link cannot carry it alongside SNC and the accelerometer.

\Cref{fig:suppl_band} shows what the band sees during one audited action.
SNC rises on all three channels while the hand reaches for the bread and grips it, and the pressure estimate steps up as the fingers close and falls after the bread is put down.

\subsection{The bar IMU boards}
\label{sec:suppl_bar}

\begin{figure*}[!htbp]
  \centering
  \includegraphics[width=\textwidth]{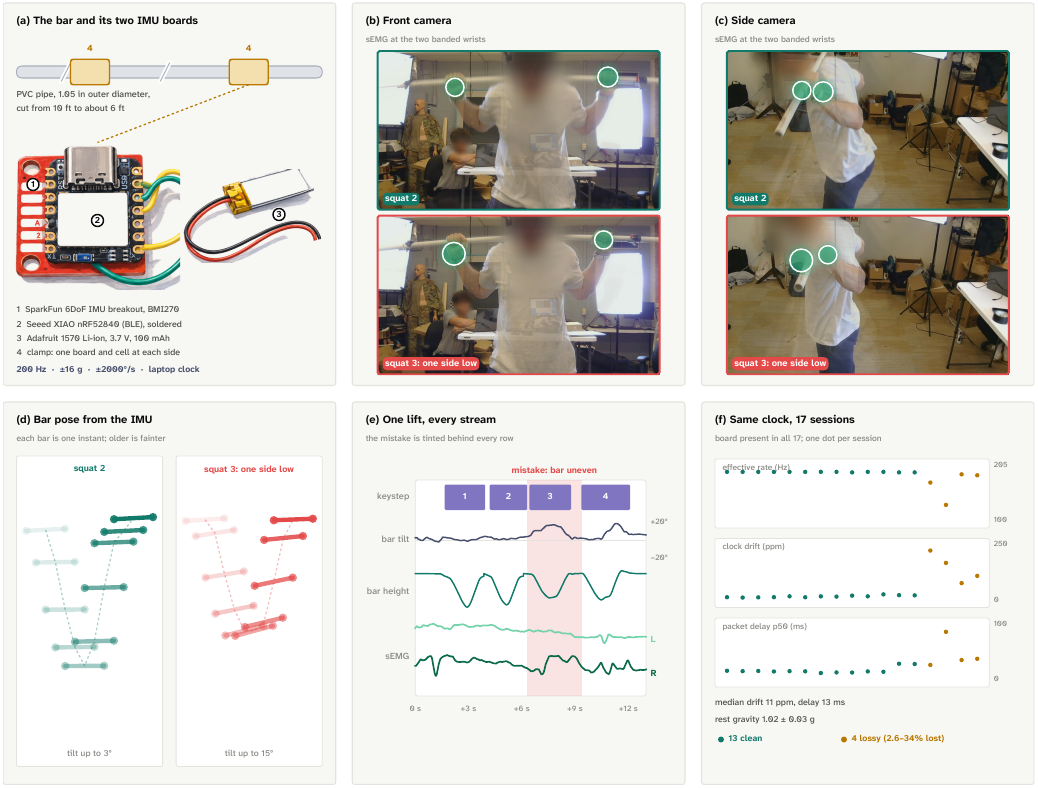}
  \caption{\textbf{The bar and its two IMU boards.}
  \emph{(a)} The PVC bar and the electronics of one board (1: BMI270 IMU breakout; 2: XIAO nRF52840, soldered to it; 3: lithium-ion cell; 4: clamp, one board on each side of the bar).
  \emph{(b, c)} Two squat repetitions from the front and the side room camera, a time-lapse per repetition: the latest instant is sharp and earlier ones fade.
  The green discs sit at the two banded wrists and grow with each band's sEMG.
  Heads are blurred.
  \emph{(d)} The bar's pose reconstructed from its IMU (bar length drawn is schematic).
  \emph{(e)} The labelled repetitions, the bar's tilt and height, and the forearm sEMG of the left and right band, with the mistake tinted behind every row.
  \emph{(f)} Clock drift, packet delay and effective sample rate of the board present in all $\nBarSessions$ sessions.}
  \label{fig:suppl_bar}
\end{figure*}

An instrumented barbell carries one or two inertial boards.
The bar is a PVC pipe of $1.05$-inch outer diameter, cut from $10$\,ft to about $6$\,ft to be closer to a real bar.
On each board, a six-axis IMU breakout (BMI270) is soldered to a Seeed XIAO nRF52840, powered by a $100$\,mAh lithium-ion cell, and held by a clamp on the bar; it records a three-axis accelerometer and gyroscope at $\barImuRate$\,Hz ($\pm16$\,g, $\pm2000^\circ$/s) and streams over Bluetooth to the recording laptop, whose clock all other streams already share.
The bar carries boards in $\nBarSessions$ sports sessions: both boards in $\nBarBothBoards$ and one board in the other $\nBarOneBoard$; in $\nBarSecondBoardEmpty$ of the two-board sessions the second board delivered no samples.
\Cref{sec:dataset} counts all $\nBarSessions$ of these sessions.
\Cref{fig:suppl_bar} shows the hardware and one lift.
The room-camera time-lapses make the bar's motion visible, with the latest instant sharp and earlier ones fading, and a green disc at each of the lifter's two wrists grows with that band's sEMG.
Beside them, the bar's own pose, reconstructed from the IMU, shows the same repetition: the bar stays level in squat~2 and tilts by up to $15^\circ$ in squat~3, the repetition labelled ``bar uneven,'' while the bands on both wrists record the effort of the forearms.
The tilt returns in squat~4, which the labels do not mark.
Heads in the room frames are blurred.

For the board present in all $\nBarSessions$ sessions, $13$ sessions lost fewer than $1\%$ of its samples.
The other four, later overhead-press and squat sessions, lost between $2.6\%$ and $34\%$, so their bar signal is usable for timing and tilt but not for fine integration.
The median clock drift is $11$\,ppm, the median packet delay $13$\,ms, and the gravity norm at rest $1.02\pm0.03$\,g.
The bar pose is an estimate: orientation comes from fusing gyroscope and accelerometer, and the vertical path is integrated inside each labelled repetition with the bar at rest at both ends, so its scale is approximate.

\subsection{The capture setup}
\label{sec:suppl_setup}

\begin{figure*}[!htbp]
  \centering
  \includegraphics[width=\textwidth]{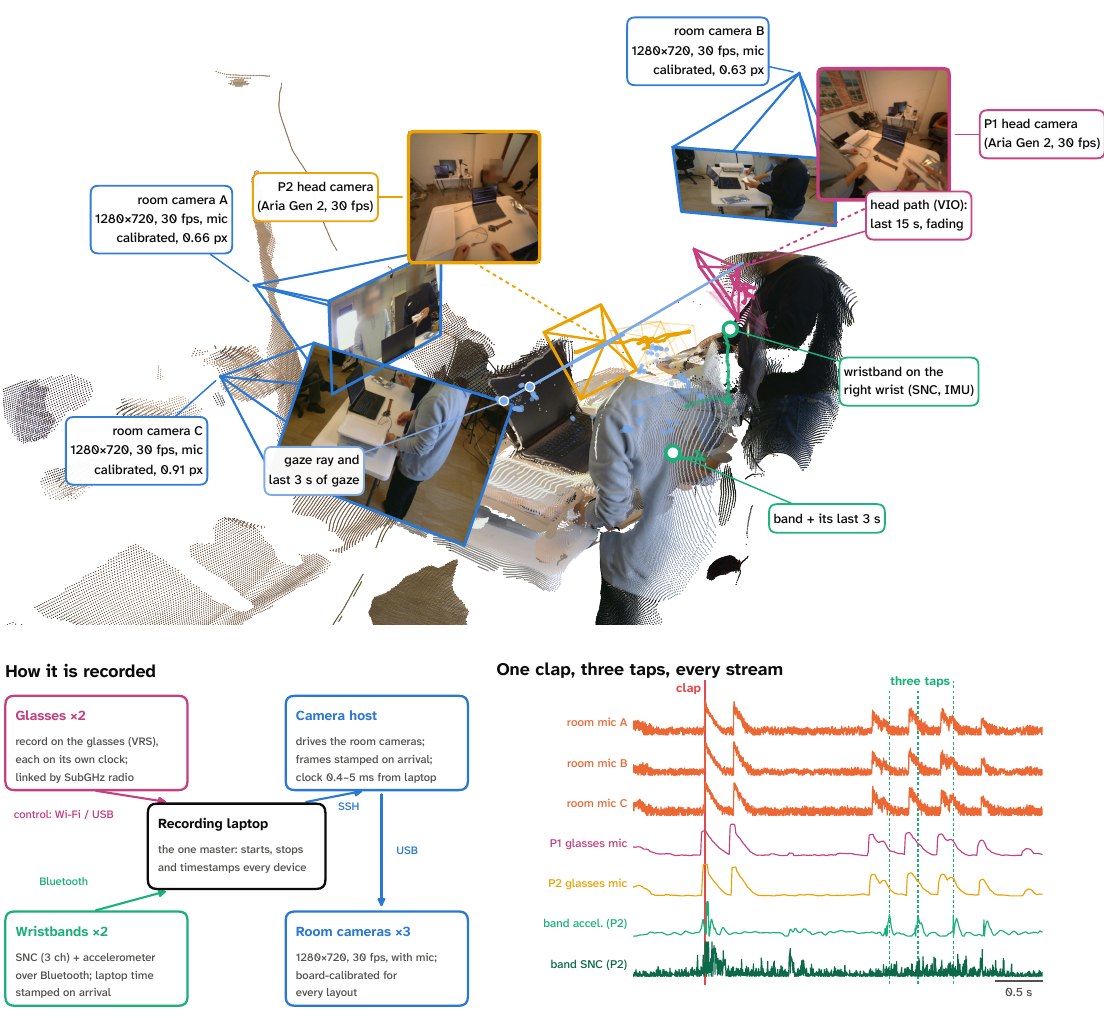}
  \caption{\textbf{One calibrated, synchronized scene.}
  \textbf{Top:} the workspace at $120$\,s, reconstructed from the five synchronized views and shown with the room and head camera poses.
  Fading head paths show the preceding $15$\,s; gaze and wrist paths show the preceding $3$\,s.
  \textbf{Bottom left:} the laptop controls the recording, receives wristband data over Bluetooth, and reaches the room cameras through a camera host computer.
  \textbf{Bottom right:} the start clap at $4.36$\,s in the room and glasses microphones and P2's wrist traces, followed by P2's three fingertip taps.
  Faces in the displayed frames are blurred, and face points are removed from the reconstruction.}
  \label{fig:suppl_setup}
\end{figure*}

Two performers stand at a table and build an Arduino LED circuit.
Each sees the work from a different angle, and each wears a band on the right wrist.
In \cref{fig:suppl_setup}, their head cameras, the three room cameras, and the wrist signals describe the same moment because the recordings share a clock and the views share a calibrated room frame.

The recording laptop sets the reference clock and starts the wristbands, room cameras when present, and glasses in that order.
Before the task, the recorder checks the camera views and confirms that the wristband streams are arriving.
After the closing clap, it stops the devices in reverse order.
The glasses record on device, while wristbands send packets over Bluetooth and room cameras write to a separate host or to the laptop.
Fixed views use Logitech Brio 101 cameras, with an e-con See3CAM 24CUG overhead camera in some setups.
The cameras free-run; the clocks are aligned after capture.

We record claps at the start and end and use the recorder keypresses to locate the search windows.
Two detected claps estimate offset and drift; one estimates offset only.
The anchor headset maps to laptop time, and the second headset maps to the anchor over the SubGHz radio link.
Across $\dumpDualPacks$ dual-headset packs, the median residual standard deviation of that radio fit is $\dumpSubGHzMedianSD$\,ms.
This measures the fit between headset clocks, not the alignment of exposures or audio across all cameras.
Fingertip taps provide a check on the timing of wrist sEMG relative to wrist acceleration.

Room-camera calibration is by setup; we reuse saved fits when the setup is retained.
The capture protocol requests $\dumpCalibSingle$ single-camera board images per camera for intrinsics and $\dumpCalibShared$ shared images for relative poses.
Camera A defines the reference frame, and the head cameras use their factory calibration.
The spatial solve estimates the lens parameters first, then uses shared board detections to place the room cameras in that reference frame.
The released sessions with room cameras use $\dumpCalibRuns$ distinct calibration runs (\cref{fig:rigs}).

To measure video delay separately from audio, we switch the lights and compare the brightness transitions across views.
In the room-host test we apply a $\dumpLabDelay$\,ms correction; the mean residuals for A, B, and C are $\dumpLabResiduals$\,ms over $\dumpLabSwitches$ switches.
A separate laptop-host test measured a $\dumpLaptopDelay$\,ms aggregate delay over $\dumpLaptopSwitches$ switches.
These measurements describe the tested setups and do not imply simultaneous exposures.

The common clock lets us reconstruct the scene from five views of the same instant.
We set the scale of a feed-forward multi-view reconstruction using the calibrated A--B and A--C camera baselines.
Their reconstructed directions agree with the calibration within $2^\circ$, and the scales inferred from the two baselines agree within $3\%$.
One rigid transform per wearer brings the on-device visual--inertial odometry (VIO) into the room frame, with held-out alignment errors of $3.4$\,cm for P1 and $4.0$\,cm for P2.
The result is a metric view of the workspace in which the head paths, gaze, and wrist motion can be followed together over time.

\subsection{Human--Human--Agent episodes}
\label{sec:suppl_hha}

In the Human--Human--Agent (HHA) episodes, two people solve an electronics task with an AI agent on their laptop.
They talk to each other, type to the agent, read its answers and act on them, so the agent takes part in the physical work alongside the partner.
The episodes belong to assembly and repair and use the full capture: both pairs of glasses, the wristbands and the three room cameras.
There are $\nEpHHA$ of them ($\hoursHHA$\,h), all audited, with $\nLabHHA$ final labels.

\begin{figure*}[!htbp]
  \centering
  \includegraphics[width=\textwidth]{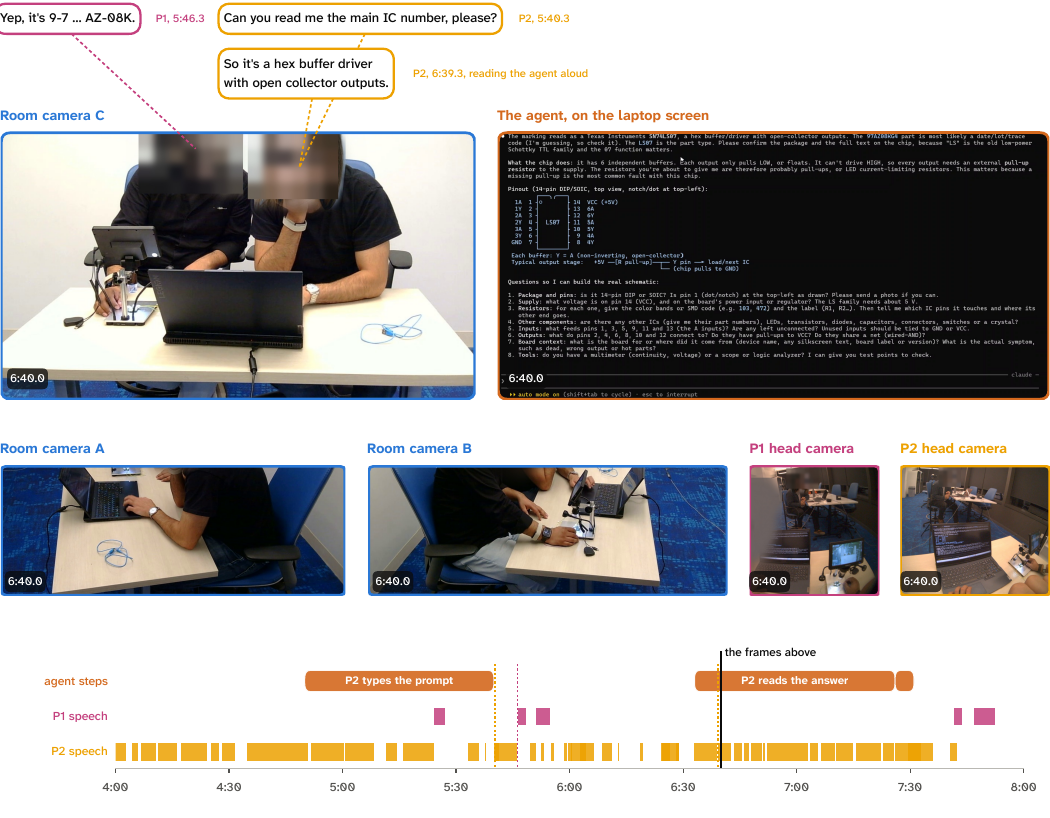}
  \caption{\textbf{Two people and an AI agent, one instant in every view.}
  Tracing an electronics board under a microscope, $6{:}40$ into the episode.
  P1 reads the main chip's marking under the microscope, P2 types it to the agent, and the agent identifies the chip and draws its pinout; P2 then reads the answer aloud.
  \textbf{Top:} the frontal room camera, with the audited speech around this instant as bubbles, and the agent's window from the screen recording ($60$ frames per second, aligned to room camera A within $0.03$\,s).
  \textbf{Middle:} the two other room cameras and both head cameras, at the same instant.
  \textbf{Bottom:} the audited speech of each person and the agent steps around it; the dotted lines mark the bubbles.
  Faces in the displayed frames are blurred; some views are cropped below the faces.}
  \label{fig:suppl_hha}
\end{figure*}

\paragraph{The screen joins the clock.}
In three of them, a screen recording of the laptop ($1920{\times}1080$, $60$ frames per second) adds what the agent shows.
Room camera A sees the same screen.
We align the recording to it by its brightness changes and then frame by frame at its sharpest changes, which places it within $0.03$\,s.
\Cref{fig:suppl_hha} shows one instant in every view, with what the two people said around it.

\subsection{Labels in the wearer's space}
\label{sec:suppl_store}

\begin{figure*}[!htbp]
  \centering
  \includegraphics[width=\textwidth]{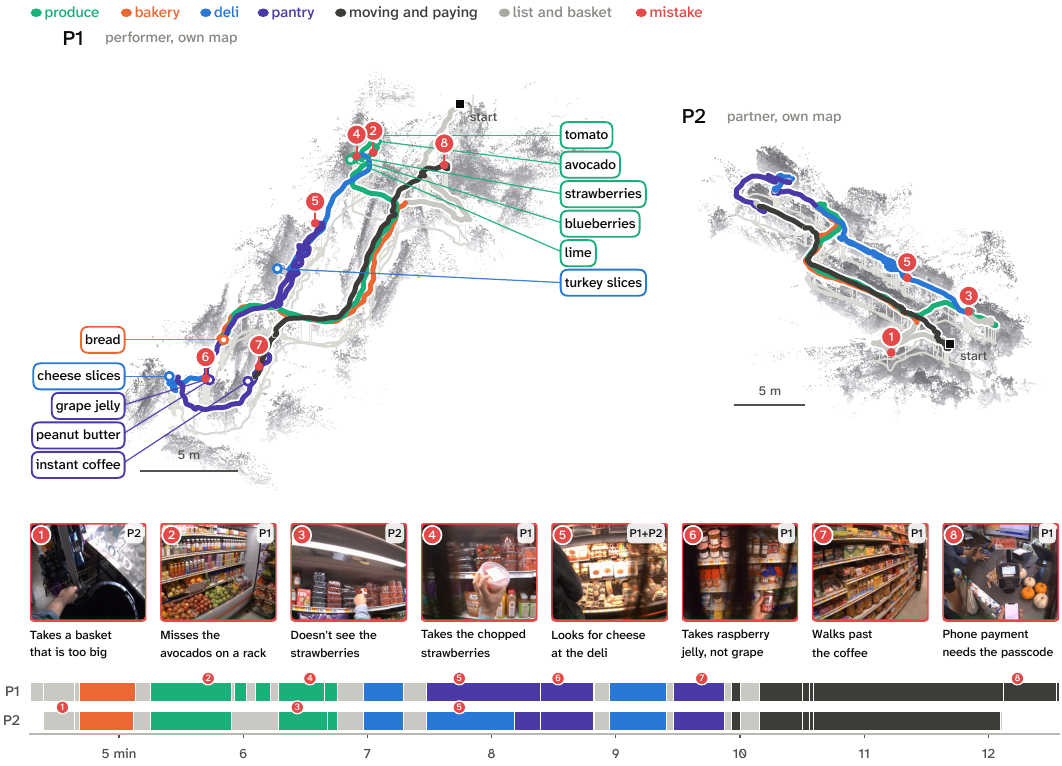}
  \caption{\textbf{A grocery trip, labeled, on each wearer's own 3D map.} The trip is a further recording outside the released set.
  Each panel is one wearer's map from an oblique view: gray points are a local stereo reconstruction from the glasses' tracking cameras, shaded by height, so shelves rise from the floor.
  The colored line is the head trajectory from on-device VIO, colored by what the current keystep is for (produce, bakery, deli, pantry, or moving and paying); a light shadow traces it on the floor.
  For P1, each item on the list is pinned where P1 picked it up; the avocados, which P2 picked up, are pinned where P1's keystep for them ended.
  Red pins are the eight mistake events, numbered in time order; the frames below show each one from the head camera of the person who made it (P1 for the shared one), with our own short paraphrase of the label.
  The strip at the bottom is the keystep timeline of each person in the same colors, with the same numbers.
  The two maps are not registered to each other.}
  \label{fig:suppl_store}
\end{figure*}

Two people walk a grocery store with a list of eleven items.
On the shared timeline their episode is a sequence of keysteps, actions and mistakes; on a map it is a route.
\Cref{fig:suppl_store} puts the audited labels of one episode back where they happened.

\paragraph{Episode.}
The episode is one further recorded shopping trip that is not part of the released set; it also supplies $\benchExtraRecordingMistakes$ of the benchmark mistakes (\cref{sec:suppl-bench-protocol}).
It belongs to the cooking domain (grocery shopping) and was recorded in a store with the two head cameras only, without room cameras.
Its labeled window runs from $4{:}14.5$ to $12{:}55$ between the start and end sync claps, and it carries $427$ labels, all made by hand.
P1 is the performer and P2 the partner.
Eight mistake events occur in the window: three of type wrong object, three wrong action, one wrong position or orientation, and one wrong state.
One of them, the search for cheese at the deli counter, is labeled for both people.

\paragraph{Maps.}
Each wearer's trajectory is the glasses' own on-device visual--inertial odometry (VIO) at $10$\,Hz, stored with the head-camera recording~\cite{kong2025aria}.
The points come from the front pair of the glasses' tracking cameras.
We rectify the pair with its factory calibration and match it every $4$\,s across the labeled window ($131$ keyframes per wearer).
We keep disparities that agree left-to-right within $1$\,px at depths of $0.35$--$8$\,m, place them with the nearest VIO pose, and keep one point per $8$\,cm voxel.
This gives $109{,}000$ points for P1 and $136{,}000$ for P2.
A label's frame maps to each wearer's device clock through the same per-frame correspondence the label tool uses, so each label lands where that wearer was when it happened.

\paragraph{What the map adds.}
The route makes the structure of the task visible at a glance: bread and produce first, then the deli and pantry aisles, then the checkout.
The mistakes are not spread evenly along it.
Three of the eight happen in the produce section, and the wrong-position mistake is a search at the deli counter before the packaged cheese turns up elsewhere.
These are observations on one episode; we do not claim them for the dataset.

\paragraph{Scope.}
The two maps are separate.
Without loop closure or registration between wearers, each starts in its own frame and drifts, so we draw them side by side and do not compare positions across them.
The clouds are sparse stereo reconstructions that include the floor, shelves, moving people and matching noise; they are not survey-grade floor plans.
A pin marks where the wearer's head was, not where the object sits.

\subsection{One trip, two stores}
\label{sec:suppl_trip2}

\begin{figure*}[!htbp]
  \centering
  \includegraphics[width=\textwidth,height=.76\textheight,keepaspectratio]{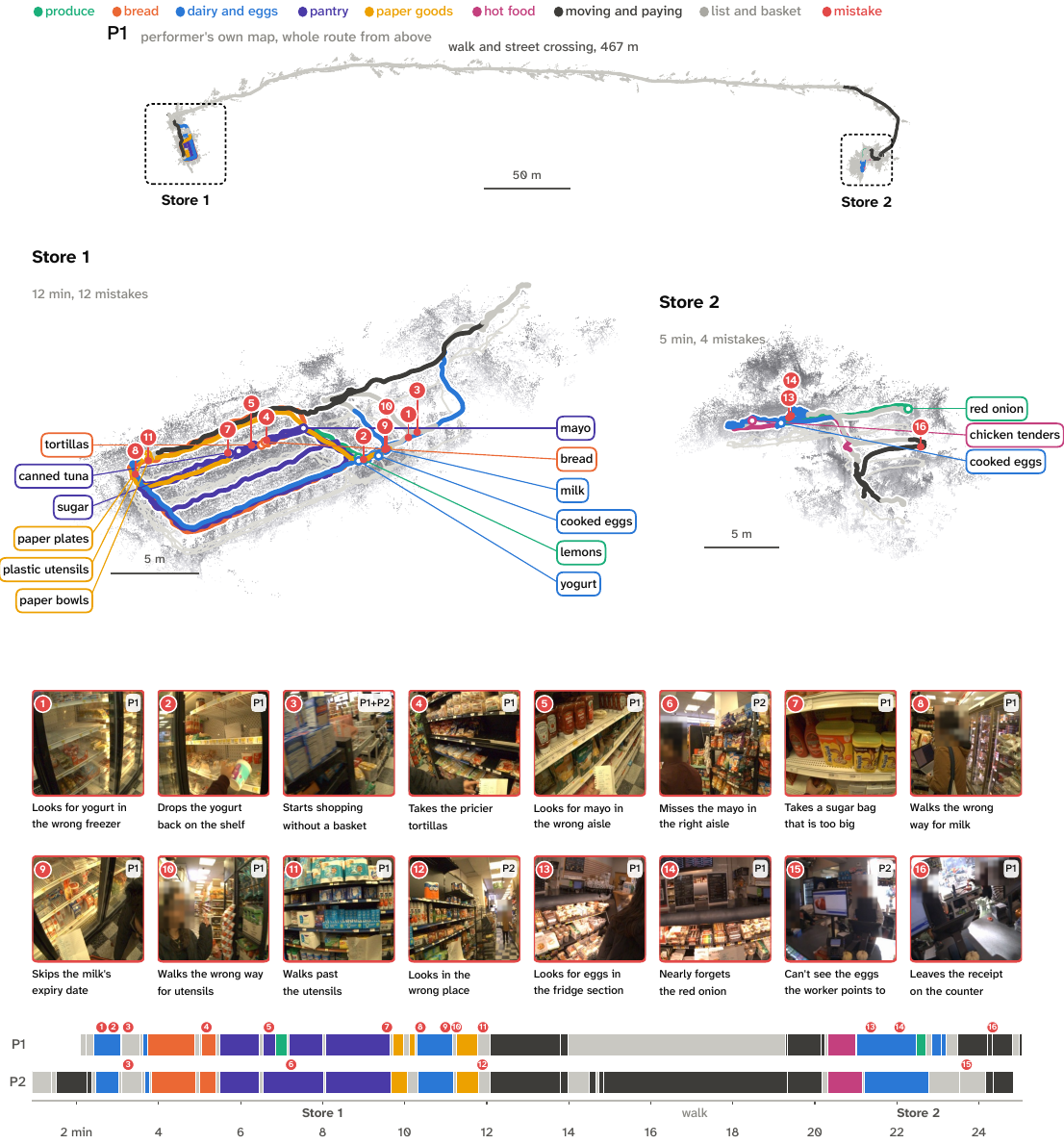}
  \caption{\textbf{One shopping trip, two stores.}
  \textbf{Top:} the performer's whole route from above, on that wearer's own map; dashed boxes mark the two stores, joined by a walk that crosses a street.
  \textbf{Middle:} each store from an oblique view, drawn as in \cref{fig:suppl_store}: the head trajectory colored by what the keystep is for, each item pinned where P1's keystep for it ended, and red pins for the mistakes P1 is part of.
  \textbf{Below:} all sixteen mistake events, numbered in time order, from the head camera of the person who made it (P1 when both did), with our own short paraphrase of the label, and the keystep timeline of both people.
  Mistakes made only by P2 appear in the frames and the timeline but not on P1's map.}
  \label{fig:suppl_trip2}
\end{figure*}

A second grocery episode covers more ground.
The two people shop in one store for about twelve minutes, walk roughly $470$\,m along a sidewalk and across a street, and buy hot food in a second store.
\Cref{fig:suppl_trip2} shows the whole route on the performer's map and each store up close, built with the same pipeline as \cref{fig:suppl_store} ($344$ stereo keyframes per wearer).
The episode carries $713$ human-audited labels, among them $17$ mistake labels for $16$ mistake events, since one missed step at $3{:}06$ is labeled for both people: $12$ events in the first store and $4$ in the second.

The map makes one pattern easy to see.
Seven of the sixteen mistakes are of type wrong position or orientation: a person looks for an item in the wrong freezer, aisle or section, or walks the wrong way to it.
On the map these are detours, not moments, which is why we place them in space as well as on the timeline.
As before, this describes one episode, and the two wearers' maps are not registered to each other.

\input{sec/X_benchmark_protocol}

\input{sec/X_prompt_windows}
\input{sec/X_dataset_methods}
\input{sec/X_inference_inputs}
\input{sec/X_suppl_more}

\input{sec/X_ethics}
\input{sec/X_prompt_reference}

\ifdefined\linenumbers\linenumbers\fi   

\subsection{Per-sensor ablation}
\label{sec:suppl-sensor-ablation}
We mask one sensor group at a time at test time in the sensor-token fine-tuned model, which was trained with random sensor-group dropout and has therefore seen missing groups.
\Cref{tab:suppl-sensor-ablation} uses the same splits, fold average and intervals as \cref{tab:suppl-omb-finetuned}; its first and last rows reproduce that table's all-sensor and sensors-off cells.
No removal of a single stream lowers BA with an interval that excludes zero.
Seven of the $40$ paired differences exclude zero, all in the direction of a small gain when a stream is removed ($+1.5$ to $+4.2$ points), with no multiplicity correction and one training run per arm per split.
Removing every sensor changes first-response identification by $-5.7$ points [$-9.8$, $+0.2$].
We therefore do not attribute the fine-tuned model's behavior to any single sensor.

\input{sec/auto/supp_sensor_ablation}

\subsection{Base-rate prompt control}
\label{sec:suppl-base-rate}
Zero-shot models rarely answer yes on early detection, although about one in three detection clips contains a mistake.
To test whether this reflects a missing prior, we repeat detection with one sentence added to the prompt: ``In this question set, the correct answer is yes for about one in three clips.''
Each run is paired with the same model's main-table answers on the same questions and scored with the same balanced accuracy and grouped intervals.
\Cref{tab:suppl-base-rate} shows that the stated base rate does not move any model off chance: with the added sentence no model answers yes on more than $2.5\%$ of clips, and no paired difference is resolved.

\begin{table*}[!htbp]
  \centering
  \caption{\textbf{Stating the base rate does not change early detection.} Paired runs without and with the base-rate sentence; yes-rate in percent, BA with the paired difference and its $95\%$ interval. Hosted rows use the questions each model answered in the main table.}
  \label{tab:suppl-base-rate}
  \footnotesize
  \setlength{\tabcolsep}{4pt}
  \begin{tabular}{@{}lrccc@{}}
    \toprule
    Model & $n$ & Yes-rate & BA & $\Delta$BA [95\% CI] \\
    \midrule
    Qwen3-VL-235B-A22B~\cite{bai2025qwen3vl} & 656 & $0.0 \rightarrow 0.0$ & $50.0 \rightarrow 50.0$ & $0.0$ [$0.0$, $0.0$] \\
    Gemini 3.8 Flash~\cite{google2026gemini38flash} & 187 & $3.7 \rightarrow 1.1$ & $50.5 \rightarrow 50.2$ & $-0.4$ [$-3.3$, $3.8$] \\
    GPT-6.1 Sol~\cite{openai2026gpt61sol} & 187 & $1.6 \rightarrow 2.1$ & $50.9 \rightarrow 49.4$ & $-1.4$ [$-4.0$, $0.0$] \\
    \bottomrule
  \end{tabular}
\end{table*}

\subsection{Sensor and audio studies}
\label{sec:suppl-sensor-studies}
\Cref{tab:suppl-extended} reports studies of individual streams on the released sessions, outside the benchmark.
Speaker identification is resolved from headset loudness and, more modestly, from the room microphones' arrival-time differences; the headset rule shares microphones with the speech drafts and is an upper bound.
Bar-IMU peaks follow repetition counts in the fitness sessions (mean count error $1.5$ repetitions per set over $6$ sets).
Gaze before reaches and mistakes, heart rate around mistakes, wristband activity with the hand out of view, and hand-pose regression from sEMG are not resolved or negative, and are reported as such.
The grocery pick-up case study covers two episodes and uses a block bootstrap.

\input{sec/auto/supp_extended_studies}

\subsection{Further analyses of benchmark answers}
\label{sec:suppl-further}
\Cref{tab:suppl-yesrate} gives the share of yes answers per model and task next to the share of questions whose answer is yes.
\Cref{tab:suppl-review-origin-full} compares questions whose label was accepted unchanged with those a reviewer edited; no BA difference is resolved.
\Cref{tab:suppl-late-cuefree} splits later detection by whether a spoken or interaction cue precedes the query; it covers one audio-capable hosted model and $14$ mistakes.
\Cref{tab:suppl-visibility} splits the $30$ mistakes marked by the five participants by when the mistake becomes visible; bins are small and the rows are descriptive.

\input{sec/auto/supp_rev_a1_yesrate}
\input{sec/auto/supp_rev_a2_label_origin}
\input{sec/auto/supp_rev_a3_late_cuefree}
\input{sec/auto/supp_rev_s8b_visibility}

\subsection{A step-order specialist baseline}
\label{sec:suppl-prego}
\input{sec/auto/supp_prego_text}

\begin{figure*}[!htbp]
  \centering
  \includegraphics[width=\textwidth]{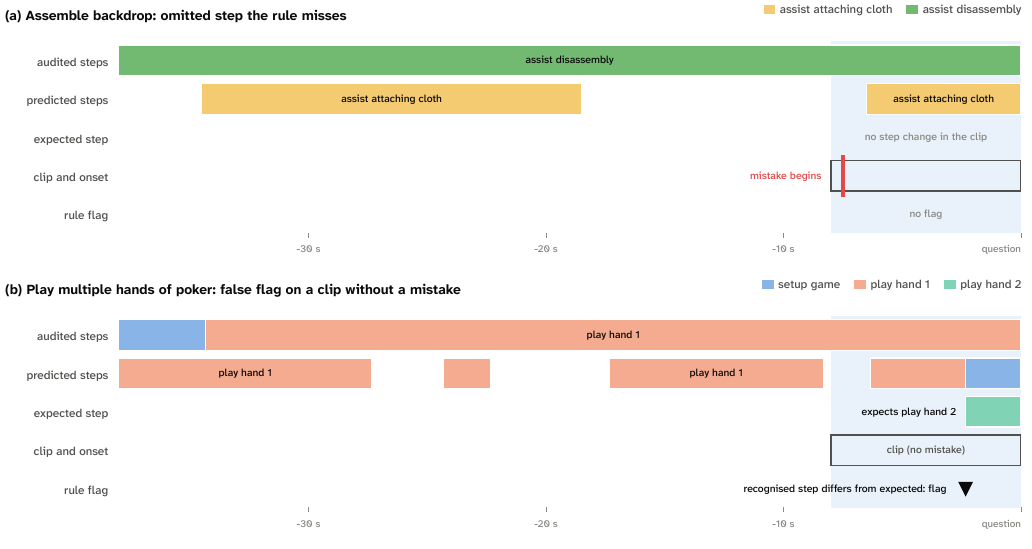}
  \caption{\textbf{Two questions through the step-order rule.} Each panel shows the 30 s before the question and the 8 s clip (shaded) for one person: the audited top-level step, the step recognised from head-camera features, the step the language model expects after the recognised history (shown only where a recognised step change falls inside the clip), and the rule's decision. (a) An omitted step begins inside a clip in which the recognised step does not change, so there is nothing to compare and no flag. (b) The recogniser switches step near the end of a clip without a mistake and the model expects a different step, so the rule flags it. Recognised steps follow the audited ones only loosely (frame accuracy 48\% and 35\% on the two splits).}
  \label{fig:suppl-prego}
\end{figure*}

\subsection{Further downstream tasks}
\label{sec:suppl-downstream}
\input{sec/auto/supp_downstream_text}

\subsection{Mistake-type task}
\label{sec:suppl-type-task}
The mistake-type task of \cref{tab:mk-tasks} asks for the type of a mistake among four options.
\Cref{tab:suppl-type-task} reports it for the four open-weight models that answered these questions.
Accuracy is $37.5$ to $44.0\%$ against $25\%$ chance.
The best rule that sees no video, choosing the longest option, reaches $35.5\%$; three of the four model intervals contain this value and only that of InternVL3.5-8B lies above it.
Hosted models, agents and human participants were not run on this task.

\input{sec/auto/supp_type_table}

%% file: sec/X_benchmark_protocol.tex
\subsection{\benchname{} protocol details}
\label{sec:suppl-bench-protocol}

\paragraph{Question construction.}
The dataset contains $\nMistakes{}$ mistake labels in $\nSessions{}$ released sessions, partitioned into $\nEpisodes{}$ task episodes.
The benchmark item file was built from the reviewed labels when its questions were written, retaining only naturally occurring mistakes.
Of the released mistakes, $\benchGateOutsideFreeze{}$ were outside the question-construction pool: $\benchGateLaterSessions{}$ not yet available at question construction and $\benchGateInduced{}$ induced events.
The first subsequent failing gates account for $\benchGateNoQuestion{}$ without a question, $\benchGateSearch{}$ search/navigation cases, $\benchGateOtherWording{}$ other wording-audit exclusions, $\benchGateDuplicate{}$ duplicates and $\benchGateJoint{}$ joint events without the required participant-specific form.
Drafting prompts deliberately include broad candidates such as searching in the wrong place; benchmark construction applies the narrower task-error definition in \cref{sec:benchmarks} and excludes search/navigation labels during the wording audit.
The $\benchGateOtherWording{}$ other exclusions include device or object failures, difficulty or requests for guidance without a specified wrong act, recording procedures, preference or strategy choices, and descriptions with unclear actors, contradictory attribution or an unverifiable error.
These benchmark exclusions do not remove annotations from the dataset release; search/navigation and duplicate cases have their own gates.
This leaves $\benchMistakesReleased{}$ released mistakes; $\benchExtraRecordingMistakes{}$ additional mistakes come from \benchFurtherSessionsWord{} further recording, whose benchmark clips are included in the benchmark release.
All $\benchMistakes{}$ asked mistakes have an eligible question and occur in $\benchAskedMistakeSessions{}$ sessions ($\benchAskedMistakeEpisodes{}$ task episodes).
The benchmark's $\benchSessions{}$ sessions are original recordings, not task episodes; its windows and step context stay on those original timelines.
Sessions with one head camera remain eligible for anticipation, detection, mistake type and correction completion, but not person-specific response questions.

\paragraph{Anchors and cutoffs.}
The generator selects organic, reviewed mistakes with at least $8$ seconds of history.
For every question at time $q$, the clip is $[q-8,q)$ in each stream.
The first reaction $r$ is the earliest of the audited correction start $c$ and the start of any label explicitly linked to the mistake.
If no such anchor is recorded, the reaction cutoff does not exclude the event.
We find the step start $s$ by time overlap: it is the start of the latest-starting keystep that contains onset $o$ for the actor or team, falling back to any containing keystep if neither exists.
The explicit affected-step field is usually empty.
Anticipation requires a containing keystep, $q\geq s$, and $q\leq r-0.1$ if $r$ is known.
Detection, mistake type, and who will respond first use $q=o+0.5$ with the same reaction cutoff.
Who will respond first further requires an observed self or partner correction and recovery.
The type question gives $\benchTypeOptionCount{}$ options: the audited type and three distractors from the $\benchErrorTypeCount{}$ observable error types.
The cue-free detection analysis keeps only positive clips with no speech, interaction, or flag by anyone starting between onset and query, and uses the same negatives.
The primary analysis uses explicit reaction links rather than treating unrelated speech as a reaction to the queried mistake.
The common-event anticipation analysis uses the events eligible at every lead and their matched clean negatives, alongside the look-alikes for each lead.
We retain $\nsPartly{}$ of $\nsTotal{}$ eligible questions ($\nsPartlyPct{}\%$) with a head camera without signal for part of the $38$-second window ($30$\,s of history and the $8$\,s clip) and $\nsFully{}$ ($\nsFullyPct{}\%$) for all of it; this nearly always affects the other person's camera because its recording ended early (the asked person's own camera is partly missing in $\nsOwnPartly{}$ questions and fully missing in $\nsOwnFully{}$), and the all-views mosaic displays an empty \texttt{NO SIGNAL} tile.

\paragraph{Negatives.}
We sample clean negatives in the same session and for the same actor as the positive.
Clean-negative generation attempts to match elapsed time within the keystep, with fallback sampling in the task span.
Detection negatives avoid mistakes and corrections within $10$ seconds of the observation window.
Anticipation negatives avoid them in the observed window and the $10$-second prediction horizon.
Look-alikes are drafts rejected by a reviewer, at least $10$ seconds from any real mistake and spaced more than $5$ seconds apart within a session.
This gives $\benchDetectLookalikes{}$ detection look-alikes; anticipation has $\benchAntLookOne{}$, $\benchAntLookTwo{}$, $\benchAntLookFour{}$ and $\benchAntLookEight{}$ at the four leads, respectively.

\paragraph{Recovery and first response.}
These prompts name the mistake and give its approximate age, so the observation need not include onset.
Let $f$ be the audited end of the correction and $e$ the audited end of the mistake.
We query confirmed recoveries at $f+2$ seconds.
A correction lasting at least $2$ seconds supplies a midpoint query $(c+f)/2$ labelled \emph{not yet} by rule, without a separate review of the midpoint.
Mistakes that were neither corrected nor recovered supply a \emph{not yet} query at $e+10$ seconds.
Past-first-response queries use $f+1$ seconds and ask who first responded by pointing out the mistake or starting to fix it.
The options are the two session participants, resolved from the audited actor and correction source.
Pointing out the mistake counts as responding even when the other person performs the physical fix.
Unresolved sources, joint events, and sessions with one head camera do not supply person-specific response questions.

\paragraph{Scoring and grouping.}
The main table scores the selected answers, independently of any graded score.
For anticipation and detection, balanced accuracy averages the true-positive rate and specificity, with specificity defined as the mean of the clean and look-alike true-negative rates.
The pooled anticipation score applies this rule to the combined lead queries, rather than averaging the four lead scores.
For future first response, past first response, and correction completion, balanced accuracy is the mean of the two class accuracies.
The main detection rates use the same selected answers: mistakes caught is the true-positive percentage, and false alarms is the mean false-positive percentage on clean clips and look-alikes.
Mistake type uses accuracy.
With head-motion input only, OneLLM reaches $\freezeHeadIMUDetectBA{}\%$ matched early-detection BA [$\freezeHeadIMUDetectLo{},\freezeHeadIMUDetectHi{}$], only slightly above chance without correction for the number of cells tested (\cref{tab:mk-main}).
Per-cell counts and missing or unparsed answers are recorded with the scored cohorts.

\Cref{tab:suppl-auroc} reports AUROC, which measures score ranking across thresholds, only where an eligible graded score is available.
The run metadata identify whether each row uses normalized option-token probabilities or model-reported probabilities.
A reported probability of option A is used only after checking consistency with the selected answer; confidence in the selected answer is converted to an option-A score using that answer.
Rows without an eligible score have no AUROC value.
Calibrated-threshold results are reported separately from chosen-answer results (\cref{tab:suppl-auroc}), with the threshold fitted on the other date-and-domain groups.

For zero-shot results, we bootstrap groups of sessions sharing a collection date and task domain (date-and-domain groups), giving $\benchGroups{}$ groups in the frozen benchmark.
Confidence intervals resample whole groups $1{,}000$ times, keeping repeated queries from the same event together.
Trained models evaluate on held-out sessions; the split by collection date and folds are specified with those runs.

\input{sec/auto/table_suppl_confidence}

%% file: sec/auto/table_suppl_confidence.tex
\begin{table*}[!htbp]
  \centering
  \caption{\textbf{Beyond Table~\ref{tab:mk-main}: model confidence, rather than chosen answers.}
  Panel (a) reports AUROC with grouped $95\%$ intervals; panel (b) reports balanced accuracy after base-rate threshold calibration,
  fitted on the other date-and-domain groups, with its own intervals. Same columns and question sets as \cref{tab:mk-main}; people give no graded score, and the agent rows cover too few questions for a stable score (dashes). Chance is $50$ in both panels. Bold\,/\,underline: best\,/\,second-best among model rows whose own $95\%$ interval is above chance ($50$); a column with one such row has bold only. Row markers as in \cref{tab:mk-main}. $^{\star}$ in (b): calibrated balanced accuracy whose permutation $p$ survives
  Benjamini--Hochberg correction over the main-table cells and whose $95\%$ interval is above $50$.}
  \label{tab:suppl-auroc}
  \scriptsize
  \setlength{\tabcolsep}{4pt}
  \renewcommand{\arraystretch}{0.92}
  \begin{tabular}{@{}lrrrr@{}}
    \toprule
    \textbf{(a) AUROC (\%)} & \shortstack{Anticipate\\(1--8\,s)} & Detect & \shortstack{Who responded\\first?} & Corrected? \\
    \midrule
    No video: text and session metadata & -- & -- & 64.0\,{\scriptsize[57.5, 71.8]} & 54.1\,{\scriptsize[52.4, 56.5]} \\
    No video: Qwen3-VL-235B, text only & 50.3\,{\scriptsize[48.4, 52.6]} & 51.8\,{\scriptsize[48.2, 55.1]} & 60.8\,{\scriptsize[56.7, 66.8]} & 51.3\,{\scriptsize[47.4, 56.1]} \\
    Human (5 people) & -- & -- & -- & -- \\
    \midrule
    \multicolumn{5}{@{}l}{\textit{Open-weight models}} \\
    Qwen3-VL-8B~\cite{bai2025qwen3vl} & 51.1\,{\scriptsize[44.5, 57.0]} & 51.3\,{\scriptsize[42.5, 58.4]} & 54.8\,{\scriptsize[48.4, 63.7]} & 54.7\,{\scriptsize[51.1, 58.0]} \\
    Qwen3-VL-235B-A22B~\cite{bai2025qwen3vl} & 51.1\,{\scriptsize[45.2, 56.3]} & 51.2\,{\scriptsize[44.0, 57.7]} & 69.0\,{\scriptsize[61.1, 74.4]} & 55.7\,{\scriptsize[53.0, 58.6]} \\
    Qwen3-Omni-30B-A3B~\cite{xu2025qwen3omni} & 55.1\,{\scriptsize[49.8, 60.1]} & 53.5\,{\scriptsize[47.4, 59.2]} & 60.1\,{\scriptsize[48.9, 67.9]} & 51.4\,{\scriptsize[48.5, 54.0]} \\
    InternVL3.5-8B~\cite{wang2025internvl} & 44.6\,{\scriptsize[38.0, 49.2]} & 49.3\,{\scriptsize[41.9, 54.5]} & 57.9\,{\scriptsize[49.3, 66.2]} & 53.9\,{\scriptsize[50.4, 56.6]} \\
    LLaVA-OneVision-7B~\cite{li2025onevision} & \textbf{60.2}\,{\scriptsize[55.8, 64.6]} & 64.2\,{\scriptsize[58.6, 68.1]} & 47.5\,{\scriptsize[37.6, 62.9]} & 48.9\,{\scriptsize[46.0, 51.4]} \\
    OneLLM-7B~\cite{han2024onellm} & 51.0\,{\scriptsize[44.3, 55.4]} & 55.9\,{\scriptsize[51.1, 60.8]} & 55.3\,{\scriptsize[40.1, 65.0]} & 52.1\,{\scriptsize[49.9, 54.1]} \\
    \quad all views & 49.0\,{\scriptsize[42.9, 53.5]} & 52.6\,{\scriptsize[46.8, 58.3]} & 56.8\,{\scriptsize[50.4, 63.9]} & 53.1\,{\scriptsize[51.5, 54.8]} \\
    \quad audio only & 46.5\,{\scriptsize[40.9, 50.9]} & 47.5\,{\scriptsize[43.0, 51.4]} & 48.7\,{\scriptsize[41.0, 56.0]} & 51.4\,{\scriptsize[48.7, 55.5]} \\
    \quad head IMU only & 52.1\,{\scriptsize[49.1, 55.9]} & 52.4\,{\scriptsize[47.6, 58.7]} & 50.1\,{\scriptsize[40.3, 58.2]} & 47.8\,{\scriptsize[44.0, 52.5]} \\
    StreamingVLM-7B~\cite{xu2025streamingvlm} & 53.9\,{\scriptsize[46.7, 59.3]} & 54.4\,{\scriptsize[46.6, 59.5]} & 56.3\,{\scriptsize[48.7, 65.8]} & 49.9\,{\scriptsize[46.7, 52.6]} \\
    \quad all views & \underline{59.5}\,{\scriptsize[55.0, 63.9]} & 52.9\,{\scriptsize[46.1, 58.7]} & 46.9\,{\scriptsize[41.0, 55.3]} & 46.9\,{\scriptsize[44.0, 49.3]} \\
    VideoJev-4B~\cite{zhu2026videojev} & 54.6\,{\scriptsize[48.4, 60.3]} & 51.9\,{\scriptsize[47.9, 55.4]} & 58.1\,{\scriptsize[46.6, 68.8]} & 53.8\,{\scriptsize[51.4, 57.1]} \\
    \quad all views & 55.9\,{\scriptsize[49.2, 61.2]} & 49.4\,{\scriptsize[42.1, 54.5]} & 45.5\,{\scriptsize[36.3, 59.4]} & 52.8\,{\scriptsize[50.7, 55.8]} \\
    \midrule
    \multicolumn{5}{@{}l}{\textit{Hosted models}} \\
    Gemini 3.1 Pro$^{\dagger *}$~\cite{google2026gemini31pro} & 53.6\,{\scriptsize[48.8, 58.7]} & 53.2\,{\scriptsize[45.8, 59.8]} & 65.4\,{\scriptsize[49.3, 81.3]} & 68.3\,{\scriptsize[62.9, 77.7]} \\
    Gemini 3.8 Flash$^{\dagger *}$~\cite{google2026gemini38flash} & 55.4\,{\scriptsize[49.9, 60.7]} & \textbf{66.5}\,{\scriptsize[57.9, 77.0]} & \textbf{83.2}\,{\scriptsize[77.7, 92.8]} & \underline{70.5}\,{\scriptsize[60.7, 83.4]} \\
    GPT-6.1 Sol$^{*}$~\cite{openai2026gpt61sol} & 52.7\,{\scriptsize[45.8, 59.8]} & \underline{64.8}\,{\scriptsize[55.7, 74.4]} & 71.9\,{\scriptsize[62.7, 87.4]} & \textbf{72.5}\,{\scriptsize[62.9, 80.1]} \\
    Claude Opus 5.5$^{*}$~\cite{anthropic2026opus55} & 56.2\,{\scriptsize[50.0, 61.3]} & 54.6\,{\scriptsize[48.0, 62.0]} & 73.7\,{\scriptsize[60.2, 89.0]} & 60.5\,{\scriptsize[50.6, 69.0]} \\
    \midrule
    \multicolumn{5}{@{}l}{\textit{Agent with tools}} \\
    Claude Opus 5.5$^{\ddagger}$~\cite{anthropic2026opus55} & -- & -- & -- & -- \\
    Claude Opus 5.5, guided$^{\ddagger}$~\cite{anthropic2026opus55} & -- & -- & -- & -- \\
    \midrule
    \multicolumn{5}{@{}l}{\textit{\omnisense: trained on \tg{}, evaluated on held-out sessions}} \\
    Frozen Qwen3-Omni features (control)~\cite{xu2025qwen3omni} & 54.7\,{\scriptsize[50.2, 62.1]} & 47.7\,{\scriptsize[43.1, 56.3]} & 55.3\,{\scriptsize[46.7, 64.4]} & 52.5\,{\scriptsize[48.9, 55.2]} \\
    \omnisense{} head, + voice & 47.6\,{\scriptsize[42.4, 55.6]} & 45.2\,{\scriptsize[41.2, 52.7]} & \underline{74.8}\,{\scriptsize[66.0, 81.3]} & 52.5\,{\scriptsize[48.9, 55.9]} \\
    \omnisense{} head, + sensors & 51.3\,{\scriptsize[45.8, 58.4]} & 52.5\,{\scriptsize[44.9, 59.5]} & 68.7\,{\scriptsize[60.4, 74.6]} & 52.5\,{\scriptsize[49.6, 55.5]} \\
    \bottomrule
  \end{tabular}
  \par\medskip
  \begin{tabular}{@{}lrrrr@{}}
    \toprule
    \textbf{(b) Calibrated balanced accuracy (\%)} & \shortstack{Anticipate\\(1--8\,s)} & Detect & \shortstack{Who responded\\first?} & Corrected? \\
    \midrule
    No video: text and session metadata & -- & -- & 58.7\,{\scriptsize[51.0, 66.6]} & 53.6\,{\scriptsize[51.3, 55.9]} \\
    No video: Qwen3-VL-235B, text only & 50.0\,{\scriptsize[50.0, 50.0]} & 50.0\,{\scriptsize[50.0, 50.0]} & 56.6\,{\scriptsize[52.3, 62.5]} & 50.0\,{\scriptsize[49.8, 50.2]} \\
    Human (5 people) & -- & -- & -- & -- \\
    \midrule
    \multicolumn{5}{@{}l}{\textit{Open-weight models}} \\
    Qwen3-VL-8B~\cite{bai2025qwen3vl} & 49.9\,{\scriptsize[46.3, 53.5]} & 47.7\,{\scriptsize[41.8, 52.5]} & 52.7\,{\scriptsize[44.8, 60.5]} & 52.3\,{\scriptsize[48.0, 56.3]} \\
    Qwen3-VL-235B-A22B~\cite{bai2025qwen3vl} & 49.4\,{\scriptsize[44.7, 52.2]} & 49.7\,{\scriptsize[44.2, 53.3]} & 65.3$^{\star}$\,{\scriptsize[54.8, 69.7]} & 52.9\,{\scriptsize[49.8, 56.7]} \\
    Qwen3-Omni-30B-A3B~\cite{xu2025qwen3omni} & 51.5\,{\scriptsize[49.3, 55.1]} & 51.6\,{\scriptsize[46.0, 56.3]} & 55.5\,{\scriptsize[46.2, 63.1]} & 50.6\,{\scriptsize[47.7, 53.1]} \\
    InternVL3.5-8B~\cite{wang2025internvl} & 45.3\,{\scriptsize[40.3, 49.0]} & 47.8\,{\scriptsize[41.1, 51.8]} & 56.8\,{\scriptsize[49.3, 62.3]} & 50.2\,{\scriptsize[46.8, 53.1]} \\
    LLaVA-OneVision-7B~\cite{li2025onevision} & \textbf{54.9}$^{\star}$\,{\scriptsize[51.5, 57.6]} & \textbf{56.9}$^{\star}$\,{\scriptsize[51.5, 60.1]} & 46.3\,{\scriptsize[39.1, 59.3]} & 47.3\,{\scriptsize[45.1, 51.3]} \\
    OneLLM-7B~\cite{han2024onellm} & 49.0\,{\scriptsize[44.6, 54.4]} & 51.4\,{\scriptsize[47.8, 55.7]} & 52.3\,{\scriptsize[40.2, 59.7]} & 52.5\,{\scriptsize[48.5, 54.4]} \\
    \quad all views & 48.5\,{\scriptsize[44.4, 54.3]} & 51.7\,{\scriptsize[47.4, 54.7]} & 54.6\,{\scriptsize[46.7, 60.7]} & 53.8\,{\scriptsize[50.1, 55.3]} \\
    \quad audio only & 48.2\,{\scriptsize[44.2, 51.3]} & 49.8\,{\scriptsize[46.0, 52.6]} & 49.5\,{\scriptsize[39.8, 55.5]} & 49.6\,{\scriptsize[47.7, 54.8]} \\
    \quad head IMU only & 50.7\,{\scriptsize[48.3, 53.7]} & 53.8\,{\scriptsize[49.6, 58.1]} & 51.0\,{\scriptsize[42.6, 55.4]} & 47.4\,{\scriptsize[43.8, 51.2]} \\
    StreamingVLM-7B~\cite{xu2025streamingvlm} & 53.4\,{\scriptsize[48.1, 57.1]} & 54.9\,{\scriptsize[48.1, 58.6]} & 53.8\,{\scriptsize[44.3, 60.8]} & 49.2\,{\scriptsize[47.4, 53.0]} \\
    \quad all views & 52.0\,{\scriptsize[49.8, 57.4]} & 47.3\,{\scriptsize[41.4, 54.9]} & 46.9\,{\scriptsize[40.5, 54.2]} & 47.4\,{\scriptsize[44.1, 50.9]} \\
    VideoJev-4B~\cite{zhu2026videojev} & 52.3\,{\scriptsize[47.9, 56.7]} & 48.7\,{\scriptsize[46.2, 52.7]} & 58.1\,{\scriptsize[47.7, 65.0]} & 52.0\,{\scriptsize[49.0, 56.6]} \\
    \quad all views & 52.1\,{\scriptsize[45.5, 58.3]} & 48.4\,{\scriptsize[41.8, 51.7]} & 48.6\,{\scriptsize[40.2, 56.6]} & 49.8\,{\scriptsize[47.4, 54.2]} \\
    \midrule
    \multicolumn{5}{@{}l}{\textit{Hosted models}} \\
    Gemini 3.1 Pro$^{\dagger *}$~\cite{google2026gemini31pro} & 51.3\,{\scriptsize[46.6, 55.7]} & 52.2\,{\scriptsize[44.6, 59.0]} & 60.1\,{\scriptsize[44.2, 74.9]} & 62.0\,{\scriptsize[55.1, 72.7]} \\
    Gemini 3.8 Flash$^{\dagger *}$~\cite{google2026gemini38flash} & 52.6\,{\scriptsize[48.6, 56.9]} & 54.2\,{\scriptsize[46.5, 64.1]} & \textbf{73.2}\,{\scriptsize[62.4, 82.5]} & \underline{66.1}\,{\scriptsize[56.0, 75.5]} \\
    GPT-6.1 Sol$^{*}$~\cite{openai2026gpt61sol} & 51.9\,{\scriptsize[45.3, 56.7]} & 56.0\,{\scriptsize[46.4, 68.1]} & 64.8\,{\scriptsize[52.0, 77.7]} & \textbf{68.2}$^{\star}$\,{\scriptsize[59.4, 74.7]} \\
    Claude Opus 5.5$^{*}$~\cite{anthropic2026opus55} & 55.9\,{\scriptsize[49.3, 59.1]} & 48.9\,{\scriptsize[42.7, 54.8]} & 66.8\,{\scriptsize[56.0, 85.9]} & 53.7\,{\scriptsize[47.0, 63.4]} \\
    \midrule
    \multicolumn{5}{@{}l}{\textit{Agent with tools}} \\
    Claude Opus 5.5$^{\ddagger}$~\cite{anthropic2026opus55} & -- & -- & -- & -- \\
    Claude Opus 5.5, guided$^{\ddagger}$~\cite{anthropic2026opus55} & -- & -- & -- & -- \\
    \midrule
    \multicolumn{5}{@{}l}{\textit{\omnisense: trained on \tg{}, evaluated on held-out sessions}} \\
    Frozen Qwen3-Omni features (control)~\cite{xu2025qwen3omni} & 53.4\,{\scriptsize[48.6, 57.1]} & 50.3\,{\scriptsize[44.4, 56.6]} & 49.1\,{\scriptsize[43.0, 63.2]} & 52.2\,{\scriptsize[49.1, 54.1]} \\
    \omnisense{} head, + voice & 47.7\,{\scriptsize[44.3, 52.6]} & 47.4\,{\scriptsize[42.9, 52.0]} & \underline{67.7}$^{\star}$\,{\scriptsize[57.5, 73.6]} & 51.9\,{\scriptsize[47.6, 55.7]} \\
    \omnisense{} head, + sensors & 49.7\,{\scriptsize[46.6, 54.0]} & 47.9\,{\scriptsize[43.5, 52.5]} & 63.8$^{\star}$\,{\scriptsize[55.2, 67.9]} & 52.3\,{\scriptsize[48.4, 55.8]} \\
    \bottomrule
  \end{tabular}
\end{table*}

%% file: sec/X_prompt_windows.tex
\definecolor{promptink}{HTML}{30302E}
\definecolor{promptrule}{HTML}{D2D1CC}
\definecolor{promptpaper}{HTML}{F7F7F4}
\definecolor{prompthead}{HTML}{E9E8E2}
\newsavebox{\promptwindowbody}
\newenvironment{promptwindow}[1]{%
  \par\noindent\begingroup
  \setlength{\fboxsep}{0pt}\setlength{\fboxrule}{0.45pt}%
  \begin{lrbox}{\promptwindowbody}%
  \begin{minipage}{\dimexpr\linewidth-2\fboxrule\relax}%
    \colorbox{prompthead}{\parbox{\linewidth}{\vspace{4pt}\hspace*{8pt}\textbf{\color{promptink}#1}\vspace{4pt}}}%
    \par\nointerlineskip
    \vspace{7pt}\noindent\hspace*{8pt}%
    \begin{minipage}{\dimexpr\linewidth-16pt\relax}%
    \small\raggedright
}{%
    \end{minipage}\par\vspace{7pt}%
  \end{minipage}%
  \end{lrbox}%
  \fcolorbox{promptrule}{promptpaper}{\usebox{\promptwindowbody}}%
  \endgroup\par
}

\lstdefinestyle{paperprompt}{
  basicstyle=\fontencoding{T1}\fontfamily{cmtt}\selectfont\footnotesize,
  captionpos=t,
  breaklines=true,
  breakatwhitespace=true,
  breakautoindent=false,
  breakindent=10pt,
  columns=fullflexible,
  keepspaces=true,
  showstringspaces=false,
  backgroundcolor=\color{promptpaper},
  frame=single,
  rulecolor=\color{promptrule},
  framerule=.4pt,
  framesep=4pt,
  xleftmargin=5pt,
  xrightmargin=5pt,
  aboveskip=6pt,
  belowskip=6pt
}

%% file: sec/X_dataset_methods.tex
\subsection{Recording inventory and episode boundaries}
\label{sec:suppl_inventory}

The collection contains $\dumpAllEpisodes$ episodes including sensor tests, $\dumpTaskEpisodes$ excluding pilot and test recordings, and $\dumpReleasedEpisodes$ released for labeling.
All $\nEpisodes$ released episodes, from $\dumpFinalRecordings$ original recordings, have released labels.
We count electronics tasks with an AI agent under assembly and repair.
We define an episode as a contiguous segment devoted to one task: a single goal state on a single workpiece, or a single joint activity (a game, an errand).
Boundaries come only from the released top-level keystep labels: an episode ends at the first frame where either participant begins the next task.
We cut when the goal changes, either by reversing (assembly to disassembly) or by moving to a different workpiece or procedure (mouse to keyboard, one knot to the next).
We do not cut between sub-steps of one goal or between repeated rounds or instances of one activity.
Setup, transition and wrap-up with no task step stay with the adjacent episode.
This yields $\nEpisodes$ episodes from $\nSessions$ sessions: $\nSplitSessions$ sessions are split, adding $\nSplitExtra$ episodes.
The split changes the episode count without creating new media or label files.

\subsection{From raw streams to the labeling pack}
\label{sec:suppl_pack_processing}

We retain the native recordings and build a separate pack on the common clock.
The first RGB frame of the anchor headset sets the timeline origin.
We use the decoded-frame correspondence to map each head-camera frame to device time, and apply the room-host clock offset and measured acquisition delay to the room-camera timestamps.
We fit wristband device time to the laptop's packet arrival clock, using clap-derived lag corrections where available.
The pack stores a synchronized mosaic at $\dumpVideoRate$ frames per second, a timeline with per-view and per-signal metadata, and a $\dumpSignalRate$\,Hz grid of derived traces.
The mosaic shows the available camera views together; missing views are not filled with another stream.
The tracing grid includes wristband, gaze, tracked wrists, and headset inertial signals; raw photoplethysmography and head pose remain available outside the standard pack.
Automatic speech recognition produces timed text with provisional speaker assignments based on microphone activity; Qwen3-VL-235B slices the transcript and does not draft labels.
Auditors can listen to the aligned audio to revise these assignments.

\subsection{Label taxonomy and annotation guide}
\label{sec:suppl_guideline}

A label specifies a span on the shared timeline and names the person or team it describes.
Person IDs are local to a recording; the first camera in the pack need not belong to the performer.
Auditors can mark which views support a label and select the most informative one.

\paragraph{Procedure and movement.}
Auditors infer task parts, goals, and subgoals through the keystep hierarchy.
Auditors nest children within the parent span and use phase labels to distinguish periods such as setup, active work, and waiting.
A hand action names a verb, an object, and the hand involved; a state change records what was true before and after and can mark contact and transition separately.

\begin{figure}[!htbp]
  \centering
  \includegraphics[width=\textwidth]{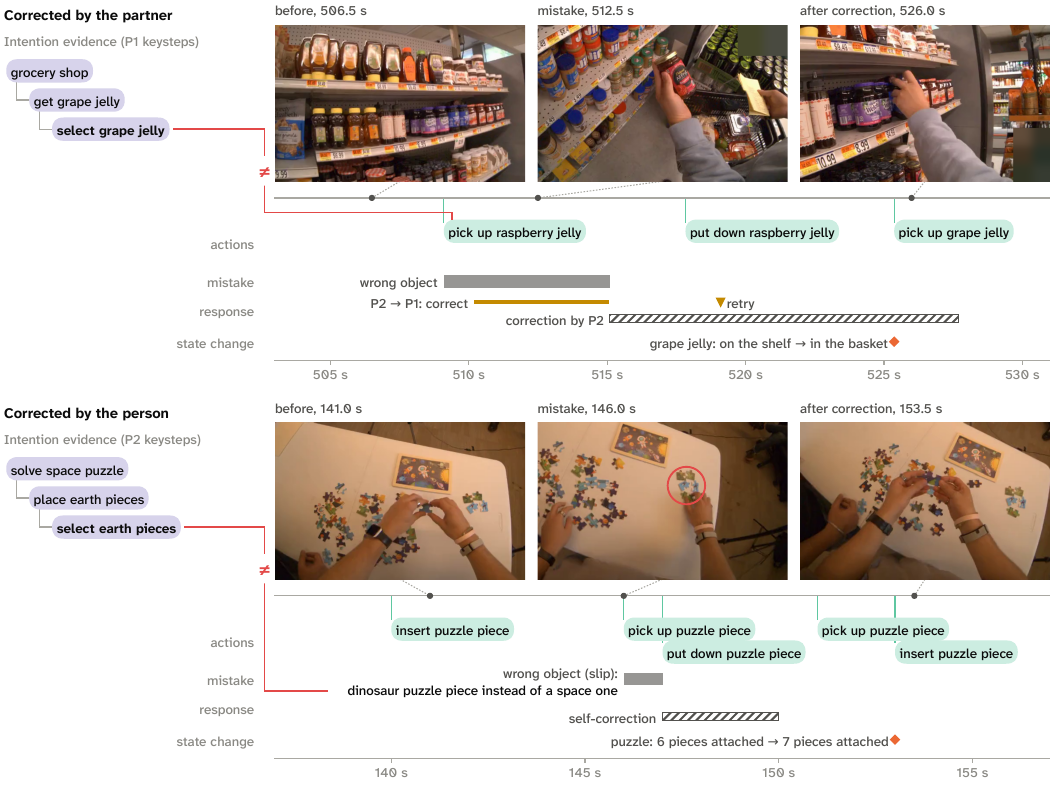}
  \caption{\textbf{A mistake is a deviation from intention evidence.} In each row the keystep hierarchy states what the person set out to do, and the audited action or mistake label at onset contradicts its leaf keystep (red). \emph{Top:} the keystep names grape jelly and the hand takes raspberry jelly; the partner corrects (this trip is the further recording outside the released set, \cref{sec:suppl_store}). \emph{Bottom:} the keystep names the earth pieces of a space puzzle and the audited mistake label records a piece from another puzzle; the person corrects it themselves. All text is taken from audited labels.}
  \label{fig:intention-mistakes}
\end{figure}

\paragraph{Mistakes and responses.}
Auditors identify a task requirement and the observed departure from it (\cref{fig:intention-mistakes}).
They distinguish visible error type from inferred error class, and record correction timing and recovery separately.
A deliberate permissible alternative, a search, or hesitation alone does not establish a mistake.
Interaction labels record acts such as pointing or handing an object over, speech labels attribute an utterance to its speaker and addressee, and flags mark moments such as retries or verification.
References connect related items when the evidence supports a link.

\begin{figure}[!htbp]
  \centering
  \includegraphics[width=\textwidth]{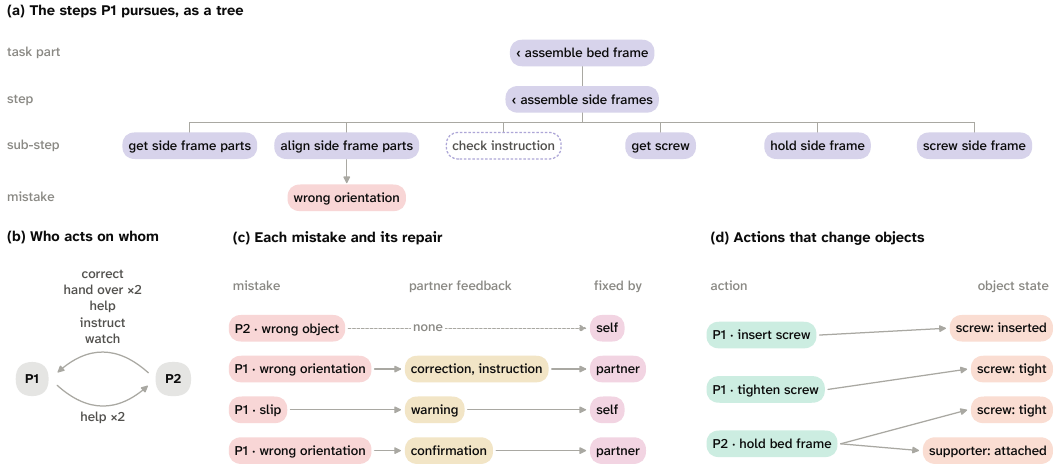}
  \caption{\textbf{One scene as a graph of its labels.} One audited scene of \tg{} (bed-frame assembly, two people, 107\,s), drawn only from its labels.
(a) P1's steps as a tree (task part, step, sub-step; dashed: optional), with the mistake under the step it affected.
(b) Audited interactions between the two people, by direction.
(c) The four mistakes in time order, the partner's feedback that began before the correction ended, and who corrected each; all four were recovered.
(d) Actions and the object-state changes they caused.}
  \label{fig:interaction-graph}
\end{figure}

\input{sec/auto/supp_label_types}

\subsection{Draft generation and prompts}
\label{sec:suppl_drafting}

The transcript pass sees timed automatic text, provisional speakers, the task name, and the roles.
Gemini 3.5 Flash proposes speech labels, an initial keystep tree, candidate mistakes, interactions, flags, and an object list.
A separate action pass with the same model sees the wearer's head camera and microphone and proposes hand actions and visible state changes.
Gemini 3.1 Pro Preview adds finer keysteps, interactions, and flags in a scene pass, then proposes mistakes with access to the earlier action and keystep drafts.
The video passes use $\dumpDraftChunk$\,s chunks per wearer, with temperature $\dumpDraftTemperature$ for model calls.
They do not see room-camera video or the wearable sensor traces.
A merge pass combines proposals, restores the clip times to the recording timeline, and builds initial phase intervals from the proposed steps.
View evidence and missing events remain for the auditors.
The drafting passes produce $\dumpDraftCount$ proposals for the $\dumpDraftPacks$ packs.

\Cref{fig:suppl_drafting_prompt} shows the inputs, selected prompt excerpts, and requested outputs.
\Cref{sec:suppl_prompt_reference} gives all four rendered templates, including the complete keystep, action, and mistake conventions and the error tree.

\input{sec/X_drafting_window}

\subsection{Human review and automatic checks}
\label{sec:suppl_audit_process}

\begin{figure*}[!htbp]
  \centering
  \includegraphics[width=\textwidth]{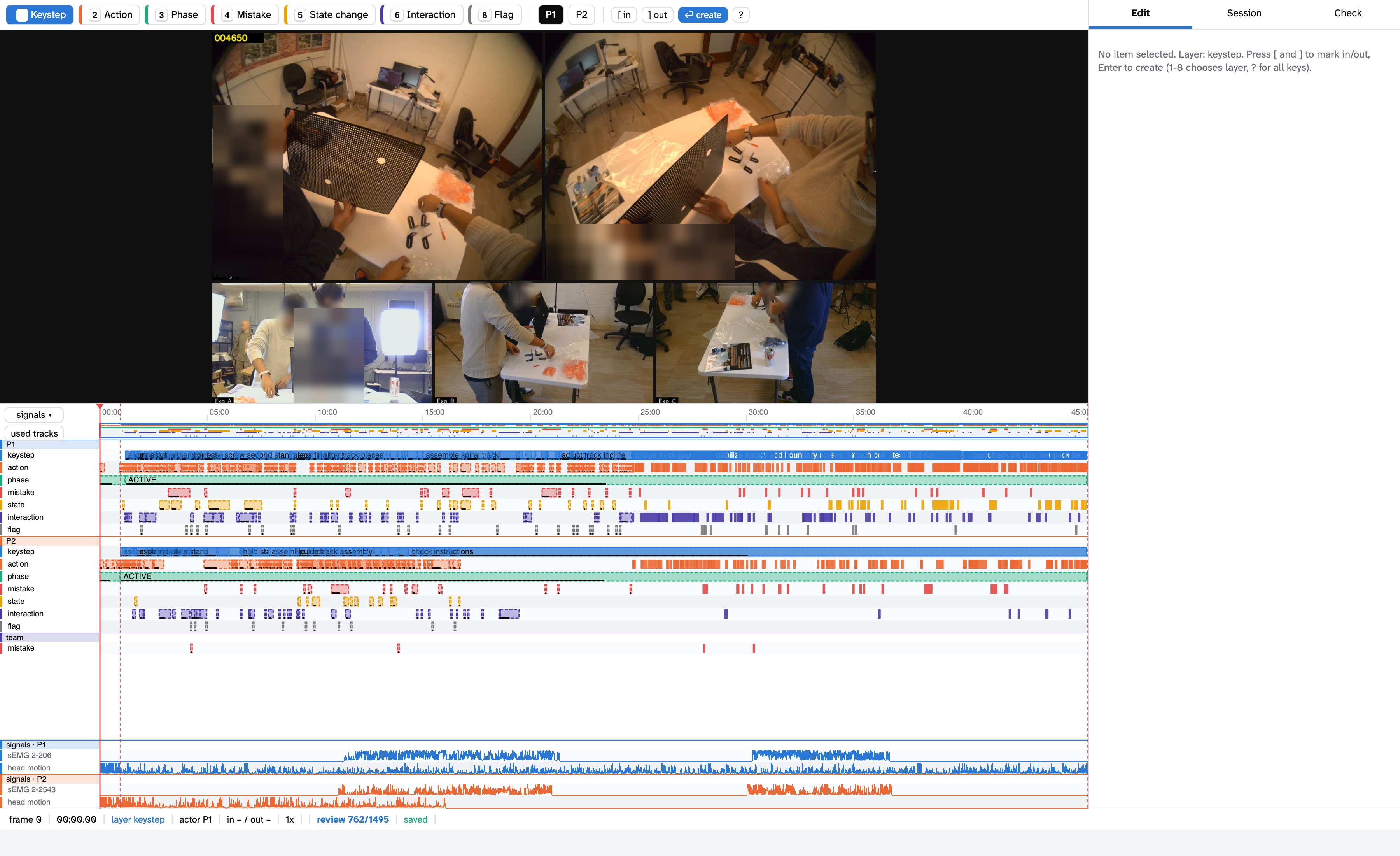}
  \caption{\textbf{The audit view: every label layer on the shared timeline.}
  Auditors inspect the camera views and signal traces together, then decide the proposed label and its span.
  Faces are blurred and identifying information and speech content are hidden.}
  \label{fig:suppl_audit_tool}
\end{figure*}

Auditors receive a written guide and a pack with synchronized views, traces, and a queue of proposals.
\Cref{fig:suppl_audit_tool} shows the interface used to review these proposals.
They loop the proposed interval, compare views, and accept, edit, or reject each draft before adding missing labels.
The tool requires playback before accepting a mistake and blocks completion when required fields or proposal decisions are missing.
A validator checks the frame range, order of events, controlled vocabulary, and the integrity of references and keystep nesting.
The server checks the timeline and participant metadata again and can hold a finished upload for human review when timing, pacing, or revision checks warrant it.
A revision starts from a teammate's previous file and is not treated as a new independent audit.
Agreement between auditors on the same drafts is reported in \cref{sec:suppl_agreement} and \cref{tab:suppl-agreement}.

\subsection{What the audit changes}
\label{sec:suppl_audit_outcomes}
Drafts used Gemini 3.5 Flash, an earlier model than the Gemini 3.8 Flash evaluated in the benchmark.

The draft-outcome analysis uses $\dumpAuditFiles$ eligible uploads from $\dumpAuditors$ auditors over $\dumpAuditRecordings$ original recordings.
All \nRecordingParticipants{} recording participants are among the auditors.
Audit assignments were shuffled and assigned at random, balancing the total video duration per auditor; sports-team auditors were assigned mainly sports and fitness sessions ($40$ of their $45$ assignments).
We retain the latest eligible vote per auditor and recording; a revision replaces the vote it revises.
We average counts across counted uploads of the same recording, then sum these recording means.
We define draft precision as the fraction of decided drafts kept as written or after an edit.
For drafts starting in the task window it is $\dumpDraftPrecisionTask$, compared with $\dumpDraftPrecisionAll$ over all drafts.
The in-task precision for mistake drafts is $\dumpMistakePrecisionTask$ after counting confirmed duplicate mistakes once.
These outcomes describe proposal quality, whereas the released inventory counts live final labels.

The counted uploads cover $\auditVideoHours$ hours of video and $\auditPersonHours$ person-hours of active review.
Active review took $\auditRealtime$ times the video duration in aggregate; the median per-upload ratio was $\auditRealtimeMedian$.
Active time sums gaps between decisions, capping each at $\dumpAuditGapCap$ seconds; it does not measure all time spent at the tool.

\subsection{Agreement on draft decisions}
\label{sec:suppl_agreement}

We randomly sampled $\nAgreementEpisodes$ episodes for the agreement study and assigned each to $\nAgreementAuditors$ independent auditors.
Random sampling avoids hand-picking episodes for agreement.
We match proposals by ID within the same draft run and compare keep or reject decisions, counting both unchanged and edited proposals as kept.
Across $\nAgreementPairs$ auditor pairs, median agreement on in-task decisions was $\agreeRaw$.
It rose to $\agreeFolded$ when we treated differences in keystep depth and in whether a two-handed action was labeled jointly or per hand as equivalent.
Agreement is limited to keep/reject decisions on shared drafts; it does not measure agreement on independently discovered events, their timing, categories or the full annotation set.

%% file: sec/auto/supp_label_types.tex
\begin{table*}[t]
  \centering
  \caption{\textbf{Label types, and how agent drafts fare in the human audit.}
  Count is the number of final human-audited labels in the $\nSessions$ released sessions; per minute divides it by their $\labelMinutes$ recorded minutes, counting overlapping labels separately.
  Kept, Edited, Rejected and Added describe the audit of agent drafts over the $\nAuditEpisodes$ audit-scored sessions, as session means over auditors: drafts kept as drafted, edited, rejected, and labels the auditors added. Kept, Edited and Rejected partition the drafts and Added counts further labels, so the columns need not sum to Count; they are scored draft decisions over the $\nAuditEpisodes$ audit-scored sessions, not the raw review-action counts of all final labels given in the text.}
  \label{tab:suppl-labeltypes}
  \footnotesize
  \setlength{\tabcolsep}{4pt}
  \begin{tabular}{@{}l p{6.9cm} rrrrrr@{}}
    \toprule
    Type & What it marks & Count & Per min. & Kept & Edited & Rejected & Added \\
    \midrule
    Keystep              & a step of the procedure; nested sub-steps, required, completed & \nLabKeystep & \labelRateKeystep & \nKeptKeystep & \nEditedKeystep & \nRejectedKeystep & \nAddedKeystep \\
    Action               & one hand motion: verb, object, tool, hand & \nLabAction & \labelRateAction & \nKeptAction & \nEditedAction & \nRejectedAction & \nAddedAction \\
    Phase                & what the body is doing (setup, active, rest, \dots) & \nLabPhase & \labelRatePhase & \nKeptPhase & \nEditedPhase & \nRejectedPhase & \nAddedPhase \\
    Mistake              & a deviation, its class and type, its correction, first responder, recovery & \nLabMistake & \labelRateMistake & \nKeptMistake & \nEditedMistake & \nRejectedMistake & \nAddedMistake \\
    Object-state change  & an object changing state, with contact and transition frames & \nLabState & \labelRateState & \nKeptState & \nEditedState & \nRejectedState & \nAddedState \\
    Interaction          & one person acting toward the other (watch, instruct, point, help, correct) & \nLabInteraction & \labelRateInteraction & \nKeptInteraction & \nEditedInteraction & \nRejectedInteraction & \nAddedInteraction \\
    Speech               & one utterance: speaker, addressee, type & \nLabSpeech & \labelRateSpeech & \nKeptSpeech & \nEditedSpeech & \nRejectedSpeech & \nAddedSpeech \\
    Flag                 & a moment: hesitation, help request, retry, verification & \nLabFlag & \labelRateFlag & \nKeptFlag & \nEditedFlag & \nRejectedFlag & \nAddedFlag \\
    \bottomrule
  \end{tabular}
\end{table*}

%% file: sec/X_drafting_window.tex
\begin{figure*}[!htbp]
  \centering
  \begin{promptwindow}{Annotation drafting \enspace|\enspace What each pass is asked to mark}
  \begin{minipage}[t]{.32\linewidth}
    \vspace{0pt}
    \textbf{Keysteps}\par\smallskip
    \textit{Input:} task, roles, timed transcript.\par
    \textit{Instruction excerpt:} \textquotedblleft the steps of the task as a TREE for each person, in time order\textquotedblright.\par
    \textit{Output:} nested steps with a span and an actor.
  \end{minipage}\hfill
  \begin{minipage}[t]{.32\linewidth}
    \vspace{0pt}
    \textbf{Actions and state}\par\smallskip
    \textit{Input:} one wearer's video and audio.\par
    \textit{Convention excerpt:} \textquotedblleft One action = one hand acting on one object, with a verb from the list.\textquotedblright\par
    \textit{Output:} hand actions and visible changes of state.
  \end{minipage}\hfill
  \begin{minipage}[t]{.32\linewidth}
    \vspace{0pt}
    \textbf{Mistakes}\par\smallskip
    \textit{Input:} same view, draft steps, actions, and transcript.\par
    \textit{Instruction excerpt:} \textquotedblleft Also check the moments between steps.\textquotedblright\par
    \textit{Output:} candidate deviations, correction timing, and recovery.
  \end{minipage}
  \end{promptwindow}
  \caption{\textbf{Conventions as instructions.}
  These excerpts show how the draft passes move from the task outline to individual actions and deviations.
  Auditors decide which proposals the recording supports.}
  \label{fig:suppl_drafting_prompt}
\end{figure*}

%% file: sec/X_inference_inputs.tex
\subsection{What the model receives}
\label{sec:suppl_inference}

\begin{figure*}[!htbp]
  \centering
  \begin{promptwindow}{Model inference \enspace|\enspace Hosted detection input}
  \begin{minipage}[t]{.43\linewidth}
    \vspace{0pt}
    \textbf{User message, in order}\par\smallskip
    \includegraphics[width=.322\linewidth]{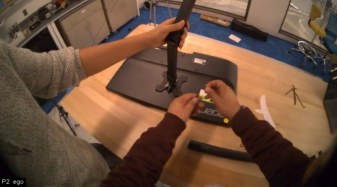}\hfill
    \includegraphics[width=.322\linewidth]{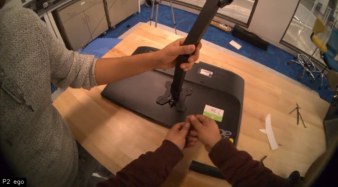}\hfill
    \includegraphics[width=.322\linewidth]{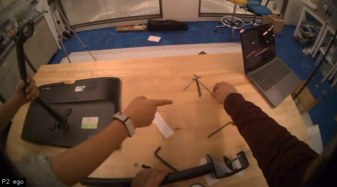}\par
    \smallskip
    \texttt{image\_url}\enspace 12 history frames, then 16 clip frames (three illustrated)\par
    \texttt{input\_audio}\enspace Same-window MP3, if enabled\par
    \texttt{text}\enspace Task, question, options, answer format
  \end{minipage}\hfill
  \begin{minipage}[t]{.53\linewidth}
    \vspace{0pt}
    \textbf{Text block}\par\smallskip
    {\ttfamily\footnotesize
    Task: Mount monitor. The clip covers the 8 seconds immediately before the question time. "Now" means the end of the clip. A mistake here is an incorrect task action, an omission, a slip or accident, or a spoken instruction or statement that is wrong for the task. Did P2 begin a mistake during the final second of the clip?\par
    A. yes\par
    B. no\par\smallskip
    Answer with the letter of your choice, then a space, then a whole number from 0 to 100: the probability that A is the correct answer (for example 'A 85' or 'B 15'). Nothing else.\par}
  \end{minipage}
  \end{promptwindow}
  \caption{\textbf{One user message at inference.}
  Three head-camera thumbnails from the teaser illustrate the visual input; they are not the exact sampled frames of a scored item.
  The text shows the frozen detection question and one hosted answer instruction; view and context prefixes are omitted here.
  The numbers in the answer instruction illustrate the response format, not model predictions.}
  \label{fig:suppl_inference_input}
\end{figure*}

\Cref{fig:suppl_inference_input} shows one inference message; \cref{sec:suppl_inference_templates} gives the text templates for all tasks.
With context, video contains twelve history frames from up to thirty seconds before the target clip, followed by sixteen clip frames.
The eight-second clip uses half-second-bin midpoints, ending a quarter second before the query.
A head-camera input shows the person named in the question.
An all-view input sends one mosaic per timestamp, with the head cameras above the available room cameras.
Blind inputs omit the visual and audio blocks.
Context gives the session's audited step list and current step, without execution timestamps or outcomes.

Local models receive the frames as a video block and, when enabled, a separate audio waveform.
Hosted models receive the same frame order as image attachments, then optional audio, then the text.
With context, the audio condition averages the two peak-normalized headset microphones into a continuous mono track from history start to query at $16$\,kHz.
The sensor-token condition encodes the eight-second target clip as $24$ tokens from wrist activity and motion, head rotation, gaze, hand tracking, and voice activity.
Its normalization uses only samples available by the query time.

Local models answer with a letter; we use the option-token probabilities as scores.
The hosted instruction also requests a whole-number probability for option A.
Hosted runs of Qwen3-VL-235B with all views and Gemini 3.8 Flash used the letter-only instruction; the two prompt versions are distinguished in the run records.

\input{sec/auto/supp_aux_diagnostics}

\subsection{Tool-assisted inference}
\label{sec:suppl_agentic}

Claude Opus 5.5 chooses what to inspect before answering.
All runs start with $\agentOverviewFrames{}$ overview frames: $\agentHistoryOverviewFrames{}$ from history and $\agentClipOverviewFrames{}$ from the clip, plus the question, options, view identities and step context.
The first run uses four functions: \texttt{look} selects camera frames, \texttt{zoom} enlarges a crop, \texttt{sensors} returns relative body signals, and \texttt{answer} supplies the choice and probability for A.
The prompt budgets $\agentCallBudget{}$ inspections.
No run has a shell, audio waveforms or observations after the query.

The guided run adds \texttt{heard}, which returns reviewed speech-label text, and requests at least three inspections including history when available.
Utterances must end by the query, but may begin before the history boundary.
This variant changes both the inspection policy and the available information.
No utterance text is reproduced here.

The code run further adds \texttt{python}, with frames at $4$\,fps, sensor traces at $25$\,Hz, available hand tracks, and crop and image-display helpers.
Python executes in a fresh offline bubblewrap sandbox, limited to $20$ seconds, $4$\,GiB of virtual memory and one CPU.
Its inputs contain only the current question's observations through the query.
Python was selected $\agentCodePythonCalls{}$ times on $\agentCodePythonQuestions{}$ questions; $\agentCodePythonSnippetExceptions{}$ snippet returned an exception.
Requiring Python yields $\agentCodeRequiredPythonCallsPerQuestion{}$ calls per question ($\agentCodeRequiredPythonCalls{}$ across all $\agentCodeRequiredQuestions{}$ questions), with $\agentCodeRequiredSnippetExceptions{}$ snippet exceptions and $\agentCodeRequiredSandboxFailures{}$ sandbox failures.
A perception variant also offered object-detection (Grounding DINO tiny) and hand-tracking tools, but neither was called ($\agentPerceptionDetectUsedN{}$ of $\agentPerceptionQuestions{}$ questions).
When at least one perception call was required, the agent used hand tracking on $\agentPerceptionRequiredHandsUsedN{}$ of $\agentPerceptionRequiredQuestions{}$ questions and made $\agentPerceptionRequiredDetectCalls{}$ object-detection calls.

\begin{figure*}[p]
\centering
\includegraphics[width=\textwidth]{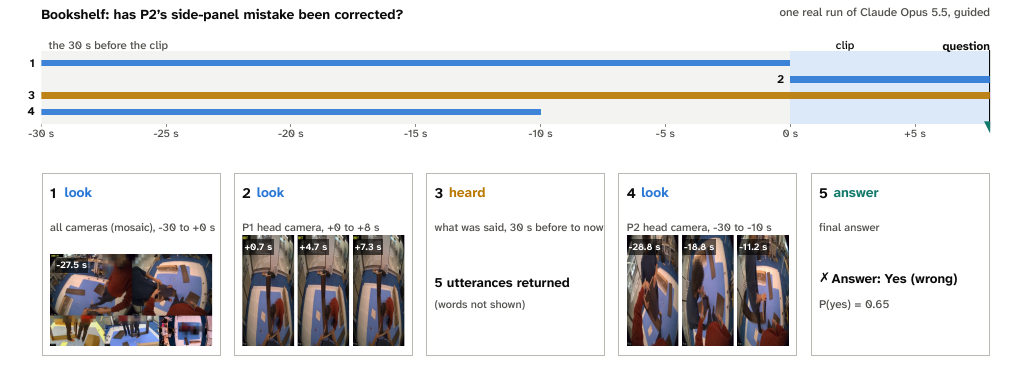}
\caption{\textbf{One guided run on a bookshelf correction question.}
Cards show calls and observation times; faces are blurred and speech is redacted.
The agent answers Yes incorrectly (reference: Not yet; stated $P(\mathrm{yes})=0.65$).}
\label{fig:suppl-agent-timeline}
\vspace{3pt}
\input{sec/auto/supp_agent_tools_body}
\caption{\textbf{Agent tools: real calls and sample outputs.}
Outputs regenerated from logged calls across questions, with selected images and blurred faces; speech is redacted to speaker, clip time and word count.}
\label{fig:suppl-agent-tools}
\end{figure*}

\Cref{tab:suppl-agent-usage} reports inspection calls, excluding initial frames and the final answer.
\Cref{fig:suppl-agent-timeline,fig:suppl-agent-tools} show one guided run and examples of each tool's output.
The first, guided and code runs catch $\agentCaught{}\%$ of mistakes on the matched anticipation and detection subsets.
Correction-completion balanced accuracy is $\agentRecoveredBA{}\%$, $\agentGuidedRecoveredBA{}\%$ and $\agentCodeRecoveredBA{}\%$ for the first, guided and code runs.
Neither required-tool run has a resolved difference from the first run or, for Python, its guided or optional counterpart (all $\agentRequiredPairedIntervalCount{}$ paired task-wise $\agentRequiredPairedCIPct{}\%$ intervals include zero); none of the $\agentPairedAllIntervalCount{}$ task-wise intervals over the \agentPairedAllPairCount{} run pairs compared excludes zero, so these samples do not support a ranking.

\begin{table*}[!htbp]
\centering
\caption{\textbf{Tool use across six agentic runs.} Each run answers $\agentQuestions{}$ questions; tool columns give the percentage using each tool, and dashes denote unavailable tools. History counts explicit visual requests before the clip, excluding implicit Python array access; costs sum completed-answer rows.}
\label{tab:suppl-agent-usage}
\footnotesize
\setlength{\tabcolsep}{3.5pt}
\begin{tabular}{@{}lrrrrrrrrrr@{}}
\toprule
& \multicolumn{3}{c}{Inspection calls} & \multicolumn{6}{c}{Questions (\%)} & \\
\cmidrule(lr){2-4}\cmidrule(lr){5-10}
Run & Mean & Median & Max & Look & Zoom & Sensors & Heard & Python & History & \shortstack{Cost/question\\(USD)} \\
\midrule
First & \agentMeanCalls & \agentMedianCalls & \agentMaxCallsObserved & \agentLookPct & \agentZoomPct & \agentSensorsPct & -- & -- & \agentHistoryPct & \agentCostPerQuestion \\
Guided & \agentGuidedMeanCalls & \agentGuidedMedianCalls & \agentGuidedMaxCallsObserved & \agentGuidedLookPct & \agentGuidedZoomPct & \agentGuidedSensorsPct & \agentGuidedHeardPct & -- & \agentGuidedHistoryPct & \agentGuidedCostPerQuestion \\
Code & \agentCodeMeanCalls & \agentCodeMedianCalls & \agentCodeMaxCallsObserved & \agentCodeLookPct & \agentCodeZoomPct & \agentCodeSensorsPct & \agentCodeHeardPct & \agentCodePythonPct & \agentCodeHistoryPct & \agentCodeCostPerQuestion \\
Code (required) & \agentCodeRequiredMeanCalls & \agentCodeRequiredMedianCalls & \agentCodeRequiredMaxCallsObserved & \agentCodeRequiredLookPct & \agentCodeRequiredZoomPct & \agentCodeRequiredSensorsPct & \agentCodeRequiredHeardPct & \agentCodeRequiredPythonPct & \agentCodeRequiredHistoryPct & \agentCodeRequiredCostPerQuestion \\
Perception & \agentPerceptionMeanCalls & \agentPerceptionMedianCalls & \agentPerceptionMaxCallsObserved & \agentPerceptionLookPct & \agentPerceptionZoomPct & \agentPerceptionSensorsPct & -- & -- & \agentPerceptionHistoryPct & \agentPerceptionCostPerQuestion \\
Perception (required) & \agentPerceptionRequiredMeanCalls & \agentPerceptionRequiredMedianCalls & \agentPerceptionRequiredMaxCallsObserved & \agentPerceptionRequiredLookPct & \agentPerceptionRequiredZoomPct & \agentPerceptionRequiredSensorsPct & -- & -- & \agentPerceptionRequiredHistoryPct & \agentPerceptionRequiredCostPerQuestion \\
\bottomrule
\end{tabular}
\end{table*}

%% file: sec/auto/supp_aux_diagnostics.tex
\paragraph{Auxiliary diagnostics.}
Selected diagnostics distinguish describing an action from judging its correctness.
Claude and GPT describe handling the stove controls but answer no (\cref{fig:qual}).
An older-wording Qwen3-Omni probe gives $\finalProbeEarlyAUC{}\%$ AUROC before a reaction and $\finalProbeReactionAUC{}\%$ once it is visible.
Separately, Qwen3-VL-8B identifies the current step with $\finalStepAccuracy{}\%$ accuracy against $\finalStepChance{}\%$ chance, using $\benchClipSeconds{}$-second video clips without context.

%% file: sec/auto/supp_agent_tools_body.tex
\begingroup
\setlength{\tabcolsep}{0pt}\renewcommand{\arraystretch}{1}
\begin{tabular}{@{}p{.38\textwidth}@{\hspace{6pt}}p{.49\textwidth}@{\hspace{6pt}}p{\dimexpr.13\textwidth-12pt\relax}@{}}
\toprule
\textbf{Call (exact arguments)} & \textbf{Returned output (sample)} & \textbf{Run} \\
\midrule
\begin{minipage}[t]{\linewidth}\vspace{0pt}
\begin{lstlisting}[style=agentcall]
look(view='all', start_s=-12, end_s=0, frames=3)
\end{lstlisting}\end{minipage} & \begin{minipage}[t]{\linewidth}\vspace{0pt}
\begin{lstlisting}[style=agentreturn]
3 frames of all at clip times -10.0, -6.0, -2.0 s fo...
\end{lstlisting}\vspace{2pt}\par\noindent \includegraphics[width=.98in,height=.50in,keepaspectratio]{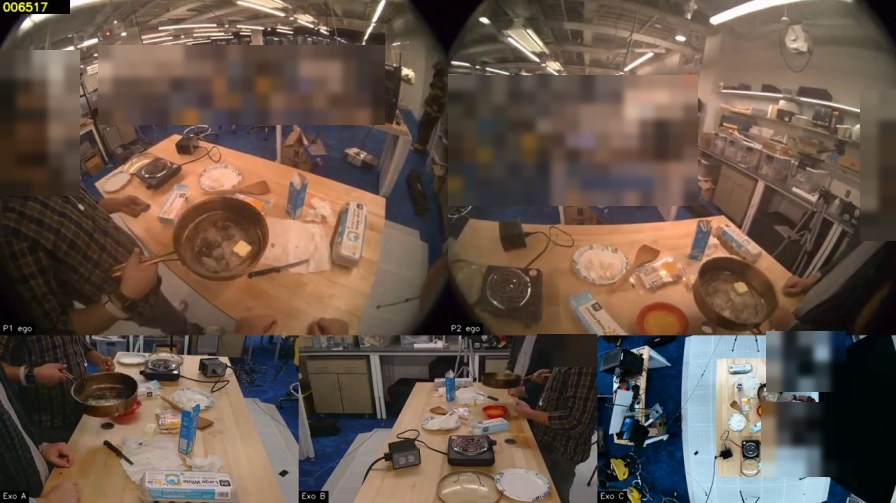}\hspace{2pt}\includegraphics[width=.98in,height=.50in,keepaspectratio]{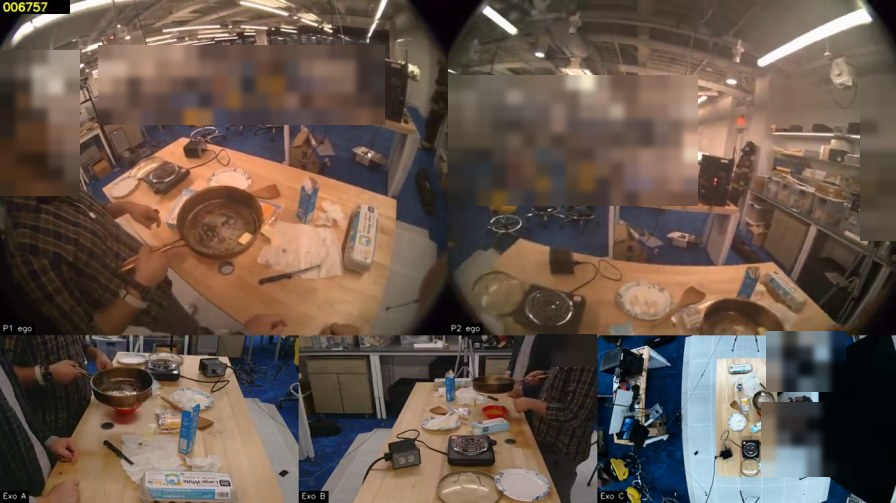}\end{minipage} & \begin{minipage}[t]{\linewidth}\vspace{0pt}\raggedright Guided\end{minipage} \\[2pt]
\midrule
\begin{minipage}[t]{\linewidth}\vspace{0pt}
\begin{lstlisting}[style=agentcall]
zoom(view='P2_head', time_s=8, x0=0.3, y0=0.2, x1=1, y1=1)
\end{lstlisting}\end{minipage} & \begin{minipage}[t]{\linewidth}\vspace{0pt}
\begin{lstlisting}[style=agentreturn]
The enlarged crop follows in the next message.
\end{lstlisting}\vspace{2pt}\par\noindent \includegraphics[width=.98in,height=.50in,keepaspectratio]{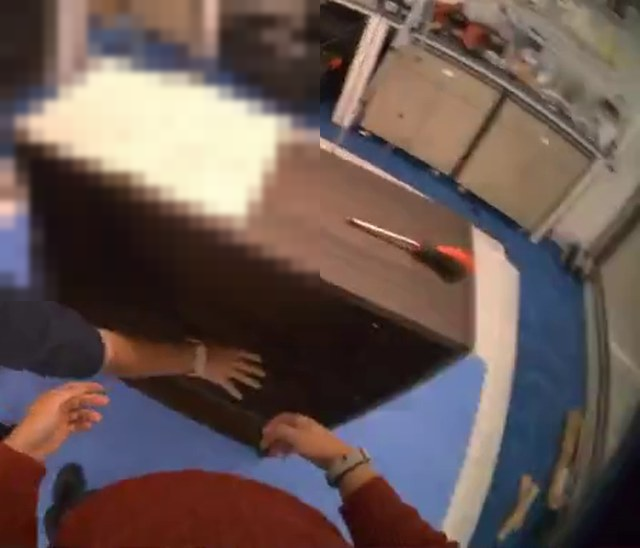}\end{minipage} & \begin{minipage}[t]{\linewidth}\vspace{0pt}\raggedright First\end{minipage} \\[2pt]
\midrule
\begin{minipage}[t]{\linewidth}\vspace{0pt}
\begin{lstlisting}[style=agentcall]
sensors(person='P1')
\end{lstlisting}\end{minipage} & \begin{minipage}[t]{\linewidth}\vspace{0pt}
\begin{lstlisting}[style=agentreturn]
second | wrist_muscle | wrist_motion | ...
0-1 | -0.1 | -0.6 | ...
1-2 | -0.1 | -0.6 | ...
\end{lstlisting}\end{minipage} & \begin{minipage}[t]{\linewidth}\vspace{0pt}\raggedright First\end{minipage} \\[2pt]
\midrule
\begin{minipage}[t]{\linewidth}\vspace{0pt}
\begin{lstlisting}[style=agentcall]
heard()
\end{lstlisting}\end{minipage} & \begin{minipage}[t]{\linewidth}\vspace{0pt}
\begin{lstlisting}[style=agentreturn]
[P2, -28.5 s: 4 words]
\end{lstlisting}\end{minipage} & \begin{minipage}[t]{\linewidth}\vspace{0pt}\raggedright Guided\end{minipage} \\[2pt]
\midrule
\begin{minipage}[t]{\linewidth}\vspace{0pt}
\begin{lstlisting}[style=agentcall]
python(code="""import numpy as np
for t in [6.0,7.0,7.5,8.0]:
    show(crop("P2_head",t,(0.35,0.55,0.6,0.85)))""")
\end{lstlisting}\end{minipage} & \begin{minipage}[t]{\linewidth}\vspace{0pt}
\begin{lstlisting}[style=agentreturn]
Python finished (no stdout).
\end{lstlisting}\vspace{2pt}\par\noindent \includegraphics[width=.98in,height=.50in,keepaspectratio]{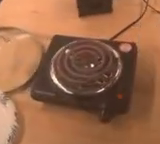}\hspace{2pt}\includegraphics[width=.98in,height=.50in,keepaspectratio]{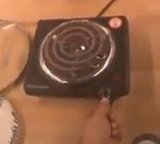}\end{minipage} & \begin{minipage}[t]{\linewidth}\vspace{0pt}\raggedright Code\end{minipage} \\[2pt]
\midrule
\begin{minipage}[t]{\linewidth}\vspace{0pt}
\begin{lstlisting}[style=agentcall]
hands(person='P2', time_s=8)
\end{lstlisting}\end{minipage} & \begin{minipage}[t]{\linewidth}\vspace{0pt}
\begin{lstlisting}[style=agentreturn]
P2 at clip time 8.0 s, in 0-1 coordinates of P2's he...
  left hand: tracked; palm (0.68, 0.96), index (0.73...
  right hand: tracked; wrist (0.98, 0.78), palm (0.9...
\end{lstlisting}\end{minipage} & \begin{minipage}[t]{\linewidth}\vspace{0pt}\raggedright Perception\\(required)\end{minipage} \\[2pt]
\midrule
\begin{minipage}[t]{\linewidth}\vspace{0pt}
\begin{lstlisting}[style=agentcall]
detect(view='room_C', time_s=8, objects=['playing cards', 'poker chips'])
\end{lstlisting}\end{minipage} & \begin{minipage}[t]{\linewidth}\vspace{0pt}
\begin{lstlisting}[style=agentreturn]
1 boxes in room_C at clip time 8.0 s (x0, y0, x1, y1...
1. playing cards  score 0.35  box [0.53, 0.457, 0.59...
\end{lstlisting}\vspace{2pt}\par\noindent \includegraphics[width=1.40in,height=.79in,keepaspectratio]{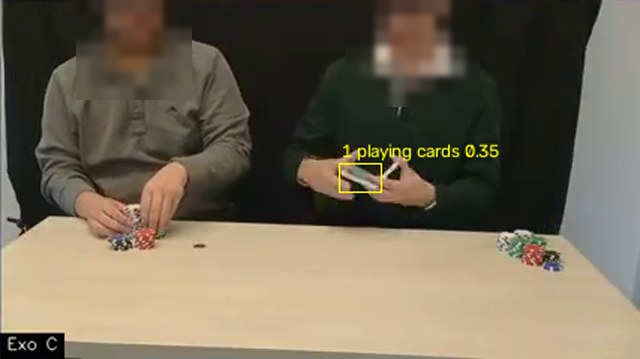}\end{minipage} & \begin{minipage}[t]{\linewidth}\vspace{0pt}\raggedright Perception\\(required)\end{minipage} \\[2pt]
\bottomrule
\end{tabular}\endgroup

%% file: sec/X_suppl_more.tex

\subsection{Dataset statistics}
\label{sec:suppl_stats}
\begin{figure*}[!htbp]
  \centering
  \includegraphics[width=\textwidth]{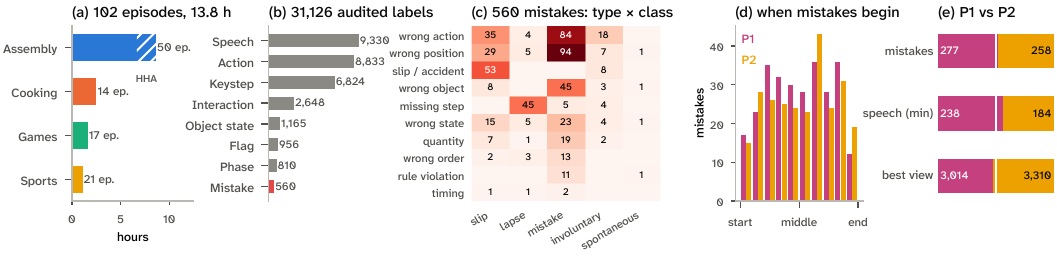}
  \caption{\textbf{The dataset at a glance.}
  (a) Episodes and hours per domain; (b) audited labels per type; (c) the $\nMistakes$ audited mistakes by type and error class; (d) where in the episode each person's mistakes begin; (e) P1 against P2 in mistakes ($\nMistakesPOne$ and $\nMistakesPTwo$; the other $\nMistakesTeam$ of the $\nMistakes$ are team mistakes), speaking time and the head camera chosen as best view; a label also lists every view in which the event is visible, and room cameras are listed far more often than they are chosen as best (\cref{fig:suppl-views}).
  Counts come from the audited labels.}
  \label{fig:stats-full}
\end{figure*}

\begin{figure*}[!htbp]
  \centering
  \includegraphics[width=\textwidth]{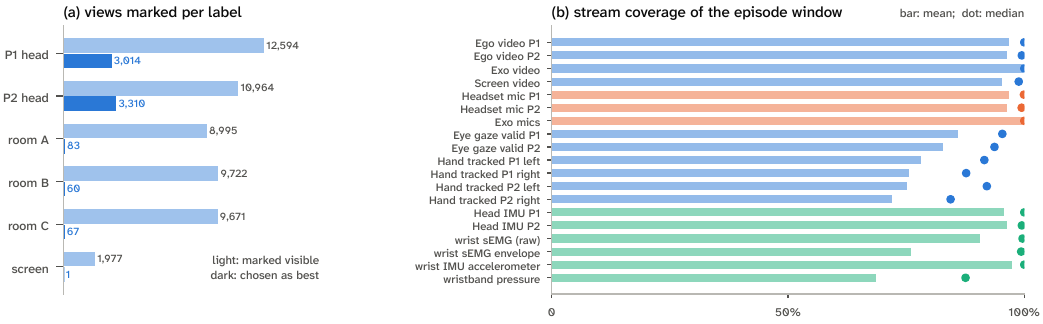}
  \caption{\textbf{Which views show each event, and how much of each stream is there.}
  \textbf{(a)} Auditors mark every view in which an event can be seen (light) and, when one clearly shows it best, that best view (dark).
  Room cameras are rarely the best view ($\nBestExo$ times) but are marked visible $\nVisibleExo$ times, so they carry evidence even when a head camera is chosen.
  $\pctVisibleAny\%$ of labels list at least one visible view, $\meanVisibleViews$ on average; $\pctBestAny\%$ name a best view.
  \textbf{(b)} Coverage of the episode window for every stream over the released episodes; for gaze and hands it is the share of time the eyes or hands are tracked.}
  \label{fig:suppl-views}
\end{figure*}

\begin{figure*}[!htbp]
  \centering
  \includegraphics[width=\textwidth]{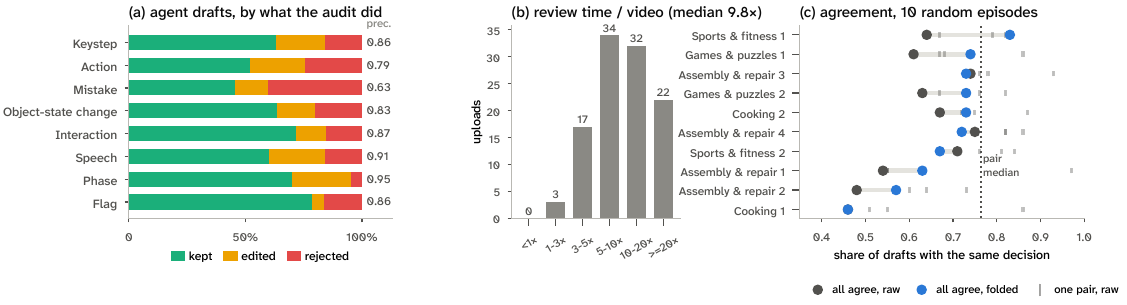}
  \caption{\textbf{The audit at a glance.}
  \textbf{(a)} What the auditors did with the agent drafts of each label type, as session means over auditors on the $\nAuditEpisodes$ audit-scored sessions, with the in-task precision of each type (\cref{sec:suppl_audit_outcomes}).
  \textbf{(b)} Active review time per upload relative to the video it covers.
  \textbf{(c)} Agreement on the $\nAgreementEpisodes$ randomly chosen episodes, each given to $\nAgreementAuditors$ independent auditors: the share of drafts on which all auditors made the same keep-or-reject decision, raw and with the two style choices folded (\cref{sec:suppl_agreement}).}
  \label{fig:suppl-audit}
\end{figure*}

\Cref{tab:suppl-populations,tab:suppl-domains,tab:suppl-sensor-configs,tab:suppl-labels,tab:suppl-mistake-fields,tab:suppl-calibration,tab:suppl-sync,tab:suppl-drafting,tab:suppl-effort,tab:suppl-agreement} and \cref{fig:suppl-views,fig:suppl-audit} give the statistics behind \cref{fig:stats-full}, generated from the dataset record.

\input{sec/auto/suppl_tables}

\begin{figure}[!htbp]
  \centering
  \includegraphics[width=0.62\linewidth]{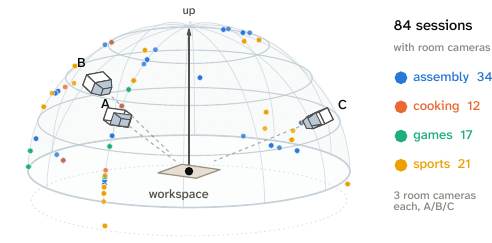}
  \caption{\textbf{Every session has its own camera layout.}
  One 3D view overlays $\rigsDirections$ calibrated camera directions from the $\rigsSessions$ released sessions with room cameras, around the estimated workspace.
  Directions are projected onto a common radius; the dome is the upper hemisphere, and cameras below the workspace remain below its rim.
  Camera A defines the front direction; the camera icons show one recorded triplet.
  Color denotes task domain.}
  \label{fig:rigs}
\end{figure}

\begin{table}[!htbp]
  \centering
  \caption{\textbf{\tg{} next to prior egocentric resources.} An interaction check marks a documented link (\cref{fig:interaction_structure}); Int.\ requires hierarchical goal/step or explicit intent annotations, not gaze, head motion, or PPG, and its basis is listed per row ((\checkmark): partial). A sensor check marks a recorded stream: head camera (\symEgo), room cameras (\symExo), audio (\symAudio), gaze (\symGaze), IMU (\symIMU), wrist sEMG (\symEMG), PPG (\symPPG).
  Blank: not a documented stream of the dataset. Ego4D's audio, gaze, and IMU cover subsets of its hours.
  A dash in the audio column: not stated in the paper (Assembly101, EgoEMG). Nymeria's partial room-camera tick is an observer-worn camera, not fixed room cameras; its partial audio tick is audio released later with NymeriaPlus~\cite{detone2026nymeriaplus}.
  Our row: the $\nEpisodes$ released episodes ($\hoursTotal$\,h of session time; $\videoHoursViews$\,h of video counting each view).}
  \label{tab:datasets}
  \footnotesize
  \setlength{\tabcolsep}{2.2pt}
  \begin{adjustbox}{max width=\linewidth}
  \begin{tabular}{@{}lcccccccccccccc rl@{}}
    \toprule
    & \multicolumn{7}{c}{Interaction chain} & \multicolumn{7}{c}{Sensors} & & \\
    \cmidrule(lr){2-8}\cmidrule(lr){9-15}
    & Int. & Mot. & Phys. & State & Outc. & Feed. & Corr. & \symT{\symEgo} & \symT{\symExo} & \symT{\symAudio} & \symT{\symGaze} & \symT{\symIMU} & \symT{\symEMG} & \symT{\symPPG} & Hours & Int.\ basis \\
    \midrule
    Ego4D~\cite{grauman2022ego4d,song2023ego4dgoalstep} & \checkmark & & \checkmark & \checkmark & & & & \checkmark &  & (\checkmark) & (\checkmark) & (\checkmark) &  &  & 3{,}670 & goal, step, substep (Goal-Step release) \\
    Ego-Exo4D~\cite{grauman2024egoexo4d}      & \checkmark & & \checkmark & & \checkmark & & & \checkmark & \checkmark & \checkmark & \checkmark & \checkmark &  &  & 1{,}286 & keystep taxonomy with parent paths \\
    HoloAssist~\cite{wang2023holoassist}      & \checkmark & & \checkmark & & \checkmark & \checkmark & \checkmark & \checkmark &  & \checkmark & \checkmark & \checkmark &  &  & 166 & task steps over fine-grained actions \\
    Assembly101~\cite{sener2022assembly101}   & \checkmark & & \checkmark & & \checkmark & & \checkmark & \checkmark & \checkmark & -- &  &  &  &  & 513 & coarse steps over fine-grained actions \\
    CaptainCook4D~\cite{peddi2024captaincook4d} & \checkmark & & \checkmark & & \checkmark & & & \checkmark &  & \checkmark &  & \checkmark &  &  & 94.5 & recipe steps over fine-grained actions \\
    Nymeria~\cite{ma2024nymeria,detone2026nymeriaplus}              & (\checkmark) & & \checkmark & & & & & \checkmark & (\checkmark) & (\checkmark) & \checkmark & \checkmark &  &  & 300 & free-form narration of motion intent \\
    EgoLife~\cite{yang2025egolife}            & & & \checkmark & & & & & \checkmark & \checkmark & \checkmark & \checkmark & \checkmark &  &  & 300 & -- \\
    EgoEMG~\cite{xi2026egoemg}                & & \checkmark & \checkmark & & & & & \checkmark & \checkmark & -- &  & \checkmark & \checkmark &  & $>$10 & -- \\
    emg2pose~\cite{salter2024emg2pose}        & & \checkmark & & & & & &  &  &  &  &  & \checkmark &  & 370 & -- \\
    \midrule
    \textbf{\tg{}} & \checkmark & \checkmark & \checkmark & \checkmark & \checkmark & \checkmark & \checkmark & \checkmark & \checkmark & \checkmark & \checkmark & \checkmark & \checkmark & \checkmark & $\hoursTotal$ & step tree, error class \\
    \bottomrule
  \end{tabular}\end{adjustbox}
\end{table}

\subsection{Label density}
\label{sec:suppl_density}

\begin{figure*}[!htbp]
  \centering
  \includegraphics[width=\textwidth]{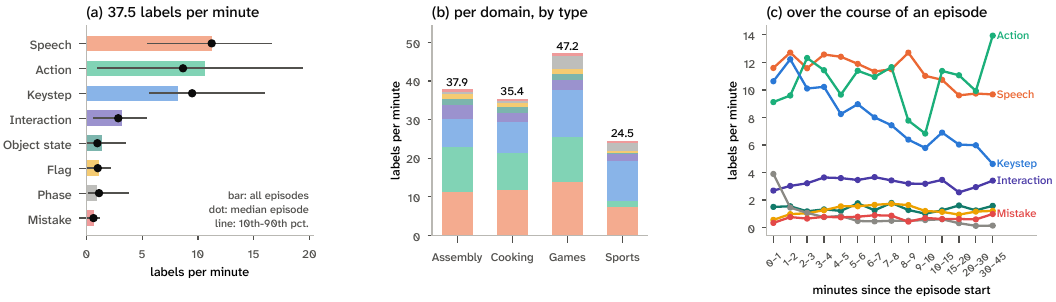}
  \caption{\textbf{How dense the labels are.}
  \textbf{(a)} Final labels per recorded minute for each type over all released episodes (bar), with the median episode (dot) and the 10th to 90th percentile over episodes (line).
  \textbf{(b)} Labels per minute in each domain, stacked by type in the colors of (a).
  \textbf{(c)} Labels per minute of video still running, by minute since the episode start, in the colors of (a); only time bins with at least five episodes still running are shown.
  Overlapping labels count separately.}
  \label{fig:suppl-density}
\end{figure*}

Across the released episodes there are $\labelRate$ final labels per recorded minute.
The median episode has $\labelRateEpMedian$ per minute, and the middle 80\% of episodes lie between $\labelRateEpPten$ and $\labelRateEpPninety$.
Speech, actions and keysteps carry most of the density (\cref{fig:suppl-density}a).
Games and puzzles are the densest domain ($\labelRateGames$ per minute) and sports and fitness the sparsest ($\labelRateSports$), because a repetition is one step with few object manipulations (\cref{fig:suppl-density}b, \cref{tab:suppl-density}).
Density stays level over the course of an episode for speech and interactions; keysteps are densest in the first minutes, when the work is broken into its first steps (\cref{fig:suppl-density}c).

\input{sec/auto/suppl_density}

\subsection{Failures, per type and per domain}
\label{sec:suppl_failures}
\Cref{tab:supp-leads,tab:supp-domain,tab:supp-kind,tab:supp-type,tab:supp-class,tab:supp-negatives,tab:supp-drafter,tab:supp-review} break the chosen-answer balanced accuracy of \cref{tab:mk-main} down by anticipation lead, activity domain, action versus spoken mistake, observable mistake type, inferred error class, kind of negative, label-drafting model family and review decision; \cref{tab:supp-human,tab:suppl-human-individual} describe the human study.
\Cref{tab:suppl-fullset} repeats the main tasks on the full rather than the history-matched question sets, \cref{tab:suppl-late} gives detection at later query times, and \cref{tab:suppl-view-audio,tab:suppl-view-paired,tab:suppl-view-visible,tab:suppl-view-visible-b,tab:suppl-view-visible-c,tab:suppl-view-visible-d} report the view and audio ablation, including whether the mistake is visible.
\input{sec/auto/supp_all}

\input{sec/auto/review_origin_table}

\input{sec/auto/table_suppl_fullset}
\input{sec/auto/supp_late}
Qwen3-VL-8B answers no to every later-timing question (\cref{tab:suppl-late}): both caught and false-alarm rates are zero, so its balanced accuracy is chance by construction.
\input{sec/auto/view_audio_full}

\subsection{Extended studies}
\label{sec:suppl_extended}
\input{sec/auto/freeze_pc_values}
\Cref{tab:extended} reports accuracy on current-keystep, next-keystep, acting-hand and speaker questions, with task-specific chance and no-model baselines.
Qwen3-VL-8B with video reaches $\freezePcCurrent{}\%$ on current keysteps and $\freezePcNext{}\%$ on next keysteps ($\freezePcStepChance{}\%$ chance).
VideoJev-4B's head-camera input reaches $\freezePcHand{}\%$ on the acting hand ($\freezePcHandChance{}\%$ chance).
Every displayed speaker interval includes $\freezePcSpeakerChance{}\%$; these results do not resolve speaker identification on this set.

\input{sec/auto/supp_pc_table}

\subsection{\texorpdfstring{\omnisense}{Omni-Beyond} details}
\label{sec:suppl_omnisense}
\omnisense{} comprises our baselines adapting Qwen3-Omni to \tg{}: a small fusion head on frozen features with per-person voice activity or wearable sensors (\cref{tab:mk-main}), and sensor-token fine-tuning (below); it is not a new foundation model.
The fusion head is evaluated on held-out sessions across $\ombRepeatRuns{}$ runs; the sensor-token variant is evaluated separately below.
Main-table rows use shuffled annotation-layer inputs, carrying no label information.
Per-person voice activity raises chosen-answer balanced accuracy for identifying who responded first from $\ombControlSourceBA{}\%$ to $\ombVoiceSourceBA{}\%$.
All sensors add $\ombAllSensorsSourceBAGain{}$ points [$\ombAllSensorsSourceBAGainLo{},\ombAllSensorsSourceBAGainHi{}$] over the same control.
Voice activity lowers the anticipation and detection point estimates to $\ombVoiceAntBA{}\%$ and $\ombVoiceDetectBA{}\%$, from $\ombControlAntBA{}\%$ and $\ombControlDetectBA{}\%$.
\Cref{tab:suppl-omb-oracle} supplies restricted features of audited labels, not predicted labels or post-query observations.
Only labels starting by the question time contribute; the mistake layer, mistake-linked annotations and keystep completion flags are excluded, and early tasks also omit correction utterances and interactions.
Thus the oracle is a privileged input condition, not an unrestricted hindsight ceiling: it supplies no later-starting labels or later video, although the underlying annotations were reviewed retrospectively.
Mean gains over shuffled layers are $\ombOracleDetectAUCGain{}$, $\ombOracleRecoveredAUCGain{}$ and $\ombOracleSourceAUCGain{}$ AUROC points for detection, correction completion and response identification.
These gains meet the table's criterion across all runs; the combined-layer anticipation result does not meet it after step elapsed time is removed.

\input{sec/auto/supp_omb_oracle}

Predicted layers (\cref{tab:suppl-omb-predicted}) are a function of the same frozen video feature, through a projection fitted to label targets on training sessions: this supervised bottleneck adds no new test-time input, reaches $\ombPredDetectAUC{}$ AUROC for detection ($+\ombPredDetectAUCGain{}$ over the shuffled floor), and retains about half the oracle correction-completion gain and a fifth of its response-identification gain.

\input{sec/auto/supp_omb_predicted}

Whole-model fine-tuning is evaluated on $\ombTwoQuestions{}$ held-out questions from $\ombTwoDates{}$ collection dates across $\ombTwoSplits{}$ session splits, with \ombTwoRunsWord{} training run per arm per split (\cref{tab:suppl-omb-finetuned}).
All summary effects below average the two split metrics equally; their paired $95\%$ intervals resample date-and-domain groups of questions within each split, not training runs.
Compared with untrained Qwen3-Omni, fine-tuning with sensors gains $\ombTwoAntAUC{}$ [$\ombTwoAntAUCLo{},\ombTwoAntAUCHi{}$] anticipation and $\ombTwoCorrectedAUC{}$ [$\ombTwoCorrectedAUCLo{},\ombTwoCorrectedAUCHi{}$] correction-completion AUROC points.
Later-detection chosen-answer BA rises by $\ombTwoLateBA{}$ [$\ombTwoLateBALo{},\ombTwoLateBAHi{}$] points, while its AUROC difference is unresolved: $\ombTwoLateAUC{}$ [$\ombTwoLateAUCLo{},\ombTwoLateAUCHi{}$].
No-sensor fine-tuning also gains $\ombTwoControlCorrectedAUC{}$ [$\ombTwoControlCorrectedAUCLo{},\ombTwoControlCorrectedAUCHi{}$] correction-completion AUROC points over the untrained model; no sensor-versus-control interval excludes zero for either metric on any task.
Removing sensors at test costs $\ombTwoSourceOffAUC{}$ [$\ombTwoSourceOffAUCLo{},\ombTwoSourceOffAUCHi{}$] first-response-identification AUROC points.
The corresponding correction-completion and later-detection AUROC differences remain unresolved: $\ombTwoCorrectedOffAUC{}$ [$\ombTwoCorrectedOffAUCLo{},\ombTwoCorrectedOffAUCHi{}$] and $\ombTwoLateOffAUC{}$ [$\ombTwoLateOffAUCLo{},\ombTwoLateOffAUCHi{}$] points. These intervals do not measure training-run variability.
\input{sec/auto/omb_ft_layers_sentence}
\Cref{fig:suppl-omb-gains} separates the change from fine-tuning from the change when sensor inputs are removed at test time.

\input{sec/auto/omb_two_layers_table}   

\begin{figure*}[!htbp]
  \centering
  \includegraphics[width=\textwidth]{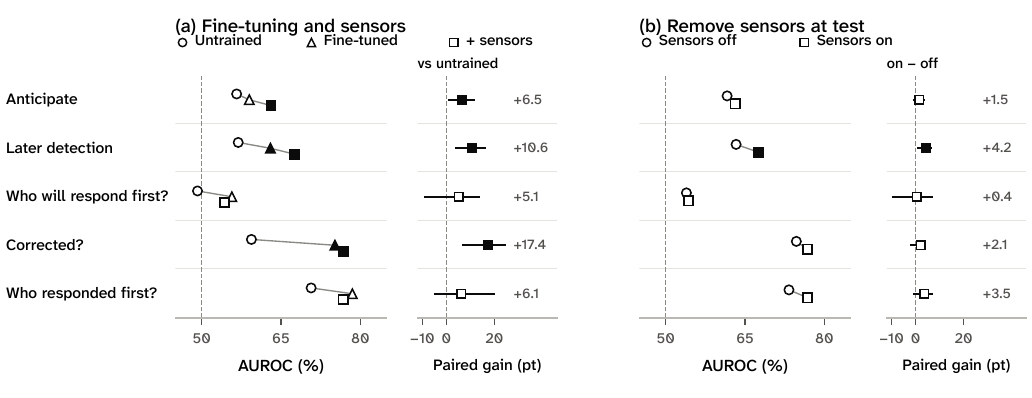}
  \input{sec/auto/omb_gain_caption}
\end{figure*}

\input{sec/auto/supp_omb_finetuned}

\begin{figure*}[!htbp]
  \centering
  \includegraphics[width=\textwidth]{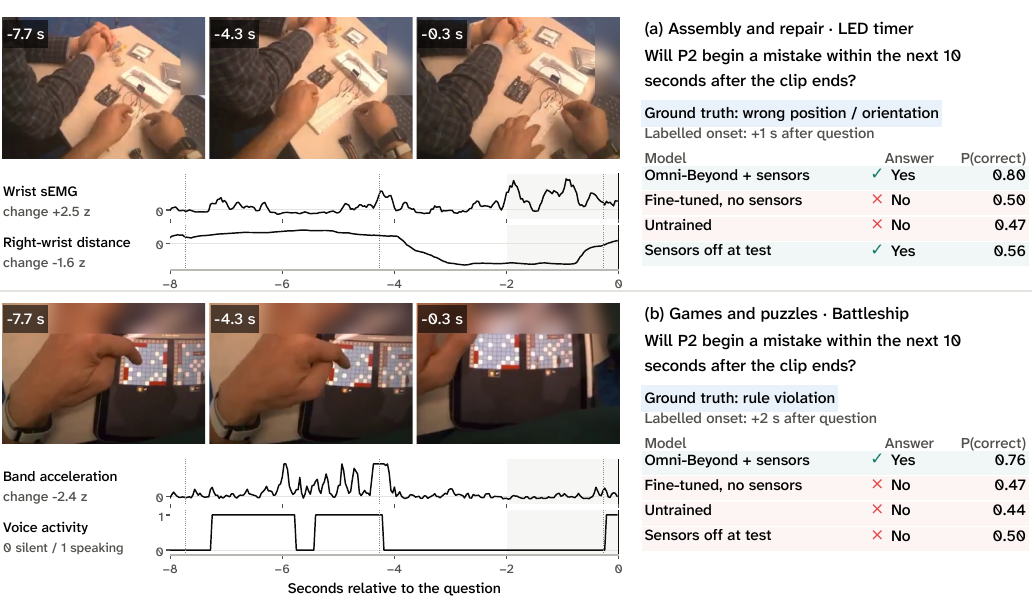}
  \caption{\textbf{Picked examples of sensor-equipped fine-tuning on split A.} Frames are cropped from the model's eight-second clips; the question is at $0$ and the audited mistakes begin $1$ and $2$ seconds later. Traces show the asked person's causal model inputs in robust z units, except binary speaking activity ($0/1$); ``change'' compares the last two seconds (shaded) with the first four. Of $952$ split-A held-out anticipation/later-detection questions, $11$ are positive cases where Omni-Beyond is correct with $P(\mathrm{correct})\geq0.7$, both the untrained and fine-tuned no-sensor controls are wrong, and at least one sensor channel changes by $1.5$ robust units. In $10$ of these $11$, removing sensors at test time also leaves the same model correct with a smaller margin: this holds for the LED example, while the Battleship answer flips. These examples and the selection funnel concern split A only, with one training run per fine-tuned checkpoint; the two-split fold averages are in \cref{tab:suppl-omb-finetuned}. Ground-truth lines and screen-text obscuring are for the reader; no speech words are shown.}
\label{fig:suppl-omb-examples}
\end{figure*}

\Cref{fig:suppl-omb-examples} shows two selected questions, their sensor traces, and the four arms' answers, including a case where removing sensors changes the answer.

\subsection{Human study}
\label{sec:suppl_human}
Human-study participants, who neither recorded nor audited episodes, could replay and scrub continuous mosaic video with mixed headset audio and the same step context, without gaze, sEMG or IMU traces; video-input models instead received sampled frames from the same causal window.
The display combines concurrent camera views and mixes both wearers' microphones into one track, so this condition requires following several views and both sound sources.
Auditors can inspect all available views, signals and full episode timelines retrospectively; study participants see only the causal query window.
The human row is a performance baseline for that display, not an upper bound implied by the annotation labels.
The study has $\benchHumanPeople{}$ participants.
\Cref{tab:supp-human} reports usable answers, agreement on shared questions, and the separate onset-marking analysis.

%% file: sec/auto/suppl_tables.tex

\begin{table}[!htbp]
  \centering
  \caption{\textbf{Recording populations.} An episode is a contiguous segment devoted to one task (\cref{sec:suppl_inventory}); splitting a session into episodes is analytical and creates no new files. Each statement in the paper names the population it uses.}
  \label{tab:suppl-populations}
  \footnotesize
  \setlength{\tabcolsep}{4pt}
  \begin{tabular}{@{}lrrrr@{}}
    \toprule
    Set & Sessions & Episodes & Duration & Hours \\
    \midrule
    All recording folders & 91 & 107 & 14:23:03 & 14.38 \\
    Task recordings & 88 & 104 & 14:14:03 & 14.23 \\
    Released for labeling & 86 & 102 & 13:50:21 & 13.84 \\
    Published final labels & 86 & 102 & 13:50:21 & 13.84 \\
    \bottomrule
  \end{tabular}
\end{table}

\begin{table}[!htbp]
  \centering
  \caption{\textbf{Published episodes per domain.} Human--Human--Agent episodes belong to assembly and repair. Mistakes per hour of the domain's recordings.}
  \label{tab:suppl-domains}
  \footnotesize
  \setlength{\tabcolsep}{4pt}
  \begin{adjustbox}{max width=\linewidth}
  \begin{tabular}{@{}lrrrrrr@{}}
    \toprule
    Domain & Sessions & Episodes & Hours & Labels & Mistakes & Mistakes per hour \\
    \midrule
    Assembly \& repair & 34 & 50 & 8.63 & 19{,}632 & 377 & 43.7 \\
    Cooking & 14 & 14 & 2.50 & 5{,}321 & 91 & 36.4 \\
    Games \& puzzles & 17 & 17 & 1.61 & 4{,}561 & 56 & 34.8 \\
    Sports \& fitness & 21 & 21 & 1.10 & 1{,}612 & 36 & 32.8 \\
    \midrule
    Total & 86 & 102 & 13.84 & 31{,}126 & 560 & 40.5 \\
    \bottomrule
  \end{tabular}\end{adjustbox}
\end{table}

\begin{table}[!htbp]
  \centering
  \caption{\textbf{Final labels per type.} Actor is the episode-local role (P1, P2, or both as a team), not a person identity. Per minute over all released recordings; median duration in seconds. Best is the share of labels with one view chosen as the best; Visible is the share that lists every view, head or room camera, in which the event can be seen.}
  \label{tab:suppl-labels}
  \footnotesize
  \setlength{\tabcolsep}{4pt}
  \begin{adjustbox}{max width=\linewidth}
  \begin{tabular}{@{}lrrrrrrrr@{}}
    \toprule
    Type & P1 & P2 & Team & Total & per min & Median s & Best \% & Visible \% \\
    \midrule
    Keystep & 3{,}562 & 3{,}229 & 33 & 6{,}824 & 8.2 & 12.0 & 13 & 31 \\
    Action & 4{,}454 & 4{,}368 & 11 & 8{,}833 & 10.6 & 2.0 & 49 & 79 \\
    Phase & 443 & 364 & 3 & 810 & 1.0 & 16.6 & 7 & 13 \\
    Mistake & 277 & 258 & 25 & 560 & 0.7 & 5.4 & 41 & 78 \\
    Object-state change & 653 & 510 & 2 & 1{,}165 & 1.4 & 3.0 & 56 & 81 \\
    Interaction & 1{,}558 & 1{,}073 & 17 & 2{,}648 & 3.2 & 4.2 & 6 & 29 \\
    Speech & 4{,}607 & 3{,}895 & 828 & 9{,}330 & 11.2 & 2.2 & 2 & 28 \\
    Flag & 484 & 452 & 20 & 956 & 1.2 & 0.0 & 6 & 30 \\
    \bottomrule
  \end{tabular}\end{adjustbox}
\end{table}

\begin{table}[!htbp]
  \centering
  \caption{\textbf{The 560 final mistake labels, by field.} Correction source ``partner'' merges the stored values \texttt{other} and \texttt{observer}.}
  \label{tab:suppl-mistake-fields}
  \footnotesize
  \setlength{\tabcolsep}{4pt}
  \begin{tabular}{@{}ll@{}}
    \toprule
    Field & Counts \\
    \midrule
    Origin & organic 552, induced 8 \\
    Correction source & self 270, partner 257, not set 33 \\
    Recovered & yes 522, no 33, not set 5 \\
    Actor & P1 277, P2 258, team 25 \\
    \bottomrule
  \end{tabular}
\end{table}

\begin{table}[!htbp]
  \centering
  \caption{\textbf{Calibration boards.} The 84 released sessions with room cameras use 19 calibration runs; a run is reused while the cameras stay in place. Printed squares: the printed grid, columns by rows; Square: side length of one printed square.}
  \label{tab:suppl-calibration}
  \footnotesize
  \setlength{\tabcolsep}{4pt}
  \begin{adjustbox}{max width=\linewidth}
  \begin{tabular}{@{}llll@{}}
    \toprule
    Board & Printed squares & Square & Sessions \\
    \midrule
    ChArUco & 9 × 7 (orientation may be transposed) & 36 mm & 30 \\
    Small checkerboard & 7 × 6 & 50 mm & 24 \\
    Large checkerboard & 11 × 8 & 80 mm & 30 \\
    \bottomrule
  \end{tabular}\end{adjustbox}
\end{table}

\begin{table}[!htbp]
  \centering
  \caption{\textbf{Synchronization, measured over the recordings with room cameras.} Claps within one frame (33 ms) of the room microphones: P1 120/168 (71.43\%), P2 112/156 (71.79\%). The radio residual measures how consistently one pair of glasses maps onto the other's clock, not camera synchronization.}
  \label{tab:suppl-sync}
  \footnotesize
  \setlength{\tabcolsep}{4pt}
  \begin{adjustbox}{max width=\linewidth}
  \begin{tabular}{@{}lrrr@{}}
    \toprule
    Measurement & n & Median & p90 \\
    \midrule
    Glasses-to-glasses radio mapping, residual SD (ms) & 80 & 0.009 & 0.026 \\
    Room microphones, spread per clap (ms) & 168 & 3.01 & 44.275 \\
    P1 head stream vs room, per clap (ms) & 168 & 7.075 & 108.746 \\
    P2 head stream vs room, per clap (ms) & 156 & 6.465 & 102.62 \\
    \bottomrule
  \end{tabular}\end{adjustbox}
\end{table}

\begin{table}[!htbp]
  \centering
  \caption{\textbf{Agent drafts.} A transcript pass and three video passes (actions, scene, mistakes) with Gemini 3.5 Flash and Gemini 3.1 Pro at temperature $0$; \cref{sec:suppl_drafting} gives the prompts.}
  \label{tab:suppl-drafting}
  \footnotesize
  \setlength{\tabcolsep}{4pt}
  \begin{tabular}{@{}lr@{}}
    \toprule
    Quantity & Value \\
    \midrule
    Sessions drafted & 86 \\
    Drafts & 35.7k \\
    Drafts per minute of video & 43 \\
    Model calls & 1,320 \\
    API cost of the drafts & \$153 \\
    Wall time of the drafting runs & 14.7 h \\
    \bottomrule
  \end{tabular}
\end{table}

\begin{table}[!htbp]
  \centering
  \caption{\textbf{Audit effort.} Active review time per upload is the sum of gaps between consecutive decisions, each capped at $5$ minutes; time per label type was not measured.}
  \label{tab:suppl-effort}
  \footnotesize
  \setlength{\tabcolsep}{4pt}
  \begin{adjustbox}{max width=\linewidth}
  \begin{tabular}{@{}lrrrr@{}}
    \toprule
    Domain & Uploads & Video min & $\times$ real time & Person-hours \\
    \midrule
    Assembly \& repair & 42 & 663.7 & 9.84 & 108.9 \\
    Cooking & 17 & 206.1 & 8.59 & 29.5 \\
    Games \& puzzles & 20 & 128.3 & 11.54 & 24.7 \\
    Sports \& fitness & 29 & 97.3 & 14.38 & 23.3 \\
    \midrule
    all & 108 & 1095.3 & 10.21 & 186.3 \\
    \bottomrule
  \end{tabular}\end{adjustbox}
\end{table}

\begin{table}[!htbp]
  \centering
  \caption{\textbf{Agreement between independent auditors} on keep or reject decisions for the same drafts (\cref{sec:suppl_agreement}). The ten episodes were chosen at random, so the sample is not biased toward easy or hard episodes; each was assigned to three auditors who worked independently. The columns give the share of drafts on which all three auditors made the same decision, in the task (raw and folded) and over all drafts; the median in-task agreement of 0.764 raw and 0.796 folded is the median over the 30 auditor pairs, not over these columns. Folded changes the units that are compared instead of relaxing the comparison: a keystep is compared together with its parent step, and a left and a right hand action as one two-handed action; because the units differ, folded agreement is not always higher than raw.}
  \label{tab:suppl-agreement}
  \footnotesize
  \setlength{\tabcolsep}{4pt}
  \begin{adjustbox}{max width=\linewidth}
  \begin{tabular}{@{}lrrrrr@{}}
    \toprule
    Episode & Auditors & In-task drafts & \shortstack{All three agree,\\raw} & \shortstack{All three agree,\\folded} & \shortstack{All three agree,\\all drafts} \\
    \midrule
    Sports \& fitness 1 & 3 & 147 & 0.64 & 0.83 & 0.53 \\
    Assembly \& repair 1 & 3 & 700 & 0.54 & 0.63 & 0.53 \\
    Assembly \& repair 2 & 3 & 809 & 0.48 & 0.57 & 0.47 \\
    Sports \& fitness 2 & 3 & 106 & 0.71 & 0.67 & 0.49 \\
    Cooking 1 & 3 & 762 & 0.46 & 0.46 & 0.42 \\
    Cooking 2 & 3 & 159 & 0.67 & 0.73 & 0.62 \\
    Games \& puzzles 1 & 3 & 277 & 0.61 & 0.74 & 0.49 \\
    Games \& puzzles 2 & 3 & 249 & 0.63 & 0.73 & 0.55 \\
    Assembly \& repair 3 & 3 & 623 & 0.74 & 0.73 & 0.73 \\
    Assembly \& repair 4 & 3 & 809 & 0.75 & 0.72 & 0.72 \\
    \bottomrule
  \end{tabular}\end{adjustbox}
\end{table}

\begin{table}[!htbp]
  \centering
  \caption{\textbf{Sensor configurations over the 102 released episodes,} and video hours across views. Session time is 13.84\,h; counting each view separately gives 26.9\,h of head-camera video, 39.2\,h of room-camera video and 1.2\,h of screen recording, 67.2\,h in all. These are view-hours with the stream present, not weighted by coverage.}
  \label{tab:suppl-sensor-configs}
  \footnotesize
  \setlength{\tabcolsep}{4pt}
  \begin{tabular}{@{}rrlcr@{}}
    \toprule
    Head cameras & Room cameras & Wristbands & Screen & Episodes \\
    \midrule
    2 & 3 & 2 bands & no & 76 \\
    2 & 3 & 1 band & no & 13 \\
    1 & 3 & 2 bands & no & 8 \\
    2 & 3 & 1 band & yes & 3 \\
    2 & 0 & 2 bands & no & 2 \\
    \bottomrule
  \end{tabular}
\end{table}

%% file: sec/auto/suppl_density.tex
\begin{table}[!htbp]
  \centering
  \caption{\textbf{Label density per domain and type,} in final labels per recorded minute (pooled within the domain). Overlapping labels count separately.}
  \label{tab:suppl-density}
  \footnotesize
  \setlength{\tabcolsep}{4pt}
  \begin{adjustbox}{max width=\linewidth}
  \begin{tabular}{@{}lrrrrrrrrr@{}}
    \toprule
    Domain & Keystep & Action & Phase & Mistake & Object-state change & Interaction & Speech & Flag & All \\
    \midrule
    Assembly \& repair & 7.2 & 11.9 & 0.5 & 0.7 & 1.5 & 3.7 & 11.1 & 1.3 & \textbf{37.9} \\
    Cooking & 8.1 & 9.6 & 0.5 & 0.6 & 1.4 & 2.4 & 11.6 & 1.0 & \textbf{35.4} \\
    Games \& puzzles & 12.2 & 11.8 & 3.5 & 0.6 & 1.7 & 2.5 & 13.7 & 1.1 & \textbf{47.2} \\
    Sports \& fitness & 10.5 & 1.5 & 2.1 & 0.5 & 0.0 & 2.0 & 7.4 & 0.4 & \textbf{24.5} \\
    \midrule
    All domains & 8.2 & 10.6 & 1.0 & 0.7 & 1.4 & 3.2 & 11.2 & 1.2 & \textbf{37.5} \\
    \bottomrule
  \end{tabular}\end{adjustbox}
\end{table}

%% file: sec/auto/supp_all.tex
\input{sec/auto/supp_S2}
\input{sec/auto/supp_S3}
\input{sec/auto/supp_S4}
\input{sec/auto/supp_S5a}
\input{sec/auto/supp_S5b}
\input{sec/auto/supp_S6}
\input{sec/auto/supp_S7a}
\input{sec/auto/supp_S7b}
\input{sec/auto/supp_S9}
\input{sec/auto/human_per_person}

%% file: sec/auto/supp_S2.tex
\begin{table*}[!htbp]
  \centering
  \caption{\textbf{Anticipation across leads on the history-matched subsets.} The difference uses shared group-bootstrap draws; lead-specific eligible cohorts differ. Bold\,/\,underline: best\,/\,second-best among model rows whose own $95\%$ interval is above chance ($50$); a column with one such row has bold only. A dash marks a cell that does not apply or has fewer than $30$ questions; small numbers give $n$. In the difference column, bold: the paired interval excludes 0. A difference of $0.0$ [$0.0$, $0.0$] marks a model that gives the same answer to every question at both leads. Row markers as in \cref{tab:mk-main}.}
  \label{tab:supp-leads}
  \footnotesize
  \setlength{\tabcolsep}{3pt}
  \begin{tabular}{@{}lrrrrrr@{}}
    \toprule
    & \multicolumn{5}{c}{Anticipate, history-matched} & \\
    \cmidrule(lr){2-6}
    Model & pooled & $8$\,s & $4$\,s & $2$\,s & $1$\,s & $8$\,s $-$ $1$\,s [$95\%$ interval] \\
    \midrule
    No video: text and session metadata & -- & -- & -- & -- & -- & -- \\
    No video: Qwen3-VL-235B, text only & 50.0\,{\scriptsize(1672)} & 50.0\,{\scriptsize(346)} & 50.0\,{\scriptsize(408)} & 50.0\,{\scriptsize(450)} & 50.0\,{\scriptsize(468)} & 0.0\,{\scriptsize[0.0, 0.0]} \\
    Human & 73.4\,{\scriptsize(78)} & 64.2\,{\scriptsize(34)} & --\,{\scriptsize(8)} & --\,{\scriptsize(25)} & --\,{\scriptsize(11)} & -- \\
    Qwen3-VL-8B~\cite{bai2025qwen3vl} & 50.0\,{\scriptsize(1672)} & 50.0\,{\scriptsize(346)} & 50.0\,{\scriptsize(408)} & 50.0\,{\scriptsize(450)} & 50.0\,{\scriptsize(468)} & 0.0\,{\scriptsize[0.0, 0.0]} \\
    Qwen3-VL-235B-A22B~\cite{bai2025qwen3vl} & 50.0\,{\scriptsize(1672)} & 50.0\,{\scriptsize(346)} & 50.0\,{\scriptsize(408)} & 50.0\,{\scriptsize(450)} & 50.0\,{\scriptsize(468)} & 0.0\,{\scriptsize[0.0, 0.0]} \\
    Qwen3-Omni-30B-A3B~\cite{xu2025qwen3omni} & \textbf{52.2}\,{\scriptsize(1672)} & \underline{52.9}\,{\scriptsize(346)} & 51.7\,{\scriptsize(408)} & \underline{52.8}\,{\scriptsize(450)} & \textbf{51.8}\,{\scriptsize(468)} & 1.1\,{\scriptsize[$-$1.2, 4.4]} \\
    InternVL3.5-8B~\cite{wang2025internvl} & 45.9\,{\scriptsize(1672)} & 46.1\,{\scriptsize(346)} & 45.0\,{\scriptsize(408)} & 45.4\,{\scriptsize(450)} & 46.9\,{\scriptsize(468)} & $-$0.8\,{\scriptsize[$-$1.7, 0.6]} \\
    LLaVA-OneVision-7B~\cite{li2025onevision} & 50.0\,{\scriptsize(1672)} & 50.0\,{\scriptsize(346)} & 50.0\,{\scriptsize(408)} & 50.0\,{\scriptsize(450)} & 50.0\,{\scriptsize(468)} & 0.0\,{\scriptsize[0.0, 0.0]} \\
    OneLLM-7B~\cite{han2024onellm} & 50.0\,{\scriptsize(1672)} & 50.0\,{\scriptsize(346)} & 50.0\,{\scriptsize(408)} & 50.0\,{\scriptsize(450)} & 50.0\,{\scriptsize(468)} & 0.0\,{\scriptsize[0.0, 0.0]} \\
    OneLLM-7B, all views & 50.0\,{\scriptsize(1672)} & 50.0\,{\scriptsize(346)} & 50.0\,{\scriptsize(408)} & 50.0\,{\scriptsize(450)} & 50.0\,{\scriptsize(468)} & 0.0\,{\scriptsize[0.0, 0.0]} \\
    OneLLM-7B, audio only & 50.0\,{\scriptsize(1672)} & 50.0\,{\scriptsize(346)} & 50.0\,{\scriptsize(408)} & 50.0\,{\scriptsize(450)} & 50.0\,{\scriptsize(468)} & 0.0\,{\scriptsize[0.0, 0.0]} \\
    OneLLM-7B, head IMU only & 49.7\,{\scriptsize(1661)} & 53.3\,{\scriptsize(345)} & \textbf{52.8}\,{\scriptsize(405)} & 47.9\,{\scriptsize(447)} & 46.7\,{\scriptsize(464)} & \textbf{6.7}\,{\scriptsize[3.2, 10.8]} \\
    StreamingVLM-7B~\cite{xu2025streamingvlm} & 50.2\,{\scriptsize(1672)} & 50.0\,{\scriptsize(346)} & 49.8\,{\scriptsize(408)} & 50.3\,{\scriptsize(450)} & 50.4\,{\scriptsize(468)} & $-$0.4\,{\scriptsize[$-$1.3, 0.0]} \\
    StreamingVLM-7B, all views & 51.2\,{\scriptsize(1672)} & 52.3\,{\scriptsize(346)} & \underline{52.0}\,{\scriptsize(408)} & 50.0\,{\scriptsize(450)} & 50.8\,{\scriptsize(468)} & 1.5\,{\scriptsize[$-$0.1, 4.0]} \\
    VideoJev-4B~\cite{zhu2026videojev} & 52.7\,{\scriptsize(1672)} & 53.7\,{\scriptsize(346)} & 52.8\,{\scriptsize(408)} & 51.3\,{\scriptsize(450)} & 53.6\,{\scriptsize(468)} & 0.1\,{\scriptsize[$-$6.7, 9.9]} \\
    VideoJev-4B, all views & 53.9\,{\scriptsize(1672)} & \textbf{55.6}\,{\scriptsize(346)} & 54.1\,{\scriptsize(408)} & 51.3\,{\scriptsize(450)} & 55.4\,{\scriptsize(468)} & 0.2\,{\scriptsize[$-$5.2, 8.3]} \\
    Gemini 3.1 Pro$^{\dagger *}$~\cite{google2026gemini31pro} & 52.3\,{\scriptsize(485)} & 47.6\,{\scriptsize(100)} & 50.9\,{\scriptsize(121)} & \textbf{59.3}\,{\scriptsize(129)} & 50.5\,{\scriptsize(135)} & $-$2.9\,{\scriptsize[$-$9.1, 3.1]} \\
    Gemini 3.8 Flash$^{\dagger *}$~\cite{google2026gemini38flash} & 51.5\,{\scriptsize(482)} & 53.0\,{\scriptsize(98)} & 52.0\,{\scriptsize(121)} & 51.1\,{\scriptsize(126)} & 51.2\,{\scriptsize(137)} & 1.8\,{\scriptsize[$-$7.4, 9.5]} \\
    GPT-6.1 Sol$^{*}$~\cite{openai2026gpt61sol} & 49.1\,{\scriptsize(489)} & 45.2\,{\scriptsize(100)} & 49.9\,{\scriptsize(122)} & 53.4\,{\scriptsize(129)} & 46.9\,{\scriptsize(138)} & $-$1.7\,{\scriptsize[$-$9.1, 4.4]} \\
    Claude Opus 5.5$^{*}$~\cite{anthropic2026opus55} & 49.9\,{\scriptsize(489)} & 52.4\,{\scriptsize(100)} & 49.4\,{\scriptsize(122)} & 48.9\,{\scriptsize(129)} & 49.5\,{\scriptsize(138)} & 2.8\,{\scriptsize[0.0, 9.1]} \\
    Claude Opus 5.5$^{\ddagger}$~\cite{anthropic2026opus55} & 50.0\,{\scriptsize(58)} & --\,{\scriptsize(24)} & --\,{\scriptsize(8)} & --\,{\scriptsize(18)} & --\,{\scriptsize(8)} & -- \\
    Claude Opus 5.5, guided$^{\ddagger}$~\cite{anthropic2026opus55} & 50.0\,{\scriptsize(58)} & --\,{\scriptsize(24)} & --\,{\scriptsize(8)} & --\,{\scriptsize(18)} & --\,{\scriptsize(8)} & -- \\
    Frozen Qwen3-Omni features (control)~\cite{xu2025qwen3omni} & 53.1\,{\scriptsize(1672)} & 51.6\,{\scriptsize(346)} & 52.4\,{\scriptsize(408)} & 52.1\,{\scriptsize(450)} & 52.8\,{\scriptsize(468)} & $-$1.2\,{\scriptsize[$-$7.7, 3.7]} \\
    \omnisense{} head, + voice & 48.7\,{\scriptsize(1672)} & 49.1\,{\scriptsize(346)} & 49.7\,{\scriptsize(408)} & 46.8\,{\scriptsize(450)} & 47.4\,{\scriptsize(468)} & 1.7\,{\scriptsize[$-$6.2, 8.8]} \\
    \omnisense{} head, + sensors & 50.2\,{\scriptsize(1672)} & 49.0\,{\scriptsize(346)} & 51.2\,{\scriptsize(408)} & 49.2\,{\scriptsize(450)} & 51.1\,{\scriptsize(468)} & $-$2.1\,{\scriptsize[$-$6.8, 5.9]} \\
    \bottomrule
  \end{tabular}
\end{table*}

%% file: sec/auto/supp_S3.tex
\begin{table*}[!htbp]
  \centering
  \caption{\textbf{Chosen-answer balanced accuracy by disjoint activity group.} Human--Human--Agent episodes are separated from assembly and repair. Bold\,/\,underline: best\,/\,second-best among model rows whose own $95\%$ interval is above chance ($50$); a column with one such row has bold only. A dash marks a cell that does not apply or has fewer than $30$ questions; small numbers give $n$. Row markers as in \cref{tab:mk-main}.}
  \label{tab:supp-domain}
  \footnotesize
  \setlength{\tabcolsep}{3pt}
  \begin{tabular}{@{}lrrrrrr@{}}
    \toprule
    \textbf{Anticipate} & All & Assembly \& repair & Cooking & Games \& puzzles & Sports \& fitness & Human--Human--Agent \\
    \midrule
    No video: text and session metadata & -- & -- & -- & -- & -- & -- \\
    No video: Qwen3-VL-235B, text only & 50.0\,{\scriptsize(1672)} & 50.0\,{\scriptsize(805)} & 50.0\,{\scriptsize(335)} & 50.0\,{\scriptsize(241)} & 50.0\,{\scriptsize(168)} & 50.0\,{\scriptsize(123)} \\
    Human & 73.4\,{\scriptsize(78)} & --\,{\scriptsize(26)} & --\,{\scriptsize(28)} & --\,{\scriptsize(13)} & --\,{\scriptsize(9)} & --\,{\scriptsize(2)} \\
    Qwen3-VL-8B~\cite{bai2025qwen3vl} & 50.0\,{\scriptsize(1672)} & 50.0\,{\scriptsize(805)} & 50.0\,{\scriptsize(335)} & 50.0\,{\scriptsize(241)} & 50.0\,{\scriptsize(168)} & 50.0\,{\scriptsize(123)} \\
    Qwen3-VL-235B-A22B~\cite{bai2025qwen3vl} & 50.0\,{\scriptsize(1672)} & 50.0\,{\scriptsize(805)} & 50.0\,{\scriptsize(335)} & 50.0\,{\scriptsize(241)} & 50.0\,{\scriptsize(168)} & 50.0\,{\scriptsize(123)} \\
    Qwen3-Omni-30B-A3B~\cite{xu2025qwen3omni} & \textbf{52.2}\,{\scriptsize(1672)} & \textbf{52.5}\,{\scriptsize(805)} & \textbf{53.3}\,{\scriptsize(335)} & 50.5\,{\scriptsize(241)} & 50.0\,{\scriptsize(168)} & 47.2\,{\scriptsize(123)} \\
    InternVL3.5-8B~\cite{wang2025internvl} & 45.9\,{\scriptsize(1672)} & 46.4\,{\scriptsize(805)} & 49.8\,{\scriptsize(335)} & 47.5\,{\scriptsize(241)} & 38.1\,{\scriptsize(168)} & 50.0\,{\scriptsize(123)} \\
    LLaVA-OneVision-7B~\cite{li2025onevision} & 50.0\,{\scriptsize(1672)} & 50.0\,{\scriptsize(805)} & 50.0\,{\scriptsize(335)} & 50.0\,{\scriptsize(241)} & 50.0\,{\scriptsize(168)} & 50.0\,{\scriptsize(123)} \\
    OneLLM-7B~\cite{han2024onellm} & 50.0\,{\scriptsize(1672)} & 50.0\,{\scriptsize(805)} & 50.0\,{\scriptsize(335)} & 50.0\,{\scriptsize(241)} & 50.0\,{\scriptsize(168)} & 50.0\,{\scriptsize(123)} \\
    OneLLM-7B, all views & 50.0\,{\scriptsize(1672)} & 50.0\,{\scriptsize(805)} & 50.0\,{\scriptsize(335)} & 50.0\,{\scriptsize(241)} & 50.0\,{\scriptsize(168)} & 50.0\,{\scriptsize(123)} \\
    OneLLM-7B, audio only & 50.0\,{\scriptsize(1672)} & 50.0\,{\scriptsize(805)} & 50.0\,{\scriptsize(335)} & 50.0\,{\scriptsize(241)} & 50.0\,{\scriptsize(168)} & 50.0\,{\scriptsize(123)} \\
    OneLLM-7B, head IMU only & 49.7\,{\scriptsize(1661)} & 49.2\,{\scriptsize(797)} & 55.1\,{\scriptsize(335)} & 47.5\,{\scriptsize(241)} & 52.2\,{\scriptsize(165)} & 52.7\,{\scriptsize(123)} \\
    StreamingVLM-7B~\cite{xu2025streamingvlm} & 50.2\,{\scriptsize(1672)} & 49.8\,{\scriptsize(805)} & 51.3\,{\scriptsize(335)} & 50.0\,{\scriptsize(241)} & 50.0\,{\scriptsize(168)} & 50.0\,{\scriptsize(123)} \\
    StreamingVLM-7B, all views & 51.2\,{\scriptsize(1672)} & 51.2\,{\scriptsize(805)} & 49.8\,{\scriptsize(335)} & 50.0\,{\scriptsize(241)} & 50.0\,{\scriptsize(168)} & 55.4\,{\scriptsize(123)} \\
    VideoJev-4B~\cite{zhu2026videojev} & 52.7\,{\scriptsize(1672)} & 52.2\,{\scriptsize(805)} & 55.9\,{\scriptsize(335)} & 45.1\,{\scriptsize(241)} & 45.5\,{\scriptsize(168)} & 35.7\,{\scriptsize(123)} \\
    VideoJev-4B, all views & 53.9\,{\scriptsize(1672)} & 56.1\,{\scriptsize(805)} & 55.7\,{\scriptsize(335)} & 46.6\,{\scriptsize(241)} & 41.4\,{\scriptsize(168)} & 51.8\,{\scriptsize(123)} \\
    Gemini 3.1 Pro$^{\dagger *}$~\cite{google2026gemini31pro} & 52.3\,{\scriptsize(485)} & 52.3\,{\scriptsize(217)} & 55.0\,{\scriptsize(117)} & 56.6\,{\scriptsize(56)} & 45.1\,{\scriptsize(57)} & 49.1\,{\scriptsize(38)} \\
    Gemini 3.8 Flash$^{\dagger *}$~\cite{google2026gemini38flash} & 51.5\,{\scriptsize(482)} & 51.8\,{\scriptsize(214)} & 51.1\,{\scriptsize(117)} & 51.5\,{\scriptsize(56)} & 50.0\,{\scriptsize(57)} & 49.1\,{\scriptsize(38)} \\
    GPT-6.1 Sol$^{*}$~\cite{openai2026gpt61sol} & 49.1\,{\scriptsize(489)} & 51.6\,{\scriptsize(218)} & 48.9\,{\scriptsize(118)} & 51.9\,{\scriptsize(58)} & 38.9\,{\scriptsize(57)} & 50.0\,{\scriptsize(38)} \\
    Claude Opus 5.5$^{*}$~\cite{anthropic2026opus55} & 49.9\,{\scriptsize(489)} & 49.7\,{\scriptsize(218)} & 50.6\,{\scriptsize(118)} & 50.0\,{\scriptsize(58)} & 50.0\,{\scriptsize(57)} & 49.1\,{\scriptsize(38)} \\
    Claude Opus 5.5$^{\ddagger}$~\cite{anthropic2026opus55} & 50.0\,{\scriptsize(58)} & --\,{\scriptsize(26)} & --\,{\scriptsize(12)} & --\,{\scriptsize(13)} & --\,{\scriptsize(5)} & --\,{\scriptsize(2)} \\
    Claude Opus 5.5, guided$^{\ddagger}$~\cite{anthropic2026opus55} & 50.0\,{\scriptsize(58)} & --\,{\scriptsize(26)} & --\,{\scriptsize(12)} & --\,{\scriptsize(13)} & --\,{\scriptsize(5)} & --\,{\scriptsize(2)} \\
    Frozen Qwen3-Omni features (control)~\cite{xu2025qwen3omni} & 53.1\,{\scriptsize(1672)} & 49.0\,{\scriptsize(805)} & 55.7\,{\scriptsize(335)} & 53.3\,{\scriptsize(241)} & 58.2\,{\scriptsize(168)} & 59.2\,{\scriptsize(123)} \\
    \omnisense{} head, + voice & 48.7\,{\scriptsize(1672)} & 43.8\,{\scriptsize(805)} & \underline{52.9}\,{\scriptsize(335)} & 51.1\,{\scriptsize(241)} & \textbf{68.4}\,{\scriptsize(168)} & \textbf{58.7}\,{\scriptsize(123)} \\
    \omnisense{} head, + sensors & 50.2\,{\scriptsize(1672)} & 44.9\,{\scriptsize(805)} & 55.8\,{\scriptsize(335)} & 52.5\,{\scriptsize(241)} & 51.9\,{\scriptsize(168)} & 34.1\,{\scriptsize(123)} \\
    \bottomrule
  \end{tabular}\par\medskip
  \begin{tabular}{@{}lrrrrrr@{}}
    \toprule
    \textbf{Detect} & All & Assembly \& repair & Cooking & Games \& puzzles & Sports \& fitness & Human--Human--Agent \\
    \midrule
    No video: text and session metadata & -- & -- & -- & -- & -- & -- \\
    No video: Qwen3-VL-235B, text only & 50.0\,{\scriptsize(554)} & 50.0\,{\scriptsize(277)} & 50.0\,{\scriptsize(103)} & 50.0\,{\scriptsize(78)} & 50.0\,{\scriptsize(55)} & 50.0\,{\scriptsize(41)} \\
    Human & 78.2\,{\scriptsize(78)} & 69.7\,{\scriptsize(38)} & --\,{\scriptsize(19)} & --\,{\scriptsize(10)} & --\,{\scriptsize(4)} & --\,{\scriptsize(7)} \\
    Qwen3-VL-8B~\cite{bai2025qwen3vl} & 50.0\,{\scriptsize(554)} & 50.0\,{\scriptsize(277)} & 50.0\,{\scriptsize(103)} & 50.0\,{\scriptsize(78)} & 50.0\,{\scriptsize(55)} & 50.0\,{\scriptsize(41)} \\
    Qwen3-VL-235B-A22B~\cite{bai2025qwen3vl} & 50.0\,{\scriptsize(554)} & 50.0\,{\scriptsize(277)} & 50.0\,{\scriptsize(103)} & 50.0\,{\scriptsize(78)} & 50.0\,{\scriptsize(55)} & 50.0\,{\scriptsize(41)} \\
    Qwen3-Omni-30B-A3B~\cite{xu2025qwen3omni} & 50.1\,{\scriptsize(554)} & 49.2\,{\scriptsize(277)} & 52.0\,{\scriptsize(103)} & 49.1\,{\scriptsize(78)} & 50.0\,{\scriptsize(55)} & 53.1\,{\scriptsize(41)} \\
    InternVL3.5-8B~\cite{wang2025internvl} & 50.4\,{\scriptsize(554)} & 50.6\,{\scriptsize(277)} & 50.0\,{\scriptsize(103)} & 50.0\,{\scriptsize(78)} & 50.0\,{\scriptsize(55)} & 50.0\,{\scriptsize(41)} \\
    LLaVA-OneVision-7B~\cite{li2025onevision} & 50.0\,{\scriptsize(554)} & 50.0\,{\scriptsize(277)} & 50.0\,{\scriptsize(103)} & 50.0\,{\scriptsize(78)} & 50.0\,{\scriptsize(55)} & 50.0\,{\scriptsize(41)} \\
    OneLLM-7B~\cite{han2024onellm} & 50.0\,{\scriptsize(554)} & 50.0\,{\scriptsize(277)} & 50.0\,{\scriptsize(103)} & 50.0\,{\scriptsize(78)} & 50.0\,{\scriptsize(55)} & 50.0\,{\scriptsize(41)} \\
    OneLLM-7B, all views & 50.0\,{\scriptsize(554)} & 50.0\,{\scriptsize(277)} & 50.0\,{\scriptsize(103)} & 50.0\,{\scriptsize(78)} & 50.0\,{\scriptsize(55)} & 50.0\,{\scriptsize(41)} \\
    OneLLM-7B, audio only & 50.0\,{\scriptsize(554)} & 50.0\,{\scriptsize(277)} & 50.0\,{\scriptsize(103)} & 50.0\,{\scriptsize(78)} & 50.0\,{\scriptsize(55)} & 50.0\,{\scriptsize(41)} \\
    OneLLM-7B, head IMU only & \textbf{52.9}\,{\scriptsize(551)} & 50.5\,{\scriptsize(275)} & 52.2\,{\scriptsize(103)} & 64.7\,{\scriptsize(78)} & 48.2\,{\scriptsize(54)} & 54.7\,{\scriptsize(41)} \\
    StreamingVLM-7B~\cite{xu2025streamingvlm} & 50.0\,{\scriptsize(554)} & 50.0\,{\scriptsize(277)} & 50.0\,{\scriptsize(103)} & 50.0\,{\scriptsize(78)} & 50.0\,{\scriptsize(55)} & 50.0\,{\scriptsize(41)} \\
    StreamingVLM-7B, all views & 50.0\,{\scriptsize(554)} & 50.0\,{\scriptsize(277)} & 50.0\,{\scriptsize(103)} & 50.0\,{\scriptsize(78)} & 50.0\,{\scriptsize(55)} & 50.0\,{\scriptsize(41)} \\
    VideoJev-4B~\cite{zhu2026videojev} & 50.7\,{\scriptsize(554)} & 51.2\,{\scriptsize(277)} & 51.3\,{\scriptsize(103)} & 50.0\,{\scriptsize(78)} & 48.4\,{\scriptsize(55)} & 50.0\,{\scriptsize(41)} \\
    VideoJev-4B, all views & 49.4\,{\scriptsize(554)} & 50.0\,{\scriptsize(277)} & 49.3\,{\scriptsize(103)} & 49.1\,{\scriptsize(78)} & 48.4\,{\scriptsize(55)} & 50.0\,{\scriptsize(41)} \\
    Gemini 3.1 Pro$^{\dagger *}$~\cite{google2026gemini31pro} & 51.6\,{\scriptsize(156)} & 49.8\,{\scriptsize(74)} & 45.4\,{\scriptsize(33)} & --\,{\scriptsize(19)} & --\,{\scriptsize(21)} & --\,{\scriptsize(9)} \\
    Gemini 3.8 Flash$^{\dagger *}$~\cite{google2026gemini38flash} & 50.8\,{\scriptsize(158)} & 51.8\,{\scriptsize(74)} & 52.5\,{\scriptsize(33)} & --\,{\scriptsize(20)} & --\,{\scriptsize(21)} & --\,{\scriptsize(10)} \\
    GPT-6.1 Sol$^{*}$~\cite{openai2026gpt61sol} & 50.7\,{\scriptsize(157)} & 52.4\,{\scriptsize(73)} & 50.0\,{\scriptsize(33)} & --\,{\scriptsize(20)} & --\,{\scriptsize(21)} & --\,{\scriptsize(10)} \\
    Claude Opus 5.5$^{*}$~\cite{anthropic2026opus55} & 50.0\,{\scriptsize(158)} & 50.0\,{\scriptsize(74)} & 50.0\,{\scriptsize(33)} & --\,{\scriptsize(20)} & --\,{\scriptsize(21)} & --\,{\scriptsize(10)} \\
    Claude Opus 5.5$^{\ddagger}$~\cite{anthropic2026opus55} & 46.0\,{\scriptsize(39)} & --\,{\scriptsize(22)} & --\,{\scriptsize(8)} & --\,{\scriptsize(4)} & --\,{\scriptsize(2)} & --\,{\scriptsize(3)} \\
    Claude Opus 5.5, guided$^{\ddagger}$~\cite{anthropic2026opus55} & 47.9\,{\scriptsize(39)} & --\,{\scriptsize(22)} & --\,{\scriptsize(8)} & --\,{\scriptsize(4)} & --\,{\scriptsize(2)} & --\,{\scriptsize(3)} \\
    Frozen Qwen3-Omni features (control)~\cite{xu2025qwen3omni} & 47.9\,{\scriptsize(554)} & 46.0\,{\scriptsize(277)} & 59.6\,{\scriptsize(103)} & 47.4\,{\scriptsize(78)} & 51.0\,{\scriptsize(55)} & 32.7\,{\scriptsize(41)} \\
    \omnisense{} head, + voice & 45.2\,{\scriptsize(554)} & 42.3\,{\scriptsize(277)} & 49.4\,{\scriptsize(103)} & 51.9\,{\scriptsize(78)} & \textbf{62.8}\,{\scriptsize(55)} & 30.3\,{\scriptsize(41)} \\
    \omnisense{} head, + sensors & 49.2\,{\scriptsize(554)} & 47.2\,{\scriptsize(277)} & 50.6\,{\scriptsize(103)} & 44.5\,{\scriptsize(78)} & 67.1\,{\scriptsize(55)} & 24.0\,{\scriptsize(41)} \\
    \bottomrule
  \end{tabular}\par\medskip
\end{table*}
\begin{table*}[!htbp]
  \centering
  \caption{\textbf{Chosen-answer balanced accuracy by disjoint activity group (continued).}}
  \footnotesize
  \setlength{\tabcolsep}{3pt}
  \begin{tabular}{@{}lrrrrrr@{}}
    \toprule
    \textbf{Who responded first?} & All & Assembly \& repair & Cooking & Games \& puzzles & Sports \& fitness & Human--Human--Agent \\
    \midrule
    No video: text and session metadata & 57.6\,{\scriptsize(223)} & 60.5\,{\scriptsize(116)} & 48.6\,{\scriptsize(31)} & --\,{\scriptsize(26)} & --\,{\scriptsize(20)} & 59.0\,{\scriptsize(30)} \\
    No video: Qwen3-VL-235B, text only & 53.3\,{\scriptsize(223)} & 54.9\,{\scriptsize(116)} & 52.4\,{\scriptsize(31)} & --\,{\scriptsize(26)} & --\,{\scriptsize(20)} & 54.3\,{\scriptsize(30)} \\
    Human & 81.0\,{\scriptsize(95)} & 78.0\,{\scriptsize(35)} & --\,{\scriptsize(10)} & --\,{\scriptsize(15)} & --\,{\scriptsize(10)} & --\,{\scriptsize(25)} \\
    Qwen3-VL-8B~\cite{bai2025qwen3vl} & 50.6\,{\scriptsize(223)} & 50.0\,{\scriptsize(116)} & 55.0\,{\scriptsize(31)} & --\,{\scriptsize(26)} & --\,{\scriptsize(20)} & 50.0\,{\scriptsize(30)} \\
    Qwen3-VL-235B-A22B~\cite{bai2025qwen3vl} & 64.6\,{\scriptsize(223)} & 66.5\,{\scriptsize(116)} & 55.7\,{\scriptsize(31)} & --\,{\scriptsize(26)} & --\,{\scriptsize(20)} & 69.9\,{\scriptsize(30)} \\
    Qwen3-Omni-30B-A3B~\cite{xu2025qwen3omni} & 54.5\,{\scriptsize(223)} & 60.3\,{\scriptsize(116)} & 35.7\,{\scriptsize(31)} & --\,{\scriptsize(26)} & --\,{\scriptsize(20)} & 57.1\,{\scriptsize(30)} \\
    InternVL3.5-8B~\cite{wang2025internvl} & 49.3\,{\scriptsize(223)} & 50.0\,{\scriptsize(116)} & 50.0\,{\scriptsize(31)} & --\,{\scriptsize(26)} & --\,{\scriptsize(20)} & 50.0\,{\scriptsize(30)} \\
    LLaVA-OneVision-7B~\cite{li2025onevision} & 48.1\,{\scriptsize(223)} & 45.0\,{\scriptsize(116)} & 58.1\,{\scriptsize(31)} & --\,{\scriptsize(26)} & --\,{\scriptsize(20)} & 44.7\,{\scriptsize(30)} \\
    OneLLM-7B~\cite{han2024onellm} & 52.1\,{\scriptsize(223)} & 57.0\,{\scriptsize(116)} & 45.7\,{\scriptsize(31)} & --\,{\scriptsize(26)} & --\,{\scriptsize(20)} & 57.5\,{\scriptsize(30)} \\
    OneLLM-7B, all views & 54.2\,{\scriptsize(223)} & 54.1\,{\scriptsize(116)} & \underline{56.9}\,{\scriptsize(31)} & --\,{\scriptsize(26)} & --\,{\scriptsize(20)} & 54.3\,{\scriptsize(30)} \\
    OneLLM-7B, audio only & 50.9\,{\scriptsize(223)} & 52.3\,{\scriptsize(116)} & \textbf{58.3}\,{\scriptsize(31)} & --\,{\scriptsize(26)} & --\,{\scriptsize(20)} & \textbf{55.3}\,{\scriptsize(30)} \\
    OneLLM-7B, head IMU only & 51.0\,{\scriptsize(223)} & 54.5\,{\scriptsize(116)} & 45.0\,{\scriptsize(31)} & --\,{\scriptsize(26)} & --\,{\scriptsize(20)} & 47.2\,{\scriptsize(30)} \\
    StreamingVLM-7B~\cite{xu2025streamingvlm} & 49.5\,{\scriptsize(223)} & 50.3\,{\scriptsize(116)} & 50.0\,{\scriptsize(31)} & --\,{\scriptsize(26)} & --\,{\scriptsize(20)} & 45.7\,{\scriptsize(30)} \\
    StreamingVLM-7B, all views & 49.9\,{\scriptsize(223)} & 49.5\,{\scriptsize(116)} & 50.0\,{\scriptsize(31)} & --\,{\scriptsize(26)} & --\,{\scriptsize(20)} & 55.0\,{\scriptsize(30)} \\
    VideoJev-4B~\cite{zhu2026videojev} & 49.6\,{\scriptsize(223)} & 50.0\,{\scriptsize(116)} & 50.0\,{\scriptsize(31)} & --\,{\scriptsize(26)} & --\,{\scriptsize(20)} & 50.0\,{\scriptsize(30)} \\
    VideoJev-4B, all views & 49.6\,{\scriptsize(223)} & 50.0\,{\scriptsize(116)} & 50.0\,{\scriptsize(31)} & --\,{\scriptsize(26)} & --\,{\scriptsize(20)} & 50.0\,{\scriptsize(30)} \\
    Gemini 3.1 Pro$^{\dagger *}$~\cite{google2026gemini31pro} & 60.3\,{\scriptsize(61)} & 57.5\,{\scriptsize(32)} & --\,{\scriptsize(7)} & --\,{\scriptsize(9)} & --\,{\scriptsize(5)} & --\,{\scriptsize(8)} \\
    Gemini 3.8 Flash$^{\dagger *}$~\cite{google2026gemini38flash} & \underline{72.5}\,{\scriptsize(62)} & 68.9\,{\scriptsize(33)} & --\,{\scriptsize(7)} & --\,{\scriptsize(9)} & --\,{\scriptsize(5)} & --\,{\scriptsize(8)} \\
    GPT-6.1 Sol$^{*}$~\cite{openai2026gpt61sol} & 66.8\,{\scriptsize(63)} & 62.8\,{\scriptsize(34)} & --\,{\scriptsize(7)} & --\,{\scriptsize(9)} & --\,{\scriptsize(5)} & --\,{\scriptsize(8)} \\
    Claude Opus 5.5$^{*}$~\cite{anthropic2026opus55} & \textbf{75.5}\,{\scriptsize(63)} & \textbf{73.5}\,{\scriptsize(34)} & --\,{\scriptsize(7)} & --\,{\scriptsize(9)} & --\,{\scriptsize(5)} & --\,{\scriptsize(8)} \\
    Claude Opus 5.5$^{\ddagger}$~\cite{anthropic2026opus55} & --\,{\scriptsize(19)} & --\,{\scriptsize(7)} & --\,{\scriptsize(2)} & --\,{\scriptsize(3)} & --\,{\scriptsize(2)} & --\,{\scriptsize(5)} \\
    Claude Opus 5.5, guided$^{\ddagger}$~\cite{anthropic2026opus55} & --\,{\scriptsize(19)} & --\,{\scriptsize(7)} & --\,{\scriptsize(2)} & --\,{\scriptsize(3)} & --\,{\scriptsize(2)} & --\,{\scriptsize(5)} \\
    Frozen Qwen3-Omni features (control)~\cite{xu2025qwen3omni} & 50.4\,{\scriptsize(223)} & 54.1\,{\scriptsize(116)} & 39.0\,{\scriptsize(31)} & --\,{\scriptsize(26)} & --\,{\scriptsize(20)} & 61.8\,{\scriptsize(30)} \\
    \omnisense{} head, + voice & 68.1\,{\scriptsize(223)} & \underline{70.5}\,{\scriptsize(116)} & 55.7\,{\scriptsize(31)} & --\,{\scriptsize(26)} & --\,{\scriptsize(20)} & 59.0\,{\scriptsize(30)} \\
    \omnisense{} head, + sensors & 62.8\,{\scriptsize(223)} & 64.3\,{\scriptsize(116)} & 53.1\,{\scriptsize(31)} & --\,{\scriptsize(26)} & --\,{\scriptsize(20)} & 56.8\,{\scriptsize(30)} \\
    \bottomrule
  \end{tabular}\par\medskip
  \begin{tabular}{@{}lrrrrrr@{}}
    \toprule
    \textbf{Corrected?} & All & Assembly \& repair & Cooking & Games \& puzzles & Sports \& fitness & Human--Human--Agent \\
    \midrule
    No video: text and session metadata & 53.8\,{\scriptsize(455)} & 52.7\,{\scriptsize(241)} & 57.1\,{\scriptsize(72)} & 54.0\,{\scriptsize(45)} & 53.1\,{\scriptsize(37)} & 55.0\,{\scriptsize(60)} \\
    No video: Qwen3-VL-235B, text only & 50.0\,{\scriptsize(455)} & 50.0\,{\scriptsize(241)} & 50.0\,{\scriptsize(72)} & 50.0\,{\scriptsize(45)} & 50.0\,{\scriptsize(37)} & 50.0\,{\scriptsize(60)} \\
    Human & 78.0\,{\scriptsize(100)} & 79.5\,{\scriptsize(53)} & --\,{\scriptsize(17)} & --\,{\scriptsize(8)} & --\,{\scriptsize(10)} & --\,{\scriptsize(12)} \\
    Qwen3-VL-8B~\cite{bai2025qwen3vl} & 50.0\,{\scriptsize(455)} & 50.0\,{\scriptsize(241)} & 50.0\,{\scriptsize(72)} & 50.0\,{\scriptsize(45)} & 50.0\,{\scriptsize(37)} & 50.0\,{\scriptsize(60)} \\
    Qwen3-VL-235B-A22B~\cite{bai2025qwen3vl} & 50.4\,{\scriptsize(455)} & 50.0\,{\scriptsize(241)} & 51.4\,{\scriptsize(72)} & 50.0\,{\scriptsize(45)} & 52.5\,{\scriptsize(37)} & 50.0\,{\scriptsize(60)} \\
    Qwen3-Omni-30B-A3B~\cite{xu2025qwen3omni} & 50.2\,{\scriptsize(455)} & 50.0\,{\scriptsize(241)} & 49.9\,{\scriptsize(72)} & 52.0\,{\scriptsize(45)} & 50.0\,{\scriptsize(37)} & 50.0\,{\scriptsize(60)} \\
    InternVL3.5-8B~\cite{wang2025internvl} & 50.4\,{\scriptsize(455)} & 50.4\,{\scriptsize(241)} & 51.4\,{\scriptsize(72)} & 50.0\,{\scriptsize(45)} & 49.6\,{\scriptsize(37)} & 50.0\,{\scriptsize(60)} \\
    LLaVA-OneVision-7B~\cite{li2025onevision} & 51.0\,{\scriptsize(455)} & 51.0\,{\scriptsize(241)} & 53.1\,{\scriptsize(72)} & 40.5\,{\scriptsize(45)} & 56.8\,{\scriptsize(37)} & 51.7\,{\scriptsize(60)} \\
    OneLLM-7B~\cite{han2024onellm} & 50.0\,{\scriptsize(455)} & 50.0\,{\scriptsize(241)} & 50.0\,{\scriptsize(72)} & 50.0\,{\scriptsize(45)} & 50.0\,{\scriptsize(37)} & 50.0\,{\scriptsize(60)} \\
    OneLLM-7B, all views & 50.0\,{\scriptsize(455)} & 50.0\,{\scriptsize(241)} & 50.0\,{\scriptsize(72)} & 50.0\,{\scriptsize(45)} & 50.0\,{\scriptsize(37)} & 50.0\,{\scriptsize(60)} \\
    OneLLM-7B, audio only & 50.0\,{\scriptsize(455)} & 50.0\,{\scriptsize(241)} & 50.0\,{\scriptsize(72)} & 50.0\,{\scriptsize(45)} & 50.0\,{\scriptsize(37)} & 50.0\,{\scriptsize(60)} \\
    OneLLM-7B, head IMU only & 49.8\,{\scriptsize(455)} & 49.6\,{\scriptsize(241)} & 50.0\,{\scriptsize(72)} & 50.0\,{\scriptsize(45)} & 52.5\,{\scriptsize(37)} & 48.3\,{\scriptsize(60)} \\
    StreamingVLM-7B~\cite{xu2025streamingvlm} & 50.4\,{\scriptsize(455)} & 49.6\,{\scriptsize(241)} & 48.6\,{\scriptsize(72)} & 49.5\,{\scriptsize(45)} & \textbf{57.5}\,{\scriptsize(37)} & 51.7\,{\scriptsize(60)} \\
    StreamingVLM-7B, all views & 48.7\,{\scriptsize(455)} & 48.3\,{\scriptsize(241)} & 49.9\,{\scriptsize(72)} & 48.5\,{\scriptsize(45)} & 54.6\,{\scriptsize(37)} & 46.7\,{\scriptsize(60)} \\
    VideoJev-4B~\cite{zhu2026videojev} & 50.8\,{\scriptsize(455)} & 50.8\,{\scriptsize(241)} & 48.8\,{\scriptsize(72)} & 53.5\,{\scriptsize(45)} & 52.9\,{\scriptsize(37)} & 50.0\,{\scriptsize(60)} \\
    VideoJev-4B, all views & 50.5\,{\scriptsize(455)} & 50.0\,{\scriptsize(241)} & 51.7\,{\scriptsize(72)} & 52.5\,{\scriptsize(45)} & 50.4\,{\scriptsize(37)} & 50.0\,{\scriptsize(60)} \\
    Gemini 3.1 Pro$^{\dagger *}$~\cite{google2026gemini31pro} & 65.8\,{\scriptsize(129)} & \underline{63.2}\,{\scriptsize(68)} & --\,{\scriptsize(23)} & --\,{\scriptsize(10)} & --\,{\scriptsize(12)} & --\,{\scriptsize(16)} \\
    Gemini 3.8 Flash$^{\dagger *}$~\cite{google2026gemini38flash} & 66.1\,{\scriptsize(109)} & \underline{63.2}\,{\scriptsize(56)} & --\,{\scriptsize(21)} & --\,{\scriptsize(9)} & --\,{\scriptsize(11)} & --\,{\scriptsize(12)} \\
    GPT-6.1 Sol$^{*}$~\cite{openai2026gpt61sol} & \underline{66.6}\,{\scriptsize(129)} & \textbf{67.6}\,{\scriptsize(68)} & --\,{\scriptsize(23)} & --\,{\scriptsize(10)} & --\,{\scriptsize(12)} & --\,{\scriptsize(16)} \\
    Claude Opus 5.5$^{*}$~\cite{anthropic2026opus55} & 55.9\,{\scriptsize(128)} & 54.4\,{\scriptsize(68)} & --\,{\scriptsize(23)} & --\,{\scriptsize(10)} & --\,{\scriptsize(11)} & --\,{\scriptsize(16)} \\
    Claude Opus 5.5$^{\ddagger}$~\cite{anthropic2026opus55} & \textbf{76.7}\,{\scriptsize(30)} & --\,{\scriptsize(18)} & --\,{\scriptsize(4)} & --\,{\scriptsize(2)} & --\,{\scriptsize(3)} & --\,{\scriptsize(3)} \\
    Claude Opus 5.5, guided$^{\ddagger}$~\cite{anthropic2026opus55} & 63.3\,{\scriptsize(30)} & --\,{\scriptsize(18)} & --\,{\scriptsize(4)} & --\,{\scriptsize(2)} & --\,{\scriptsize(3)} & --\,{\scriptsize(3)} \\
    Frozen Qwen3-Omni features (control)~\cite{xu2025qwen3omni} & 48.7\,{\scriptsize(455)} & 49.2\,{\scriptsize(241)} & 49.4\,{\scriptsize(72)} & 48.5\,{\scriptsize(45)} & 52.5\,{\scriptsize(37)} & 43.3\,{\scriptsize(60)} \\
    \omnisense{} head, + voice & 50.9\,{\scriptsize(455)} & 49.1\,{\scriptsize(241)} & 51.6\,{\scriptsize(72)} & 52.5\,{\scriptsize(45)} & 56.2\,{\scriptsize(37)} & 51.7\,{\scriptsize(60)} \\
    \omnisense{} head, + sensors & 51.3\,{\scriptsize(455)} & 51.1\,{\scriptsize(241)} & 52.7\,{\scriptsize(72)} & \textbf{64.0}\,{\scriptsize(45)} & 52.4\,{\scriptsize(37)} & 41.7\,{\scriptsize(60)} \\
    \bottomrule
  \end{tabular}\par\medskip
\end{table*}

%% file: sec/auto/supp_S4.tex
\begin{table*}[!htbp]
  \centering
  \caption{\textbf{Action versus spoken mistakes.} Early-task balanced accuracy uses clean negatives only; look-alike false alarms are reported separately. Bold\,/\,underline: best\,/\,second-best among model rows whose own $95\%$ interval is above chance ($50$); a column with one such row has bold only. A dash marks a cell that does not apply or has fewer than $30$ questions; small numbers give $n$. Row markers as in \cref{tab:mk-main}.}
  \label{tab:supp-kind}
  \footnotesize
  \setlength{\tabcolsep}{3pt}
  \begin{tabular}{@{}lrrr@{}}
    \toprule
    \textbf{Anticipate} & All vs clean & Action & Spoken \\
    \midrule
    No video: text and session metadata & -- & -- & -- \\
    No video: Qwen3-VL-235B, text only & 50.0\,{\scriptsize(1041)} & 50.0\,{\scriptsize(834)} & 50.0\,{\scriptsize(207)} \\
    Human & 65.8\,{\scriptsize(40)} & 65.2\,{\scriptsize(31)} & --\,{\scriptsize(9)} \\
    Qwen3-VL-8B~\cite{bai2025qwen3vl} & 50.0\,{\scriptsize(1041)} & 50.0\,{\scriptsize(834)} & 50.0\,{\scriptsize(207)} \\
    Qwen3-VL-235B-A22B~\cite{bai2025qwen3vl} & 50.0\,{\scriptsize(1041)} & 50.0\,{\scriptsize(834)} & 50.0\,{\scriptsize(207)} \\
    Qwen3-Omni-30B-A3B~\cite{xu2025qwen3omni} & \underline{51.9}\,{\scriptsize(1041)} & \underline{52.0}\,{\scriptsize(834)} & 51.6\,{\scriptsize(207)} \\
    InternVL3.5-8B~\cite{wang2025internvl} & 49.6\,{\scriptsize(1041)} & 50.2\,{\scriptsize(834)} & 47.4\,{\scriptsize(207)} \\
    LLaVA-OneVision-7B~\cite{li2025onevision} & 50.0\,{\scriptsize(1041)} & 50.0\,{\scriptsize(834)} & 50.0\,{\scriptsize(207)} \\
    OneLLM-7B~\cite{han2024onellm} & 50.0\,{\scriptsize(1041)} & 50.0\,{\scriptsize(834)} & 50.0\,{\scriptsize(207)} \\
    OneLLM-7B, all views & 50.0\,{\scriptsize(1041)} & 50.0\,{\scriptsize(834)} & 50.0\,{\scriptsize(207)} \\
    OneLLM-7B, audio only & 50.0\,{\scriptsize(1041)} & 50.0\,{\scriptsize(834)} & 50.0\,{\scriptsize(207)} \\
    OneLLM-7B, head IMU only & 50.4\,{\scriptsize(1039)} & 51.0\,{\scriptsize(834)} & 47.7\,{\scriptsize(205)} \\
    StreamingVLM-7B~\cite{xu2025streamingvlm} & 50.3\,{\scriptsize(1041)} & 50.3\,{\scriptsize(834)} & 50.0\,{\scriptsize(207)} \\
    StreamingVLM-7B, all views & 51.1\,{\scriptsize(1041)} & 51.3\,{\scriptsize(834)} & 50.4\,{\scriptsize(207)} \\
    VideoJev-4B~\cite{zhu2026videojev} & 50.6\,{\scriptsize(1041)} & 49.2\,{\scriptsize(834)} & \textbf{56.5}\,{\scriptsize(207)} \\
    VideoJev-4B, all views & 52.1\,{\scriptsize(1041)} & 52.6\,{\scriptsize(834)} & 50.6\,{\scriptsize(207)} \\
    Gemini 3.1 Pro$^{\dagger *}$~\cite{google2026gemini31pro} & \textbf{53.7}\,{\scriptsize(307)} & \textbf{54.4}\,{\scriptsize(248)} & 49.9\,{\scriptsize(59)} \\
    Gemini 3.8 Flash$^{\dagger *}$~\cite{google2026gemini38flash} & 51.3\,{\scriptsize(306)} & 51.1\,{\scriptsize(247)} & 52.4\,{\scriptsize(59)} \\
    GPT-6.1 Sol$^{*}$~\cite{openai2026gpt61sol} & 50.3\,{\scriptsize(309)} & 50.0\,{\scriptsize(250)} & 51.2\,{\scriptsize(59)} \\
    Claude Opus 5.5$^{*}$~\cite{anthropic2026opus55} & 49.9\,{\scriptsize(309)} & 50.1\,{\scriptsize(250)} & 48.7\,{\scriptsize(59)} \\
    Claude Opus 5.5$^{\ddagger}$~\cite{anthropic2026opus55} & 50.0\,{\scriptsize(31)} & --\,{\scriptsize(21)} & --\,{\scriptsize(10)} \\
    Claude Opus 5.5, guided$^{\ddagger}$~\cite{anthropic2026opus55} & 50.0\,{\scriptsize(31)} & --\,{\scriptsize(21)} & --\,{\scriptsize(10)} \\
    Frozen Qwen3-Omni features (control)~\cite{xu2025qwen3omni} & 53.0\,{\scriptsize(1041)} & 53.0\,{\scriptsize(834)} & 52.9\,{\scriptsize(207)} \\
    \omnisense{} head, + voice & 49.0\,{\scriptsize(1041)} & 47.4\,{\scriptsize(834)} & 55.2\,{\scriptsize(207)} \\
    \omnisense{} head, + sensors & 49.2\,{\scriptsize(1041)} & 49.0\,{\scriptsize(834)} & 50.1\,{\scriptsize(207)} \\
    \bottomrule
  \end{tabular}\par\medskip
  \begin{tabular}{@{}lrrr@{}}
    \toprule
    \textbf{Detect} & All vs clean & Action & Spoken \\
    \midrule
    No video: text and session metadata & -- & -- & -- \\
    No video: Qwen3-VL-235B, text only & 50.0\,{\scriptsize(394)} & 50.0\,{\scriptsize(327)} & 50.0\,{\scriptsize(67)} \\
    Human & 75.7\,{\scriptsize(48)} & 76.4\,{\scriptsize(44)} & --\,{\scriptsize(4)} \\
    Qwen3-VL-8B~\cite{bai2025qwen3vl} & 50.0\,{\scriptsize(394)} & 50.0\,{\scriptsize(327)} & 50.0\,{\scriptsize(67)} \\
    Qwen3-VL-235B-A22B~\cite{bai2025qwen3vl} & 50.0\,{\scriptsize(394)} & 50.0\,{\scriptsize(327)} & 50.0\,{\scriptsize(67)} \\
    Qwen3-Omni-30B-A3B~\cite{xu2025qwen3omni} & 50.0\,{\scriptsize(394)} & 50.6\,{\scriptsize(327)} & 47.6\,{\scriptsize(67)} \\
    InternVL3.5-8B~\cite{wang2025internvl} & 50.5\,{\scriptsize(394)} & 50.6\,{\scriptsize(327)} & 50.0\,{\scriptsize(67)} \\
    LLaVA-OneVision-7B~\cite{li2025onevision} & 50.0\,{\scriptsize(394)} & 50.0\,{\scriptsize(327)} & 50.0\,{\scriptsize(67)} \\
    OneLLM-7B~\cite{han2024onellm} & 50.0\,{\scriptsize(394)} & 50.0\,{\scriptsize(327)} & 50.0\,{\scriptsize(67)} \\
    OneLLM-7B, all views & 50.0\,{\scriptsize(394)} & 50.0\,{\scriptsize(327)} & 50.0\,{\scriptsize(67)} \\
    OneLLM-7B, audio only & 50.0\,{\scriptsize(394)} & 50.0\,{\scriptsize(327)} & 50.0\,{\scriptsize(67)} \\
    OneLLM-7B, head IMU only & 53.2\,{\scriptsize(394)} & \textbf{54.0}\,{\scriptsize(327)} & 48.7\,{\scriptsize(67)} \\
    StreamingVLM-7B~\cite{xu2025streamingvlm} & 50.0\,{\scriptsize(394)} & 50.0\,{\scriptsize(327)} & 50.0\,{\scriptsize(67)} \\
    StreamingVLM-7B, all views & 50.0\,{\scriptsize(394)} & 50.0\,{\scriptsize(327)} & 50.0\,{\scriptsize(67)} \\
    VideoJev-4B~\cite{zhu2026videojev} & 50.9\,{\scriptsize(394)} & 51.1\,{\scriptsize(327)} & 50.0\,{\scriptsize(67)} \\
    VideoJev-4B, all views & 50.0\,{\scriptsize(394)} & 50.0\,{\scriptsize(327)} & 50.0\,{\scriptsize(67)} \\
    Gemini 3.1 Pro$^{\dagger *}$~\cite{google2026gemini31pro} & 52.7\,{\scriptsize(111)} & 53.1\,{\scriptsize(97)} & --\,{\scriptsize(14)} \\
    Gemini 3.8 Flash$^{\dagger *}$~\cite{google2026gemini38flash} & 50.3\,{\scriptsize(112)} & 50.4\,{\scriptsize(98)} & --\,{\scriptsize(14)} \\
    GPT-6.1 Sol$^{*}$~\cite{openai2026gpt61sol} & 51.2\,{\scriptsize(111)} & 51.4\,{\scriptsize(97)} & --\,{\scriptsize(14)} \\
    Claude Opus 5.5$^{*}$~\cite{anthropic2026opus55} & 50.0\,{\scriptsize(112)} & 50.0\,{\scriptsize(98)} & --\,{\scriptsize(14)} \\
    Claude Opus 5.5$^{\ddagger}$~\cite{anthropic2026opus55} & --\,{\scriptsize(26)} & --\,{\scriptsize(22)} & --\,{\scriptsize(4)} \\
    Claude Opus 5.5, guided$^{\ddagger}$~\cite{anthropic2026opus55} & --\,{\scriptsize(26)} & --\,{\scriptsize(22)} & --\,{\scriptsize(4)} \\
    Frozen Qwen3-Omni features (control)~\cite{xu2025qwen3omni} & 49.9\,{\scriptsize(394)} & 50.0\,{\scriptsize(327)} & 49.1\,{\scriptsize(67)} \\
    \omnisense{} head, + voice & 46.6\,{\scriptsize(394)} & 48.1\,{\scriptsize(327)} & 39.0\,{\scriptsize(67)} \\
    \omnisense{} head, + sensors & 47.4\,{\scriptsize(394)} & 48.1\,{\scriptsize(327)} & 43.7\,{\scriptsize(67)} \\
    \bottomrule
  \end{tabular}\par\medskip
\end{table*}
\begin{table*}[!htbp]
  \centering
  \caption{\textbf{Action versus spoken mistakes (continued).}}
  \footnotesize
  \setlength{\tabcolsep}{3pt}
  \begin{tabular}{@{}lrrr@{}}
    \toprule
    \textbf{Who responded first?} & All & Action & Spoken \\
    \midrule
    No video: text and session metadata & 57.6\,{\scriptsize(223)} & 56.3\,{\scriptsize(179)} & 62.9\,{\scriptsize(44)} \\
    No video: Qwen3-VL-235B, text only & 53.3\,{\scriptsize(223)} & 52.4\,{\scriptsize(179)} & 56.9\,{\scriptsize(44)} \\
    Human & 81.0\,{\scriptsize(95)} & 86.8\,{\scriptsize(55)} & 70.0\,{\scriptsize(40)} \\
    Qwen3-VL-8B~\cite{bai2025qwen3vl} & 50.6\,{\scriptsize(223)} & 50.7\,{\scriptsize(179)} & 50.0\,{\scriptsize(44)} \\
    Qwen3-VL-235B-A22B~\cite{bai2025qwen3vl} & 64.6\,{\scriptsize(223)} & 65.9\,{\scriptsize(179)} & 56.6\,{\scriptsize(44)} \\
    Qwen3-Omni-30B-A3B~\cite{xu2025qwen3omni} & 54.5\,{\scriptsize(223)} & 54.1\,{\scriptsize(179)} & 54.9\,{\scriptsize(44)} \\
    InternVL3.5-8B~\cite{wang2025internvl} & 49.3\,{\scriptsize(223)} & 49.5\,{\scriptsize(179)} & 48.3\,{\scriptsize(44)} \\
    LLaVA-OneVision-7B~\cite{li2025onevision} & 48.1\,{\scriptsize(223)} & 48.4\,{\scriptsize(179)} & 47.7\,{\scriptsize(44)} \\
    OneLLM-7B~\cite{han2024onellm} & 52.1\,{\scriptsize(223)} & 53.2\,{\scriptsize(179)} & 52.2\,{\scriptsize(44)} \\
    OneLLM-7B, all views & 54.2\,{\scriptsize(223)} & 55.6\,{\scriptsize(179)} & 50.0\,{\scriptsize(44)} \\
    OneLLM-7B, audio only & 50.9\,{\scriptsize(223)} & 52.4\,{\scriptsize(179)} & 48.5\,{\scriptsize(44)} \\
    OneLLM-7B, head IMU only & 51.0\,{\scriptsize(223)} & 51.2\,{\scriptsize(179)} & 47.1\,{\scriptsize(44)} \\
    StreamingVLM-7B~\cite{xu2025streamingvlm} & 49.5\,{\scriptsize(223)} & 49.3\,{\scriptsize(179)} & 50.0\,{\scriptsize(44)} \\
    StreamingVLM-7B, all views & 49.9\,{\scriptsize(223)} & 50.4\,{\scriptsize(179)} & 48.2\,{\scriptsize(44)} \\
    VideoJev-4B~\cite{zhu2026videojev} & 49.6\,{\scriptsize(223)} & 49.5\,{\scriptsize(179)} & 50.0\,{\scriptsize(44)} \\
    VideoJev-4B, all views & 49.6\,{\scriptsize(223)} & 49.5\,{\scriptsize(179)} & 50.0\,{\scriptsize(44)} \\
    Gemini 3.1 Pro$^{\dagger *}$~\cite{google2026gemini31pro} & 60.3\,{\scriptsize(61)} & 64.5\,{\scriptsize(47)} & --\,{\scriptsize(14)} \\
    Gemini 3.8 Flash$^{\dagger *}$~\cite{google2026gemini38flash} & \underline{72.5}\,{\scriptsize(62)} & \underline{69.9}\,{\scriptsize(48)} & --\,{\scriptsize(14)} \\
    GPT-6.1 Sol$^{*}$~\cite{openai2026gpt61sol} & 66.8\,{\scriptsize(63)} & 67.7\,{\scriptsize(48)} & --\,{\scriptsize(15)} \\
    Claude Opus 5.5$^{*}$~\cite{anthropic2026opus55} & \textbf{75.5}\,{\scriptsize(63)} & \textbf{77.1}\,{\scriptsize(48)} & --\,{\scriptsize(15)} \\
    Claude Opus 5.5$^{\ddagger}$~\cite{anthropic2026opus55} & --\,{\scriptsize(19)} & --\,{\scriptsize(11)} & --\,{\scriptsize(8)} \\
    Claude Opus 5.5, guided$^{\ddagger}$~\cite{anthropic2026opus55} & --\,{\scriptsize(19)} & --\,{\scriptsize(11)} & --\,{\scriptsize(8)} \\
    Frozen Qwen3-Omni features (control)~\cite{xu2025qwen3omni} & 50.4\,{\scriptsize(223)} & 49.6\,{\scriptsize(179)} & 51.1\,{\scriptsize(44)} \\
    \omnisense{} head, + voice & 68.1\,{\scriptsize(223)} & 65.6\,{\scriptsize(179)} & \textbf{81.1}\,{\scriptsize(44)} \\
    \omnisense{} head, + sensors & 62.8\,{\scriptsize(223)} & 60.4\,{\scriptsize(179)} & \underline{76.1}\,{\scriptsize(44)} \\
    \bottomrule
  \end{tabular}\par\medskip
  \begin{tabular}{@{}lrrr@{}}
    \toprule
    \textbf{Corrected?} & All & Action & Spoken \\
    \midrule
    No video: text and session metadata & 53.8\,{\scriptsize(455)} & 54.1\,{\scriptsize(369)} & 52.1\,{\scriptsize(86)} \\
    No video: Qwen3-VL-235B, text only & 50.0\,{\scriptsize(455)} & 50.0\,{\scriptsize(369)} & 50.0\,{\scriptsize(86)} \\
    Human & 78.0\,{\scriptsize(100)} & 76.9\,{\scriptsize(90)} & --\,{\scriptsize(10)} \\
    Qwen3-VL-8B~\cite{bai2025qwen3vl} & 50.0\,{\scriptsize(455)} & 50.0\,{\scriptsize(369)} & 50.0\,{\scriptsize(86)} \\
    Qwen3-VL-235B-A22B~\cite{bai2025qwen3vl} & 50.4\,{\scriptsize(455)} & 50.5\,{\scriptsize(369)} & 50.0\,{\scriptsize(86)} \\
    Qwen3-Omni-30B-A3B~\cite{xu2025qwen3omni} & 50.2\,{\scriptsize(455)} & 49.7\,{\scriptsize(369)} & 52.1\,{\scriptsize(86)} \\
    InternVL3.5-8B~\cite{wang2025internvl} & 50.4\,{\scriptsize(455)} & 50.5\,{\scriptsize(369)} & 50.0\,{\scriptsize(86)} \\
    LLaVA-OneVision-7B~\cite{li2025onevision} & 51.0\,{\scriptsize(455)} & 51.9\,{\scriptsize(369)} & 48.0\,{\scriptsize(86)} \\
    OneLLM-7B~\cite{han2024onellm} & 50.0\,{\scriptsize(455)} & 50.0\,{\scriptsize(369)} & 50.0\,{\scriptsize(86)} \\
    OneLLM-7B, all views & 50.0\,{\scriptsize(455)} & 50.0\,{\scriptsize(369)} & 50.0\,{\scriptsize(86)} \\
    OneLLM-7B, audio only & 50.0\,{\scriptsize(455)} & 50.0\,{\scriptsize(369)} & 50.0\,{\scriptsize(86)} \\
    OneLLM-7B, head IMU only & 49.8\,{\scriptsize(455)} & 49.7\,{\scriptsize(369)} & 49.9\,{\scriptsize(86)} \\
    StreamingVLM-7B~\cite{xu2025streamingvlm} & 50.4\,{\scriptsize(455)} & 50.2\,{\scriptsize(369)} & 51.1\,{\scriptsize(86)} \\
    StreamingVLM-7B, all views & 48.7\,{\scriptsize(455)} & 48.9\,{\scriptsize(369)} & 48.3\,{\scriptsize(86)} \\
    VideoJev-4B~\cite{zhu2026videojev} & 50.8\,{\scriptsize(455)} & 50.6\,{\scriptsize(369)} & 51.5\,{\scriptsize(86)} \\
    VideoJev-4B, all views & 50.5\,{\scriptsize(455)} & 50.1\,{\scriptsize(369)} & \textbf{52.7}\,{\scriptsize(86)} \\
    Gemini 3.1 Pro$^{\dagger *}$~\cite{google2026gemini31pro} & 65.8\,{\scriptsize(129)} & 64.3\,{\scriptsize(104)} & --\,{\scriptsize(25)} \\
    Gemini 3.8 Flash$^{\dagger *}$~\cite{google2026gemini38flash} & 66.1\,{\scriptsize(109)} & \underline{64.9}\,{\scriptsize(89)} & --\,{\scriptsize(20)} \\
    GPT-6.1 Sol$^{*}$~\cite{openai2026gpt61sol} & \underline{66.6}\,{\scriptsize(129)} & \textbf{66.3}\,{\scriptsize(104)} & --\,{\scriptsize(25)} \\
    Claude Opus 5.5$^{*}$~\cite{anthropic2026opus55} & 55.9\,{\scriptsize(128)} & 56.6\,{\scriptsize(103)} & --\,{\scriptsize(25)} \\
    Claude Opus 5.5$^{\ddagger}$~\cite{anthropic2026opus55} & \textbf{76.7}\,{\scriptsize(30)} & --\,{\scriptsize(26)} & --\,{\scriptsize(4)} \\
    Claude Opus 5.5, guided$^{\ddagger}$~\cite{anthropic2026opus55} & 63.3\,{\scriptsize(30)} & --\,{\scriptsize(26)} & --\,{\scriptsize(4)} \\
    Frozen Qwen3-Omni features (control)~\cite{xu2025qwen3omni} & 48.7\,{\scriptsize(455)} & 48.0\,{\scriptsize(369)} & 51.4\,{\scriptsize(86)} \\
    \omnisense{} head, + voice & 50.9\,{\scriptsize(455)} & 51.9\,{\scriptsize(369)} & 46.3\,{\scriptsize(86)} \\
    \omnisense{} head, + sensors & 51.3\,{\scriptsize(455)} & 52.4\,{\scriptsize(369)} & 46.6\,{\scriptsize(86)} \\
    \bottomrule
  \end{tabular}\par\medskip
\end{table*}

%% file: sec/auto/supp_S5a.tex
\begin{table*}[!htbp]
  \centering
  \caption{\textbf{Chosen-answer balanced accuracy by observable mistake type.} Early tasks use the clean-negative reference and fixed audited category groups. Bold\,/\,underline: best\,/\,second-best among model rows whose own $95\%$ interval is above chance ($50$); a column with one such row has bold only. A dash marks a cell that does not apply or has fewer than $30$ questions; small numbers give $n$. Row markers as in \cref{tab:mk-main}.}
  \label{tab:supp-type}
  \scriptsize
  \setlength{\tabcolsep}{0.9pt}
  \begin{tabular}{@{}lrrrrrrrrrr@{}}
    \toprule
    \textbf{Anticipate} & All vs clean & \shortstack{Missing\\step} & \shortstack{Quantity or\\parameter} & \shortstack{Rule\\violation} & \shortstack{Slip or\\accident} & \shortstack{Wrong\\action} & \shortstack{Wrong\\object} & Wrong order & \shortstack{Wrong position\\or orientation} & Wrong state \\
    \midrule
    No video: text and session metadata & -- & -- & -- & -- & -- & -- & -- & -- & -- & -- \\
    No video: Qwen3-VL-235B, text only & 50.0\,{\scriptsize(1041)} & 50.0\,{\scriptsize(137)} & 50.0\,{\scriptsize(76)} & 50.0\,{\scriptsize(34)} & 50.0\,{\scriptsize(122)} & 50.0\,{\scriptsize(196)} & 50.0\,{\scriptsize(145)} & 50.0\,{\scriptsize(46)} & 50.0\,{\scriptsize(240)} & 50.0\,{\scriptsize(45)} \\
    Human & 65.8\,{\scriptsize(40)} & --\,{\scriptsize(2)} & --\,{\scriptsize(11)} & --\,{\scriptsize(2)} & --\,{\scriptsize(3)} & --\,{\scriptsize(4)} & --\,{\scriptsize(10)} & --\,{\scriptsize(1)} & --\,{\scriptsize(5)} & --\,{\scriptsize(2)}  \\
    Qwen3-VL-8B~\cite{bai2025qwen3vl} & 50.0\,{\scriptsize(1041)} & 50.0\,{\scriptsize(137)} & 50.0\,{\scriptsize(76)} & 50.0\,{\scriptsize(34)} & 50.0\,{\scriptsize(122)} & 50.0\,{\scriptsize(196)} & 50.0\,{\scriptsize(145)} & 50.0\,{\scriptsize(46)} & 50.0\,{\scriptsize(240)} & 50.0\,{\scriptsize(45)} \\
    Qwen3-VL-235B-A22B~\cite{bai2025qwen3vl} & 50.0\,{\scriptsize(1041)} & 50.0\,{\scriptsize(137)} & 50.0\,{\scriptsize(76)} & 50.0\,{\scriptsize(34)} & 50.0\,{\scriptsize(122)} & 50.0\,{\scriptsize(196)} & 50.0\,{\scriptsize(145)} & 50.0\,{\scriptsize(46)} & 50.0\,{\scriptsize(240)} & 50.0\,{\scriptsize(45)} \\
    Qwen3-Omni-30B-A3B~\cite{xu2025qwen3omni} & \underline{51.9}\,{\scriptsize(1041)} & 48.8\,{\scriptsize(137)} & 56.4\,{\scriptsize(76)} & 50.0\,{\scriptsize(34)} & 55.3\,{\scriptsize(122)} & 49.8\,{\scriptsize(196)} & 49.6\,{\scriptsize(145)} & 48.4\,{\scriptsize(46)} & 53.1\,{\scriptsize(240)} & 59.4\,{\scriptsize(45)} \\
    InternVL3.5-8B~\cite{wang2025internvl} & 49.6\,{\scriptsize(1041)} & 50.3\,{\scriptsize(137)} & 46.4\,{\scriptsize(76)} & 53.3\,{\scriptsize(34)} & 54.3\,{\scriptsize(122)} & 47.4\,{\scriptsize(196)} & 51.0\,{\scriptsize(145)} & 47.3\,{\scriptsize(46)} & 48.7\,{\scriptsize(240)} & 50.0\,{\scriptsize(45)} \\
    LLaVA-OneVision-7B~\cite{li2025onevision} & 50.0\,{\scriptsize(1041)} & 50.0\,{\scriptsize(137)} & 50.0\,{\scriptsize(76)} & 50.0\,{\scriptsize(34)} & 50.0\,{\scriptsize(122)} & 50.0\,{\scriptsize(196)} & 50.0\,{\scriptsize(145)} & 50.0\,{\scriptsize(46)} & 50.0\,{\scriptsize(240)} & 50.0\,{\scriptsize(45)} \\
    OneLLM-7B~\cite{han2024onellm} & 50.0\,{\scriptsize(1041)} & 50.0\,{\scriptsize(137)} & 50.0\,{\scriptsize(76)} & 50.0\,{\scriptsize(34)} & 50.0\,{\scriptsize(122)} & 50.0\,{\scriptsize(196)} & 50.0\,{\scriptsize(145)} & 50.0\,{\scriptsize(46)} & 50.0\,{\scriptsize(240)} & 50.0\,{\scriptsize(45)} \\
    OneLLM-7B, all views & 50.0\,{\scriptsize(1041)} & 50.0\,{\scriptsize(137)} & 50.0\,{\scriptsize(76)} & 50.0\,{\scriptsize(34)} & 50.0\,{\scriptsize(122)} & 50.0\,{\scriptsize(196)} & 50.0\,{\scriptsize(145)} & 50.0\,{\scriptsize(46)} & 50.0\,{\scriptsize(240)} & 50.0\,{\scriptsize(45)} \\
    OneLLM-7B, audio only & 50.0\,{\scriptsize(1041)} & 50.0\,{\scriptsize(137)} & 50.0\,{\scriptsize(76)} & 50.0\,{\scriptsize(34)} & 50.0\,{\scriptsize(122)} & 50.0\,{\scriptsize(196)} & 50.0\,{\scriptsize(145)} & 50.0\,{\scriptsize(46)} & 50.0\,{\scriptsize(240)} & 50.0\,{\scriptsize(45)} \\
    OneLLM-7B, head IMU only & 50.4\,{\scriptsize(1039)} & 53.1\,{\scriptsize(137)} & 44.0\,{\scriptsize(74)} & 60.0\,{\scriptsize(34)} & \textbf{57.0}\,{\scriptsize(122)} & 46.9\,{\scriptsize(196)} & 47.2\,{\scriptsize(145)} & 56.5\,{\scriptsize(46)} & 48.8\,{\scriptsize(240)} & 51.1\,{\scriptsize(45)} \\
    StreamingVLM-7B~\cite{xu2025streamingvlm} & 50.3\,{\scriptsize(1041)} & 50.0\,{\scriptsize(137)} & 52.9\,{\scriptsize(76)} & 50.0\,{\scriptsize(34)} & 50.0\,{\scriptsize(122)} & 50.0\,{\scriptsize(196)} & 50.0\,{\scriptsize(145)} & 50.0\,{\scriptsize(46)} & 50.0\,{\scriptsize(240)} & 50.0\,{\scriptsize(45)} \\
    StreamingVLM-7B, all views & 51.1\,{\scriptsize(1041)} & 50.0\,{\scriptsize(137)} & 52.9\,{\scriptsize(76)} & 50.0\,{\scriptsize(34)} & 52.1\,{\scriptsize(122)} & 50.8\,{\scriptsize(196)} & 50.0\,{\scriptsize(145)} & 46.9\,{\scriptsize(46)} & 53.0\,{\scriptsize(240)} & 50.0\,{\scriptsize(45)} \\
    VideoJev-4B~\cite{zhu2026videojev} & 50.6\,{\scriptsize(1041)} & 48.7\,{\scriptsize(137)} & \textbf{58.8}\,{\scriptsize(76)} & 55.1\,{\scriptsize(34)} & 42.1\,{\scriptsize(122)} & 57.3\,{\scriptsize(196)} & 51.2\,{\scriptsize(145)} & 54.7\,{\scriptsize(46)} & 49.8\,{\scriptsize(240)} & 45.4\,{\scriptsize(45)} \\
    VideoJev-4B, all views & 52.1\,{\scriptsize(1041)} & 46.7\,{\scriptsize(137)} & 51.2\,{\scriptsize(76)} & 50.4\,{\scriptsize(34)} & 57.8\,{\scriptsize(122)} & 56.3\,{\scriptsize(196)} & 55.1\,{\scriptsize(145)} & 39.5\,{\scriptsize(46)} & 52.0\,{\scriptsize(240)} & 57.4\,{\scriptsize(45)} \\
    Gemini 3.1 Pro$^{\dagger *}$~\cite{google2026gemini31pro} & \textbf{53.7}\,{\scriptsize(307)} & 53.8\,{\scriptsize(46)} & --\,{\scriptsize(28)} & --\,{\scriptsize(10)} & 50.1\,{\scriptsize(39)} & 50.1\,{\scriptsize(52)} & 60.0\,{\scriptsize(44)} & --\,{\scriptsize(11)} & \underline{56.0}\,{\scriptsize(67)} & --\,{\scriptsize(10)} \\
    Gemini 3.8 Flash$^{\dagger *}$~\cite{google2026gemini38flash} & 51.3\,{\scriptsize(306)} & 49.2\,{\scriptsize(46)} & --\,{\scriptsize(28)} & --\,{\scriptsize(10)} & 47.6\,{\scriptsize(39)} & 56.5\,{\scriptsize(51)} & 53.0\,{\scriptsize(45)} & --\,{\scriptsize(11)} & 50.9\,{\scriptsize(66)} & --\,{\scriptsize(10)} \\
    GPT-6.1 Sol$^{*}$~\cite{openai2026gpt61sol} & 50.3\,{\scriptsize(309)} & 51.0\,{\scriptsize(46)} & --\,{\scriptsize(28)} & --\,{\scriptsize(10)} & 45.2\,{\scriptsize(40)} & 57.4\,{\scriptsize(52)} & 53.0\,{\scriptsize(45)} & --\,{\scriptsize(11)} & 48.8\,{\scriptsize(67)} & --\,{\scriptsize(10)} \\
    Claude Opus 5.5$^{*}$~\cite{anthropic2026opus55} & 49.9\,{\scriptsize(309)} & 50.0\,{\scriptsize(46)} & --\,{\scriptsize(28)} & --\,{\scriptsize(10)} & 52.6\,{\scriptsize(40)} & 50.0\,{\scriptsize(52)} & 48.0\,{\scriptsize(45)} & --\,{\scriptsize(11)} & 50.0\,{\scriptsize(67)} & --\,{\scriptsize(10)} \\
    Claude Opus 5.5$^{\ddagger}$~\cite{anthropic2026opus55} & 50.0\,{\scriptsize(31)} & --\,{\scriptsize(2)} & --\,{\scriptsize(3)} & --\,{\scriptsize(2)} & --\,{\scriptsize(3)} & --\,{\scriptsize(5)} & --\,{\scriptsize(6)} & --\,{\scriptsize(1)} & --\,{\scriptsize(7)} & --\,{\scriptsize(2)} \\
    Claude Opus 5.5, guided$^{\ddagger}$~\cite{anthropic2026opus55} & 50.0\,{\scriptsize(31)} & --\,{\scriptsize(2)} & --\,{\scriptsize(3)} & --\,{\scriptsize(2)} & --\,{\scriptsize(3)} & --\,{\scriptsize(5)} & --\,{\scriptsize(6)} & --\,{\scriptsize(1)} & --\,{\scriptsize(7)} & --\,{\scriptsize(2)} \\
    Frozen Qwen3-Omni features (control)~\cite{xu2025qwen3omni} & 53.0\,{\scriptsize(1041)} & 46.3\,{\scriptsize(137)} & 54.8\,{\scriptsize(76)} & 54.9\,{\scriptsize(34)} & 45.4\,{\scriptsize(122)} & 52.7\,{\scriptsize(196)} & 55.9\,{\scriptsize(145)} & 43.5\,{\scriptsize(46)} & \textbf{58.1}\,{\scriptsize(240)} & 51.9\,{\scriptsize(45)} \\
    \omnisense{} head, + voice & 49.0\,{\scriptsize(1041)} & 34.7\,{\scriptsize(137)} & 53.8\,{\scriptsize(76)} & 53.0\,{\scriptsize(34)} & 44.5\,{\scriptsize(122)} & 49.9\,{\scriptsize(196)} & 52.9\,{\scriptsize(145)} & 50.7\,{\scriptsize(46)} & 51.5\,{\scriptsize(240)} & 55.0\,{\scriptsize(45)} \\
    \omnisense{} head, + sensors & 49.2\,{\scriptsize(1041)} & 56.2\,{\scriptsize(137)} & 52.5\,{\scriptsize(76)} & 41.6\,{\scriptsize(34)} & 46.4\,{\scriptsize(122)} & 44.3\,{\scriptsize(196)} & 37.9\,{\scriptsize(145)} & \textbf{70.8}\,{\scriptsize(46)} & 50.7\,{\scriptsize(240)} & 64.0\,{\scriptsize(45)} \\
    \bottomrule
  \end{tabular}\par\medskip
  \begin{tabular}{@{}lrrrrrrrrrr@{}}
    \toprule
    \textbf{Detect} & All vs clean & \shortstack{Missing\\step} & \shortstack{Quantity or\\parameter} & \shortstack{Rule\\violation} & \shortstack{Slip or\\accident} & \shortstack{Wrong\\action} & \shortstack{Wrong\\object} & Wrong order & \shortstack{Wrong position\\or orientation} & Wrong state \\
    \midrule
    No video: text and session metadata & -- & -- & -- & -- & -- & -- & -- & -- & -- & -- \\
    No video: Qwen3-VL-235B, text only & 50.0\,{\scriptsize(394)} & 50.0\,{\scriptsize(49)} & --\,{\scriptsize(24)} & --\,{\scriptsize(14)} & 50.0\,{\scriptsize(41)} & 50.0\,{\scriptsize(79)} & 50.0\,{\scriptsize(62)} & --\,{\scriptsize(18)} & 50.0\,{\scriptsize(87)} & --\,{\scriptsize(20)} \\
    Human & 75.7\,{\scriptsize(48)} & --\,{\scriptsize(8)} & --\,{\scriptsize(3)} & --\,{\scriptsize(4)} & --\,{\scriptsize(4)} & --\,{\scriptsize(7)} & --\,{\scriptsize(3)} & -- & --\,{\scriptsize(15)} & --\,{\scriptsize(4)}  \\
    Qwen3-VL-8B~\cite{bai2025qwen3vl} & 50.0\,{\scriptsize(394)} & 50.0\,{\scriptsize(49)} & --\,{\scriptsize(24)} & --\,{\scriptsize(14)} & 50.0\,{\scriptsize(41)} & 50.0\,{\scriptsize(79)} & 50.0\,{\scriptsize(62)} & --\,{\scriptsize(18)} & 50.0\,{\scriptsize(87)} & --\,{\scriptsize(20)} \\
    Qwen3-VL-235B-A22B~\cite{bai2025qwen3vl} & 50.0\,{\scriptsize(394)} & 50.0\,{\scriptsize(49)} & --\,{\scriptsize(24)} & --\,{\scriptsize(14)} & 50.0\,{\scriptsize(41)} & 50.0\,{\scriptsize(79)} & 50.0\,{\scriptsize(62)} & --\,{\scriptsize(18)} & 50.0\,{\scriptsize(87)} & --\,{\scriptsize(20)} \\
    Qwen3-Omni-30B-A3B~\cite{xu2025qwen3omni} & 50.0\,{\scriptsize(394)} & 50.0\,{\scriptsize(49)} & --\,{\scriptsize(24)} & --\,{\scriptsize(14)} & 53.3\,{\scriptsize(41)} & 47.1\,{\scriptsize(79)} & 52.0\,{\scriptsize(62)} & --\,{\scriptsize(18)} & 50.8\,{\scriptsize(87)} & --\,{\scriptsize(20)} \\
    InternVL3.5-8B~\cite{wang2025internvl} & 50.5\,{\scriptsize(394)} & 51.0\,{\scriptsize(49)} & --\,{\scriptsize(24)} & --\,{\scriptsize(14)} & 53.3\,{\scriptsize(41)} & 50.0\,{\scriptsize(79)} & 50.0\,{\scriptsize(62)} & --\,{\scriptsize(18)} & 50.0\,{\scriptsize(87)} & --\,{\scriptsize(20)} \\
    LLaVA-OneVision-7B~\cite{li2025onevision} & 50.0\,{\scriptsize(394)} & 50.0\,{\scriptsize(49)} & --\,{\scriptsize(24)} & --\,{\scriptsize(14)} & 50.0\,{\scriptsize(41)} & 50.0\,{\scriptsize(79)} & 50.0\,{\scriptsize(62)} & --\,{\scriptsize(18)} & 50.0\,{\scriptsize(87)} & --\,{\scriptsize(20)} \\
    OneLLM-7B~\cite{han2024onellm} & 50.0\,{\scriptsize(394)} & 50.0\,{\scriptsize(49)} & --\,{\scriptsize(24)} & --\,{\scriptsize(14)} & 50.0\,{\scriptsize(41)} & 50.0\,{\scriptsize(79)} & 50.0\,{\scriptsize(62)} & --\,{\scriptsize(18)} & 50.0\,{\scriptsize(87)} & --\,{\scriptsize(20)} \\
    OneLLM-7B, all views & 50.0\,{\scriptsize(394)} & 50.0\,{\scriptsize(49)} & --\,{\scriptsize(24)} & --\,{\scriptsize(14)} & 50.0\,{\scriptsize(41)} & 50.0\,{\scriptsize(79)} & 50.0\,{\scriptsize(62)} & --\,{\scriptsize(18)} & 50.0\,{\scriptsize(87)} & --\,{\scriptsize(20)} \\
    OneLLM-7B, audio only & 50.0\,{\scriptsize(394)} & 50.0\,{\scriptsize(49)} & --\,{\scriptsize(24)} & --\,{\scriptsize(14)} & 50.0\,{\scriptsize(41)} & 50.0\,{\scriptsize(79)} & 50.0\,{\scriptsize(62)} & --\,{\scriptsize(18)} & 50.0\,{\scriptsize(87)} & --\,{\scriptsize(20)} \\
    OneLLM-7B, head IMU only & 53.2\,{\scriptsize(394)} & 51.9\,{\scriptsize(49)} & --\,{\scriptsize(24)} & --\,{\scriptsize(14)} & 56.2\,{\scriptsize(41)} & 54.3\,{\scriptsize(79)} & 50.6\,{\scriptsize(62)} & --\,{\scriptsize(18)} & 46.3\,{\scriptsize(87)} & --\,{\scriptsize(20)} \\
    StreamingVLM-7B~\cite{xu2025streamingvlm} & 50.0\,{\scriptsize(394)} & 50.0\,{\scriptsize(49)} & --\,{\scriptsize(24)} & --\,{\scriptsize(14)} & 50.0\,{\scriptsize(41)} & 50.0\,{\scriptsize(79)} & 50.0\,{\scriptsize(62)} & --\,{\scriptsize(18)} & 50.0\,{\scriptsize(87)} & --\,{\scriptsize(20)} \\
    StreamingVLM-7B, all views & 50.0\,{\scriptsize(394)} & 50.0\,{\scriptsize(49)} & --\,{\scriptsize(24)} & --\,{\scriptsize(14)} & 50.0\,{\scriptsize(41)} & 50.0\,{\scriptsize(79)} & 50.0\,{\scriptsize(62)} & --\,{\scriptsize(18)} & 50.0\,{\scriptsize(87)} & --\,{\scriptsize(20)} \\
    VideoJev-4B~\cite{zhu2026videojev} & 50.9\,{\scriptsize(394)} & 51.0\,{\scriptsize(49)} & --\,{\scriptsize(24)} & --\,{\scriptsize(14)} & 50.0\,{\scriptsize(41)} & 50.0\,{\scriptsize(79)} & 58.0\,{\scriptsize(62)} & --\,{\scriptsize(18)} & 49.1\,{\scriptsize(87)} & --\,{\scriptsize(20)} \\
    VideoJev-4B, all views & 50.0\,{\scriptsize(394)} & 50.0\,{\scriptsize(49)} & --\,{\scriptsize(24)} & --\,{\scriptsize(14)} & 50.0\,{\scriptsize(41)} & 50.0\,{\scriptsize(79)} & 50.0\,{\scriptsize(62)} & --\,{\scriptsize(18)} & 50.0\,{\scriptsize(87)} & --\,{\scriptsize(20)} \\
    Gemini 3.1 Pro$^{\dagger *}$~\cite{google2026gemini31pro} & 52.7\,{\scriptsize(111)} & --\,{\scriptsize(17)} & --\,{\scriptsize(7)} & --\,{\scriptsize(4)} & --\,{\scriptsize(15)} & --\,{\scriptsize(17)} & --\,{\scriptsize(13)} & --\,{\scriptsize(10)} & --\,{\scriptsize(24)} & --\,{\scriptsize(4)} \\
    Gemini 3.8 Flash$^{\dagger *}$~\cite{google2026gemini38flash} & 50.3\,{\scriptsize(112)} & --\,{\scriptsize(17)} & --\,{\scriptsize(7)} & --\,{\scriptsize(4)} & --\,{\scriptsize(15)} & --\,{\scriptsize(17)} & --\,{\scriptsize(13)} & --\,{\scriptsize(10)} & --\,{\scriptsize(25)} & --\,{\scriptsize(4)} \\
    GPT-6.1 Sol$^{*}$~\cite{openai2026gpt61sol} & 51.2\,{\scriptsize(111)} & --\,{\scriptsize(17)} & --\,{\scriptsize(7)} & --\,{\scriptsize(4)} & --\,{\scriptsize(14)} & --\,{\scriptsize(17)} & --\,{\scriptsize(13)} & --\,{\scriptsize(10)} & --\,{\scriptsize(25)} & --\,{\scriptsize(4)} \\
    Claude Opus 5.5$^{*}$~\cite{anthropic2026opus55} & 50.0\,{\scriptsize(112)} & --\,{\scriptsize(17)} & --\,{\scriptsize(7)} & --\,{\scriptsize(4)} & --\,{\scriptsize(15)} & --\,{\scriptsize(17)} & --\,{\scriptsize(13)} & --\,{\scriptsize(10)} & --\,{\scriptsize(25)} & --\,{\scriptsize(4)} \\
    Claude Opus 5.5$^{\ddagger}$~\cite{anthropic2026opus55} & --\,{\scriptsize(26)} & --\,{\scriptsize(5)} & --\,{\scriptsize(2)} & --\,{\scriptsize(2)} & --\,{\scriptsize(2)} & --\,{\scriptsize(3)} & --\,{\scriptsize(3)} & -- & --\,{\scriptsize(6)} & --\,{\scriptsize(3)} \\
    Claude Opus 5.5, guided$^{\ddagger}$~\cite{anthropic2026opus55} & --\,{\scriptsize(26)} & --\,{\scriptsize(5)} & --\,{\scriptsize(2)} & --\,{\scriptsize(2)} & --\,{\scriptsize(2)} & --\,{\scriptsize(3)} & --\,{\scriptsize(3)} & -- & --\,{\scriptsize(6)} & --\,{\scriptsize(3)} \\
    Frozen Qwen3-Omni features (control)~\cite{xu2025qwen3omni} & 49.9\,{\scriptsize(394)} & 42.7\,{\scriptsize(49)} & --\,{\scriptsize(24)} & --\,{\scriptsize(14)} & 52.6\,{\scriptsize(41)} & 47.4\,{\scriptsize(79)} & 54.5\,{\scriptsize(62)} & --\,{\scriptsize(18)} & 52.4\,{\scriptsize(87)} & --\,{\scriptsize(20)} \\
    \omnisense{} head, + voice & 46.6\,{\scriptsize(394)} & 37.5\,{\scriptsize(49)} & --\,{\scriptsize(24)} & --\,{\scriptsize(14)} & 51.2\,{\scriptsize(41)} & 53.6\,{\scriptsize(79)} & 49.7\,{\scriptsize(62)} & --\,{\scriptsize(18)} & 46.1\,{\scriptsize(87)} & --\,{\scriptsize(20)} \\
    \omnisense{} head, + sensors & 47.4\,{\scriptsize(394)} & 50.8\,{\scriptsize(49)} & --\,{\scriptsize(24)} & --\,{\scriptsize(14)} & 38.8\,{\scriptsize(41)} & 43.8\,{\scriptsize(79)} & 43.1\,{\scriptsize(62)} & --\,{\scriptsize(18)} & 52.5\,{\scriptsize(87)} & --\,{\scriptsize(20)} \\
    \bottomrule
  \end{tabular}\par\medskip
\end{table*}
\begin{table*}[!htbp]
  \centering
  \caption{\textbf{Chosen-answer balanced accuracy by observable mistake type (continued).}}
  \scriptsize
  \setlength{\tabcolsep}{0.9pt}
  \begin{tabular}{@{}lrrrrrrrrrr@{}}
    \toprule
    \textbf{Who responded first?} & All & \shortstack{Missing\\step} & \shortstack{Quantity or\\parameter} & \shortstack{Rule\\violation} & \shortstack{Slip or\\accident} & \shortstack{Wrong\\action} & \shortstack{Wrong\\object} & Wrong order & \shortstack{Wrong position\\or orientation} & Wrong state \\
    \midrule
    No video: text and session metadata & 57.6\,{\scriptsize(223)} & --\,{\scriptsize(23)} & --\,{\scriptsize(11)} & --\,{\scriptsize(5)} & --\,{\scriptsize(24)} & 55.9\,{\scriptsize(47)} & 58.2\,{\scriptsize(34)} & --\,{\scriptsize(10)} & 39.7\,{\scriptsize(59)} & --\,{\scriptsize(10)} \\
    No video: Qwen3-VL-235B, text only & 53.3\,{\scriptsize(223)} & --\,{\scriptsize(23)} & --\,{\scriptsize(11)} & --\,{\scriptsize(5)} & --\,{\scriptsize(24)} & 52.7\,{\scriptsize(47)} & 57.9\,{\scriptsize(34)} & --\,{\scriptsize(10)} & 53.3\,{\scriptsize(59)} & --\,{\scriptsize(10)} \\
    Human & 81.0\,{\scriptsize(95)} & --\,{\scriptsize(10)} & --\,{\scriptsize(5)} & -- & --\,{\scriptsize(10)} & --\,{\scriptsize(20)} & --\,{\scriptsize(15)} & --\,{\scriptsize(5)} & 77.5\,{\scriptsize(30)} & --  \\
    Qwen3-VL-8B~\cite{bai2025qwen3vl} & 50.6\,{\scriptsize(223)} & --\,{\scriptsize(23)} & --\,{\scriptsize(11)} & --\,{\scriptsize(5)} & --\,{\scriptsize(24)} & 50.0\,{\scriptsize(47)} & 50.0\,{\scriptsize(34)} & --\,{\scriptsize(10)} & 50.0\,{\scriptsize(59)} & --\,{\scriptsize(10)} \\
    Qwen3-VL-235B-A22B~\cite{bai2025qwen3vl} & 64.6\,{\scriptsize(223)} & --\,{\scriptsize(23)} & --\,{\scriptsize(11)} & --\,{\scriptsize(5)} & --\,{\scriptsize(24)} & 54.2\,{\scriptsize(47)} & 64.7\,{\scriptsize(34)} & --\,{\scriptsize(10)} & 57.8\,{\scriptsize(59)} & --\,{\scriptsize(10)} \\
    Qwen3-Omni-30B-A3B~\cite{xu2025qwen3omni} & 54.5\,{\scriptsize(223)} & --\,{\scriptsize(23)} & --\,{\scriptsize(11)} & --\,{\scriptsize(5)} & --\,{\scriptsize(24)} & 47.3\,{\scriptsize(47)} & 60.7\,{\scriptsize(34)} & --\,{\scriptsize(10)} & 56.1\,{\scriptsize(59)} & --\,{\scriptsize(10)} \\
    InternVL3.5-8B~\cite{wang2025internvl} & 49.3\,{\scriptsize(223)} & --\,{\scriptsize(23)} & --\,{\scriptsize(11)} & --\,{\scriptsize(5)} & --\,{\scriptsize(24)} & 50.0\,{\scriptsize(47)} & 50.0\,{\scriptsize(34)} & --\,{\scriptsize(10)} & 48.9\,{\scriptsize(59)} & --\,{\scriptsize(10)} \\
    LLaVA-OneVision-7B~\cite{li2025onevision} & 48.1\,{\scriptsize(223)} & --\,{\scriptsize(23)} & --\,{\scriptsize(11)} & --\,{\scriptsize(5)} & --\,{\scriptsize(24)} & 41.0\,{\scriptsize(47)} & 46.1\,{\scriptsize(34)} & --\,{\scriptsize(10)} & 45.2\,{\scriptsize(59)} & --\,{\scriptsize(10)} \\
    OneLLM-7B~\cite{han2024onellm} & 52.1\,{\scriptsize(223)} & --\,{\scriptsize(23)} & --\,{\scriptsize(11)} & --\,{\scriptsize(5)} & --\,{\scriptsize(24)} & 49.7\,{\scriptsize(47)} & 66.1\,{\scriptsize(34)} & --\,{\scriptsize(10)} & 49.7\,{\scriptsize(59)} & --\,{\scriptsize(10)} \\
    OneLLM-7B, all views & 54.2\,{\scriptsize(223)} & --\,{\scriptsize(23)} & --\,{\scriptsize(11)} & --\,{\scriptsize(5)} & --\,{\scriptsize(24)} & 51.0\,{\scriptsize(47)} & 57.2\,{\scriptsize(34)} & --\,{\scriptsize(10)} & 54.8\,{\scriptsize(59)} & --\,{\scriptsize(10)} \\
    OneLLM-7B, audio only & 50.9\,{\scriptsize(223)} & --\,{\scriptsize(23)} & --\,{\scriptsize(11)} & --\,{\scriptsize(5)} & --\,{\scriptsize(24)} & 49.5\,{\scriptsize(47)} & 57.7\,{\scriptsize(34)} & --\,{\scriptsize(10)} & 51.4\,{\scriptsize(59)} & --\,{\scriptsize(10)} \\
    OneLLM-7B, head IMU only & 51.0\,{\scriptsize(223)} & --\,{\scriptsize(23)} & --\,{\scriptsize(11)} & --\,{\scriptsize(5)} & --\,{\scriptsize(24)} & 43.9\,{\scriptsize(47)} & 46.7\,{\scriptsize(34)} & --\,{\scriptsize(10)} & 53.3\,{\scriptsize(59)} & --\,{\scriptsize(10)} \\
    StreamingVLM-7B~\cite{xu2025streamingvlm} & 49.5\,{\scriptsize(223)} & --\,{\scriptsize(23)} & --\,{\scriptsize(11)} & --\,{\scriptsize(5)} & --\,{\scriptsize(24)} & 48.2\,{\scriptsize(47)} & 53.3\,{\scriptsize(34)} & --\,{\scriptsize(10)} & 48.9\,{\scriptsize(59)} & --\,{\scriptsize(10)} \\
    StreamingVLM-7B, all views & 49.9\,{\scriptsize(223)} & --\,{\scriptsize(23)} & --\,{\scriptsize(11)} & --\,{\scriptsize(5)} & --\,{\scriptsize(24)} & 48.2\,{\scriptsize(47)} & 53.3\,{\scriptsize(34)} & --\,{\scriptsize(10)} & 51.7\,{\scriptsize(59)} & --\,{\scriptsize(10)} \\
    VideoJev-4B~\cite{zhu2026videojev} & 49.6\,{\scriptsize(223)} & --\,{\scriptsize(23)} & --\,{\scriptsize(11)} & --\,{\scriptsize(5)} & --\,{\scriptsize(24)} & 50.0\,{\scriptsize(47)} & 50.0\,{\scriptsize(34)} & --\,{\scriptsize(10)} & 48.9\,{\scriptsize(59)} & --\,{\scriptsize(10)} \\
    VideoJev-4B, all views & 49.6\,{\scriptsize(223)} & --\,{\scriptsize(23)} & --\,{\scriptsize(11)} & --\,{\scriptsize(5)} & --\,{\scriptsize(24)} & 50.0\,{\scriptsize(47)} & 50.0\,{\scriptsize(34)} & --\,{\scriptsize(10)} & 48.9\,{\scriptsize(59)} & --\,{\scriptsize(10)} \\
    Gemini 3.1 Pro$^{\dagger *}$~\cite{google2026gemini31pro} & 60.3\,{\scriptsize(61)} & --\,{\scriptsize(2)} & --\,{\scriptsize(2)} & --\,{\scriptsize(5)} & --\,{\scriptsize(5)} & --\,{\scriptsize(16)} & --\,{\scriptsize(10)} & --\,{\scriptsize(3)} & --\,{\scriptsize(15)} & --\,{\scriptsize(3)} \\
    Gemini 3.8 Flash$^{\dagger *}$~\cite{google2026gemini38flash} & \underline{72.5}\,{\scriptsize(62)} & --\,{\scriptsize(3)} & --\,{\scriptsize(2)} & --\,{\scriptsize(5)} & --\,{\scriptsize(5)} & --\,{\scriptsize(16)} & --\,{\scriptsize(10)} & --\,{\scriptsize(3)} & --\,{\scriptsize(15)} & --\,{\scriptsize(3)} \\
    GPT-6.1 Sol$^{*}$~\cite{openai2026gpt61sol} & 66.8\,{\scriptsize(63)} & --\,{\scriptsize(3)} & --\,{\scriptsize(2)} & --\,{\scriptsize(5)} & --\,{\scriptsize(5)} & --\,{\scriptsize(16)} & --\,{\scriptsize(10)} & --\,{\scriptsize(4)} & --\,{\scriptsize(15)} & --\,{\scriptsize(3)} \\
    Claude Opus 5.5$^{*}$~\cite{anthropic2026opus55} & \textbf{75.5}\,{\scriptsize(63)} & --\,{\scriptsize(3)} & --\,{\scriptsize(2)} & --\,{\scriptsize(5)} & --\,{\scriptsize(5)} & --\,{\scriptsize(16)} & --\,{\scriptsize(10)} & --\,{\scriptsize(4)} & --\,{\scriptsize(15)} & --\,{\scriptsize(3)} \\
    Claude Opus 5.5$^{\ddagger}$~\cite{anthropic2026opus55} & --\,{\scriptsize(19)} & --\,{\scriptsize(2)} & --\,{\scriptsize(1)} & -- & --\,{\scriptsize(2)} & --\,{\scriptsize(4)} & --\,{\scriptsize(3)} & --\,{\scriptsize(1)} & --\,{\scriptsize(6)} & -- \\
    Claude Opus 5.5, guided$^{\ddagger}$~\cite{anthropic2026opus55} & --\,{\scriptsize(19)} & --\,{\scriptsize(2)} & --\,{\scriptsize(1)} & -- & --\,{\scriptsize(2)} & --\,{\scriptsize(4)} & --\,{\scriptsize(3)} & --\,{\scriptsize(1)} & --\,{\scriptsize(6)} & -- \\
    Frozen Qwen3-Omni features (control)~\cite{xu2025qwen3omni} & 50.4\,{\scriptsize(223)} & --\,{\scriptsize(23)} & --\,{\scriptsize(11)} & --\,{\scriptsize(5)} & --\,{\scriptsize(24)} & 41.7\,{\scriptsize(47)} & 60.9\,{\scriptsize(34)} & --\,{\scriptsize(10)} & 39.3\,{\scriptsize(59)} & --\,{\scriptsize(10)} \\
    \omnisense{} head, + voice & 68.1\,{\scriptsize(223)} & --\,{\scriptsize(23)} & --\,{\scriptsize(11)} & --\,{\scriptsize(5)} & --\,{\scriptsize(24)} & 64.8\,{\scriptsize(47)} & 66.3\,{\scriptsize(34)} & --\,{\scriptsize(10)} & 77.6\,{\scriptsize(59)} & --\,{\scriptsize(10)} \\
    \omnisense{} head, + sensors & 62.8\,{\scriptsize(223)} & --\,{\scriptsize(23)} & --\,{\scriptsize(11)} & --\,{\scriptsize(5)} & --\,{\scriptsize(24)} & 65.6\,{\scriptsize(47)} & 67.5\,{\scriptsize(34)} & --\,{\scriptsize(10)} & 56.2\,{\scriptsize(59)} & --\,{\scriptsize(10)} \\
    \bottomrule
  \end{tabular}\par\medskip
  \begin{tabular}{@{}lrrrrrrrrrr@{}}
    \toprule
    \textbf{Corrected?} & All & \shortstack{Missing\\step} & \shortstack{Quantity or\\parameter} & \shortstack{Rule\\violation} & \shortstack{Slip or\\accident} & \shortstack{Wrong\\action} & \shortstack{Wrong\\object} & Wrong order & \shortstack{Wrong position\\or orientation} & Wrong state \\
    \midrule
    No video: text and session metadata & 53.8\,{\scriptsize(455)} & 54.9\,{\scriptsize(51)} & --\,{\scriptsize(25)} & --\,{\scriptsize(10)} & 53.6\,{\scriptsize(41)} & 56.4\,{\scriptsize(89)} & 51.8\,{\scriptsize(71)} & --\,{\scriptsize(24)} & 51.3\,{\scriptsize(123)} & --\,{\scriptsize(21)} \\
    No video: Qwen3-VL-235B, text only & 50.0\,{\scriptsize(455)} & 50.0\,{\scriptsize(51)} & --\,{\scriptsize(25)} & --\,{\scriptsize(10)} & 50.0\,{\scriptsize(41)} & 50.0\,{\scriptsize(89)} & 50.0\,{\scriptsize(71)} & --\,{\scriptsize(24)} & 50.0\,{\scriptsize(123)} & --\,{\scriptsize(21)} \\
    Human & 78.0\,{\scriptsize(100)} & --\,{\scriptsize(13)} & -- & --\,{\scriptsize(5)} & --\,{\scriptsize(2)} & --\,{\scriptsize(9)} & --\,{\scriptsize(7)} & --\,{\scriptsize(2)} & 80.6\,{\scriptsize(41)} & --\,{\scriptsize(21)}  \\
    Qwen3-VL-8B~\cite{bai2025qwen3vl} & 50.0\,{\scriptsize(455)} & 50.0\,{\scriptsize(51)} & --\,{\scriptsize(25)} & --\,{\scriptsize(10)} & 50.0\,{\scriptsize(41)} & 50.0\,{\scriptsize(89)} & 50.0\,{\scriptsize(71)} & --\,{\scriptsize(24)} & 50.0\,{\scriptsize(123)} & --\,{\scriptsize(21)} \\
    Qwen3-VL-235B-A22B~\cite{bai2025qwen3vl} & 50.4\,{\scriptsize(455)} & 50.0\,{\scriptsize(51)} & --\,{\scriptsize(25)} & --\,{\scriptsize(10)} & 52.2\,{\scriptsize(41)} & 50.0\,{\scriptsize(89)} & 50.0\,{\scriptsize(71)} & --\,{\scriptsize(24)} & 50.0\,{\scriptsize(123)} & --\,{\scriptsize(21)} \\
    Qwen3-Omni-30B-A3B~\cite{xu2025qwen3omni} & 50.2\,{\scriptsize(455)} & 50.0\,{\scriptsize(51)} & --\,{\scriptsize(25)} & --\,{\scriptsize(10)} & 50.0\,{\scriptsize(41)} & 49.7\,{\scriptsize(89)} & 49.9\,{\scriptsize(71)} & --\,{\scriptsize(24)} & 50.0\,{\scriptsize(123)} & --\,{\scriptsize(21)} \\
    InternVL3.5-8B~\cite{wang2025internvl} & 50.4\,{\scriptsize(455)} & 50.0\,{\scriptsize(51)} & --\,{\scriptsize(25)} & --\,{\scriptsize(10)} & 52.2\,{\scriptsize(41)} & 48.7\,{\scriptsize(89)} & 50.0\,{\scriptsize(71)} & --\,{\scriptsize(24)} & 50.8\,{\scriptsize(123)} & --\,{\scriptsize(21)} \\
    LLaVA-OneVision-7B~\cite{li2025onevision} & 51.0\,{\scriptsize(455)} & 47.8\,{\scriptsize(51)} & --\,{\scriptsize(25)} & --\,{\scriptsize(10)} & 49.0\,{\scriptsize(41)} & 51.8\,{\scriptsize(89)} & \textbf{57.8}\,{\scriptsize(71)} & --\,{\scriptsize(24)} & 51.8\,{\scriptsize(123)} & --\,{\scriptsize(21)} \\
    OneLLM-7B~\cite{han2024onellm} & 50.0\,{\scriptsize(455)} & 50.0\,{\scriptsize(51)} & --\,{\scriptsize(25)} & --\,{\scriptsize(10)} & 50.0\,{\scriptsize(41)} & 50.0\,{\scriptsize(89)} & 50.0\,{\scriptsize(71)} & --\,{\scriptsize(24)} & 50.0\,{\scriptsize(123)} & --\,{\scriptsize(21)} \\
    OneLLM-7B, all views & 50.0\,{\scriptsize(455)} & 50.0\,{\scriptsize(51)} & --\,{\scriptsize(25)} & --\,{\scriptsize(10)} & 50.0\,{\scriptsize(41)} & 50.0\,{\scriptsize(89)} & 50.0\,{\scriptsize(71)} & --\,{\scriptsize(24)} & 50.0\,{\scriptsize(123)} & --\,{\scriptsize(21)} \\
    OneLLM-7B, audio only & 50.0\,{\scriptsize(455)} & 50.0\,{\scriptsize(51)} & --\,{\scriptsize(25)} & --\,{\scriptsize(10)} & 50.0\,{\scriptsize(41)} & 50.0\,{\scriptsize(89)} & 50.0\,{\scriptsize(71)} & --\,{\scriptsize(24)} & 50.0\,{\scriptsize(123)} & --\,{\scriptsize(21)} \\
    OneLLM-7B, head IMU only & 49.8\,{\scriptsize(455)} & 50.0\,{\scriptsize(51)} & --\,{\scriptsize(25)} & --\,{\scriptsize(10)} & 47.2\,{\scriptsize(41)} & 50.0\,{\scriptsize(89)} & 50.0\,{\scriptsize(71)} & --\,{\scriptsize(24)} & 51.6\,{\scriptsize(123)} & --\,{\scriptsize(21)} \\
    StreamingVLM-7B~\cite{xu2025streamingvlm} & 50.4\,{\scriptsize(455)} & 50.0\,{\scriptsize(51)} & --\,{\scriptsize(25)} & --\,{\scriptsize(10)} & 52.2\,{\scriptsize(41)} & 52.7\,{\scriptsize(89)} & 48.6\,{\scriptsize(71)} & --\,{\scriptsize(24)} & 49.1\,{\scriptsize(123)} & --\,{\scriptsize(21)} \\
    StreamingVLM-7B, all views & 48.7\,{\scriptsize(455)} & 48.2\,{\scriptsize(51)} & --\,{\scriptsize(25)} & --\,{\scriptsize(10)} & 50.4\,{\scriptsize(41)} & 44.2\,{\scriptsize(89)} & 51.3\,{\scriptsize(71)} & --\,{\scriptsize(24)} & 47.3\,{\scriptsize(123)} & --\,{\scriptsize(21)} \\
    VideoJev-4B~\cite{zhu2026videojev} & 50.8\,{\scriptsize(455)} & 51.8\,{\scriptsize(51)} & --\,{\scriptsize(25)} & --\,{\scriptsize(10)} & 55.6\,{\scriptsize(41)} & 49.3\,{\scriptsize(89)} & 50.0\,{\scriptsize(71)} & --\,{\scriptsize(24)} & 50.0\,{\scriptsize(123)} & --\,{\scriptsize(21)} \\
    VideoJev-4B, all views & 50.5\,{\scriptsize(455)} & 47.8\,{\scriptsize(51)} & --\,{\scriptsize(25)} & --\,{\scriptsize(10)} & 50.6\,{\scriptsize(41)} & 50.3\,{\scriptsize(89)} & 51.4\,{\scriptsize(71)} & --\,{\scriptsize(24)} & 50.8\,{\scriptsize(123)} & --\,{\scriptsize(21)} \\
    Gemini 3.1 Pro$^{\dagger *}$~\cite{google2026gemini31pro} & 65.8\,{\scriptsize(129)} & --\,{\scriptsize(14)} & --\,{\scriptsize(7)} & --\,{\scriptsize(4)} & --\,{\scriptsize(9)} & --\,{\scriptsize(24)} & --\,{\scriptsize(25)} & --\,{\scriptsize(6)} & 62.8\,{\scriptsize(33)} & --\,{\scriptsize(7)} \\
    Gemini 3.8 Flash$^{\dagger *}$~\cite{google2026gemini38flash} & 66.1\,{\scriptsize(109)} & --\,{\scriptsize(12)} & --\,{\scriptsize(7)} & --\,{\scriptsize(4)} & --\,{\scriptsize(8)} & --\,{\scriptsize(20)} & --\,{\scriptsize(20)} & --\,{\scriptsize(5)} & --\,{\scriptsize(26)} & --\,{\scriptsize(7)} \\
    GPT-6.1 Sol$^{*}$~\cite{openai2026gpt61sol} & \underline{66.6}\,{\scriptsize(129)} & --\,{\scriptsize(14)} & --\,{\scriptsize(7)} & --\,{\scriptsize(4)} & --\,{\scriptsize(9)} & --\,{\scriptsize(24)} & --\,{\scriptsize(25)} & --\,{\scriptsize(6)} & \textbf{76.1}\,{\scriptsize(33)} & --\,{\scriptsize(7)} \\
    Claude Opus 5.5$^{*}$~\cite{anthropic2026opus55} & 55.9\,{\scriptsize(128)} & --\,{\scriptsize(14)} & --\,{\scriptsize(7)} & --\,{\scriptsize(4)} & --\,{\scriptsize(9)} & --\,{\scriptsize(24)} & --\,{\scriptsize(25)} & --\,{\scriptsize(6)} & 60.3\,{\scriptsize(32)} & --\,{\scriptsize(7)} \\
    Claude Opus 5.5$^{\ddagger}$~\cite{anthropic2026opus55} & \textbf{76.7}\,{\scriptsize(30)} & --\,{\scriptsize(4)} & -- & --\,{\scriptsize(1)} & --\,{\scriptsize(1)} & --\,{\scriptsize(3)} & --\,{\scriptsize(3)} & --\,{\scriptsize(1)} & --\,{\scriptsize(10)} & --\,{\scriptsize(7)} \\
    Claude Opus 5.5, guided$^{\ddagger}$~\cite{anthropic2026opus55} & 63.3\,{\scriptsize(30)} & --\,{\scriptsize(4)} & -- & --\,{\scriptsize(1)} & --\,{\scriptsize(1)} & --\,{\scriptsize(3)} & --\,{\scriptsize(3)} & --\,{\scriptsize(1)} & --\,{\scriptsize(10)} & --\,{\scriptsize(7)} \\
    Frozen Qwen3-Omni features (control)~\cite{xu2025qwen3omni} & 48.7\,{\scriptsize(455)} & 48.1\,{\scriptsize(51)} & --\,{\scriptsize(25)} & --\,{\scriptsize(10)} & 46.6\,{\scriptsize(41)} & 46.6\,{\scriptsize(89)} & 48.4\,{\scriptsize(71)} & --\,{\scriptsize(24)} & 48.3\,{\scriptsize(123)} & --\,{\scriptsize(21)} \\
    \omnisense{} head, + voice & 50.9\,{\scriptsize(455)} & 46.5\,{\scriptsize(51)} & --\,{\scriptsize(25)} & --\,{\scriptsize(10)} & 51.9\,{\scriptsize(41)} & 52.8\,{\scriptsize(89)} & 51.0\,{\scriptsize(71)} & --\,{\scriptsize(24)} & 51.5\,{\scriptsize(123)} & --\,{\scriptsize(21)} \\
    \omnisense{} head, + sensors & 51.3\,{\scriptsize(455)} & 58.9\,{\scriptsize(51)} & --\,{\scriptsize(25)} & --\,{\scriptsize(10)} & 43.0\,{\scriptsize(41)} & 46.8\,{\scriptsize(89)} & \underline{56.5}\,{\scriptsize(71)} & --\,{\scriptsize(24)} & 50.5\,{\scriptsize(123)} & --\,{\scriptsize(21)} \\
    \bottomrule
  \end{tabular}\par\medskip
\end{table*}

%% file: sec/auto/supp_S5b.tex
\begin{table*}[!htbp]
  \centering
  \caption{\textbf{Chosen-answer balanced accuracy by inferred error class.} Early tasks use the clean-negative reference; classes describe the audit labels, not directly observed intention. Bold\,/\,underline: best\,/\,second-best among model rows whose own $95\%$ interval is above chance ($50$); a column with one such row has bold only. A dash marks a cell that does not apply or has fewer than $30$ questions; small numbers give $n$. Row markers as in \cref{tab:mk-main}.}
  \label{tab:supp-class}
  \footnotesize
  \setlength{\tabcolsep}{3pt}
  \begin{tabular}{@{}lrrrrrrr@{}}
    \toprule
    \textbf{Anticipate} & All vs clean & Involuntary & Lapse & Mistake & None & Slip & Spontaneous \\
    \midrule
    No video: text and session metadata & -- & -- & -- & -- & -- & -- & -- \\
    No video: Qwen3-VL-235B, text only & 50.0\,{\scriptsize(1041)} & 50.0\,{\scriptsize(56)} & 50.0\,{\scriptsize(129)} & 50.0\,{\scriptsize(603)} & --\,{\scriptsize(4)} & 50.0\,{\scriptsize(245)} & --\,{\scriptsize(4)} \\
    Human & 65.8\,{\scriptsize(40)} & --\,{\scriptsize(1)} & --\,{\scriptsize(3)} & 59.1\,{\scriptsize(33)} & -- & --\,{\scriptsize(3)} & -- \\
    Qwen3-VL-8B~\cite{bai2025qwen3vl} & 50.0\,{\scriptsize(1041)} & 50.0\,{\scriptsize(56)} & 50.0\,{\scriptsize(129)} & 50.0\,{\scriptsize(603)} & --\,{\scriptsize(4)} & 50.0\,{\scriptsize(245)} & --\,{\scriptsize(4)} \\
    Qwen3-VL-235B-A22B~\cite{bai2025qwen3vl} & 50.0\,{\scriptsize(1041)} & 50.0\,{\scriptsize(56)} & 50.0\,{\scriptsize(129)} & 50.0\,{\scriptsize(603)} & --\,{\scriptsize(4)} & 50.0\,{\scriptsize(245)} & --\,{\scriptsize(4)} \\
    Qwen3-Omni-30B-A3B~\cite{xu2025qwen3omni} & \underline{51.9}\,{\scriptsize(1041)} & 50.0\,{\scriptsize(56)} & 49.9\,{\scriptsize(129)} & 51.3\,{\scriptsize(603)} & --\,{\scriptsize(4)} & 55.3\,{\scriptsize(245)} & --\,{\scriptsize(4)} \\
    InternVL3.5-8B~\cite{wang2025internvl} & 49.6\,{\scriptsize(1041)} & 50.0\,{\scriptsize(56)} & 50.4\,{\scriptsize(129)} & 48.5\,{\scriptsize(603)} & --\,{\scriptsize(4)} & 51.9\,{\scriptsize(245)} & --\,{\scriptsize(4)} \\
    LLaVA-OneVision-7B~\cite{li2025onevision} & 50.0\,{\scriptsize(1041)} & 50.0\,{\scriptsize(56)} & 50.0\,{\scriptsize(129)} & 50.0\,{\scriptsize(603)} & --\,{\scriptsize(4)} & 50.0\,{\scriptsize(245)} & --\,{\scriptsize(4)} \\
    OneLLM-7B~\cite{han2024onellm} & 50.0\,{\scriptsize(1041)} & 50.0\,{\scriptsize(56)} & 50.0\,{\scriptsize(129)} & 50.0\,{\scriptsize(603)} & --\,{\scriptsize(4)} & 50.0\,{\scriptsize(245)} & --\,{\scriptsize(4)} \\
    OneLLM-7B, all views & 50.0\,{\scriptsize(1041)} & 50.0\,{\scriptsize(56)} & 50.0\,{\scriptsize(129)} & 50.0\,{\scriptsize(603)} & --\,{\scriptsize(4)} & 50.0\,{\scriptsize(245)} & --\,{\scriptsize(4)} \\
    OneLLM-7B, audio only & 50.0\,{\scriptsize(1041)} & 50.0\,{\scriptsize(56)} & 50.0\,{\scriptsize(129)} & 50.0\,{\scriptsize(603)} & --\,{\scriptsize(4)} & 50.0\,{\scriptsize(245)} & --\,{\scriptsize(4)} \\
    OneLLM-7B, head IMU only & 50.4\,{\scriptsize(1039)} & \textbf{59.2}\,{\scriptsize(56)} & 51.9\,{\scriptsize(129)} & 48.8\,{\scriptsize(601)} & --\,{\scriptsize(4)} & 52.0\,{\scriptsize(245)} & --\,{\scriptsize(4)} \\
    StreamingVLM-7B~\cite{xu2025streamingvlm} & 50.3\,{\scriptsize(1041)} & 50.0\,{\scriptsize(56)} & 50.0\,{\scriptsize(129)} & 50.4\,{\scriptsize(603)} & --\,{\scriptsize(4)} & 50.0\,{\scriptsize(245)} & --\,{\scriptsize(4)} \\
    StreamingVLM-7B, all views & 51.1\,{\scriptsize(1041)} & 50.0\,{\scriptsize(56)} & 50.0\,{\scriptsize(129)} & 50.9\,{\scriptsize(603)} & --\,{\scriptsize(4)} & 52.5\,{\scriptsize(245)} & --\,{\scriptsize(4)} \\
    VideoJev-4B~\cite{zhu2026videojev} & 50.6\,{\scriptsize(1041)} & 37.9\,{\scriptsize(56)} & 48.8\,{\scriptsize(129)} & 51.8\,{\scriptsize(603)} & --\,{\scriptsize(4)} & 50.6\,{\scriptsize(245)} & --\,{\scriptsize(4)} \\
    VideoJev-4B, all views & 52.1\,{\scriptsize(1041)} & 37.9\,{\scriptsize(56)} & 47.8\,{\scriptsize(129)} & 50.5\,{\scriptsize(603)} & --\,{\scriptsize(4)} & \textbf{62.0}\,{\scriptsize(245)} & --\,{\scriptsize(4)} \\
    Gemini 3.1 Pro$^{\dagger *}$~\cite{google2026gemini31pro} & \textbf{53.7}\,{\scriptsize(307)} & --\,{\scriptsize(20)} & 52.4\,{\scriptsize(42)} & 53.7\,{\scriptsize(169)} & --\,{\scriptsize(3)} & 51.9\,{\scriptsize(72)} & --\,{\scriptsize(1)} \\
    Gemini 3.8 Flash$^{\dagger *}$~\cite{google2026gemini38flash} & 51.3\,{\scriptsize(306)} & --\,{\scriptsize(20)} & 46.2\,{\scriptsize(42)} & 53.4\,{\scriptsize(167)} & --\,{\scriptsize(3)} & 49.7\,{\scriptsize(73)} & --\,{\scriptsize(1)} \\
    GPT-6.1 Sol$^{*}$~\cite{openai2026gpt61sol} & 50.3\,{\scriptsize(309)} & --\,{\scriptsize(20)} & 51.2\,{\scriptsize(42)} & 51.0\,{\scriptsize(169)} & --\,{\scriptsize(3)} & 48.9\,{\scriptsize(74)} & --\,{\scriptsize(1)} \\
    Claude Opus 5.5$^{*}$~\cite{anthropic2026opus55} & 49.9\,{\scriptsize(309)} & --\,{\scriptsize(20)} & 50.0\,{\scriptsize(42)} & 49.5\,{\scriptsize(169)} & --\,{\scriptsize(3)} & 51.8\,{\scriptsize(74)} & --\,{\scriptsize(1)} \\
    Claude Opus 5.5$^{\ddagger}$~\cite{anthropic2026opus55} & 50.0\,{\scriptsize(31)} & --\,{\scriptsize(2)} & --\,{\scriptsize(3)} & --\,{\scriptsize(22)} & -- & --\,{\scriptsize(4)} & -- \\
    Claude Opus 5.5, guided$^{\ddagger}$~\cite{anthropic2026opus55} & 50.0\,{\scriptsize(31)} & --\,{\scriptsize(2)} & --\,{\scriptsize(3)} & --\,{\scriptsize(22)} & -- & --\,{\scriptsize(4)} & -- \\
    Frozen Qwen3-Omni features (control)~\cite{xu2025qwen3omni} & 53.0\,{\scriptsize(1041)} & 46.5\,{\scriptsize(56)} & 49.9\,{\scriptsize(129)} & \textbf{55.8}\,{\scriptsize(603)} & --\,{\scriptsize(4)} & 50.0\,{\scriptsize(245)} & --\,{\scriptsize(4)} \\
    \omnisense{} head, + voice & 49.0\,{\scriptsize(1041)} & 57.8\,{\scriptsize(56)} & 34.1\,{\scriptsize(129)} & \underline{53.6}\,{\scriptsize(603)} & --\,{\scriptsize(4)} & 45.9\,{\scriptsize(245)} & --\,{\scriptsize(4)} \\
    \omnisense{} head, + sensors & 49.2\,{\scriptsize(1041)} & 47.3\,{\scriptsize(56)} & 54.9\,{\scriptsize(129)} & 47.6\,{\scriptsize(603)} & --\,{\scriptsize(4)} & 50.7\,{\scriptsize(245)} & --\,{\scriptsize(4)} \\
    \bottomrule
  \end{tabular}\par\medskip
  \begin{tabular}{@{}lrrrrrrr@{}}
    \toprule
    \textbf{Detect} & All vs clean & Involuntary & Lapse & Mistake & None & Slip & Spontaneous \\
    \midrule
    No video: text and session metadata & -- & -- & -- & -- & -- & -- & -- \\
    No video: Qwen3-VL-235B, text only & 50.0\,{\scriptsize(394)} & --\,{\scriptsize(20)} & 50.0\,{\scriptsize(44)} & 50.0\,{\scriptsize(233)} & -- & 50.0\,{\scriptsize(94)} & --\,{\scriptsize(3)} \\
    Human & 75.7\,{\scriptsize(48)} & --\,{\scriptsize(6)} & --\,{\scriptsize(6)} & 75.4\,{\scriptsize(34)} & -- & --\,{\scriptsize(2)} & -- \\
    Qwen3-VL-8B~\cite{bai2025qwen3vl} & 50.0\,{\scriptsize(394)} & --\,{\scriptsize(20)} & 50.0\,{\scriptsize(44)} & 50.0\,{\scriptsize(233)} & -- & 50.0\,{\scriptsize(94)} & --\,{\scriptsize(3)} \\
    Qwen3-VL-235B-A22B~\cite{bai2025qwen3vl} & 50.0\,{\scriptsize(394)} & --\,{\scriptsize(20)} & 50.0\,{\scriptsize(44)} & 50.0\,{\scriptsize(233)} & -- & 50.0\,{\scriptsize(94)} & --\,{\scriptsize(3)} \\
    Qwen3-Omni-30B-A3B~\cite{xu2025qwen3omni} & 50.0\,{\scriptsize(394)} & --\,{\scriptsize(20)} & 50.0\,{\scriptsize(44)} & 50.4\,{\scriptsize(233)} & -- & 50.0\,{\scriptsize(94)} & --\,{\scriptsize(3)} \\
    InternVL3.5-8B~\cite{wang2025internvl} & 50.5\,{\scriptsize(394)} & --\,{\scriptsize(20)} & 52.9\,{\scriptsize(44)} & 49.6\,{\scriptsize(233)} & -- & 51.6\,{\scriptsize(94)} & --\,{\scriptsize(3)} \\
    LLaVA-OneVision-7B~\cite{li2025onevision} & 50.0\,{\scriptsize(394)} & --\,{\scriptsize(20)} & 50.0\,{\scriptsize(44)} & 50.0\,{\scriptsize(233)} & -- & 50.0\,{\scriptsize(94)} & --\,{\scriptsize(3)} \\
    OneLLM-7B~\cite{han2024onellm} & 50.0\,{\scriptsize(394)} & --\,{\scriptsize(20)} & 50.0\,{\scriptsize(44)} & 50.0\,{\scriptsize(233)} & -- & 50.0\,{\scriptsize(94)} & --\,{\scriptsize(3)} \\
    OneLLM-7B, all views & 50.0\,{\scriptsize(394)} & --\,{\scriptsize(20)} & 50.0\,{\scriptsize(44)} & 50.0\,{\scriptsize(233)} & -- & 50.0\,{\scriptsize(94)} & --\,{\scriptsize(3)} \\
    OneLLM-7B, audio only & 50.0\,{\scriptsize(394)} & --\,{\scriptsize(20)} & 50.0\,{\scriptsize(44)} & 50.0\,{\scriptsize(233)} & -- & 50.0\,{\scriptsize(94)} & --\,{\scriptsize(3)} \\
    OneLLM-7B, head IMU only & 53.2\,{\scriptsize(394)} & --\,{\scriptsize(20)} & 52.2\,{\scriptsize(44)} & 53.0\,{\scriptsize(233)} & -- & 54.1\,{\scriptsize(94)} & --\,{\scriptsize(3)} \\
    StreamingVLM-7B~\cite{xu2025streamingvlm} & 50.0\,{\scriptsize(394)} & --\,{\scriptsize(20)} & 50.0\,{\scriptsize(44)} & 50.0\,{\scriptsize(233)} & -- & 50.0\,{\scriptsize(94)} & --\,{\scriptsize(3)} \\
    StreamingVLM-7B, all views & 50.0\,{\scriptsize(394)} & --\,{\scriptsize(20)} & 50.0\,{\scriptsize(44)} & 50.0\,{\scriptsize(233)} & -- & 50.0\,{\scriptsize(94)} & --\,{\scriptsize(3)} \\
    VideoJev-4B~\cite{zhu2026videojev} & 50.9\,{\scriptsize(394)} & --\,{\scriptsize(20)} & 50.0\,{\scriptsize(44)} & 50.2\,{\scriptsize(233)} & -- & 53.2\,{\scriptsize(94)} & --\,{\scriptsize(3)} \\
    VideoJev-4B, all views & 50.0\,{\scriptsize(394)} & --\,{\scriptsize(20)} & 50.0\,{\scriptsize(44)} & 50.0\,{\scriptsize(233)} & -- & 50.0\,{\scriptsize(94)} & --\,{\scriptsize(3)} \\
    Gemini 3.1 Pro$^{\dagger *}$~\cite{google2026gemini31pro} & 52.7\,{\scriptsize(111)} & --\,{\scriptsize(7)} & --\,{\scriptsize(17)} & 56.0\,{\scriptsize(63)} & -- & --\,{\scriptsize(24)} & -- \\
    Gemini 3.8 Flash$^{\dagger *}$~\cite{google2026gemini38flash} & 50.3\,{\scriptsize(112)} & --\,{\scriptsize(7)} & --\,{\scriptsize(17)} & 52.4\,{\scriptsize(64)} & -- & --\,{\scriptsize(24)} & -- \\
    GPT-6.1 Sol$^{*}$~\cite{openai2026gpt61sol} & 51.2\,{\scriptsize(111)} & --\,{\scriptsize(7)} & --\,{\scriptsize(17)} & 51.9\,{\scriptsize(64)} & -- & --\,{\scriptsize(23)} & -- \\
    Claude Opus 5.5$^{*}$~\cite{anthropic2026opus55} & 50.0\,{\scriptsize(112)} & --\,{\scriptsize(7)} & --\,{\scriptsize(17)} & 50.0\,{\scriptsize(64)} & -- & --\,{\scriptsize(24)} & -- \\
    Claude Opus 5.5$^{\ddagger}$~\cite{anthropic2026opus55} & --\,{\scriptsize(26)} & --\,{\scriptsize(3)} & --\,{\scriptsize(4)} & --\,{\scriptsize(18)} & -- & --\,{\scriptsize(1)} & -- \\
    Claude Opus 5.5, guided$^{\ddagger}$~\cite{anthropic2026opus55} & --\,{\scriptsize(26)} & --\,{\scriptsize(3)} & --\,{\scriptsize(4)} & --\,{\scriptsize(18)} & -- & --\,{\scriptsize(1)} & -- \\
    Frozen Qwen3-Omni features (control)~\cite{xu2025qwen3omni} & 49.9\,{\scriptsize(394)} & --\,{\scriptsize(20)} & 47.6\,{\scriptsize(44)} & 52.6\,{\scriptsize(233)} & -- & 47.2\,{\scriptsize(94)} & --\,{\scriptsize(3)} \\
    \omnisense{} head, + voice & 46.6\,{\scriptsize(394)} & --\,{\scriptsize(20)} & 35.1\,{\scriptsize(44)} & 49.1\,{\scriptsize(233)} & -- & 46.4\,{\scriptsize(94)} & --\,{\scriptsize(3)} \\
    \omnisense{} head, + sensors & 47.4\,{\scriptsize(394)} & --\,{\scriptsize(20)} & 46.9\,{\scriptsize(44)} & 49.8\,{\scriptsize(233)} & -- & 42.3\,{\scriptsize(94)} & --\,{\scriptsize(3)} \\
    \bottomrule
  \end{tabular}\par\medskip
\end{table*}
\begin{table*}[!htbp]
  \centering
  \caption{\textbf{Chosen-answer balanced accuracy by inferred error class (continued).}}
  \footnotesize
  \setlength{\tabcolsep}{3pt}
  \begin{tabular}{@{}lrrrrrrr@{}}
    \toprule
    \textbf{Who responded first?} & All & Involuntary & Lapse & Mistake & None & Slip & Spontaneous \\
    \midrule
    No video: text and session metadata & 57.6\,{\scriptsize(223)} & --\,{\scriptsize(13)} & --\,{\scriptsize(22)} & 51.1\,{\scriptsize(129)} & --\,{\scriptsize(2)} & 47.5\,{\scriptsize(56)} & --\,{\scriptsize(1)} \\
    No video: Qwen3-VL-235B, text only & 53.3\,{\scriptsize(223)} & --\,{\scriptsize(13)} & --\,{\scriptsize(22)} & 56.0\,{\scriptsize(129)} & --\,{\scriptsize(2)} & 48.8\,{\scriptsize(56)} & --\,{\scriptsize(1)} \\
    Human & 81.0\,{\scriptsize(95)} & --\,{\scriptsize(10)} & --\,{\scriptsize(10)} & 81.5\,{\scriptsize(45)} & -- & 76.7\,{\scriptsize(30)} & -- \\
    Qwen3-VL-8B~\cite{bai2025qwen3vl} & 50.6\,{\scriptsize(223)} & --\,{\scriptsize(13)} & --\,{\scriptsize(22)} & 50.0\,{\scriptsize(129)} & --\,{\scriptsize(2)} & 51.2\,{\scriptsize(56)} & --\,{\scriptsize(1)} \\
    Qwen3-VL-235B-A22B~\cite{bai2025qwen3vl} & 64.6\,{\scriptsize(223)} & --\,{\scriptsize(13)} & --\,{\scriptsize(22)} & 53.9\,{\scriptsize(129)} & --\,{\scriptsize(2)} & \textbf{67.5}\,{\scriptsize(56)} & --\,{\scriptsize(1)} \\
    Qwen3-Omni-30B-A3B~\cite{xu2025qwen3omni} & 54.5\,{\scriptsize(223)} & --\,{\scriptsize(13)} & --\,{\scriptsize(22)} & 52.9\,{\scriptsize(129)} & --\,{\scriptsize(2)} & 53.1\,{\scriptsize(56)} & --\,{\scriptsize(1)} \\
    InternVL3.5-8B~\cite{wang2025internvl} & 49.3\,{\scriptsize(223)} & --\,{\scriptsize(13)} & --\,{\scriptsize(22)} & 50.0\,{\scriptsize(129)} & --\,{\scriptsize(2)} & 50.0\,{\scriptsize(56)} & --\,{\scriptsize(1)} \\
    LLaVA-OneVision-7B~\cite{li2025onevision} & 48.1\,{\scriptsize(223)} & --\,{\scriptsize(13)} & --\,{\scriptsize(22)} & 45.3\,{\scriptsize(129)} & --\,{\scriptsize(2)} & 45.9\,{\scriptsize(56)} & --\,{\scriptsize(1)} \\
    OneLLM-7B~\cite{han2024onellm} & 52.1\,{\scriptsize(223)} & --\,{\scriptsize(13)} & --\,{\scriptsize(22)} & 55.8\,{\scriptsize(129)} & --\,{\scriptsize(2)} & 53.4\,{\scriptsize(56)} & --\,{\scriptsize(1)} \\
    OneLLM-7B, all views & 54.2\,{\scriptsize(223)} & --\,{\scriptsize(13)} & --\,{\scriptsize(22)} & 51.9\,{\scriptsize(129)} & --\,{\scriptsize(2)} & 54.2\,{\scriptsize(56)} & --\,{\scriptsize(1)} \\
    OneLLM-7B, audio only & 50.9\,{\scriptsize(223)} & --\,{\scriptsize(13)} & --\,{\scriptsize(22)} & 54.0\,{\scriptsize(129)} & --\,{\scriptsize(2)} & 48.9\,{\scriptsize(56)} & --\,{\scriptsize(1)} \\
    OneLLM-7B, head IMU only & 51.0\,{\scriptsize(223)} & --\,{\scriptsize(13)} & --\,{\scriptsize(22)} & 48.9\,{\scriptsize(129)} & --\,{\scriptsize(2)} & 50.0\,{\scriptsize(56)} & --\,{\scriptsize(1)} \\
    StreamingVLM-7B~\cite{xu2025streamingvlm} & 49.5\,{\scriptsize(223)} & --\,{\scriptsize(13)} & --\,{\scriptsize(22)} & 50.8\,{\scriptsize(129)} & --\,{\scriptsize(2)} & 46.7\,{\scriptsize(56)} & --\,{\scriptsize(1)} \\
    StreamingVLM-7B, all views & 49.9\,{\scriptsize(223)} & --\,{\scriptsize(13)} & --\,{\scriptsize(22)} & 49.1\,{\scriptsize(129)} & --\,{\scriptsize(2)} & 51.2\,{\scriptsize(56)} & --\,{\scriptsize(1)} \\
    VideoJev-4B~\cite{zhu2026videojev} & 49.6\,{\scriptsize(223)} & --\,{\scriptsize(13)} & --\,{\scriptsize(22)} & 50.0\,{\scriptsize(129)} & --\,{\scriptsize(2)} & 50.0\,{\scriptsize(56)} & --\,{\scriptsize(1)} \\
    VideoJev-4B, all views & 49.6\,{\scriptsize(223)} & --\,{\scriptsize(13)} & --\,{\scriptsize(22)} & 50.0\,{\scriptsize(129)} & --\,{\scriptsize(2)} & 50.0\,{\scriptsize(56)} & --\,{\scriptsize(1)} \\
    Gemini 3.1 Pro$^{\dagger *}$~\cite{google2026gemini31pro} & 60.3\,{\scriptsize(61)} & --\,{\scriptsize(3)} & --\,{\scriptsize(3)} & 47.4\,{\scriptsize(39)} & -- & --\,{\scriptsize(15)} & --\,{\scriptsize(1)} \\
    Gemini 3.8 Flash$^{\dagger *}$~\cite{google2026gemini38flash} & \underline{72.5}\,{\scriptsize(62)} & --\,{\scriptsize(3)} & --\,{\scriptsize(4)} & 68.3\,{\scriptsize(39)} & -- & --\,{\scriptsize(15)} & --\,{\scriptsize(1)} \\
    GPT-6.1 Sol$^{*}$~\cite{openai2026gpt61sol} & 66.8\,{\scriptsize(63)} & --\,{\scriptsize(3)} & --\,{\scriptsize(4)} & 62.4\,{\scriptsize(40)} & -- & --\,{\scriptsize(15)} & --\,{\scriptsize(1)} \\
    Claude Opus 5.5$^{*}$~\cite{anthropic2026opus55} & \textbf{75.5}\,{\scriptsize(63)} & --\,{\scriptsize(3)} & --\,{\scriptsize(4)} & 68.0\,{\scriptsize(40)} & -- & --\,{\scriptsize(15)} & --\,{\scriptsize(1)} \\
    Claude Opus 5.5$^{\ddagger}$~\cite{anthropic2026opus55} & --\,{\scriptsize(19)} & --\,{\scriptsize(2)} & --\,{\scriptsize(2)} & --\,{\scriptsize(9)} & -- & --\,{\scriptsize(6)} & -- \\
    Claude Opus 5.5, guided$^{\ddagger}$~\cite{anthropic2026opus55} & --\,{\scriptsize(19)} & --\,{\scriptsize(2)} & --\,{\scriptsize(2)} & --\,{\scriptsize(9)} & -- & --\,{\scriptsize(6)} & -- \\
    Frozen Qwen3-Omni features (control)~\cite{xu2025qwen3omni} & 50.4\,{\scriptsize(223)} & --\,{\scriptsize(13)} & --\,{\scriptsize(22)} & 49.2\,{\scriptsize(129)} & --\,{\scriptsize(2)} & 46.8\,{\scriptsize(56)} & --\,{\scriptsize(1)} \\
    \omnisense{} head, + voice & 68.1\,{\scriptsize(223)} & --\,{\scriptsize(13)} & --\,{\scriptsize(22)} & \textbf{80.9}\,{\scriptsize(129)} & --\,{\scriptsize(2)} & 51.1\,{\scriptsize(56)} & --\,{\scriptsize(1)} \\
    \omnisense{} head, + sensors & 62.8\,{\scriptsize(223)} & --\,{\scriptsize(13)} & --\,{\scriptsize(22)} & \underline{75.3}\,{\scriptsize(129)} & --\,{\scriptsize(2)} & 44.6\,{\scriptsize(56)} & --\,{\scriptsize(1)} \\
    \bottomrule
  \end{tabular}\par\medskip
  \begin{tabular}{@{}lrrrrrrr@{}}
    \toprule
    \textbf{Corrected?} & All & Involuntary & Lapse & Mistake & None & Slip & Spontaneous \\
    \midrule
    No video: text and session metadata & 53.8\,{\scriptsize(455)} & --\,{\scriptsize(27)} & 51.0\,{\scriptsize(45)} & 53.2\,{\scriptsize(263)} & --\,{\scriptsize(4)} & 53.7\,{\scriptsize(114)} & --\,{\scriptsize(2)} \\
    No video: Qwen3-VL-235B, text only & 50.0\,{\scriptsize(455)} & --\,{\scriptsize(27)} & 50.0\,{\scriptsize(45)} & 50.0\,{\scriptsize(263)} & --\,{\scriptsize(4)} & 50.0\,{\scriptsize(114)} & --\,{\scriptsize(2)} \\
    Human & 78.0\,{\scriptsize(100)} & --\,{\scriptsize(5)} & --\,{\scriptsize(16)} & 70.3\,{\scriptsize(38)} & -- & 74.8\,{\scriptsize(41)} & -- \\
    Qwen3-VL-8B~\cite{bai2025qwen3vl} & 50.0\,{\scriptsize(455)} & --\,{\scriptsize(27)} & 50.0\,{\scriptsize(45)} & 50.0\,{\scriptsize(263)} & --\,{\scriptsize(4)} & 50.0\,{\scriptsize(114)} & --\,{\scriptsize(2)} \\
    Qwen3-VL-235B-A22B~\cite{bai2025qwen3vl} & 50.4\,{\scriptsize(455)} & --\,{\scriptsize(27)} & 50.0\,{\scriptsize(45)} & 50.4\,{\scriptsize(263)} & --\,{\scriptsize(4)} & 50.0\,{\scriptsize(114)} & --\,{\scriptsize(2)} \\
    Qwen3-Omni-30B-A3B~\cite{xu2025qwen3omni} & 50.2\,{\scriptsize(455)} & --\,{\scriptsize(27)} & 50.0\,{\scriptsize(45)} & 50.4\,{\scriptsize(263)} & --\,{\scriptsize(4)} & 50.0\,{\scriptsize(114)} & --\,{\scriptsize(2)} \\
    InternVL3.5-8B~\cite{wang2025internvl} & 50.4\,{\scriptsize(455)} & --\,{\scriptsize(27)} & 50.0\,{\scriptsize(45)} & 50.0\,{\scriptsize(263)} & --\,{\scriptsize(4)} & 50.8\,{\scriptsize(114)} & --\,{\scriptsize(2)} \\
    LLaVA-OneVision-7B~\cite{li2025onevision} & 51.0\,{\scriptsize(455)} & --\,{\scriptsize(27)} & 48.0\,{\scriptsize(45)} & 51.0\,{\scriptsize(263)} & --\,{\scriptsize(4)} & 49.9\,{\scriptsize(114)} & --\,{\scriptsize(2)} \\
    OneLLM-7B~\cite{han2024onellm} & 50.0\,{\scriptsize(455)} & --\,{\scriptsize(27)} & 50.0\,{\scriptsize(45)} & 50.0\,{\scriptsize(263)} & --\,{\scriptsize(4)} & 50.0\,{\scriptsize(114)} & --\,{\scriptsize(2)} \\
    OneLLM-7B, all views & 50.0\,{\scriptsize(455)} & --\,{\scriptsize(27)} & 50.0\,{\scriptsize(45)} & 50.0\,{\scriptsize(263)} & --\,{\scriptsize(4)} & 50.0\,{\scriptsize(114)} & --\,{\scriptsize(2)} \\
    OneLLM-7B, audio only & 50.0\,{\scriptsize(455)} & --\,{\scriptsize(27)} & 50.0\,{\scriptsize(45)} & 50.0\,{\scriptsize(263)} & --\,{\scriptsize(4)} & 50.0\,{\scriptsize(114)} & --\,{\scriptsize(2)} \\
    OneLLM-7B, head IMU only & 49.8\,{\scriptsize(455)} & --\,{\scriptsize(27)} & 50.0\,{\scriptsize(45)} & 50.0\,{\scriptsize(263)} & --\,{\scriptsize(4)} & 49.0\,{\scriptsize(114)} & --\,{\scriptsize(2)} \\
    StreamingVLM-7B~\cite{xu2025streamingvlm} & 50.4\,{\scriptsize(455)} & --\,{\scriptsize(27)} & 50.0\,{\scriptsize(45)} & 50.0\,{\scriptsize(263)} & --\,{\scriptsize(4)} & 50.8\,{\scriptsize(114)} & --\,{\scriptsize(2)} \\
    StreamingVLM-7B, all views & 48.7\,{\scriptsize(455)} & --\,{\scriptsize(27)} & 49.8\,{\scriptsize(45)} & 48.5\,{\scriptsize(263)} & --\,{\scriptsize(4)} & 47.6\,{\scriptsize(114)} & --\,{\scriptsize(2)} \\
    VideoJev-4B~\cite{zhu2026videojev} & 50.8\,{\scriptsize(455)} & --\,{\scriptsize(27)} & 52.5\,{\scriptsize(45)} & 50.7\,{\scriptsize(263)} & --\,{\scriptsize(4)} & 50.3\,{\scriptsize(114)} & --\,{\scriptsize(2)} \\
    VideoJev-4B, all views & 50.5\,{\scriptsize(455)} & --\,{\scriptsize(27)} & 48.1\,{\scriptsize(45)} & 51.5\,{\scriptsize(263)} & --\,{\scriptsize(4)} & 49.3\,{\scriptsize(114)} & --\,{\scriptsize(2)} \\
    Gemini 3.1 Pro$^{\dagger *}$~\cite{google2026gemini31pro} & 65.8\,{\scriptsize(129)} & --\,{\scriptsize(11)} & --\,{\scriptsize(11)} & \underline{69.4}\,{\scriptsize(78)} & --\,{\scriptsize(2)} & --\,{\scriptsize(27)} & -- \\
    Gemini 3.8 Flash$^{\dagger *}$~\cite{google2026gemini38flash} & 66.1\,{\scriptsize(109)} & --\,{\scriptsize(9)} & --\,{\scriptsize(9)} & \textbf{70.0}\,{\scriptsize(64)} & --\,{\scriptsize(2)} & --\,{\scriptsize(25)} & -- \\
    GPT-6.1 Sol$^{*}$~\cite{openai2026gpt61sol} & \underline{66.6}\,{\scriptsize(129)} & --\,{\scriptsize(11)} & --\,{\scriptsize(11)} & 66.8\,{\scriptsize(78)} & --\,{\scriptsize(2)} & --\,{\scriptsize(27)} & -- \\
    Claude Opus 5.5$^{*}$~\cite{anthropic2026opus55} & 55.9\,{\scriptsize(128)} & --\,{\scriptsize(11)} & --\,{\scriptsize(11)} & 57.3\,{\scriptsize(77)} & --\,{\scriptsize(2)} & --\,{\scriptsize(27)} & -- \\
    Claude Opus 5.5$^{\ddagger}$~\cite{anthropic2026opus55} & \textbf{76.7}\,{\scriptsize(30)} & --\,{\scriptsize(1)} & --\,{\scriptsize(5)} & --\,{\scriptsize(12)} & -- & --\,{\scriptsize(12)} & -- \\
    Claude Opus 5.5, guided$^{\ddagger}$~\cite{anthropic2026opus55} & 63.3\,{\scriptsize(30)} & --\,{\scriptsize(1)} & --\,{\scriptsize(5)} & --\,{\scriptsize(12)} & -- & --\,{\scriptsize(12)} & -- \\
    Frozen Qwen3-Omni features (control)~\cite{xu2025qwen3omni} & 48.7\,{\scriptsize(455)} & --\,{\scriptsize(27)} & 52.2\,{\scriptsize(45)} & 49.3\,{\scriptsize(263)} & --\,{\scriptsize(4)} & 44.7\,{\scriptsize(114)} & --\,{\scriptsize(2)} \\
    \omnisense{} head, + voice & 50.9\,{\scriptsize(455)} & --\,{\scriptsize(27)} & 51.8\,{\scriptsize(45)} & 50.9\,{\scriptsize(263)} & --\,{\scriptsize(4)} & 49.1\,{\scriptsize(114)} & --\,{\scriptsize(2)} \\
    \omnisense{} head, + sensors & 51.3\,{\scriptsize(455)} & --\,{\scriptsize(27)} & 57.7\,{\scriptsize(45)} & 53.6\,{\scriptsize(263)} & --\,{\scriptsize(4)} & 45.8\,{\scriptsize(114)} & --\,{\scriptsize(2)} \\
    \bottomrule
  \end{tabular}\par\medskip
\end{table*}

%% file: sec/auto/supp_S6.tex
\begin{table*}[!htbp]
  \centering
  \caption{\textbf{False alarms on clean clips and look-alikes.} Percentages use negative questions only; the reference mean weights the two kinds equally. False-alarm percentages are not marked. A dash marks a cell that does not apply or has fewer than $30$ questions; small numbers give $n$. Row markers as in \cref{tab:mk-main}.}
  \label{tab:supp-negatives}
  \footnotesize
  \setlength{\tabcolsep}{3pt}
  \begin{tabular}{@{}lrrr@{}}
    \toprule
    \textbf{Anticipate} & Clean (\%) & Look-alike (\%) & Equal-weight mean (\%) \\
    \midrule
    No video: text and session metadata & -- & -- & -- \\
    No video: Qwen3-VL-235B, text only & 0.0\,{\scriptsize(647)} & 0.0\,{\scriptsize(631)} & 0.0\,{\scriptsize(1278)} \\
    Human & --\,{\scriptsize(13)} & 15.8\,{\scriptsize(38)} & 31.0\,{\scriptsize(51)} \\
    Qwen3-VL-8B~\cite{bai2025qwen3vl} & 0.0\,{\scriptsize(647)} & 0.0\,{\scriptsize(631)} & 0.0\,{\scriptsize(1278)} \\
    Qwen3-VL-235B-A22B~\cite{bai2025qwen3vl} & 0.0\,{\scriptsize(647)} & 0.0\,{\scriptsize(631)} & 0.0\,{\scriptsize(1278)} \\
    Qwen3-Omni-30B-A3B~\cite{xu2025qwen3omni} & 2.5\,{\scriptsize(647)} & 1.3\,{\scriptsize(631)} & 1.9\,{\scriptsize(1278)} \\
    InternVL3.5-8B~\cite{wang2025internvl} & 3.2\,{\scriptsize(647)} & 18.1\,{\scriptsize(631)} & 10.7\,{\scriptsize(1278)} \\
    LLaVA-OneVision-7B~\cite{li2025onevision} & 0.0\,{\scriptsize(647)} & 0.0\,{\scriptsize(631)} & 0.0\,{\scriptsize(1278)} \\
    OneLLM-7B~\cite{han2024onellm} & 0.0\,{\scriptsize(647)} & 0.0\,{\scriptsize(631)} & 0.0\,{\scriptsize(1278)} \\
    OneLLM-7B, all views & 0.0\,{\scriptsize(647)} & 0.0\,{\scriptsize(631)} & 0.0\,{\scriptsize(1278)} \\
    OneLLM-7B, audio only & 0.0\,{\scriptsize(647)} & 0.0\,{\scriptsize(631)} & 0.0\,{\scriptsize(1278)} \\
    OneLLM-7B, head IMU only & 10.4\,{\scriptsize(645)} & 13.0\,{\scriptsize(622)} & 11.7\,{\scriptsize(1267)} \\
    StreamingVLM-7B~\cite{xu2025streamingvlm} & 0.0\,{\scriptsize(647)} & 0.3\,{\scriptsize(631)} & 0.2\,{\scriptsize(1278)} \\
    StreamingVLM-7B, all views & 1.4\,{\scriptsize(647)} & 1.1\,{\scriptsize(631)} & 1.3\,{\scriptsize(1278)} \\
    VideoJev-4B~\cite{zhu2026videojev} & 70.3\,{\scriptsize(647)} & 62.0\,{\scriptsize(631)} & 66.1\,{\scriptsize(1278)} \\
    VideoJev-4B, all views & 49.1\,{\scriptsize(647)} & 41.8\,{\scriptsize(631)} & 45.5\,{\scriptsize(1278)} \\
    Gemini 3.1 Pro$^{\dagger *}$~\cite{google2026gemini31pro} & 4.9\,{\scriptsize(184)} & 10.1\,{\scriptsize(178)} & 7.5\,{\scriptsize(362)} \\
    Gemini 3.8 Flash$^{\dagger *}$~\cite{google2026gemini38flash} & 4.8\,{\scriptsize(186)} & 4.0\,{\scriptsize(176)} & 4.4\,{\scriptsize(362)} \\
    GPT-6.1 Sol$^{*}$~\cite{openai2026gpt61sol} & 4.3\,{\scriptsize(186)} & 8.9\,{\scriptsize(180)} & 6.6\,{\scriptsize(366)} \\
    Claude Opus 5.5$^{*}$~\cite{anthropic2026opus55} & 1.1\,{\scriptsize(186)} & 1.1\,{\scriptsize(180)} & 1.1\,{\scriptsize(366)} \\
    Claude Opus 5.5$^{\ddagger}$~\cite{anthropic2026opus55} & --\,{\scriptsize(12)} & --\,{\scriptsize(27)} & 0.0\,{\scriptsize(39)} \\
    Claude Opus 5.5, guided$^{\ddagger}$~\cite{anthropic2026opus55} & --\,{\scriptsize(12)} & --\,{\scriptsize(27)} & 0.0\,{\scriptsize(39)} \\
    Frozen Qwen3-Omni features (control)~\cite{xu2025qwen3omni} & 38.9\,{\scriptsize(647)} & 38.7\,{\scriptsize(631)} & 38.8\,{\scriptsize(1278)} \\
    \omnisense{} head, + voice & 47.4\,{\scriptsize(647)} & 48.8\,{\scriptsize(631)} & 48.1\,{\scriptsize(1278)} \\
    \omnisense{} head, + sensors & 28.7\,{\scriptsize(647)} & 24.7\,{\scriptsize(631)} & 26.7\,{\scriptsize(1278)} \\
    \bottomrule
  \end{tabular}\par\medskip
  \begin{tabular}{@{}lrrr@{}}
    \toprule
    \textbf{Detect} & Clean (\%) & Look-alike (\%) & Equal-weight mean (\%) \\
    \midrule
    No video: text and session metadata & -- & -- & -- \\
    No video: Qwen3-VL-235B, text only & 0.0\,{\scriptsize(248)} & 0.0\,{\scriptsize(160)} & 0.0\,{\scriptsize(408)} \\
    Human & --\,{\scriptsize(20)} & 10.0\,{\scriptsize(30)} & 15.0\,{\scriptsize(50)} \\
    Qwen3-VL-8B~\cite{bai2025qwen3vl} & 0.0\,{\scriptsize(248)} & 0.0\,{\scriptsize(160)} & 0.0\,{\scriptsize(408)} \\
    Qwen3-VL-235B-A22B~\cite{bai2025qwen3vl} & 0.0\,{\scriptsize(248)} & 0.0\,{\scriptsize(160)} & 0.0\,{\scriptsize(408)} \\
    Qwen3-Omni-30B-A3B~\cite{xu2025qwen3omni} & 2.0\,{\scriptsize(248)} & 1.9\,{\scriptsize(160)} & 1.9\,{\scriptsize(408)} \\
    InternVL3.5-8B~\cite{wang2025internvl} & 0.4\,{\scriptsize(248)} & 0.6\,{\scriptsize(160)} & 0.5\,{\scriptsize(408)} \\
    LLaVA-OneVision-7B~\cite{li2025onevision} & 0.0\,{\scriptsize(248)} & 0.0\,{\scriptsize(160)} & 0.0\,{\scriptsize(408)} \\
    OneLLM-7B~\cite{han2024onellm} & 0.0\,{\scriptsize(248)} & 0.0\,{\scriptsize(160)} & 0.0\,{\scriptsize(408)} \\
    OneLLM-7B, all views & 0.0\,{\scriptsize(248)} & 0.0\,{\scriptsize(160)} & 0.0\,{\scriptsize(408)} \\
    OneLLM-7B, audio only & 0.0\,{\scriptsize(248)} & 0.0\,{\scriptsize(160)} & 0.0\,{\scriptsize(408)} \\
    OneLLM-7B, head IMU only & 12.1\,{\scriptsize(248)} & 13.4\,{\scriptsize(157)} & 12.7\,{\scriptsize(405)} \\
    StreamingVLM-7B~\cite{xu2025streamingvlm} & 0.0\,{\scriptsize(248)} & 0.0\,{\scriptsize(160)} & 0.0\,{\scriptsize(408)} \\
    StreamingVLM-7B, all views & 0.0\,{\scriptsize(248)} & 0.0\,{\scriptsize(160)} & 0.0\,{\scriptsize(408)} \\
    VideoJev-4B~\cite{zhu2026videojev} & 1.6\,{\scriptsize(248)} & 2.5\,{\scriptsize(160)} & 2.1\,{\scriptsize(408)} \\
    VideoJev-4B, all views & 0.0\,{\scriptsize(248)} & 2.5\,{\scriptsize(160)} & 1.2\,{\scriptsize(408)} \\
    Gemini 3.1 Pro$^{\dagger *}$~\cite{google2026gemini31pro} & 4.3\,{\scriptsize(70)} & 8.9\,{\scriptsize(45)} & 6.6\,{\scriptsize(115)} \\
    Gemini 3.8 Flash$^{\dagger *}$~\cite{google2026gemini38flash} & 4.2\,{\scriptsize(71)} & 2.2\,{\scriptsize(46)} & 3.2\,{\scriptsize(117)} \\
    GPT-6.1 Sol$^{*}$~\cite{openai2026gpt61sol} & 0.0\,{\scriptsize(70)} & 2.2\,{\scriptsize(46)} & 1.1\,{\scriptsize(116)} \\
    Claude Opus 5.5$^{*}$~\cite{anthropic2026opus55} & 0.0\,{\scriptsize(71)} & 0.0\,{\scriptsize(46)} & 0.0\,{\scriptsize(117)} \\
    Claude Opus 5.5$^{\ddagger}$~\cite{anthropic2026opus55} & --\,{\scriptsize(12)} & --\,{\scriptsize(13)} & --\,{\scriptsize(25)} \\
    Claude Opus 5.5, guided$^{\ddagger}$~\cite{anthropic2026opus55} & --\,{\scriptsize(12)} & --\,{\scriptsize(13)} & --\,{\scriptsize(25)} \\
    Frozen Qwen3-Omni features (control)~\cite{xu2025qwen3omni} & 42.7\,{\scriptsize(248)} & 50.6\,{\scriptsize(160)} & 46.7\,{\scriptsize(408)} \\
    \omnisense{} head, + voice & 56.0\,{\scriptsize(248)} & 61.9\,{\scriptsize(160)} & 59.0\,{\scriptsize(408)} \\
    \omnisense{} head, + sensors & 36.7\,{\scriptsize(248)} & 29.4\,{\scriptsize(160)} & 33.0\,{\scriptsize(408)} \\
    \bottomrule
  \end{tabular}\par\medskip
\end{table*}

%% file: sec/auto/supp_S7a.tex
\begin{table*}[!htbp]
  \centering
  \caption{\textbf{Chosen-answer balanced accuracy by label-drafting family.} This provenance comparison is descriptive, with the same fixed cohorts for every model. Bold\,/\,underline: best\,/\,second-best among model rows whose own $95\%$ interval is above chance ($50$); a column with one such row has bold only. A dash marks a cell that does not apply or has fewer than $30$ questions; small numbers give $n$. Row markers as in \cref{tab:mk-main}.}
  \label{tab:supp-drafter}
  \footnotesize
  \setlength{\tabcolsep}{3pt}
  \begin{tabular}{@{}lrrrr@{}}
    \toprule
    \textbf{Anticipate} & All & Gemini 3.1 Pro & Gemini 3.5 Flash & Other \\
    \midrule
    No video: text and session metadata & -- & -- & -- & -- \\
    No video: Qwen3-VL-235B, text only & 50.0\,{\scriptsize(1672)} & 50.0\,{\scriptsize(1407)} & 50.0\,{\scriptsize(207)} & 50.0\,{\scriptsize(58)} \\
    Human & 73.4\,{\scriptsize(78)} & 71.5\,{\scriptsize(69)} & --\,{\scriptsize(7)} & --\,{\scriptsize(2)}  \\
    Qwen3-VL-8B~\cite{bai2025qwen3vl} & 50.0\,{\scriptsize(1672)} & 50.0\,{\scriptsize(1407)} & 50.0\,{\scriptsize(207)} & 50.0\,{\scriptsize(58)} \\
    Qwen3-VL-235B-A22B~\cite{bai2025qwen3vl} & 50.0\,{\scriptsize(1672)} & 50.0\,{\scriptsize(1407)} & 50.0\,{\scriptsize(207)} & 50.0\,{\scriptsize(58)} \\
    Qwen3-Omni-30B-A3B~\cite{xu2025qwen3omni} & \textbf{52.2}\,{\scriptsize(1672)} & \textbf{52.3}\,{\scriptsize(1407)} & 52.3\,{\scriptsize(207)} & 50.7\,{\scriptsize(58)} \\
    InternVL3.5-8B~\cite{wang2025internvl} & 45.9\,{\scriptsize(1672)} & 46.0\,{\scriptsize(1407)} & 44.5\,{\scriptsize(207)} & 51.7\,{\scriptsize(58)} \\
    LLaVA-OneVision-7B~\cite{li2025onevision} & 50.0\,{\scriptsize(1672)} & 50.0\,{\scriptsize(1407)} & 50.0\,{\scriptsize(207)} & 50.0\,{\scriptsize(58)} \\
    OneLLM-7B~\cite{han2024onellm} & 50.0\,{\scriptsize(1672)} & 50.0\,{\scriptsize(1407)} & 50.0\,{\scriptsize(207)} & 50.0\,{\scriptsize(58)} \\
    OneLLM-7B, all views & 50.0\,{\scriptsize(1672)} & 50.0\,{\scriptsize(1407)} & 50.0\,{\scriptsize(207)} & 50.0\,{\scriptsize(58)} \\
    OneLLM-7B, audio only & 50.0\,{\scriptsize(1672)} & 50.0\,{\scriptsize(1407)} & 50.0\,{\scriptsize(207)} & 50.0\,{\scriptsize(58)} \\
    OneLLM-7B, head IMU only & 49.7\,{\scriptsize(1661)} & 50.2\,{\scriptsize(1399)} & 45.8\,{\scriptsize(204)} & 51.4\,{\scriptsize(58)} \\
    StreamingVLM-7B~\cite{xu2025streamingvlm} & 50.2\,{\scriptsize(1672)} & 50.2\,{\scriptsize(1407)} & 50.0\,{\scriptsize(207)} & 50.0\,{\scriptsize(58)} \\
    StreamingVLM-7B, all views & 51.2\,{\scriptsize(1672)} & 51.5\,{\scriptsize(1407)} & 49.4\,{\scriptsize(207)} & 50.0\,{\scriptsize(58)} \\
    VideoJev-4B~\cite{zhu2026videojev} & 52.7\,{\scriptsize(1672)} & 52.9\,{\scriptsize(1407)} & 52.5\,{\scriptsize(207)} & 50.5\,{\scriptsize(58)} \\
    VideoJev-4B, all views & 53.9\,{\scriptsize(1672)} & 53.8\,{\scriptsize(1407)} & 55.5\,{\scriptsize(207)} & 55.4\,{\scriptsize(58)} \\
    Gemini 3.1 Pro$^{\dagger *}$~\cite{google2026gemini31pro} & 52.3\,{\scriptsize(485)} & 51.2\,{\scriptsize(406)} & 57.5\,{\scriptsize(55)} & --\,{\scriptsize(24)} \\
    Gemini 3.8 Flash$^{\dagger *}$~\cite{google2026gemini38flash} & 51.5\,{\scriptsize(482)} & 50.6\,{\scriptsize(401)} & 60.0\,{\scriptsize(56)} & --\,{\scriptsize(25)} \\
    GPT-6.1 Sol$^{*}$~\cite{openai2026gpt61sol} & 49.1\,{\scriptsize(489)} & 48.7\,{\scriptsize(408)} & 52.9\,{\scriptsize(56)} & --\,{\scriptsize(25)} \\
    Claude Opus 5.5$^{*}$~\cite{anthropic2026opus55} & 49.9\,{\scriptsize(489)} & 49.3\,{\scriptsize(408)} & 53.3\,{\scriptsize(56)} & --\,{\scriptsize(25)} \\
    Claude Opus 5.5$^{\ddagger}$~\cite{anthropic2026opus55} & 50.0\,{\scriptsize(58)} & 50.0\,{\scriptsize(48)} & --\,{\scriptsize(8)} & --\,{\scriptsize(2)} \\
    Claude Opus 5.5, guided$^{\ddagger}$~\cite{anthropic2026opus55} & 50.0\,{\scriptsize(58)} & 50.0\,{\scriptsize(48)} & --\,{\scriptsize(8)} & --\,{\scriptsize(2)} \\
    Frozen Qwen3-Omni features (control)~\cite{xu2025qwen3omni} & 53.1\,{\scriptsize(1672)} & 52.9\,{\scriptsize(1407)} & 54.9\,{\scriptsize(207)} & 51.0\,{\scriptsize(58)} \\
    \omnisense{} head, + voice & 48.7\,{\scriptsize(1672)} & 47.6\,{\scriptsize(1407)} & 56.2\,{\scriptsize(207)} & 49.8\,{\scriptsize(58)} \\
    \omnisense{} head, + sensors & 50.2\,{\scriptsize(1672)} & 50.5\,{\scriptsize(1407)} & 49.3\,{\scriptsize(207)} & 47.7\,{\scriptsize(58)} \\
    \bottomrule
  \end{tabular}\par\medskip
  \begin{tabular}{@{}lrrrr@{}}
    \toprule
    \textbf{Detect} & All & Gemini 3.1 Pro & Gemini 3.5 Flash & Other \\
    \midrule
    No video: text and session metadata & -- & -- & -- & -- \\
    No video: Qwen3-VL-235B, text only & 50.0\,{\scriptsize(554)} & 50.0\,{\scriptsize(469)} & 50.0\,{\scriptsize(69)} & --\,{\scriptsize(16)} \\
    Human & 78.2\,{\scriptsize(78)} & 74.3\,{\scriptsize(69)} & --\,{\scriptsize(9)} & --  \\
    Qwen3-VL-8B~\cite{bai2025qwen3vl} & 50.0\,{\scriptsize(554)} & 50.0\,{\scriptsize(469)} & 50.0\,{\scriptsize(69)} & --\,{\scriptsize(16)} \\
    Qwen3-VL-235B-A22B~\cite{bai2025qwen3vl} & 50.0\,{\scriptsize(554)} & 50.0\,{\scriptsize(469)} & 50.0\,{\scriptsize(69)} & --\,{\scriptsize(16)} \\
    Qwen3-Omni-30B-A3B~\cite{xu2025qwen3omni} & 50.1\,{\scriptsize(554)} & 49.7\,{\scriptsize(469)} & 52.9\,{\scriptsize(69)} & --\,{\scriptsize(16)} \\
    InternVL3.5-8B~\cite{wang2025internvl} & 50.4\,{\scriptsize(554)} & 50.5\,{\scriptsize(469)} & 50.0\,{\scriptsize(69)} & --\,{\scriptsize(16)} \\
    LLaVA-OneVision-7B~\cite{li2025onevision} & 50.0\,{\scriptsize(554)} & 50.0\,{\scriptsize(469)} & 50.0\,{\scriptsize(69)} & --\,{\scriptsize(16)} \\
    OneLLM-7B~\cite{han2024onellm} & 50.0\,{\scriptsize(554)} & 50.0\,{\scriptsize(469)} & 50.0\,{\scriptsize(69)} & --\,{\scriptsize(16)} \\
    OneLLM-7B, all views & 50.0\,{\scriptsize(554)} & 50.0\,{\scriptsize(469)} & 50.0\,{\scriptsize(69)} & --\,{\scriptsize(16)} \\
    OneLLM-7B, audio only & 50.0\,{\scriptsize(554)} & 50.0\,{\scriptsize(469)} & 50.0\,{\scriptsize(69)} & --\,{\scriptsize(16)} \\
    OneLLM-7B, head IMU only & \textbf{52.9}\,{\scriptsize(551)} & 51.9\,{\scriptsize(467)} & 56.5\,{\scriptsize(68)} & --\,{\scriptsize(16)} \\
    StreamingVLM-7B~\cite{xu2025streamingvlm} & 50.0\,{\scriptsize(554)} & 50.0\,{\scriptsize(469)} & 50.0\,{\scriptsize(69)} & --\,{\scriptsize(16)} \\
    StreamingVLM-7B, all views & 50.0\,{\scriptsize(554)} & 50.0\,{\scriptsize(469)} & 50.0\,{\scriptsize(69)} & --\,{\scriptsize(16)} \\
    VideoJev-4B~\cite{zhu2026videojev} & 50.7\,{\scriptsize(554)} & 50.5\,{\scriptsize(469)} & 49.2\,{\scriptsize(69)} & --\,{\scriptsize(16)} \\
    VideoJev-4B, all views & 49.4\,{\scriptsize(554)} & 49.3\,{\scriptsize(469)} & 50.0\,{\scriptsize(69)} & --\,{\scriptsize(16)} \\
    Gemini 3.1 Pro$^{\dagger *}$~\cite{google2026gemini31pro} & 51.6\,{\scriptsize(156)} & 50.2\,{\scriptsize(130)} & --\,{\scriptsize(18)} & --\,{\scriptsize(8)} \\
    Gemini 3.8 Flash$^{\dagger *}$~\cite{google2026gemini38flash} & 50.8\,{\scriptsize(158)} & 52.2\,{\scriptsize(131)} & --\,{\scriptsize(19)} & --\,{\scriptsize(8)} \\
    GPT-6.1 Sol$^{*}$~\cite{openai2026gpt61sol} & 50.7\,{\scriptsize(157)} & 51.5\,{\scriptsize(130)} & --\,{\scriptsize(19)} & --\,{\scriptsize(8)} \\
    Claude Opus 5.5$^{*}$~\cite{anthropic2026opus55} & 50.0\,{\scriptsize(158)} & 50.0\,{\scriptsize(131)} & --\,{\scriptsize(19)} & --\,{\scriptsize(8)} \\
    Claude Opus 5.5$^{\ddagger}$~\cite{anthropic2026opus55} & 46.0\,{\scriptsize(39)} & 45.8\,{\scriptsize(35)} & --\,{\scriptsize(4)} & -- \\
    Claude Opus 5.5, guided$^{\ddagger}$~\cite{anthropic2026opus55} & 47.9\,{\scriptsize(39)} & 47.7\,{\scriptsize(35)} & --\,{\scriptsize(4)} & -- \\
    Frozen Qwen3-Omni features (control)~\cite{xu2025qwen3omni} & 47.9\,{\scriptsize(554)} & 47.0\,{\scriptsize(469)} & 49.6\,{\scriptsize(69)} & --\,{\scriptsize(16)} \\
    \omnisense{} head, + voice & 45.2\,{\scriptsize(554)} & 44.3\,{\scriptsize(469)} & 48.8\,{\scriptsize(69)} & --\,{\scriptsize(16)} \\
    \omnisense{} head, + sensors & 49.2\,{\scriptsize(554)} & 49.0\,{\scriptsize(469)} & 46.8\,{\scriptsize(69)} & --\,{\scriptsize(16)} \\
    \bottomrule
  \end{tabular}\par\medskip
\end{table*}
\begin{table*}[!htbp]
  \centering
  \caption{\textbf{Chosen-answer balanced accuracy by label-drafting family (continued).}}
  \footnotesize
  \setlength{\tabcolsep}{3pt}
  \begin{tabular}{@{}lrrrr@{}}
    \toprule
    \textbf{Who responded first?} & All & Gemini 3.1 Pro & Gemini 3.5 Flash & Other \\
    \midrule
    No video: text and session metadata & 57.6\,{\scriptsize(223)} & 59.9\,{\scriptsize(181)} & 48.2\,{\scriptsize(33)} & --\,{\scriptsize(9)} \\
    No video: Qwen3-VL-235B, text only & 53.3\,{\scriptsize(223)} & 53.1\,{\scriptsize(181)} & 50.0\,{\scriptsize(33)} & --\,{\scriptsize(9)} \\
    Human & 81.0\,{\scriptsize(95)} & 83.7\,{\scriptsize(70)} & --\,{\scriptsize(20)} & --\,{\scriptsize(5)}  \\
    Qwen3-VL-8B~\cite{bai2025qwen3vl} & 50.6\,{\scriptsize(223)} & 50.7\,{\scriptsize(181)} & 50.0\,{\scriptsize(33)} & --\,{\scriptsize(9)} \\
    Qwen3-VL-235B-A22B~\cite{bai2025qwen3vl} & 64.6\,{\scriptsize(223)} & 65.3\,{\scriptsize(181)} & 63.1\,{\scriptsize(33)} & --\,{\scriptsize(9)} \\
    Qwen3-Omni-30B-A3B~\cite{xu2025qwen3omni} & 54.5\,{\scriptsize(223)} & 54.7\,{\scriptsize(181)} & 53.7\,{\scriptsize(33)} & --\,{\scriptsize(9)} \\
    InternVL3.5-8B~\cite{wang2025internvl} & 49.3\,{\scriptsize(223)} & 49.1\,{\scriptsize(181)} & 50.0\,{\scriptsize(33)} & --\,{\scriptsize(9)} \\
    LLaVA-OneVision-7B~\cite{li2025onevision} & 48.1\,{\scriptsize(223)} & 46.0\,{\scriptsize(181)} & 59.9\,{\scriptsize(33)} & --\,{\scriptsize(9)} \\
    OneLLM-7B~\cite{han2024onellm} & 52.1\,{\scriptsize(223)} & 50.7\,{\scriptsize(181)} & 57.2\,{\scriptsize(33)} & --\,{\scriptsize(9)} \\
    OneLLM-7B, all views & 54.2\,{\scriptsize(223)} & 54.2\,{\scriptsize(181)} & 49.8\,{\scriptsize(33)} & --\,{\scriptsize(9)} \\
    OneLLM-7B, audio only & 50.9\,{\scriptsize(223)} & 51.7\,{\scriptsize(181)} & 39.7\,{\scriptsize(33)} & --\,{\scriptsize(9)} \\
    OneLLM-7B, head IMU only & 51.0\,{\scriptsize(223)} & 51.0\,{\scriptsize(181)} & 49.8\,{\scriptsize(33)} & --\,{\scriptsize(9)} \\
    StreamingVLM-7B~\cite{xu2025streamingvlm} & 49.5\,{\scriptsize(223)} & 49.8\,{\scriptsize(181)} & 47.1\,{\scriptsize(33)} & --\,{\scriptsize(9)} \\
    StreamingVLM-7B, all views & 49.9\,{\scriptsize(223)} & 49.1\,{\scriptsize(181)} & 53.1\,{\scriptsize(33)} & --\,{\scriptsize(9)} \\
    VideoJev-4B~\cite{zhu2026videojev} & 49.6\,{\scriptsize(223)} & 49.5\,{\scriptsize(181)} & 50.0\,{\scriptsize(33)} & --\,{\scriptsize(9)} \\
    VideoJev-4B, all views & 49.6\,{\scriptsize(223)} & 49.5\,{\scriptsize(181)} & 50.0\,{\scriptsize(33)} & --\,{\scriptsize(9)} \\
    Gemini 3.1 Pro$^{\dagger *}$~\cite{google2026gemini31pro} & 60.3\,{\scriptsize(61)} & 58.4\,{\scriptsize(54)} & --\,{\scriptsize(5)} & --\,{\scriptsize(2)} \\
    Gemini 3.8 Flash$^{\dagger *}$~\cite{google2026gemini38flash} & \underline{72.5}\,{\scriptsize(62)} & \underline{73.0}\,{\scriptsize(55)} & --\,{\scriptsize(5)} & --\,{\scriptsize(2)} \\
    GPT-6.1 Sol$^{*}$~\cite{openai2026gpt61sol} & 66.8\,{\scriptsize(63)} & 68.6\,{\scriptsize(56)} & --\,{\scriptsize(5)} & --\,{\scriptsize(2)} \\
    Claude Opus 5.5$^{*}$~\cite{anthropic2026opus55} & \textbf{75.5}\,{\scriptsize(63)} & \textbf{76.7}\,{\scriptsize(56)} & --\,{\scriptsize(5)} & --\,{\scriptsize(2)} \\
    Claude Opus 5.5$^{\ddagger}$~\cite{anthropic2026opus55} & --\,{\scriptsize(19)} & --\,{\scriptsize(14)} & --\,{\scriptsize(4)} & --\,{\scriptsize(1)} \\
    Claude Opus 5.5, guided$^{\ddagger}$~\cite{anthropic2026opus55} & --\,{\scriptsize(19)} & --\,{\scriptsize(14)} & --\,{\scriptsize(4)} & --\,{\scriptsize(1)} \\
    Frozen Qwen3-Omni features (control)~\cite{xu2025qwen3omni} & 50.4\,{\scriptsize(223)} & 52.9\,{\scriptsize(181)} & 42.3\,{\scriptsize(33)} & --\,{\scriptsize(9)} \\
    \omnisense{} head, + voice & 68.1\,{\scriptsize(223)} & 68.1\,{\scriptsize(181)} & 69.7\,{\scriptsize(33)} & --\,{\scriptsize(9)} \\
    \omnisense{} head, + sensors & 62.8\,{\scriptsize(223)} & 65.1\,{\scriptsize(181)} & 51.3\,{\scriptsize(33)} & --\,{\scriptsize(9)} \\
    \bottomrule
  \end{tabular}\par\medskip
  \begin{tabular}{@{}lrrrr@{}}
    \toprule
    \textbf{Corrected?} & All & Gemini 3.1 Pro & Gemini 3.5 Flash & Other \\
    \midrule
    No video: text and session metadata & 53.8\,{\scriptsize(455)} & 53.8\,{\scriptsize(373)} & 52.9\,{\scriptsize(63)} & --\,{\scriptsize(19)} \\
    No video: Qwen3-VL-235B, text only & 50.0\,{\scriptsize(455)} & 50.0\,{\scriptsize(373)} & 50.0\,{\scriptsize(63)} & --\,{\scriptsize(19)} \\
    Human & 78.0\,{\scriptsize(100)} & 75.6\,{\scriptsize(86)} & --\,{\scriptsize(14)} & --  \\
    Qwen3-VL-8B~\cite{bai2025qwen3vl} & 50.0\,{\scriptsize(455)} & 50.0\,{\scriptsize(373)} & 50.0\,{\scriptsize(63)} & --\,{\scriptsize(19)} \\
    Qwen3-VL-235B-A22B~\cite{bai2025qwen3vl} & 50.4\,{\scriptsize(455)} & 50.5\,{\scriptsize(373)} & 50.0\,{\scriptsize(63)} & --\,{\scriptsize(19)} \\
    Qwen3-Omni-30B-A3B~\cite{xu2025qwen3omni} & 50.2\,{\scriptsize(455)} & 50.3\,{\scriptsize(373)} & 49.6\,{\scriptsize(63)} & --\,{\scriptsize(19)} \\
    InternVL3.5-8B~\cite{wang2025internvl} & 50.4\,{\scriptsize(455)} & 50.5\,{\scriptsize(373)} & 50.0\,{\scriptsize(63)} & --\,{\scriptsize(19)} \\
    LLaVA-OneVision-7B~\cite{li2025onevision} & 51.0\,{\scriptsize(455)} & 51.3\,{\scriptsize(373)} & 46.8\,{\scriptsize(63)} & --\,{\scriptsize(19)} \\
    OneLLM-7B~\cite{han2024onellm} & 50.0\,{\scriptsize(455)} & 50.0\,{\scriptsize(373)} & 50.0\,{\scriptsize(63)} & --\,{\scriptsize(19)} \\
    OneLLM-7B, all views & 50.0\,{\scriptsize(455)} & 50.0\,{\scriptsize(373)} & 50.0\,{\scriptsize(63)} & --\,{\scriptsize(19)} \\
    OneLLM-7B, audio only & 50.0\,{\scriptsize(455)} & 50.0\,{\scriptsize(373)} & 50.0\,{\scriptsize(63)} & --\,{\scriptsize(19)} \\
    OneLLM-7B, head IMU only & 49.8\,{\scriptsize(455)} & 49.7\,{\scriptsize(373)} & 50.0\,{\scriptsize(63)} & --\,{\scriptsize(19)} \\
    StreamingVLM-7B~\cite{xu2025streamingvlm} & 50.4\,{\scriptsize(455)} & 50.2\,{\scriptsize(373)} & 51.4\,{\scriptsize(63)} & --\,{\scriptsize(19)} \\
    StreamingVLM-7B, all views & 48.7\,{\scriptsize(455)} & 48.8\,{\scriptsize(373)} & 47.9\,{\scriptsize(63)} & --\,{\scriptsize(19)} \\
    VideoJev-4B~\cite{zhu2026videojev} & 50.8\,{\scriptsize(455)} & 51.1\,{\scriptsize(373)} & 48.9\,{\scriptsize(63)} & --\,{\scriptsize(19)} \\
    VideoJev-4B, all views & 50.5\,{\scriptsize(455)} & 50.3\,{\scriptsize(373)} & 52.1\,{\scriptsize(63)} & --\,{\scriptsize(19)} \\
    Gemini 3.1 Pro$^{\dagger *}$~\cite{google2026gemini31pro} & 65.8\,{\scriptsize(129)} & 64.1\,{\scriptsize(101)} & --\,{\scriptsize(21)} & --\,{\scriptsize(7)} \\
    Gemini 3.8 Flash$^{\dagger *}$~\cite{google2026gemini38flash} & 66.1\,{\scriptsize(109)} & \underline{64.5}\,{\scriptsize(84)} & --\,{\scriptsize(19)} & --\,{\scriptsize(6)} \\
    GPT-6.1 Sol$^{*}$~\cite{openai2026gpt61sol} & \underline{66.6}\,{\scriptsize(129)} & \textbf{67.2}\,{\scriptsize(101)} & --\,{\scriptsize(21)} & --\,{\scriptsize(7)} \\
    Claude Opus 5.5$^{*}$~\cite{anthropic2026opus55} & 55.9\,{\scriptsize(128)} & 54.5\,{\scriptsize(100)} & --\,{\scriptsize(21)} & --\,{\scriptsize(7)} \\
    Claude Opus 5.5$^{\ddagger}$~\cite{anthropic2026opus55} & \textbf{76.7}\,{\scriptsize(30)} & --\,{\scriptsize(26)} & --\,{\scriptsize(4)} & -- \\
    Claude Opus 5.5, guided$^{\ddagger}$~\cite{anthropic2026opus55} & 63.3\,{\scriptsize(30)} & --\,{\scriptsize(26)} & --\,{\scriptsize(4)} & -- \\
    Frozen Qwen3-Omni features (control)~\cite{xu2025qwen3omni} & 48.7\,{\scriptsize(455)} & 49.4\,{\scriptsize(373)} & 44.3\,{\scriptsize(63)} & --\,{\scriptsize(19)} \\
    \omnisense{} head, + voice & 50.9\,{\scriptsize(455)} & 51.7\,{\scriptsize(373)} & 48.6\,{\scriptsize(63)} & --\,{\scriptsize(19)} \\
    \omnisense{} head, + sensors & 51.3\,{\scriptsize(455)} & 51.0\,{\scriptsize(373)} & 51.1\,{\scriptsize(63)} & --\,{\scriptsize(19)} \\
    \bottomrule
  \end{tabular}\par\medskip
\end{table*}

%% file: sec/auto/supp_S7b.tex
\begin{table*}[!htbp]
  \centering
  \caption{\textbf{Chosen-answer balanced accuracy by review decision.} Early tasks use clean negatives only; rejected-look-alike false alarms have their home in the negative-kind table. Bold\,/\,underline: best\,/\,second-best among model rows whose own $95\%$ interval is above chance ($50$); a column with one such row has bold only. A dash marks a cell that does not apply or has fewer than $30$ questions; small numbers give $n$. Accepted and edited are the review actions recorded by the labeller. Row markers as in \cref{tab:mk-main}.}
  \label{tab:supp-review}
  \footnotesize
  \setlength{\tabcolsep}{3pt}
  \begin{tabular}{@{}lrrrr@{}}
    \toprule
    \textbf{Anticipate} & All vs clean & Accepted & Edited & None/other \\
    \midrule
    No video: text and session metadata & -- & -- & -- & -- \\
    No video: Qwen3-VL-235B, text only & 50.0\,{\scriptsize(1041)} & 50.0\,{\scriptsize(857)} & 50.0\,{\scriptsize(175)} & --\,{\scriptsize(9)} \\
    Human & 65.8\,{\scriptsize(40)} & 64.6\,{\scriptsize(30)} & --\,{\scriptsize(10)} & --  \\
    Qwen3-VL-8B~\cite{bai2025qwen3vl} & 50.0\,{\scriptsize(1041)} & 50.0\,{\scriptsize(857)} & 50.0\,{\scriptsize(175)} & --\,{\scriptsize(9)} \\
    Qwen3-VL-235B-A22B~\cite{bai2025qwen3vl} & 50.0\,{\scriptsize(1041)} & 50.0\,{\scriptsize(857)} & 50.0\,{\scriptsize(175)} & --\,{\scriptsize(9)} \\
    Qwen3-Omni-30B-A3B~\cite{xu2025qwen3omni} & \underline{51.9}\,{\scriptsize(1041)} & 51.3\,{\scriptsize(857)} & \textbf{54.7}\,{\scriptsize(175)} & --\,{\scriptsize(9)} \\
    InternVL3.5-8B~\cite{wang2025internvl} & 49.6\,{\scriptsize(1041)} & 49.2\,{\scriptsize(857)} & 51.4\,{\scriptsize(175)} & --\,{\scriptsize(9)} \\
    LLaVA-OneVision-7B~\cite{li2025onevision} & 50.0\,{\scriptsize(1041)} & 50.0\,{\scriptsize(857)} & 50.0\,{\scriptsize(175)} & --\,{\scriptsize(9)} \\
    OneLLM-7B~\cite{han2024onellm} & 50.0\,{\scriptsize(1041)} & 50.0\,{\scriptsize(857)} & 50.0\,{\scriptsize(175)} & --\,{\scriptsize(9)} \\
    OneLLM-7B, all views & 50.0\,{\scriptsize(1041)} & 50.0\,{\scriptsize(857)} & 50.0\,{\scriptsize(175)} & --\,{\scriptsize(9)} \\
    OneLLM-7B, audio only & 50.0\,{\scriptsize(1041)} & 50.0\,{\scriptsize(857)} & 50.0\,{\scriptsize(175)} & --\,{\scriptsize(9)} \\
    OneLLM-7B, head IMU only & 50.4\,{\scriptsize(1039)} & 49.8\,{\scriptsize(855)} & 51.2\,{\scriptsize(175)} & --\,{\scriptsize(9)} \\
    StreamingVLM-7B~\cite{xu2025streamingvlm} & 50.3\,{\scriptsize(1041)} & 50.3\,{\scriptsize(857)} & 50.0\,{\scriptsize(175)} & --\,{\scriptsize(9)} \\
    StreamingVLM-7B, all views & 51.1\,{\scriptsize(1041)} & 50.2\,{\scriptsize(857)} & 55.0\,{\scriptsize(175)} & --\,{\scriptsize(9)} \\
    VideoJev-4B~\cite{zhu2026videojev} & 50.6\,{\scriptsize(1041)} & 50.7\,{\scriptsize(857)} & 50.2\,{\scriptsize(175)} & --\,{\scriptsize(9)} \\
    VideoJev-4B, all views & 52.1\,{\scriptsize(1041)} & 51.4\,{\scriptsize(857)} & 55.3\,{\scriptsize(175)} & --\,{\scriptsize(9)} \\
    Gemini 3.1 Pro$^{\dagger *}$~\cite{google2026gemini31pro} & \textbf{53.7}\,{\scriptsize(307)} & 53.1\,{\scriptsize(244)} & 55.6\,{\scriptsize(61)} & --\,{\scriptsize(2)} \\
    Gemini 3.8 Flash$^{\dagger *}$~\cite{google2026gemini38flash} & 51.3\,{\scriptsize(306)} & 50.6\,{\scriptsize(244)} & 54.0\,{\scriptsize(60)} & --\,{\scriptsize(2)} \\
    GPT-6.1 Sol$^{*}$~\cite{openai2026gpt61sol} & 50.3\,{\scriptsize(309)} & 51.2\,{\scriptsize(246)} & 47.0\,{\scriptsize(61)} & --\,{\scriptsize(2)} \\
    Claude Opus 5.5$^{*}$~\cite{anthropic2026opus55} & 49.9\,{\scriptsize(309)} & 50.2\,{\scriptsize(246)} & 48.5\,{\scriptsize(61)} & --\,{\scriptsize(2)} \\
    Claude Opus 5.5$^{\ddagger}$~\cite{anthropic2026opus55} & 50.0\,{\scriptsize(31)} & --\,{\scriptsize(24)} & --\,{\scriptsize(7)} & -- \\
    Claude Opus 5.5, guided$^{\ddagger}$~\cite{anthropic2026opus55} & 50.0\,{\scriptsize(31)} & --\,{\scriptsize(24)} & --\,{\scriptsize(7)} & -- \\
    Frozen Qwen3-Omni features (control)~\cite{xu2025qwen3omni} & 53.0\,{\scriptsize(1041)} & 53.4\,{\scriptsize(857)} & 49.4\,{\scriptsize(175)} & --\,{\scriptsize(9)} \\
    \omnisense{} head, + voice & 49.0\,{\scriptsize(1041)} & 48.8\,{\scriptsize(857)} & 48.7\,{\scriptsize(175)} & --\,{\scriptsize(9)} \\
    \omnisense{} head, + sensors & 49.2\,{\scriptsize(1041)} & 47.6\,{\scriptsize(857)} & 56.0\,{\scriptsize(175)} & --\,{\scriptsize(9)} \\
    \bottomrule
  \end{tabular}\par\medskip
  \begin{tabular}{@{}lrrrr@{}}
    \toprule
    \textbf{Detect} & All vs clean & Accepted & Edited & None/other \\
    \midrule
    No video: text and session metadata & -- & -- & -- & -- \\
    No video: Qwen3-VL-235B, text only & 50.0\,{\scriptsize(394)} & 50.0\,{\scriptsize(329)} & 50.0\,{\scriptsize(62)} & --\,{\scriptsize(3)} \\
    Human & 75.7\,{\scriptsize(48)} & 71.6\,{\scriptsize(35)} & --\,{\scriptsize(13)} & --  \\
    Qwen3-VL-8B~\cite{bai2025qwen3vl} & 50.0\,{\scriptsize(394)} & 50.0\,{\scriptsize(329)} & 50.0\,{\scriptsize(62)} & --\,{\scriptsize(3)} \\
    Qwen3-VL-235B-A22B~\cite{bai2025qwen3vl} & 50.0\,{\scriptsize(394)} & 50.0\,{\scriptsize(329)} & 50.0\,{\scriptsize(62)} & --\,{\scriptsize(3)} \\
    Qwen3-Omni-30B-A3B~\cite{xu2025qwen3omni} & 50.0\,{\scriptsize(394)} & 49.7\,{\scriptsize(329)} & 51.5\,{\scriptsize(62)} & --\,{\scriptsize(3)} \\
    InternVL3.5-8B~\cite{wang2025internvl} & 50.5\,{\scriptsize(394)} & 50.6\,{\scriptsize(329)} & 50.0\,{\scriptsize(62)} & --\,{\scriptsize(3)} \\
    LLaVA-OneVision-7B~\cite{li2025onevision} & 50.0\,{\scriptsize(394)} & 50.0\,{\scriptsize(329)} & 50.0\,{\scriptsize(62)} & --\,{\scriptsize(3)} \\
    OneLLM-7B~\cite{han2024onellm} & 50.0\,{\scriptsize(394)} & 50.0\,{\scriptsize(329)} & 50.0\,{\scriptsize(62)} & --\,{\scriptsize(3)} \\
    OneLLM-7B, all views & 50.0\,{\scriptsize(394)} & 50.0\,{\scriptsize(329)} & 50.0\,{\scriptsize(62)} & --\,{\scriptsize(3)} \\
    OneLLM-7B, audio only & 50.0\,{\scriptsize(394)} & 50.0\,{\scriptsize(329)} & 50.0\,{\scriptsize(62)} & --\,{\scriptsize(3)} \\
    OneLLM-7B, head IMU only & 53.2\,{\scriptsize(394)} & 53.3\,{\scriptsize(329)} & 52.3\,{\scriptsize(62)} & --\,{\scriptsize(3)} \\
    StreamingVLM-7B~\cite{xu2025streamingvlm} & 50.0\,{\scriptsize(394)} & 50.0\,{\scriptsize(329)} & 50.0\,{\scriptsize(62)} & --\,{\scriptsize(3)} \\
    StreamingVLM-7B, all views & 50.0\,{\scriptsize(394)} & 50.0\,{\scriptsize(329)} & 50.0\,{\scriptsize(62)} & --\,{\scriptsize(3)} \\
    VideoJev-4B~\cite{zhu2026videojev} & 50.9\,{\scriptsize(394)} & 50.7\,{\scriptsize(329)} & 52.1\,{\scriptsize(62)} & --\,{\scriptsize(3)} \\
    VideoJev-4B, all views & 50.0\,{\scriptsize(394)} & 50.0\,{\scriptsize(329)} & 50.0\,{\scriptsize(62)} & --\,{\scriptsize(3)} \\
    Gemini 3.1 Pro$^{\dagger *}$~\cite{google2026gemini31pro} & 52.7\,{\scriptsize(111)} & 53.1\,{\scriptsize(89)} & --\,{\scriptsize(20)} & --\,{\scriptsize(2)} \\
    Gemini 3.8 Flash$^{\dagger *}$~\cite{google2026gemini38flash} & 50.3\,{\scriptsize(112)} & 49.0\,{\scriptsize(89)} & --\,{\scriptsize(21)} & --\,{\scriptsize(2)} \\
    GPT-6.1 Sol$^{*}$~\cite{openai2026gpt61sol} & 51.2\,{\scriptsize(111)} & 51.6\,{\scriptsize(88)} & --\,{\scriptsize(21)} & --\,{\scriptsize(2)} \\
    Claude Opus 5.5$^{*}$~\cite{anthropic2026opus55} & 50.0\,{\scriptsize(112)} & 50.0\,{\scriptsize(89)} & --\,{\scriptsize(21)} & --\,{\scriptsize(2)} \\
    Claude Opus 5.5$^{\ddagger}$~\cite{anthropic2026opus55} & --\,{\scriptsize(26)} & --\,{\scriptsize(18)} & --\,{\scriptsize(8)} & -- \\
    Claude Opus 5.5, guided$^{\ddagger}$~\cite{anthropic2026opus55} & --\,{\scriptsize(26)} & --\,{\scriptsize(18)} & --\,{\scriptsize(8)} & -- \\
    Frozen Qwen3-Omni features (control)~\cite{xu2025qwen3omni} & 49.9\,{\scriptsize(394)} & 50.5\,{\scriptsize(329)} & 46.1\,{\scriptsize(62)} & --\,{\scriptsize(3)} \\
    \omnisense{} head, + voice & 46.6\,{\scriptsize(394)} & 47.0\,{\scriptsize(329)} & 44.7\,{\scriptsize(62)} & --\,{\scriptsize(3)} \\
    \omnisense{} head, + sensors & 47.4\,{\scriptsize(394)} & 46.4\,{\scriptsize(329)} & 51.1\,{\scriptsize(62)} & --\,{\scriptsize(3)} \\
    \bottomrule
  \end{tabular}\par\medskip
\end{table*}
\begin{table*}[!htbp]
  \centering
  \caption{\textbf{Chosen-answer balanced accuracy by review decision (continued).}}
  \footnotesize
  \setlength{\tabcolsep}{3pt}
  \begin{tabular}{@{}lrrrr@{}}
    \toprule
    \textbf{Who responded first?} & All & Accepted & Edited & None/other \\
    \midrule
    No video: text and session metadata & 57.6\,{\scriptsize(223)} & 56.9\,{\scriptsize(188)} & 59.5\,{\scriptsize(34)} & --\,{\scriptsize(1)} \\
    No video: Qwen3-VL-235B, text only & 53.3\,{\scriptsize(223)} & 54.7\,{\scriptsize(188)} & 45.8\,{\scriptsize(34)} & --\,{\scriptsize(1)} \\
    Human & 81.0\,{\scriptsize(95)} & 76.7\,{\scriptsize(60)} & 87.5\,{\scriptsize(30)} & --\,{\scriptsize(5)}  \\
    Qwen3-VL-8B~\cite{bai2025qwen3vl} & 50.6\,{\scriptsize(223)} & 50.0\,{\scriptsize(188)} & 54.2\,{\scriptsize(34)} & --\,{\scriptsize(1)} \\
    Qwen3-VL-235B-A22B~\cite{bai2025qwen3vl} & 64.6\,{\scriptsize(223)} & 66.3\,{\scriptsize(188)} & 57.2\,{\scriptsize(34)} & --\,{\scriptsize(1)} \\
    Qwen3-Omni-30B-A3B~\cite{xu2025qwen3omni} & 54.5\,{\scriptsize(223)} & 55.8\,{\scriptsize(188)} & 49.2\,{\scriptsize(34)} & --\,{\scriptsize(1)} \\
    InternVL3.5-8B~\cite{wang2025internvl} & 49.3\,{\scriptsize(223)} & 50.0\,{\scriptsize(188)} & 45.5\,{\scriptsize(34)} & --\,{\scriptsize(1)} \\
    LLaVA-OneVision-7B~\cite{li2025onevision} & 48.1\,{\scriptsize(223)} & 49.8\,{\scriptsize(188)} & 40.2\,{\scriptsize(34)} & --\,{\scriptsize(1)} \\
    OneLLM-7B~\cite{han2024onellm} & 52.1\,{\scriptsize(223)} & 50.4\,{\scriptsize(188)} & 64.4\,{\scriptsize(34)} & --\,{\scriptsize(1)} \\
    OneLLM-7B, all views & 54.2\,{\scriptsize(223)} & 53.4\,{\scriptsize(188)} & \textbf{59.1}\,{\scriptsize(34)} & --\,{\scriptsize(1)} \\
    OneLLM-7B, audio only & 50.9\,{\scriptsize(223)} & 49.3\,{\scriptsize(188)} & 59.8\,{\scriptsize(34)} & --\,{\scriptsize(1)} \\
    OneLLM-7B, head IMU only & 51.0\,{\scriptsize(223)} & 51.2\,{\scriptsize(188)} & 50.4\,{\scriptsize(34)} & --\,{\scriptsize(1)} \\
    StreamingVLM-7B~\cite{xu2025streamingvlm} & 49.5\,{\scriptsize(223)} & 49.8\,{\scriptsize(188)} & 47.7\,{\scriptsize(34)} & --\,{\scriptsize(1)} \\
    StreamingVLM-7B, all views & 49.9\,{\scriptsize(223)} & 50.2\,{\scriptsize(188)} & 47.7\,{\scriptsize(34)} & --\,{\scriptsize(1)} \\
    VideoJev-4B~\cite{zhu2026videojev} & 49.6\,{\scriptsize(223)} & 50.0\,{\scriptsize(188)} & 47.7\,{\scriptsize(34)} & --\,{\scriptsize(1)} \\
    VideoJev-4B, all views & 49.6\,{\scriptsize(223)} & 50.0\,{\scriptsize(188)} & 47.7\,{\scriptsize(34)} & --\,{\scriptsize(1)} \\
    Gemini 3.1 Pro$^{\dagger *}$~\cite{google2026gemini31pro} & 60.3\,{\scriptsize(61)} & 59.4\,{\scriptsize(52)} & --\,{\scriptsize(9)} & -- \\
    Gemini 3.8 Flash$^{\dagger *}$~\cite{google2026gemini38flash} & \underline{72.5}\,{\scriptsize(62)} & 70.0\,{\scriptsize(53)} & --\,{\scriptsize(9)} & -- \\
    GPT-6.1 Sol$^{*}$~\cite{openai2026gpt61sol} & 66.8\,{\scriptsize(63)} & 65.6\,{\scriptsize(54)} & --\,{\scriptsize(9)} & -- \\
    Claude Opus 5.5$^{*}$~\cite{anthropic2026opus55} & \textbf{75.5}\,{\scriptsize(63)} & \textbf{73.6}\,{\scriptsize(54)} & --\,{\scriptsize(9)} & -- \\
    Claude Opus 5.5$^{\ddagger}$~\cite{anthropic2026opus55} & --\,{\scriptsize(19)} & --\,{\scriptsize(12)} & --\,{\scriptsize(6)} & --\,{\scriptsize(1)} \\
    Claude Opus 5.5, guided$^{\ddagger}$~\cite{anthropic2026opus55} & --\,{\scriptsize(19)} & --\,{\scriptsize(12)} & --\,{\scriptsize(6)} & --\,{\scriptsize(1)} \\
    Frozen Qwen3-Omni features (control)~\cite{xu2025qwen3omni} & 50.4\,{\scriptsize(223)} & 51.6\,{\scriptsize(188)} & 47.0\,{\scriptsize(34)} & --\,{\scriptsize(1)} \\
    \omnisense{} head, + voice & 68.1\,{\scriptsize(223)} & \underline{70.4}\,{\scriptsize(188)} & 54.5\,{\scriptsize(34)} & --\,{\scriptsize(1)} \\
    \omnisense{} head, + sensors & 62.8\,{\scriptsize(223)} & 64.7\,{\scriptsize(188)} & 50.8\,{\scriptsize(34)} & --\,{\scriptsize(1)} \\
    \bottomrule
  \end{tabular}\par\medskip
  \begin{tabular}{@{}lrrrr@{}}
    \toprule
    \textbf{Corrected?} & All & Accepted & Edited & None/other \\
    \midrule
    No video: text and session metadata & 53.8\,{\scriptsize(455)} & 52.6\,{\scriptsize(372)} & 59.7\,{\scriptsize(77)} & --\,{\scriptsize(6)} \\
    No video: Qwen3-VL-235B, text only & 50.0\,{\scriptsize(455)} & 50.0\,{\scriptsize(372)} & 50.0\,{\scriptsize(77)} & --\,{\scriptsize(6)} \\
    Human & 78.0\,{\scriptsize(100)} & 75.0\,{\scriptsize(71)} & --\,{\scriptsize(29)} & --  \\
    Qwen3-VL-8B~\cite{bai2025qwen3vl} & 50.0\,{\scriptsize(455)} & 50.0\,{\scriptsize(372)} & 50.0\,{\scriptsize(77)} & --\,{\scriptsize(6)} \\
    Qwen3-VL-235B-A22B~\cite{bai2025qwen3vl} & 50.4\,{\scriptsize(455)} & 50.5\,{\scriptsize(372)} & 50.0\,{\scriptsize(77)} & --\,{\scriptsize(6)} \\
    Qwen3-Omni-30B-A3B~\cite{xu2025qwen3omni} & 50.2\,{\scriptsize(455)} & 50.2\,{\scriptsize(372)} & 50.0\,{\scriptsize(77)} & --\,{\scriptsize(6)} \\
    InternVL3.5-8B~\cite{wang2025internvl} & 50.4\,{\scriptsize(455)} & 50.2\,{\scriptsize(372)} & 51.3\,{\scriptsize(77)} & --\,{\scriptsize(6)} \\
    LLaVA-OneVision-7B~\cite{li2025onevision} & 51.0\,{\scriptsize(455)} & 51.1\,{\scriptsize(372)} & 52.3\,{\scriptsize(77)} & --\,{\scriptsize(6)} \\
    OneLLM-7B~\cite{han2024onellm} & 50.0\,{\scriptsize(455)} & 50.0\,{\scriptsize(372)} & 50.0\,{\scriptsize(77)} & --\,{\scriptsize(6)} \\
    OneLLM-7B, all views & 50.0\,{\scriptsize(455)} & 50.0\,{\scriptsize(372)} & 50.0\,{\scriptsize(77)} & --\,{\scriptsize(6)} \\
    OneLLM-7B, audio only & 50.0\,{\scriptsize(455)} & 50.0\,{\scriptsize(372)} & 50.0\,{\scriptsize(77)} & --\,{\scriptsize(6)} \\
    OneLLM-7B, head IMU only & 49.8\,{\scriptsize(455)} & 49.7\,{\scriptsize(372)} & 50.0\,{\scriptsize(77)} & --\,{\scriptsize(6)} \\
    StreamingVLM-7B~\cite{xu2025streamingvlm} & 50.4\,{\scriptsize(455)} & 50.2\,{\scriptsize(372)} & 51.3\,{\scriptsize(77)} & --\,{\scriptsize(6)} \\
    StreamingVLM-7B, all views & 48.7\,{\scriptsize(455)} & 48.8\,{\scriptsize(372)} & 49.1\,{\scriptsize(77)} & --\,{\scriptsize(6)} \\
    VideoJev-4B~\cite{zhu2026videojev} & 50.8\,{\scriptsize(455)} & 50.7\,{\scriptsize(372)} & 51.3\,{\scriptsize(77)} & --\,{\scriptsize(6)} \\
    VideoJev-4B, all views & 50.5\,{\scriptsize(455)} & 50.1\,{\scriptsize(372)} & 52.5\,{\scriptsize(77)} & --\,{\scriptsize(6)} \\
    Gemini 3.1 Pro$^{\dagger *}$~\cite{google2026gemini31pro} & 65.8\,{\scriptsize(129)} & 63.1\,{\scriptsize(99)} & --\,{\scriptsize(27)} & --\,{\scriptsize(3)} \\
    Gemini 3.8 Flash$^{\dagger *}$~\cite{google2026gemini38flash} & 66.1\,{\scriptsize(109)} & \textbf{65.9}\,{\scriptsize(82)} & --\,{\scriptsize(24)} & --\,{\scriptsize(3)} \\
    GPT-6.1 Sol$^{*}$~\cite{openai2026gpt61sol} & \underline{66.6}\,{\scriptsize(129)} & \underline{65.7}\,{\scriptsize(99)} & --\,{\scriptsize(27)} & --\,{\scriptsize(3)} \\
    Claude Opus 5.5$^{*}$~\cite{anthropic2026opus55} & 55.9\,{\scriptsize(128)} & 55.4\,{\scriptsize(98)} & --\,{\scriptsize(27)} & --\,{\scriptsize(3)} \\
    Claude Opus 5.5$^{\ddagger}$~\cite{anthropic2026opus55} & \textbf{76.7}\,{\scriptsize(30)} & --\,{\scriptsize(23)} & --\,{\scriptsize(7)} & -- \\
    Claude Opus 5.5, guided$^{\ddagger}$~\cite{anthropic2026opus55} & 63.3\,{\scriptsize(30)} & --\,{\scriptsize(23)} & --\,{\scriptsize(7)} & -- \\
    Frozen Qwen3-Omni features (control)~\cite{xu2025qwen3omni} & 48.7\,{\scriptsize(455)} & 49.4\,{\scriptsize(372)} & 44.9\,{\scriptsize(77)} & --\,{\scriptsize(6)} \\
    \omnisense{} head, + voice & 50.9\,{\scriptsize(455)} & 50.2\,{\scriptsize(372)} & 54.3\,{\scriptsize(77)} & --\,{\scriptsize(6)} \\
    \omnisense{} head, + sensors & 51.3\,{\scriptsize(455)} & 52.0\,{\scriptsize(372)} & 49.2\,{\scriptsize(77)} & --\,{\scriptsize(6)} \\
    \bottomrule
  \end{tabular}\par\medskip
\end{table*}

%% file: sec/auto/supp_S9.tex
\begin{table*}[!htbp]
  \centering
  \caption{\textbf{The human study.} Counts distinguish individual human participants, shared questions and questions with usable answers. Panel (b) and the main text use the questions answered by every participant, with mean pairwise raw agreement and Fleiss $\kappa$. Onset agreement counts participant-pair comparisons, not unique mistakes. Offsets are relative to audited onset and use per-mistake averages of the available marks.}
  \label{tab:supp-human}
  \footnotesize
  \setlength{\tabcolsep}{4pt}
  \begin{tabular}{@{}lrrrrr@{}}
    \toprule
    \textbf{(a) Usable answers} & Anticipate & Detect & Who responds first? & Who responded first? & Corrected? \\
    \midrule
    Participant 1 & 16 & 17 & 20 & 19 & 20 \\
    Participant 2 & 15 & 15 & 20 & 19 & 20 \\
    Participant 3 & 14 & 14 & 20 & 19 & 20 \\
    Participant 4 & 18 & 15 & 20 & 19 & 20 \\
    Participant 5 & 15 & 17 & 20 & 19 & 20 \\
    All human participants & 78 & 78 & 100 & 95 & 100 \\
    \bottomrule
  \end{tabular}\par\medskip
  \begin{tabular}{@{}lrrrr@{}}
    \toprule
    \textbf{(b) Questions answered by all participants} & Shared $n$ & All agree (\%) & Pairwise (\%) & Fleiss $\kappa$ \\
    \midrule
    Anticipate & 8 & 50.0 & 75.0 & 0.49 \\
    Detect & 8 & 50.0 & 75.0 & 0.49 \\
    Who responds first? & 8 & 25.0 & 62.5 & 0.20 \\
    Who responded first? & 19 & 31.6 & 70.5 & 0.41 \\
    Corrected? & 10 & 50.0 & 78.0 & 0.55 \\
    \midrule
    All shared questions & 53 & 39.6 & 72.1 & 0.44 \\
    \bottomrule
  \end{tabular}\par\medskip
  \begin{tabular}{@{}lrr@{}}
    \toprule
    \textbf{(c) First visible, relative to labelled onset} & Mistakes & Median offset (s) \\
    \midrule
    Onset from the video pass & 15 & 1.4 \\
    Onset from a speech line & 13 & $-$1.3 \\
    All mistakes marked by every participant & 28 & 1.3 \\
    \midrule
    Mark pairs within $1$\,s of each other & 69 (24\%) & median gap 3.2 \\
    \bottomrule
  \end{tabular}
\end{table*}

%% file: sec/auto/human_per_person.tex
\begin{table*}[!htbp]\centering\small
\caption{\textbf{Individual human participants.} Descriptive chosen-answer BA [95\% grouped interval] ($n$); small individual samples are shown explicitly, not ranked. Anticipation and detection use the history-matched questions.}
\label{tab:suppl-human-individual}\setlength{\tabcolsep}{4pt}
\begin{tabular}{@{}lccccc@{}}\toprule Participant & Anticipate & Detect & Who responds first? & Who responded first? & Corrected? \\ \midrule
Participant 1 & 70.8 [45.0, 93.8] (16) & 71.4 [50.0, 88.9] (17) & 75.0 [60.7, 89.0] (20) & 78.4 [60.7, 95.0] (19) & 65.0 [45.8, 86.7] (20) \\
Participant 2 & 77.5 [50.0, 100.0] (15) & 90.0 [75.0, 100.0] (15) & 80.0 [60.6, 94.4] (20) & 90.9 [78.6, 100.0] (19) & 75.0 [52.5, 94.4] (20) \\
Participant 3 & 52.1 [30.0, 75.0] (14) & 66.7 [35.0, 100.0] (14) & 75.0 [39.3, 93.3] (20) & 84.7 [58.9, 100.0] (19) & 80.0 [56.4, 100.0] (20) \\
Participant 4 & 78.3 [63.2, 100.0] (18) & 75.0 [50.0, 87.9] (15) & 85.0 [66.2, 100.0] (20) & 81.8 [66.7, 94.4] (19) & 85.0 [71.4, 100.0] (20) \\
Participant 5 & 91.7 [68.8, 97.7] (15) & 84.5 [66.7, 100.0] (17) & 85.0 [69.3, 100.0] (20) & 69.3 [42.9, 88.9] (19) & 85.0 [68.7, 100.0] (20) \\
\bottomrule\end{tabular}\end{table*}

%% file: sec/auto/review_origin_table.tex
\begin{table*}[!htbp]\centering
\caption{\textbf{Provenance strata for Gemini 3.1 Pro.} BA with grouped intervals; strata are descriptive, not paired own-draft effects. A stratum needs at least $10$ mistake questions (yes/no tasks) or $20$ questions (two-option tasks); accepted unchanged means accepted with no field changed, edited means the action was edited or any field changed. Pro/video and Flash/speech are the same split and cannot separate drafter from onset source. Counts across the benchmark: $\reviewOriginPro{}$ Pro, $\reviewOriginFlash{}$ Flash, $\reviewOriginClaude{}$ author edits entered through an agent interface and $\reviewOriginHuman{}$ auditor-added origins; $\reviewAccepted{}$ unchanged, $\reviewEdited{}$ edited and $\reviewOriginHuman{}$ auditor-added mistakes. The edited total includes $\reviewEditNoAction{}$ verified edit without an action field; score rows use only the $\reviewEditedAction{}$ edits with that field. Only $\reviewOriginHuman{}$ auditor-added mistakes exist, too few to test. Small strata have no estimate; each yes/no stratum keeps the same negatives.}
\label{tab:suppl-review-origin}\small\setlength{\tabcolsep}{5pt}
\begin{tabular}{@{}llrl@{}}\toprule Task & Stratum & Questions & BA [interval] \\ \midrule
Anticipation & Pro video-pass drafts & 464 & 51.2 [47.8, 54.6] \\
 & Flash speech-pass drafts & 377 & 56.2 [46.1, 75.5] \\
 & Accepted unchanged & 447 & 52.1 [48.0, 55.2] \\
 & Edited, action recorded & 398 & 50.4 [45.8, 57.0] \\
\addlinespace[3pt]
Detection at annotated onset & Pro video-pass drafts & 148 & 49.7 [46.7, 53.9] \\
 & Flash speech-pass drafts & 122 & too few \\
 & Accepted unchanged & 141 & 52.5 [47.3, 58.2] \\
 & Edited, action recorded & 129 & 46.7 [43.9, 48.7] \\
\addlinespace[3pt]
First-response identification & Pro video-pass drafts & 54 & 58.4 [43.5, 71.2] \\
 & Flash speech-pass drafts & 5 & too few \\
 & Accepted unchanged & 46 & 54.7 [36.8, 64.0] \\
 & Edited, action recorded & 15 & too few \\
\addlinespace[3pt]
Correction completion & Pro video-pass drafts & 101 & 64.1 [57.4, 76.1] \\
 & Flash speech-pass drafts & 21 & 61.8 [44.4, 81.7] \\
 & Accepted unchanged & 89 & 63.6 [58.0, 74.2] \\
 & Edited, action recorded & 35 & 65.4 [49.3, 82.6] \\
\addlinespace[3pt]
\bottomrule\end{tabular}\end{table*}

%% file: sec/auto/table_suppl_fullset.tex
\begin{table*}[!htbp]
  \centering
  \caption{\textbf{Full-set chosen answers, supplementing Table~\ref{tab:mk-main}.} Anticipation includes each lead and its pooled score; full and history-matched cohorts are compared, with future first response reported separately.
  Full and history-matched sets are nested views, not a partition. Head IMU: the asked person's glasses IMU; questions are answered where its $2$\,s window has no gap longer than $50$\,ms (at least $99.3\%$ per task). Bold\,/\,underline: best\,/\,second-best among model rows whose own $95\%$ interval is above chance ($50$); a column with one such row has bold only. A dash marks a cell that does not apply or has fewer than $30$ answers. Row markers as in \cref{tab:mk-main}.}
  \label{tab:suppl-fullset}
  \footnotesize
  \setlength{\tabcolsep}{2.6pt}
  \begin{tabular}{@{}llrrrrrr@{\hspace{8pt}}rr@{\hspace{8pt}}r@{}}
    \toprule
    & & \multicolumn{5}{c}{Anticipate, full set} & \shortstack{Anticipate,\\matched} & \multicolumn{2}{c}{Detect} & \shortstack{Who responds\\first?} \\
    \cmidrule(lr){3-7}\cmidrule(lr){9-10}
    Model & Input & $8$\,s & $4$\,s & $2$\,s & $1$\,s & pooled & pooled & full set & matched & full set \\
    \midrule
    No video: text and session metadata & text & -- & -- & -- & -- & -- & -- & -- & -- & 63.2 \\
    No video: Qwen3-VL-235B, text only & text & 50.0 & 50.0 & 50.0 & 50.0 & 50.0 & 50.0 & 50.0 & 50.0 & 50.1 \\
    Human & same clips & 65.3 & -- & 91.7 & -- & 75.3 & 73.4 & 80.5 & 78.2 & 80.0 \\
    \midrule
    \multicolumn{11}{@{}l}{\textit{Open-weight models}} \\
    Qwen3-VL-8B~\cite{bai2025qwen3vl} & \symEgo\symExo & 50.0 & 50.0 & 50.0 & 50.0 & 50.0 & 50.0 & 50.0 & 50.0 & 50.0 \\
    Qwen3-VL-235B-A22B~\cite{bai2025qwen3vl} & \symEgo\symExo & 50.0 & 50.0 & 50.0 & 50.0 & 50.0 & 50.0 & 50.0 & 50.0 & 58.0 \\
    Qwen3-Omni-30B-A3B~\cite{xu2025qwen3omni} & \symEgo\symExo\symAudio & \textbf{53.9} & \textbf{52.6} & \underline{53.4} & \underline{52.7} & \underline{53.1} & \textbf{52.2} & 51.0 & 50.1 & 50.0 \\
    InternVL3.5-8B~\cite{wang2025internvl} & \symEgo\symExo & 45.8 & 45.3 & 45.7 & 46.6 & 45.9 & 45.9 & 50.1 & 50.4 & 50.0 \\
    LLaVA-OneVision-7B~\cite{li2025onevision} & \symEgo\symExo & 50.0 & 50.0 & 50.0 & 50.0 & 50.0 & 50.0 & 50.0 & 50.0 & 49.6 \\
    OneLLM-7B~\cite{han2024onellm} & \symEgo & 50.0 & 50.0 & 50.0 & 50.0 & 50.0 & 50.0 & 50.0 & 50.0 & 49.9 \\
    \quad all views & \symEgo\symExo & 50.0 & 50.0 & 50.0 & 50.0 & 50.0 & 50.0 & 50.0 & 50.0 & 49.3 \\
    \quad audio only & \symAudio & 50.0 & 50.0 & 50.0 & 50.0 & 50.0 & 50.0 & 50.0 & 50.0 & 47.4 \\
    \quad head IMU only & \symIMU & 50.6 & 51.3 & 46.9 & 46.1 & 48.5 & 49.7 & \textbf{52.7} & \textbf{52.9} & 47.5 \\
    StreamingVLM-7B~\cite{xu2025streamingvlm} & \symEgo & 50.0 & 49.8 & 50.1 & 50.3 & 50.1 & 50.2 & 50.0 & 50.0 & 48.6 \\
    \quad all views & \symEgo\symExo & 51.1 & 51.3 & 49.7 & 50.6 & 50.6 & 51.2 & 50.0 & 50.0 & 46.9 \\
    VideoJev-4B~\cite{zhu2026videojev} & \symEgo & 53.2 & 52.3 & 50.8 & 53.2 & 52.2 & 52.7 & 50.0 & 50.7 & 50.0 \\
    \quad all views & \symEgo\symExo & 54.8 & 54.0 & 51.1 & 55.6 & 53.8 & 53.9 & 49.4 & 49.4 & 50.0 \\
    \midrule
    \multicolumn{11}{@{}l}{\textit{Hosted models}} \\
    Gemini 3.1 Pro$^{\dagger *}$~\cite{google2026gemini31pro} & \symEgo\symExo\symAudio & 48.1 & 50.0 & \textbf{56.4} & 48.9 & 51.1 & 52.3 & 51.6 & 51.6 & 49.1 \\
    Gemini 3.8 Flash$^{\dagger *}$~\cite{google2026gemini38flash} & \symEgo\symExo\symAudio & 50.1 & 53.3 & 52.8 & 52.2 & 52.2 & 51.5 & 50.5 & 50.8 & 55.8 \\
    GPT-6.1 Sol$^{*}$~\cite{openai2026gpt61sol} & \symEgo\symExo & 48.2 & 49.4 & 52.4 & 48.7 & 49.9 & 49.1 & 50.9 & 50.7 & 59.8 \\
    Claude Opus 5.5$^{*}$~\cite{anthropic2026opus55} & \symEgo\symExo & 51.5 & 49.4 & 48.9 & 49.5 & 49.7 & 49.9 & 50.0 & 50.0 & 50.3 \\
    \midrule
    \multicolumn{11}{@{}l}{\textit{Agent with tools}} \\
    Claude Opus 5.5$^{\ddagger}$~\cite{anthropic2026opus55} & tool-selected & 50.0 & -- & -- & -- & 50.0 & 50.0 & 46.0 & 46.0 & 55.0 \\
    Claude Opus 5.5, guided$^{\ddagger}$~\cite{anthropic2026opus55} & tool-selected + speech text & 50.0 & -- & -- & -- & 51.5 & 50.0 & 47.9 & 47.9 & \textbf{67.5} \\
    \midrule
    \multicolumn{11}{@{}l}{\textit{\omnisense: trained on \tg{}, evaluated on held-out sessions}} \\
    Frozen Qwen3-Omni features (control)~\cite{xu2025qwen3omni} & \symEgo\symExo\symAudio & 53.3 & 53.9 & 53.7 & \textbf{53.7} & \textbf{54.3} & 53.1 & 51.1 & 47.9 & 49.5 \\
    \omnisense{} head, + voice & \symEgo\symExo\symAudio\symSpeech & 49.1 & 50.3 & 48.3 & 48.9 & 49.6 & 48.7 & 46.7 & 45.2 & 59.4 \\
    \omnisense{} head, + sensors & \symEgo\symExo\symAudio\symIMU\symEMG\symGaze & 51.8 & 54.1 & 51.3 & 52.9 & 52.6 & 50.2 & 51.8 & 49.2 & 47.7 \\
    \bottomrule
  \end{tabular}
\end{table*}

%% file: sec/auto/supp_late.tex
\begin{table*}[!htbp]
  \centering
  \caption{\textbf{Later detection query, a timing and wording variant outside the frozen benchmark.}
  The detection clip ends at the earliest of the mistake's end, $0.1$\,s before the first reaction, and onset $+\,7.5$\,s, instead of onset $+\,0.5$\,s, and the question asks whether a mistake began during the $8$\,s clip rather than during its final second.
  Mistakes are queried a median of 4.4\,s later than in the frozen benchmark (quartiles 2.0 and 7.0\,s); questions are eligible when the query is at least $1$\,s after onset with $8$\,s of video before it.
  630 eligible questions: 222 mistakes, 248 clean clips and 160 look-alikes, these ending at the earlier of the rejected draft's end and $7.5$\,s after its start (never before the frozen query).
  Balanced accuracy and AUROC with $95\%$ intervals from a bootstrap over date-and-domain groups; caught and false-alarm columns are percentages answering yes.
  Only completed runs are shown. Bold\,/\,underline: best\,/\,second-best among model rows whose own $95\%$ interval is above chance ($50$); a column with one such row has bold only. Caught and false-alarm columns are not marked.}
  \label{tab:suppl-late}
  \footnotesize
  \setlength{\tabcolsep}{4pt}
  \begin{tabular}{@{}llccccc@{}}
    \toprule
    & & & & \multicolumn{2}{c}{False alarms} & \\
    \cmidrule(lr){5-6}
    Model & Input & Balanced accuracy & Caught & Clean & Look-alike & AUROC \\
    \midrule
    Qwen3-VL-8B~\cite{bai2025qwen3vl} & \symEgo\symExo & 50.0\,{\scriptsize[50.0, 50.0]} & 0.0 & 0.0 & 0.0 & 51.0\,{\scriptsize[43.8, 58.5]} \\
    Qwen3-Omni-30B-A3B~\cite{xu2025qwen3omni} & \symEgo\symExo\symAudio & \textbf{51.1}\,{\scriptsize[50.4, 52.1]} & 2.7 & 0.8 & 0.0 & \textbf{57.6}\,{\scriptsize[51.5, 62.7]} \\
    StreamingVLM-7B~\cite{xu2025streamingvlm} & \symEgo & 50.1\,{\scriptsize[49.3, 50.9]} & 1.4 & 1.6 & 0.6 & 56.6\,{\scriptsize[51.3, 62.5]} \\
    \quad all views & \symEgo\symExo & 49.9\,{\scriptsize[49.6, 50.0]} & 0.0 & 0.4 & 0.0 & \underline{57.2}\,{\scriptsize[52.8, 62.4]} \\
    VideoJev-4B~\cite{zhu2026videojev} & \symEgo & 49.6\,{\scriptsize[47.9, 50.7]} & 1.8 & 0.4 & 5.0 & 48.1\,{\scriptsize[43.3, 52.1]} \\
    \quad all views & \symEgo\symExo & 48.1\,{\scriptsize[46.6, 49.3]} & 0.5 & 0.8 & 7.5 & 47.0\,{\scriptsize[40.0, 52.1]} \\
    \bottomrule
  \end{tabular}
\end{table*}

%% file: sec/auto/view_audio_full.tex
\begin{table*}[!htbp]\centering
\caption{\textbf{Full view/audio ablation.} Gemini Flash inputs are compared on the same questions within each task. Cells give BA with $95\%$ grouped intervals; later detection differs from the separate onset check.}
\label{tab:suppl-view-audio}
\footnotesize\setlength{\tabcolsep}{6pt}
\begin{tabular}{@{}llccc@{}}\toprule
\multicolumn{5}{@{}l}{Gemini 3.8 Flash} \\
View & Audio & \shortstack{Later\\detection\\ $n=45$} & \shortstack{Corrected?\\ $n=64$} & \shortstack{Who responded\\first?\\ $n=40$} \\ \midrule
Own head & with & $66.5$ [54.5, 75.7] & $67.3$ [54.8, 80.9] & $84.0$ [76.8, 93.8] \\
Own head & without & $50.0$ [50.0, 50.0] & $52.4$ [42.3, 63.6] & $70.7$ [50.6, 82.4] \\
Partner head & with & $63.0$ [54.0, 69.2] & $71.3$ [61.3, 81.9] & $85.3$ [77.3, 94.4] \\
Partner head & without & $53.6$ [50.0, 60.0] & $56.9$ [48.9, 62.8] & $68.0$ [43.9, 82.0] \\
Both heads & with & $64.3$ [57.1, 70.0] & $65.0$ [53.8, 79.3] & $82.0$ [73.7, 92.0] \\
Both heads & without & $53.6$ [50.0, 60.0] & $51.5$ [43.1, 58.3] & $56.7$ [28.3, 72.8] \\
All views & with & $53.7$ [41.3, 60.5] & $64.4$ [53.2, 79.9] & $70.0$ [63.0, 83.3] \\
All views & without & $50.0$ [50.0, 50.0] & $45.2$ [35.5, 55.6] & $48.7$ [25.9, 66.5] \\
\bottomrule\end{tabular}
\end{table*}
\begin{table*}[!htbp]\centering
\caption{\textbf{Paired view/audio differences.} BA difference in points [$95\%$ interval], using the same questions and group draws; bold marks a difference whose interval excludes zero.}
\label{tab:suppl-view-paired}
\footnotesize\setlength{\tabcolsep}{5pt}
\begin{tabular}{@{}lccc@{}}\toprule
Input contrast & Later detection & Corrected? & Who responded first? \\ \midrule
\multicolumn{4}{@{}l}{Gemini 3.8 Flash} \\
Own head, with audio minus all views + audio & \textbf{$+$12.8 [$+$3.1, $+$25.0]} & $+$2.9 [$-$4.8, $+$7.6] & \textbf{$+$14.0 [$+$4.5, $+$19.4]} \\
Own head, without audio minus all views + audio & $-$3.7 [$-$10.5, $+$8.7] & \textbf{$-$12.1 [$-$21.6, $-$5.1]} & $+$0.7 [$-$30.0, $+$13.8] \\
Partner head, with audio minus all views + audio & $+$9.2 [0.0, $+$23.5] & $+$6.9 [$-$3.6, $+$14.7] & \textbf{$+$15.3 [$+$1.9, $+$25.5]} \\
Partner head, without audio minus all views + audio & $-$0.2 [$-$6.4, $+$10.0] & $-$7.5 [$-$24.1, $+$2.6] & $-$2.0 [$-$34.3, $+$13.7] \\
Both heads, with audio minus all views + audio & \textbf{$+$10.5 [$+$1.4, $+$26.0]} & $+$0.6 [$-$8.9, $+$7.4] & $+$12.0 [0.0, $+$17.9] \\
Both heads, without audio minus all views + audio & $-$0.2 [$-$6.4, $+$10.0] & \textbf{$-$13.0 [$-$30.5, $-$2.6]} & $-$13.3 [$-$51.3, $+$3.6] \\
All views, without audio minus all views + audio & $-$3.7 [$-$10.5, $+$8.7] & \textbf{$-$19.3 [$-$32.3, $-$10.9]} & \textbf{$-$21.3 [$-$49.0, $-$4.5]} \\
Partner minus own, with audio & $-$3.6 [$-$10.0, 0.0] & $+$4.0 [$-$4.2, $+$12.5] & $+$1.3 [$-$13.3, $+$13.6] \\
Partner minus own, without audio & $+$3.6 [0.0, $+$10.0] & $+$4.6 [$-$7.1, $+$13.6] & $-$2.7 [$-$12.5, $+$2.1] \\
\bottomrule\end{tabular}\end{table*}
\begin{table*}[!htbp]\centering
\caption{\textbf{Visibility-conditioned evidence (1 of 4): Corrected?, evidence in the partner's head camera.} Gemini 3.8 Flash balanced accuracy on the questions whose mistake the auditors marked as visible or not visible in the partner's head camera; the rows are the same inputs as in \cref{tab:suppl-view-audio}. Cells with fewer than $30$ questions show the count only. }
\label{tab:suppl-view-visible}
\footnotesize\setlength{\tabcolsep}{6pt}
\begin{tabular}{@{}llrrr@{}}\toprule
Input & Evidence in view & $n$ & BA & $95\%$ interval \\ \midrule
All views, with audio & visible & 30 & 64.0 & [46.1, 88.1] \\
All views, without audio & visible & 30 & 49.8 & [33.3, 67.0] \\
Own head, with audio & visible & 30 & 69.9 & [50.0, 88.5] \\
Own head, without audio & visible & 30 & 47.7 & [33.6, 61.3] \\
Partner head, with audio & visible & 30 & 64.0 & [44.4, 83.0] \\
Partner head, without audio & visible & 30 & 57.5 & [41.0, 79.5] \\
Both heads, with audio & visible & 30 & 64.0 & [44.4, 83.0] \\
Both heads, without audio & visible & 30 & 59.5 & [43.3, 75.3] \\
All views, with audio & not visible & 15 & -- & -- \\
All views, without audio & not visible & 15 & -- & -- \\
Own head, with audio & not visible & 15 & -- & -- \\
Own head, without audio & not visible & 15 & -- & -- \\
Partner head, with audio & not visible & 15 & -- & -- \\
Partner head, without audio & not visible & 15 & -- & -- \\
Both heads, with audio & not visible & 15 & -- & -- \\
Both heads, without audio & not visible & 15 & -- & -- \\
\bottomrule\end{tabular}\end{table*}
\begin{table*}[!htbp]\centering
\caption{\textbf{Visibility-conditioned evidence (2 of 4): Corrected?, evidence in the room cameras.} Gemini 3.8 Flash balanced accuracy on the questions whose mistake the auditors marked as visible or not visible in the room cameras; the rows are the same inputs as in \cref{tab:suppl-view-audio}. }
\label{tab:suppl-view-visible-b}
\footnotesize\setlength{\tabcolsep}{6pt}
\begin{tabular}{@{}llrrr@{}}\toprule
Input & Evidence in view & $n$ & BA & $95\%$ interval \\ \midrule
All views, with audio & visible & 26 & -- & -- \\
All views, without audio & visible & 26 & -- & -- \\
Own head, with audio & visible & 26 & -- & -- \\
Own head, without audio & visible & 26 & -- & -- \\
Partner head, with audio & visible & 26 & -- & -- \\
Partner head, without audio & visible & 26 & -- & -- \\
Both heads, with audio & visible & 26 & -- & -- \\
Both heads, without audio & visible & 26 & -- & -- \\
All views, with audio & not visible & 19 & -- & -- \\
All views, without audio & not visible & 19 & -- & -- \\
Own head, with audio & not visible & 19 & -- & -- \\
Own head, without audio & not visible & 19 & -- & -- \\
Partner head, with audio & not visible & 19 & -- & -- \\
Partner head, without audio & not visible & 19 & -- & -- \\
Both heads, with audio & not visible & 19 & -- & -- \\
Both heads, without audio & not visible & 19 & -- & -- \\
\bottomrule\end{tabular}\end{table*}
\begin{table*}[!htbp]\centering
\caption{\textbf{Visibility-conditioned evidence (3 of 4): Who responded first?, evidence in the partner's head camera.} Gemini 3.8 Flash balanced accuracy on the questions whose mistake the auditors marked as visible or not visible in the partner's head camera; the rows are the same inputs as in \cref{tab:suppl-view-audio}. }
\label{tab:suppl-view-visible-c}
\footnotesize\setlength{\tabcolsep}{6pt}
\begin{tabular}{@{}llrrr@{}}\toprule
Input & Evidence in view & $n$ & BA & $95\%$ interval \\ \midrule
All views, with audio & visible & 18 & -- & -- \\
All views, without audio & visible & 18 & -- & -- \\
Own head, with audio & visible & 18 & -- & -- \\
Own head, without audio & visible & 18 & -- & -- \\
Partner head, with audio & visible & 18 & -- & -- \\
Partner head, without audio & visible & 18 & -- & -- \\
Both heads, with audio & visible & 18 & -- & -- \\
Both heads, without audio & visible & 18 & -- & -- \\
All views, with audio & not visible & 15 & -- & -- \\
All views, without audio & not visible & 15 & -- & -- \\
Own head, with audio & not visible & 15 & -- & -- \\
Own head, without audio & not visible & 15 & -- & -- \\
Partner head, with audio & not visible & 15 & -- & -- \\
Partner head, without audio & not visible & 15 & -- & -- \\
Both heads, with audio & not visible & 15 & -- & -- \\
Both heads, without audio & not visible & 15 & -- & -- \\
\bottomrule\end{tabular}\end{table*}
\begin{table*}[!htbp]\centering
\caption{\textbf{Visibility-conditioned evidence (4 of 4): Who responded first?, evidence in the room cameras.} Gemini 3.8 Flash balanced accuracy on the questions whose mistake the auditors marked as visible or not visible in the room cameras; the rows are the same inputs as in \cref{tab:suppl-view-audio}. }
\label{tab:suppl-view-visible-d}
\footnotesize\setlength{\tabcolsep}{6pt}
\begin{tabular}{@{}llrrr@{}}\toprule
Input & Evidence in view & $n$ & BA & $95\%$ interval \\ \midrule
All views, with audio & visible & 16 & -- & -- \\
All views, without audio & visible & 16 & -- & -- \\
Own head, with audio & visible & 16 & -- & -- \\
Own head, without audio & visible & 16 & -- & -- \\
Partner head, with audio & visible & 16 & -- & -- \\
Partner head, without audio & visible & 16 & -- & -- \\
Both heads, with audio & visible & 16 & -- & -- \\
Both heads, without audio & visible & 16 & -- & -- \\
All views, with audio & not visible & 17 & -- & -- \\
All views, without audio & not visible & 17 & -- & -- \\
Own head, with audio & not visible & 17 & -- & -- \\
Own head, without audio & not visible & 17 & -- & -- \\
Partner head, with audio & not visible & 17 & -- & -- \\
Partner head, without audio & not visible & 17 & -- & -- \\
Both heads, with audio & not visible & 17 & -- & -- \\
Both heads, without audio & not visible & 17 & -- & -- \\
\bottomrule\end{tabular}\end{table*}

%% file: sec/auto/freeze_pc_values.tex
\providecommand{\freezePcCurrent}{48.4}
\providecommand{\freezePcNext}{40.9}
\providecommand{\freezePcHand}{41.7}
\providecommand{\freezePcStepChance}{25.0}
\providecommand{\freezePcHandChance}{33.3}
\providecommand{\freezePcSpeakerChance}{50.0}

%% file: sec/auto/supp_pc_table.tex
\begin{table*}[!htbp]
  \centering
  \caption{\textbf{Extended benchmarks.} Accuracy (\%) with $95\%$ intervals from a bootstrap over date-and-domain groups.
  The best no-model baseline is the highest of majority letter, majority answer text, longest option, shortest option and the episode's own step prior.
  One question sharing an identifier with a different question is excluded.
  $^{\dagger}$Questions about both participants together have no single head camera and are not answered. $^{\ddagger}$IMU: the asked person's head (glasses) IMU; answered where the $2$\,s window has no gap longer than $50$\,ms. Bold\,/\,underline: best\,/\,second-best among model rows whose own $95\%$ interval is above the chance level of its column; a column with one such row has bold only.}
  \label{tab:extended}
  \footnotesize
  \setlength{\tabcolsep}{4pt}
  \begin{tabular}{@{}llcccc@{}}
    \toprule
    Model & Input & Current step & Next step & Which hand & Speaker \\
    \midrule
    Questions & & 1773 & 1325 & 1368 & 1396 \\
    Chance & & 25.0 & 25.0 & 33.3 & 50.0 \\
    Best no-model baseline & & 26.7 & 28.3 & 33.3 & 50.0 \\
    \midrule
    Qwen3-VL-8B~\cite{bai2025qwen3vl} & \symEgo\symExo & \textbf{48.4}\,{\scriptsize[41.6, 55.5]} & \textbf{40.9}\,{\scriptsize[38.0, 44.2]} & \underline{37.1}\,{\scriptsize[35.3, 38.9]} & 50.6\,{\scriptsize[48.7, 52.6]} \\
    StreamingVLM-7B~\cite{xu2025streamingvlm} & \symEgo & 42.8\,{\scriptsize[37.4, 48.5]}$^{\dagger}$ & \underline{39.9}\,{\scriptsize[37.6, 42.8]}$^{\dagger}$ & 36.8\,{\scriptsize[35.2, 37.9]} & 50.3\,{\scriptsize[49.4, 51.7]} \\
    \quad all views & \symEgo\symExo & 41.1\,{\scriptsize[36.6, 46.2]} & 39.5\,{\scriptsize[36.6, 42.5]} & 34.4\,{\scriptsize[33.2, 35.3]} & 51.4\,{\scriptsize[49.8, 52.8]} \\
    VideoJev-4B~\cite{zhu2026videojev} & \symEgo & \underline{42.9}\,{\scriptsize[37.5, 48.5]}$^{\dagger}$ & 36.6\,{\scriptsize[32.2, 40.6]}$^{\dagger}$ & \textbf{41.7}\,{\scriptsize[39.6, 45.2]} & 52.7\,{\scriptsize[49.6, 55.2]} \\
    \quad all views & \symEgo\symExo & 41.2\,{\scriptsize[35.6, 47.2]} & 35.7\,{\scriptsize[32.0, 39.0]} & 35.9\,{\scriptsize[33.8, 38.6]} & 49.4\,{\scriptsize[47.0, 52.0]} \\
    OneLLM-7B~\cite{han2024onellm} & \symEgo & 30.5\,{\scriptsize[27.7, 33.6]}$^{\dagger}$ & 28.4\,{\scriptsize[26.0, 30.7]}$^{\dagger}$ & 33.0\,{\scriptsize[32.6, 33.7]} & 50.2\,{\scriptsize[48.8, 52.1]} \\
    \quad all views & \symEgo\symExo & 29.9\,{\scriptsize[27.2, 33.3]} & 27.8\,{\scriptsize[25.4, 30.4]} & 33.3\,{\scriptsize[32.8, 34.0]} & 50.1\,{\scriptsize[48.3, 51.8]} \\
    \quad audio only & \symAudio & 28.6\,{\scriptsize[26.7, 30.7]} & 27.1\,{\scriptsize[24.2, 29.6]} & 33.1\,{\scriptsize[32.5, 33.7]} & 49.1\,{\scriptsize[47.4, 50.9]} \\
    \quad head IMU only & \symIMU & 27.1\,{\scriptsize[24.8, 29.7]}$^{\ddagger}$ & 27.0\,{\scriptsize[24.4, 29.0]}$^{\ddagger}$ & 32.4\,{\scriptsize[30.7, 34.1]}$^{\ddagger}$ & 49.8\,{\scriptsize[47.2, 52.5]}$^{\ddagger}$ \\
    \bottomrule
  \end{tabular}
\end{table*}

%% file: sec/auto/supp_omb_oracle.tex
\begin{table*}[!htbp]
\centering
\caption{\textbf{Restricted human annotation layers as input.}
AUROC has $95\%$ intervals; gains are paired means (ranges) over $\ombRepeatRuns{}$ runs relative to shuffled-layer inputs.
A star requires a positive gain in every run and an AUROC interval above $50\%$.}
\label{tab:suppl-omb-oracle}
\footnotesize\setlength{\tabcolsep}{4pt}
\begin{tabular}{@{}lrrrr@{}}
\toprule
& \multicolumn{2}{c}{Combined human label inputs} & \multicolumn{2}{c}{Without step elapsed time} \\
\cmidrule(lr){2-3}\cmidrule(lr){4-5}
Task & AUROC [interval] & Gain over floor & AUROC [interval] & Gain over floor \\
\midrule
Anticipation & $56.0$ [$ 50.6, 61.9 $] & $+6.1$ (4.2--8.0)$^{*}$ & $54.8$ [$ 49.8, 60.7 $] & $+5.2$ (3.7--6.2) \\
Detection & $58.1$ [$ 50.4, 65.7 $] & $+10.3$ (8.7--11.5)$^{*}$ & $56.9$ [$ 50.1, 63.7 $] & $+9.3$ (6.6--11.8)$^{*}$ \\
Who responded first? & $71.9$ [$ 62.4, 80.4 $] & $+17.8$ (15.5--19.7)$^{*}$ & $71.4$ [$ 60.6, 80.5 $] & $+17.9$ (14.4--21.4)$^{*}$ \\
Corrected? & $59.7$ [$ 54.7, 66.3 $] & $+10.9$ (9.2--13.0)$^{*}$ & $58.0$ [$ 53.4, 65.0 $] & $+9.3$ (7.4--11.0)$^{*}$ \\
\bottomrule
\end{tabular}
\end{table*}

%% file: sec/auto/supp_omb_predicted.tex
\begin{table*}[!htbp]
\centering
\caption{\textbf{Predicted layers from the same frozen video feature.}
AUROC has $95\%$ intervals; gains are paired means (ranges) over $\ombRepeatRuns{}$ runs against the shuffled-layer floor, with stars defined as in \cref{tab:suppl-omb-oracle}.
Later detection is unavailable; anticipation is not interpreted here.}
\label{tab:suppl-omb-predicted}
\footnotesize\setlength{\tabcolsep}{5pt}
\begin{tabular}{@{}lrrr@{}}
\toprule
Task & Questions & Predicted layers: AUROC & Gain over floor \\
\midrule
Detection & 554 & $59.4$ [52.8, 66.4] & $+11.4$ (+9.8 to +14.8)$^{*}$ \\
Who responded first? & 223 & $57.3$ [50.8, 67.6] & $+3.7$ (+0.4 to +8.5)$^{*}$ \\
Corrected? & 455 & $54.0$ [50.1, 59.2] & $+5.5$ (+3.9 to +6.9)$^{*}$ \\
\bottomrule
\end{tabular}
\end{table*}

%% file: sec/auto/omb_ft_layers_sentence.tex
On split A, adding $\ombTwoLayerQuestions{}$ label-layer questions to fine-tuning produces no resolved difference from the mistake-only control on any task (all paired $95\%$ intervals include zero for both AUROC and chosen-answer BA).
\Cref{tab:suppl-omb-layers-a} gives the arm's own AUROC and chosen-answer BA.

%% file: sec/auto/omb_two_layers_table.tex
\begin{table*}[!htbp]\centering\caption{\textbf{Label-layer augmentation, split A only.} The label-layer arm adds $\ombTwoLayerQuestions{}$ questions; it was not trained for split B. Cells show AUROC / chosen-answer BA, each with its question-sampling interval.}\label{tab:suppl-omb-layers-a}\small\begin{tabular}{@{}lcc@{}}\toprule Task & AUROC & BA \\ \midrule
Anticipation & $\ombTwoALayersAntAUC{}\,[\ombTwoALayersAntAUCLo{}, \ombTwoALayersAntAUCHi{}]$ & $\ombTwoALayersAntBA{}\,[\ombTwoALayersAntBALo{}, \ombTwoALayersAntBAHi{}]$ \\
Later detection & $\ombTwoALayersLateAUC{}\,[\ombTwoALayersLateAUCLo{}, \ombTwoALayersLateAUCHi{}]$ & $\ombTwoALayersLateBA{}\,[\ombTwoALayersLateBALo{}, \ombTwoALayersLateBAHi{}]$ \\
Who will respond first? & $\ombTwoALayersFutureAUC{}\,[\ombTwoALayersFutureAUCLo{}, \ombTwoALayersFutureAUCHi{}]$ & $\ombTwoALayersFutureBA{}\,[\ombTwoALayersFutureBALo{}, \ombTwoALayersFutureBAHi{}]$ \\
Correction completion & $\ombTwoALayersCorrectedAUC{}\,[\ombTwoALayersCorrectedAUCLo{}, \ombTwoALayersCorrectedAUCHi{}]$ & $\ombTwoALayersCorrectedBA{}\,[\ombTwoALayersCorrectedBALo{}, \ombTwoALayersCorrectedBAHi{}]$ \\
First-response identification & $\ombTwoALayersSourceAUC{}\,[\ombTwoALayersSourceAUCLo{}, \ombTwoALayersSourceAUCHi{}]$ & $\ombTwoALayersSourceBA{}\,[\ombTwoALayersSourceBALo{}, \ombTwoALayersSourceBAHi{}]$ \\
\bottomrule\end{tabular}\end{table*}

%% file: sec/auto/omb_gain_caption.tex
\caption{\textbf{Fine-tuning and sensor inputs on split A.} (a) Connected points show untrained Qwen3-Omni, fine-tuning without sensors, and Omni-Beyond with sensors on the same held-out questions. (b) The same sensor-equipped checkpoint with sensors removed or retained at test time. Adjacent bars show paired AUROC gains with $95\%$ grouped intervals. Filled markers: the paired interval over the $\ombFtGroups{}$ date-and-domain groups excludes zero. Chance is $50\%$ AUROC. This is a split-A illustration, not the two-split summary. The later-detection AUROC gain and the sensor-removal cost shown here did not replicate on split B; fold averages are in \cref{tab:suppl-omb-finetuned}. These are single-run checkpoints on held-out sessions from $\ombFtDays{}$ collection dates. For Corrected, the gain over untrained no longer excludes zero when resampling the $\ombFtDays{}$ whole collection dates instead. Chosen-answer BA can differ from AUROC (\cref{tab:suppl-omb-finetuned}).}
\label{fig:suppl-omb-gains}

%% file: sec/auto/supp_omb_finetuned.tex
\begin{table*}[!htbp]
\centering\caption{\textbf{Whole-model fine-tuning: split A, split B and their equal-weight average.} AUROC with chosen-answer BA beneath; paired rows are differences in points. The fold-average is the mean of the two split metrics, not pooled-score AUROC. Intervals resample date-and-domain groups within each split using matched draws across arms; there is \ombTwoRunsWord{} training run per arm per split, so intervals measure question-sampling uncertainty, not training-run variability. $^{*}$ a paired interval excludes zero. Sensors off removes tokens at test from the same sensor-equipped checkpoint.}
\label{tab:suppl-omb-finetuned}
\begingroup\fontsize{8}{9.5}\selectfont\setlength{\tabcolsep}{5pt}
\begin{tabular}{@{}lccc@{}}\toprule
Arm or paired difference & Split A & Split B & Fold-average \\
\midrule
\multicolumn{4}{@{}l}{\textbf{Anticipation}; questions A / B: $\ombTwoAAntN{} / \ombTwoBAntN{}$} \\[2pt]
Untrained Qwen3-Omni & \shortstack{$\ombTwoAUntrainedAntAUC{}\,[\ombTwoAUntrainedAntAUCLo{}, \ombTwoAUntrainedAntAUCHi{}]$\\ {\scriptsize BA $\ombTwoAUntrainedAntBA{}\,[\ombTwoAUntrainedAntBALo{}, \ombTwoAUntrainedAntBAHi{}]$}} & \shortstack{$\ombTwoBUntrainedAntAUC{}\,[\ombTwoBUntrainedAntAUCLo{}, \ombTwoBUntrainedAntAUCHi{}]$\\ {\scriptsize BA $\ombTwoBUntrainedAntBA{}\,[\ombTwoBUntrainedAntBALo{}, \ombTwoBUntrainedAntBAHi{}]$}} & \shortstack{$\ombTwoMeanUntrainedAntAUC{}\,[\ombTwoMeanUntrainedAntAUCLo{}, \ombTwoMeanUntrainedAntAUCHi{}]$\\ {\scriptsize BA $\ombTwoMeanUntrainedAntBA{}\,[\ombTwoMeanUntrainedAntBALo{}, \ombTwoMeanUntrainedAntBAHi{}]$}} \\[3pt]
Fine-tuned, no sensors & \shortstack{$\ombTwoAControlAntAUC{}\,[\ombTwoAControlAntAUCLo{}, \ombTwoAControlAntAUCHi{}]$\\ {\scriptsize BA $\ombTwoAControlAntBA{}\,[\ombTwoAControlAntBALo{}, \ombTwoAControlAntBAHi{}]$}} & \shortstack{$\ombTwoBControlAntAUC{}\,[\ombTwoBControlAntAUCLo{}, \ombTwoBControlAntAUCHi{}]$\\ {\scriptsize BA $\ombTwoBControlAntBA{}\,[\ombTwoBControlAntBALo{}, \ombTwoBControlAntBAHi{}]$}} & \shortstack{$\ombTwoMeanControlAntAUC{}\,[\ombTwoMeanControlAntAUCLo{}, \ombTwoMeanControlAntAUCHi{}]$\\ {\scriptsize BA $\ombTwoMeanControlAntBA{}\,[\ombTwoMeanControlAntBALo{}, \ombTwoMeanControlAntBAHi{}]$}} \\[3pt]
Fine-tuned \omnisense{}, + sensors & \shortstack{$\ombTwoASensorsAntAUC{}\,[\ombTwoASensorsAntAUCLo{}, \ombTwoASensorsAntAUCHi{}]$\\ {\scriptsize BA $\ombTwoASensorsAntBA{}\,[\ombTwoASensorsAntBALo{}, \ombTwoASensorsAntBAHi{}]$}} & \shortstack{$\ombTwoBSensorsAntAUC{}\,[\ombTwoBSensorsAntAUCLo{}, \ombTwoBSensorsAntAUCHi{}]$\\ {\scriptsize BA $\ombTwoBSensorsAntBA{}\,[\ombTwoBSensorsAntBALo{}, \ombTwoBSensorsAntBAHi{}]$}} & \shortstack{$\ombTwoMeanSensorsAntAUC{}\,[\ombTwoMeanSensorsAntAUCLo{}, \ombTwoMeanSensorsAntAUCHi{}]$\\ {\scriptsize BA $\ombTwoMeanSensorsAntBA{}\,[\ombTwoMeanSensorsAntBALo{}, \ombTwoMeanSensorsAntBAHi{}]$}} \\[3pt]
Fine-tuned \omnisense{}, sensors off at test & \shortstack{$\ombTwoAOffAntAUC{}\,[\ombTwoAOffAntAUCLo{}, \ombTwoAOffAntAUCHi{}]$\\ {\scriptsize BA $\ombTwoAOffAntBA{}\,[\ombTwoAOffAntBALo{}, \ombTwoAOffAntBAHi{}]$}} & \shortstack{$\ombTwoBOffAntAUC{}\,[\ombTwoBOffAntAUCLo{}, \ombTwoBOffAntAUCHi{}]$\\ {\scriptsize BA $\ombTwoBOffAntBA{}\,[\ombTwoBOffAntBALo{}, \ombTwoBOffAntBAHi{}]$}} & \shortstack{$\ombTwoMeanOffAntAUC{}\,[\ombTwoMeanOffAntAUCLo{}, \ombTwoMeanOffAntAUCHi{}]$\\ {\scriptsize BA $\ombTwoMeanOffAntBA{}\,[\ombTwoMeanOffAntBALo{}, \ombTwoMeanOffAntBAHi{}]$}} \\[3pt]
\addlinespace[3pt]
Sensors minus untrained & \shortstack{$\ombTwoAVsUntrainedAntAUC{}\,[\ombTwoAVsUntrainedAntAUCLo{}, \ombTwoAVsUntrainedAntAUCHi{}]$$^{*}$\\ {\scriptsize BA $\ombTwoAVsUntrainedAntBA{}\,[\ombTwoAVsUntrainedAntBALo{}, \ombTwoAVsUntrainedAntBAHi{}]$$^{*}$}} & \shortstack{$\ombTwoBVsUntrainedAntAUC{}\,[\ombTwoBVsUntrainedAntAUCLo{}, \ombTwoBVsUntrainedAntAUCHi{}]$\\ {\scriptsize BA $\ombTwoBVsUntrainedAntBA{}\,[\ombTwoBVsUntrainedAntBALo{}, \ombTwoBVsUntrainedAntBAHi{}]$$^{*}$}} & \shortstack{$\ombTwoMeanVsUntrainedAntAUC{}\,[\ombTwoMeanVsUntrainedAntAUCLo{}, \ombTwoMeanVsUntrainedAntAUCHi{}]$$^{*}$\\ {\scriptsize BA $\ombTwoMeanVsUntrainedAntBA{}\,[\ombTwoMeanVsUntrainedAntBALo{}, \ombTwoMeanVsUntrainedAntBAHi{}]$}} \\[3pt]
No-sensor control minus untrained & \shortstack{$\ombTwoAControlVsUntrainedAntAUC{}\,[\ombTwoAControlVsUntrainedAntAUCLo{}, \ombTwoAControlVsUntrainedAntAUCHi{}]$\\ {\scriptsize BA $\ombTwoAControlVsUntrainedAntBA{}\,[\ombTwoAControlVsUntrainedAntBALo{}, \ombTwoAControlVsUntrainedAntBAHi{}]$}} & \shortstack{$\ombTwoBControlVsUntrainedAntAUC{}\,[\ombTwoBControlVsUntrainedAntAUCLo{}, \ombTwoBControlVsUntrainedAntAUCHi{}]$\\ {\scriptsize BA $\ombTwoBControlVsUntrainedAntBA{}\,[\ombTwoBControlVsUntrainedAntBALo{}, \ombTwoBControlVsUntrainedAntBAHi{}]$}} & \shortstack{$\ombTwoMeanControlVsUntrainedAntAUC{}\,[\ombTwoMeanControlVsUntrainedAntAUCLo{}, \ombTwoMeanControlVsUntrainedAntAUCHi{}]$$^{*}$\\ {\scriptsize BA $\ombTwoMeanControlVsUntrainedAntBA{}\,[\ombTwoMeanControlVsUntrainedAntBALo{}, \ombTwoMeanControlVsUntrainedAntBAHi{}]$}} \\[3pt]
Sensors minus no-sensor control & \shortstack{$\ombTwoAVsControlAntAUC{}\,[\ombTwoAVsControlAntAUCLo{}, \ombTwoAVsControlAntAUCHi{}]$$^{*}$\\ {\scriptsize BA $\ombTwoAVsControlAntBA{}\,[\ombTwoAVsControlAntBALo{}, \ombTwoAVsControlAntBAHi{}]$}} & \shortstack{$\ombTwoBVsControlAntAUC{}\,[\ombTwoBVsControlAntAUCLo{}, \ombTwoBVsControlAntAUCHi{}]$\\ {\scriptsize BA $\ombTwoBVsControlAntBA{}\,[\ombTwoBVsControlAntBALo{}, \ombTwoBVsControlAntBAHi{}]$}} & \shortstack{$\ombTwoMeanVsControlAntAUC{}\,[\ombTwoMeanVsControlAntAUCLo{}, \ombTwoMeanVsControlAntAUCHi{}]$\\ {\scriptsize BA $\ombTwoMeanVsControlAntBA{}\,[\ombTwoMeanVsControlAntBALo{}, \ombTwoMeanVsControlAntBAHi{}]$}} \\[3pt]
Sensors on minus off at test & \shortstack{$\ombTwoAVsOffAntAUC{}\,[\ombTwoAVsOffAntAUCLo{}, \ombTwoAVsOffAntAUCHi{}]$\\ {\scriptsize BA $\ombTwoAVsOffAntBA{}\,[\ombTwoAVsOffAntBALo{}, \ombTwoAVsOffAntBAHi{}]$}} & \shortstack{$\ombTwoBVsOffAntAUC{}\,[\ombTwoBVsOffAntAUCLo{}, \ombTwoBVsOffAntAUCHi{}]$\\ {\scriptsize BA $\ombTwoBVsOffAntBA{}\,[\ombTwoBVsOffAntBALo{}, \ombTwoBVsOffAntBAHi{}]$}} & \shortstack{$\ombTwoMeanVsOffAntAUC{}\,[\ombTwoMeanVsOffAntAUCLo{}, \ombTwoMeanVsOffAntAUCHi{}]$\\ {\scriptsize BA $\ombTwoMeanVsOffAntBA{}\,[\ombTwoMeanVsOffAntBALo{}, \ombTwoMeanVsOffAntBAHi{}]$}} \\[3pt]
\midrule
\multicolumn{4}{@{}l}{\textbf{Later detection}; questions A / B: $\ombTwoALateN{} / \ombTwoBLateN{}$} \\[2pt]
Untrained Qwen3-Omni & \shortstack{$\ombTwoAUntrainedLateAUC{}\,[\ombTwoAUntrainedLateAUCLo{}, \ombTwoAUntrainedLateAUCHi{}]$\\ {\scriptsize BA $\ombTwoAUntrainedLateBA{}\,[\ombTwoAUntrainedLateBALo{}, \ombTwoAUntrainedLateBAHi{}]$}} & \shortstack{$\ombTwoBUntrainedLateAUC{}\,[\ombTwoBUntrainedLateAUCLo{}, \ombTwoBUntrainedLateAUCHi{}]$\\ {\scriptsize BA $\ombTwoBUntrainedLateBA{}\,[\ombTwoBUntrainedLateBALo{}, \ombTwoBUntrainedLateBAHi{}]$}} & \shortstack{$\ombTwoMeanUntrainedLateAUC{}\,[\ombTwoMeanUntrainedLateAUCLo{}, \ombTwoMeanUntrainedLateAUCHi{}]$\\ {\scriptsize BA $\ombTwoMeanUntrainedLateBA{}\,[\ombTwoMeanUntrainedLateBALo{}, \ombTwoMeanUntrainedLateBAHi{}]$}} \\[3pt]
Fine-tuned, no sensors & \shortstack{$\ombTwoAControlLateAUC{}\,[\ombTwoAControlLateAUCLo{}, \ombTwoAControlLateAUCHi{}]$\\ {\scriptsize BA $\ombTwoAControlLateBA{}\,[\ombTwoAControlLateBALo{}, \ombTwoAControlLateBAHi{}]$}} & \shortstack{$\ombTwoBControlLateAUC{}\,[\ombTwoBControlLateAUCLo{}, \ombTwoBControlLateAUCHi{}]$\\ {\scriptsize BA $\ombTwoBControlLateBA{}\,[\ombTwoBControlLateBALo{}, \ombTwoBControlLateBAHi{}]$}} & \shortstack{$\ombTwoMeanControlLateAUC{}\,[\ombTwoMeanControlLateAUCLo{}, \ombTwoMeanControlLateAUCHi{}]$\\ {\scriptsize BA $\ombTwoMeanControlLateBA{}\,[\ombTwoMeanControlLateBALo{}, \ombTwoMeanControlLateBAHi{}]$}} \\[3pt]
Fine-tuned \omnisense{}, + sensors & \shortstack{$\ombTwoASensorsLateAUC{}\,[\ombTwoASensorsLateAUCLo{}, \ombTwoASensorsLateAUCHi{}]$\\ {\scriptsize BA $\ombTwoASensorsLateBA{}\,[\ombTwoASensorsLateBALo{}, \ombTwoASensorsLateBAHi{}]$}} & \shortstack{$\ombTwoBSensorsLateAUC{}\,[\ombTwoBSensorsLateAUCLo{}, \ombTwoBSensorsLateAUCHi{}]$\\ {\scriptsize BA $\ombTwoBSensorsLateBA{}\,[\ombTwoBSensorsLateBALo{}, \ombTwoBSensorsLateBAHi{}]$}} & \shortstack{$\ombTwoMeanSensorsLateAUC{}\,[\ombTwoMeanSensorsLateAUCLo{}, \ombTwoMeanSensorsLateAUCHi{}]$\\ {\scriptsize BA $\ombTwoMeanSensorsLateBA{}\,[\ombTwoMeanSensorsLateBALo{}, \ombTwoMeanSensorsLateBAHi{}]$}} \\[3pt]
Fine-tuned \omnisense{}, sensors off at test & \shortstack{$\ombTwoAOffLateAUC{}\,[\ombTwoAOffLateAUCLo{}, \ombTwoAOffLateAUCHi{}]$\\ {\scriptsize BA $\ombTwoAOffLateBA{}\,[\ombTwoAOffLateBALo{}, \ombTwoAOffLateBAHi{}]$}} & \shortstack{$\ombTwoBOffLateAUC{}\,[\ombTwoBOffLateAUCLo{}, \ombTwoBOffLateAUCHi{}]$\\ {\scriptsize BA $\ombTwoBOffLateBA{}\,[\ombTwoBOffLateBALo{}, \ombTwoBOffLateBAHi{}]$}} & \shortstack{$\ombTwoMeanOffLateAUC{}\,[\ombTwoMeanOffLateAUCLo{}, \ombTwoMeanOffLateAUCHi{}]$\\ {\scriptsize BA $\ombTwoMeanOffLateBA{}\,[\ombTwoMeanOffLateBALo{}, \ombTwoMeanOffLateBAHi{}]$}} \\[3pt]
\addlinespace[3pt]
Sensors minus untrained & \shortstack{$\ombTwoAVsUntrainedLateAUC{}\,[\ombTwoAVsUntrainedLateAUCLo{}, \ombTwoAVsUntrainedLateAUCHi{}]$$^{*}$\\ {\scriptsize BA $\ombTwoAVsUntrainedLateBA{}\,[\ombTwoAVsUntrainedLateBALo{}, \ombTwoAVsUntrainedLateBAHi{}]$$^{*}$}} & \shortstack{$\ombTwoBVsUntrainedLateAUC{}\,[\ombTwoBVsUntrainedLateAUCLo{}, \ombTwoBVsUntrainedLateAUCHi{}]$\\ {\scriptsize BA $\ombTwoBVsUntrainedLateBA{}\,[\ombTwoBVsUntrainedLateBALo{}, \ombTwoBVsUntrainedLateBAHi{}]$$^{*}$}} & \shortstack{$\ombTwoMeanVsUntrainedLateAUC{}\,[\ombTwoMeanVsUntrainedLateAUCLo{}, \ombTwoMeanVsUntrainedLateAUCHi{}]$\\ {\scriptsize BA $\ombTwoMeanVsUntrainedLateBA{}\,[\ombTwoMeanVsUntrainedLateBALo{}, \ombTwoMeanVsUntrainedLateBAHi{}]$$^{*}$}} \\[3pt]
No-sensor control minus untrained & \shortstack{$\ombTwoAControlVsUntrainedLateAUC{}\,[\ombTwoAControlVsUntrainedLateAUCLo{}, \ombTwoAControlVsUntrainedLateAUCHi{}]$$^{*}$\\ {\scriptsize BA $\ombTwoAControlVsUntrainedLateBA{}\,[\ombTwoAControlVsUntrainedLateBALo{}, \ombTwoAControlVsUntrainedLateBAHi{}]$$^{*}$}} & \shortstack{$\ombTwoBControlVsUntrainedLateAUC{}\,[\ombTwoBControlVsUntrainedLateAUCLo{}, \ombTwoBControlVsUntrainedLateAUCHi{}]$\\ {\scriptsize BA $\ombTwoBControlVsUntrainedLateBA{}\,[\ombTwoBControlVsUntrainedLateBALo{}, \ombTwoBControlVsUntrainedLateBAHi{}]$$^{*}$}} & \shortstack{$\ombTwoMeanControlVsUntrainedLateAUC{}\,[\ombTwoMeanControlVsUntrainedLateAUCLo{}, \ombTwoMeanControlVsUntrainedLateAUCHi{}]$\\ {\scriptsize BA $\ombTwoMeanControlVsUntrainedLateBA{}\,[\ombTwoMeanControlVsUntrainedLateBALo{}, \ombTwoMeanControlVsUntrainedLateBAHi{}]$$^{*}$}} \\[3pt]
Sensors minus no-sensor control & \shortstack{$\ombTwoAVsControlLateAUC{}\,[\ombTwoAVsControlLateAUCLo{}, \ombTwoAVsControlLateAUCHi{}]$\\ {\scriptsize BA $\ombTwoAVsControlLateBA{}\,[\ombTwoAVsControlLateBALo{}, \ombTwoAVsControlLateBAHi{}]$}} & \shortstack{$\ombTwoBVsControlLateAUC{}\,[\ombTwoBVsControlLateAUCLo{}, \ombTwoBVsControlLateAUCHi{}]$\\ {\scriptsize BA $\ombTwoBVsControlLateBA{}\,[\ombTwoBVsControlLateBALo{}, \ombTwoBVsControlLateBAHi{}]$}} & \shortstack{$\ombTwoMeanVsControlLateAUC{}\,[\ombTwoMeanVsControlLateAUCLo{}, \ombTwoMeanVsControlLateAUCHi{}]$\\ {\scriptsize BA $\ombTwoMeanVsControlLateBA{}\,[\ombTwoMeanVsControlLateBALo{}, \ombTwoMeanVsControlLateBAHi{}]$}} \\[3pt]
Sensors on minus off at test & \shortstack{$\ombTwoAVsOffLateAUC{}\,[\ombTwoAVsOffLateAUCLo{}, \ombTwoAVsOffLateAUCHi{}]$$^{*}$\\ {\scriptsize BA $\ombTwoAVsOffLateBA{}\,[\ombTwoAVsOffLateBALo{}, \ombTwoAVsOffLateBAHi{}]$}} & \shortstack{$\ombTwoBVsOffLateAUC{}\,[\ombTwoBVsOffLateAUCLo{}, \ombTwoBVsOffLateAUCHi{}]$\\ {\scriptsize BA $\ombTwoBVsOffLateBA{}\,[\ombTwoBVsOffLateBALo{}, \ombTwoBVsOffLateBAHi{}]$}} & \shortstack{$\ombTwoMeanVsOffLateAUC{}\,[\ombTwoMeanVsOffLateAUCLo{}, \ombTwoMeanVsOffLateAUCHi{}]$\\ {\scriptsize BA $\ombTwoMeanVsOffLateBA{}\,[\ombTwoMeanVsOffLateBALo{}, \ombTwoMeanVsOffLateBAHi{}]$}} \\[3pt]
\bottomrule\end{tabular}\endgroup\end{table*}

\begin{table*}[!htbp]
\ContinuedFloat
\centering\caption{\textbf{Whole-model fine-tuning (continued).} Same metrics, intervals and arm definitions as above.}
\label{tab:suppl-omb-finetuned-cont}
\begingroup\fontsize{8}{9.5}\selectfont\setlength{\tabcolsep}{5pt}
\begin{tabular}{@{}lccc@{}}\toprule
Arm or paired difference & Split A & Split B & Fold-average \\
\midrule
\multicolumn{4}{@{}l}{\textbf{Who will respond first?}; questions A / B: $\ombTwoAFutureN{} / \ombTwoBFutureN{}$} \\[2pt]
Untrained Qwen3-Omni & \shortstack{$\ombTwoAUntrainedFutureAUC{}\,[\ombTwoAUntrainedFutureAUCLo{}, \ombTwoAUntrainedFutureAUCHi{}]$\\ {\scriptsize BA $\ombTwoAUntrainedFutureBA{}\,[\ombTwoAUntrainedFutureBALo{}, \ombTwoAUntrainedFutureBAHi{}]$}} & \shortstack{$\ombTwoBUntrainedFutureAUC{}\,[\ombTwoBUntrainedFutureAUCLo{}, \ombTwoBUntrainedFutureAUCHi{}]$\\ {\scriptsize BA $\ombTwoBUntrainedFutureBA{}\,[\ombTwoBUntrainedFutureBALo{}, \ombTwoBUntrainedFutureBAHi{}]$}} & \shortstack{$\ombTwoMeanUntrainedFutureAUC{}\,[\ombTwoMeanUntrainedFutureAUCLo{}, \ombTwoMeanUntrainedFutureAUCHi{}]$\\ {\scriptsize BA $\ombTwoMeanUntrainedFutureBA{}\,[\ombTwoMeanUntrainedFutureBALo{}, \ombTwoMeanUntrainedFutureBAHi{}]$}} \\[3pt]
Fine-tuned, no sensors & \shortstack{$\ombTwoAControlFutureAUC{}\,[\ombTwoAControlFutureAUCLo{}, \ombTwoAControlFutureAUCHi{}]$\\ {\scriptsize BA $\ombTwoAControlFutureBA{}\,[\ombTwoAControlFutureBALo{}, \ombTwoAControlFutureBAHi{}]$}} & \shortstack{$\ombTwoBControlFutureAUC{}\,[\ombTwoBControlFutureAUCLo{}, \ombTwoBControlFutureAUCHi{}]$\\ {\scriptsize BA $\ombTwoBControlFutureBA{}\,[\ombTwoBControlFutureBALo{}, \ombTwoBControlFutureBAHi{}]$}} & \shortstack{$\ombTwoMeanControlFutureAUC{}\,[\ombTwoMeanControlFutureAUCLo{}, \ombTwoMeanControlFutureAUCHi{}]$\\ {\scriptsize BA $\ombTwoMeanControlFutureBA{}\,[\ombTwoMeanControlFutureBALo{}, \ombTwoMeanControlFutureBAHi{}]$}} \\[3pt]
Fine-tuned \omnisense{}, + sensors & \shortstack{$\ombTwoASensorsFutureAUC{}\,[\ombTwoASensorsFutureAUCLo{}, \ombTwoASensorsFutureAUCHi{}]$\\ {\scriptsize BA $\ombTwoASensorsFutureBA{}\,[\ombTwoASensorsFutureBALo{}, \ombTwoASensorsFutureBAHi{}]$}} & \shortstack{$\ombTwoBSensorsFutureAUC{}\,[\ombTwoBSensorsFutureAUCLo{}, \ombTwoBSensorsFutureAUCHi{}]$\\ {\scriptsize BA $\ombTwoBSensorsFutureBA{}\,[\ombTwoBSensorsFutureBALo{}, \ombTwoBSensorsFutureBAHi{}]$}} & \shortstack{$\ombTwoMeanSensorsFutureAUC{}\,[\ombTwoMeanSensorsFutureAUCLo{}, \ombTwoMeanSensorsFutureAUCHi{}]$\\ {\scriptsize BA $\ombTwoMeanSensorsFutureBA{}\,[\ombTwoMeanSensorsFutureBALo{}, \ombTwoMeanSensorsFutureBAHi{}]$}} \\[3pt]
Fine-tuned \omnisense{}, sensors off at test & \shortstack{$\ombTwoAOffFutureAUC{}\,[\ombTwoAOffFutureAUCLo{}, \ombTwoAOffFutureAUCHi{}]$\\ {\scriptsize BA $\ombTwoAOffFutureBA{}\,[\ombTwoAOffFutureBALo{}, \ombTwoAOffFutureBAHi{}]$}} & \shortstack{$\ombTwoBOffFutureAUC{}\,[\ombTwoBOffFutureAUCLo{}, \ombTwoBOffFutureAUCHi{}]$\\ {\scriptsize BA $\ombTwoBOffFutureBA{}\,[\ombTwoBOffFutureBALo{}, \ombTwoBOffFutureBAHi{}]$}} & \shortstack{$\ombTwoMeanOffFutureAUC{}\,[\ombTwoMeanOffFutureAUCLo{}, \ombTwoMeanOffFutureAUCHi{}]$\\ {\scriptsize BA $\ombTwoMeanOffFutureBA{}\,[\ombTwoMeanOffFutureBALo{}, \ombTwoMeanOffFutureBAHi{}]$}} \\[3pt]
\addlinespace[3pt]
Sensors minus untrained & \shortstack{$\ombTwoAVsUntrainedFutureAUC{}\,[\ombTwoAVsUntrainedFutureAUCLo{}, \ombTwoAVsUntrainedFutureAUCHi{}]$\\ {\scriptsize BA $\ombTwoAVsUntrainedFutureBA{}\,[\ombTwoAVsUntrainedFutureBALo{}, \ombTwoAVsUntrainedFutureBAHi{}]$}} & \shortstack{$\ombTwoBVsUntrainedFutureAUC{}\,[\ombTwoBVsUntrainedFutureAUCLo{}, \ombTwoBVsUntrainedFutureAUCHi{}]$\\ {\scriptsize BA $\ombTwoBVsUntrainedFutureBA{}\,[\ombTwoBVsUntrainedFutureBALo{}, \ombTwoBVsUntrainedFutureBAHi{}]$}} & \shortstack{$\ombTwoMeanVsUntrainedFutureAUC{}\,[\ombTwoMeanVsUntrainedFutureAUCLo{}, \ombTwoMeanVsUntrainedFutureAUCHi{}]$\\ {\scriptsize BA $\ombTwoMeanVsUntrainedFutureBA{}\,[\ombTwoMeanVsUntrainedFutureBALo{}, \ombTwoMeanVsUntrainedFutureBAHi{}]$}} \\[3pt]
No-sensor control minus untrained & \shortstack{$\ombTwoAControlVsUntrainedFutureAUC{}\,[\ombTwoAControlVsUntrainedFutureAUCLo{}, \ombTwoAControlVsUntrainedFutureAUCHi{}]$\\ {\scriptsize BA $\ombTwoAControlVsUntrainedFutureBA{}\,[\ombTwoAControlVsUntrainedFutureBALo{}, \ombTwoAControlVsUntrainedFutureBAHi{}]$}} & \shortstack{$\ombTwoBControlVsUntrainedFutureAUC{}\,[\ombTwoBControlVsUntrainedFutureAUCLo{}, \ombTwoBControlVsUntrainedFutureAUCHi{}]$\\ {\scriptsize BA $\ombTwoBControlVsUntrainedFutureBA{}\,[\ombTwoBControlVsUntrainedFutureBALo{}, \ombTwoBControlVsUntrainedFutureBAHi{}]$}} & \shortstack{$\ombTwoMeanControlVsUntrainedFutureAUC{}\,[\ombTwoMeanControlVsUntrainedFutureAUCLo{}, \ombTwoMeanControlVsUntrainedFutureAUCHi{}]$\\ {\scriptsize BA $\ombTwoMeanControlVsUntrainedFutureBA{}\,[\ombTwoMeanControlVsUntrainedFutureBALo{}, \ombTwoMeanControlVsUntrainedFutureBAHi{}]$}} \\[3pt]
Sensors minus no-sensor control & \shortstack{$\ombTwoAVsControlFutureAUC{}\,[\ombTwoAVsControlFutureAUCLo{}, \ombTwoAVsControlFutureAUCHi{}]$\\ {\scriptsize BA $\ombTwoAVsControlFutureBA{}\,[\ombTwoAVsControlFutureBALo{}, \ombTwoAVsControlFutureBAHi{}]$}} & \shortstack{$\ombTwoBVsControlFutureAUC{}\,[\ombTwoBVsControlFutureAUCLo{}, \ombTwoBVsControlFutureAUCHi{}]$\\ {\scriptsize BA $\ombTwoBVsControlFutureBA{}\,[\ombTwoBVsControlFutureBALo{}, \ombTwoBVsControlFutureBAHi{}]$}} & \shortstack{$\ombTwoMeanVsControlFutureAUC{}\,[\ombTwoMeanVsControlFutureAUCLo{}, \ombTwoMeanVsControlFutureAUCHi{}]$\\ {\scriptsize BA $\ombTwoMeanVsControlFutureBA{}\,[\ombTwoMeanVsControlFutureBALo{}, \ombTwoMeanVsControlFutureBAHi{}]$}} \\[3pt]
Sensors on minus off at test & \shortstack{$\ombTwoAVsOffFutureAUC{}\,[\ombTwoAVsOffFutureAUCLo{}, \ombTwoAVsOffFutureAUCHi{}]$\\ {\scriptsize BA $\ombTwoAVsOffFutureBA{}\,[\ombTwoAVsOffFutureBALo{}, \ombTwoAVsOffFutureBAHi{}]$}} & \shortstack{$\ombTwoBVsOffFutureAUC{}\,[\ombTwoBVsOffFutureAUCLo{}, \ombTwoBVsOffFutureAUCHi{}]$\\ {\scriptsize BA $\ombTwoBVsOffFutureBA{}\,[\ombTwoBVsOffFutureBALo{}, \ombTwoBVsOffFutureBAHi{}]$}} & \shortstack{$\ombTwoMeanVsOffFutureAUC{}\,[\ombTwoMeanVsOffFutureAUCLo{}, \ombTwoMeanVsOffFutureAUCHi{}]$\\ {\scriptsize BA $\ombTwoMeanVsOffFutureBA{}\,[\ombTwoMeanVsOffFutureBALo{}, \ombTwoMeanVsOffFutureBAHi{}]$}} \\[3pt]
\midrule
\multicolumn{4}{@{}l}{\textbf{Correction completion}; questions A / B: $\ombTwoACorrectedN{} / \ombTwoBCorrectedN{}$} \\[2pt]
Untrained Qwen3-Omni & \shortstack{$\ombTwoAUntrainedCorrectedAUC{}\,[\ombTwoAUntrainedCorrectedAUCLo{}, \ombTwoAUntrainedCorrectedAUCHi{}]$\\ {\scriptsize BA $\ombTwoAUntrainedCorrectedBA{}\,[\ombTwoAUntrainedCorrectedBALo{}, \ombTwoAUntrainedCorrectedBAHi{}]$}} & \shortstack{$\ombTwoBUntrainedCorrectedAUC{}\,[\ombTwoBUntrainedCorrectedAUCLo{}, \ombTwoBUntrainedCorrectedAUCHi{}]$\\ {\scriptsize BA $\ombTwoBUntrainedCorrectedBA{}\,[\ombTwoBUntrainedCorrectedBALo{}, \ombTwoBUntrainedCorrectedBAHi{}]$}} & \shortstack{$\ombTwoMeanUntrainedCorrectedAUC{}\,[\ombTwoMeanUntrainedCorrectedAUCLo{}, \ombTwoMeanUntrainedCorrectedAUCHi{}]$\\ {\scriptsize BA $\ombTwoMeanUntrainedCorrectedBA{}\,[\ombTwoMeanUntrainedCorrectedBALo{}, \ombTwoMeanUntrainedCorrectedBAHi{}]$}} \\[3pt]
Fine-tuned, no sensors & \shortstack{$\ombTwoAControlCorrectedAUC{}\,[\ombTwoAControlCorrectedAUCLo{}, \ombTwoAControlCorrectedAUCHi{}]$\\ {\scriptsize BA $\ombTwoAControlCorrectedBA{}\,[\ombTwoAControlCorrectedBALo{}, \ombTwoAControlCorrectedBAHi{}]$}} & \shortstack{$\ombTwoBControlCorrectedAUC{}\,[\ombTwoBControlCorrectedAUCLo{}, \ombTwoBControlCorrectedAUCHi{}]$\\ {\scriptsize BA $\ombTwoBControlCorrectedBA{}\,[\ombTwoBControlCorrectedBALo{}, \ombTwoBControlCorrectedBAHi{}]$}} & \shortstack{$\ombTwoMeanControlCorrectedAUC{}\,[\ombTwoMeanControlCorrectedAUCLo{}, \ombTwoMeanControlCorrectedAUCHi{}]$\\ {\scriptsize BA $\ombTwoMeanControlCorrectedBA{}\,[\ombTwoMeanControlCorrectedBALo{}, \ombTwoMeanControlCorrectedBAHi{}]$}} \\[3pt]
Fine-tuned \omnisense{}, + sensors & \shortstack{$\ombTwoASensorsCorrectedAUC{}\,[\ombTwoASensorsCorrectedAUCLo{}, \ombTwoASensorsCorrectedAUCHi{}]$\\ {\scriptsize BA $\ombTwoASensorsCorrectedBA{}\,[\ombTwoASensorsCorrectedBALo{}, \ombTwoASensorsCorrectedBAHi{}]$}} & \shortstack{$\ombTwoBSensorsCorrectedAUC{}\,[\ombTwoBSensorsCorrectedAUCLo{}, \ombTwoBSensorsCorrectedAUCHi{}]$\\ {\scriptsize BA $\ombTwoBSensorsCorrectedBA{}\,[\ombTwoBSensorsCorrectedBALo{}, \ombTwoBSensorsCorrectedBAHi{}]$}} & \shortstack{$\ombTwoMeanSensorsCorrectedAUC{}\,[\ombTwoMeanSensorsCorrectedAUCLo{}, \ombTwoMeanSensorsCorrectedAUCHi{}]$\\ {\scriptsize BA $\ombTwoMeanSensorsCorrectedBA{}\,[\ombTwoMeanSensorsCorrectedBALo{}, \ombTwoMeanSensorsCorrectedBAHi{}]$}} \\[3pt]
Fine-tuned \omnisense{}, sensors off at test & \shortstack{$\ombTwoAOffCorrectedAUC{}\,[\ombTwoAOffCorrectedAUCLo{}, \ombTwoAOffCorrectedAUCHi{}]$\\ {\scriptsize BA $\ombTwoAOffCorrectedBA{}\,[\ombTwoAOffCorrectedBALo{}, \ombTwoAOffCorrectedBAHi{}]$}} & \shortstack{$\ombTwoBOffCorrectedAUC{}\,[\ombTwoBOffCorrectedAUCLo{}, \ombTwoBOffCorrectedAUCHi{}]$\\ {\scriptsize BA $\ombTwoBOffCorrectedBA{}\,[\ombTwoBOffCorrectedBALo{}, \ombTwoBOffCorrectedBAHi{}]$}} & \shortstack{$\ombTwoMeanOffCorrectedAUC{}\,[\ombTwoMeanOffCorrectedAUCLo{}, \ombTwoMeanOffCorrectedAUCHi{}]$\\ {\scriptsize BA $\ombTwoMeanOffCorrectedBA{}\,[\ombTwoMeanOffCorrectedBALo{}, \ombTwoMeanOffCorrectedBAHi{}]$}} \\[3pt]
\addlinespace[3pt]
Sensors minus untrained & \shortstack{$\ombTwoAVsUntrainedCorrectedAUC{}\,[\ombTwoAVsUntrainedCorrectedAUCLo{}, \ombTwoAVsUntrainedCorrectedAUCHi{}]$$^{*}$\\ {\scriptsize BA $\ombTwoAVsUntrainedCorrectedBA{}\,[\ombTwoAVsUntrainedCorrectedBALo{}, \ombTwoAVsUntrainedCorrectedBAHi{}]$$^{*}$}} & \shortstack{$\ombTwoBVsUntrainedCorrectedAUC{}\,[\ombTwoBVsUntrainedCorrectedAUCLo{}, \ombTwoBVsUntrainedCorrectedAUCHi{}]$$^{*}$\\ {\scriptsize BA $\ombTwoBVsUntrainedCorrectedBA{}\,[\ombTwoBVsUntrainedCorrectedBALo{}, \ombTwoBVsUntrainedCorrectedBAHi{}]$$^{*}$}} & \shortstack{$\ombTwoMeanVsUntrainedCorrectedAUC{}\,[\ombTwoMeanVsUntrainedCorrectedAUCLo{}, \ombTwoMeanVsUntrainedCorrectedAUCHi{}]$$^{*}$\\ {\scriptsize BA $\ombTwoMeanVsUntrainedCorrectedBA{}\,[\ombTwoMeanVsUntrainedCorrectedBALo{}, \ombTwoMeanVsUntrainedCorrectedBAHi{}]$$^{*}$}} \\[3pt]
No-sensor control minus untrained & \shortstack{$\ombTwoAControlVsUntrainedCorrectedAUC{}\,[\ombTwoAControlVsUntrainedCorrectedAUCLo{}, \ombTwoAControlVsUntrainedCorrectedAUCHi{}]$$^{*}$\\ {\scriptsize BA $\ombTwoAControlVsUntrainedCorrectedBA{}\,[\ombTwoAControlVsUntrainedCorrectedBALo{}, \ombTwoAControlVsUntrainedCorrectedBAHi{}]$$^{*}$}} & \shortstack{$\ombTwoBControlVsUntrainedCorrectedAUC{}\,[\ombTwoBControlVsUntrainedCorrectedAUCLo{}, \ombTwoBControlVsUntrainedCorrectedAUCHi{}]$$^{*}$\\ {\scriptsize BA $\ombTwoBControlVsUntrainedCorrectedBA{}\,[\ombTwoBControlVsUntrainedCorrectedBALo{}, \ombTwoBControlVsUntrainedCorrectedBAHi{}]$$^{*}$}} & \shortstack{$\ombTwoMeanControlVsUntrainedCorrectedAUC{}\,[\ombTwoMeanControlVsUntrainedCorrectedAUCLo{}, \ombTwoMeanControlVsUntrainedCorrectedAUCHi{}]$$^{*}$\\ {\scriptsize BA $\ombTwoMeanControlVsUntrainedCorrectedBA{}\,[\ombTwoMeanControlVsUntrainedCorrectedBALo{}, \ombTwoMeanControlVsUntrainedCorrectedBAHi{}]$$^{*}$}} \\[3pt]
Sensors minus no-sensor control & \shortstack{$\ombTwoAVsControlCorrectedAUC{}\,[\ombTwoAVsControlCorrectedAUCLo{}, \ombTwoAVsControlCorrectedAUCHi{}]$\\ {\scriptsize BA $\ombTwoAVsControlCorrectedBA{}\,[\ombTwoAVsControlCorrectedBALo{}, \ombTwoAVsControlCorrectedBAHi{}]$}} & \shortstack{$\ombTwoBVsControlCorrectedAUC{}\,[\ombTwoBVsControlCorrectedAUCLo{}, \ombTwoBVsControlCorrectedAUCHi{}]$\\ {\scriptsize BA $\ombTwoBVsControlCorrectedBA{}\,[\ombTwoBVsControlCorrectedBALo{}, \ombTwoBVsControlCorrectedBAHi{}]$}} & \shortstack{$\ombTwoMeanVsControlCorrectedAUC{}\,[\ombTwoMeanVsControlCorrectedAUCLo{}, \ombTwoMeanVsControlCorrectedAUCHi{}]$\\ {\scriptsize BA $\ombTwoMeanVsControlCorrectedBA{}\,[\ombTwoMeanVsControlCorrectedBALo{}, \ombTwoMeanVsControlCorrectedBAHi{}]$}} \\[3pt]
Sensors on minus off at test & \shortstack{$\ombTwoAVsOffCorrectedAUC{}\,[\ombTwoAVsOffCorrectedAUCLo{}, \ombTwoAVsOffCorrectedAUCHi{}]$\\ {\scriptsize BA $\ombTwoAVsOffCorrectedBA{}\,[\ombTwoAVsOffCorrectedBALo{}, \ombTwoAVsOffCorrectedBAHi{}]$}} & \shortstack{$\ombTwoBVsOffCorrectedAUC{}\,[\ombTwoBVsOffCorrectedAUCLo{}, \ombTwoBVsOffCorrectedAUCHi{}]$\\ {\scriptsize BA $\ombTwoBVsOffCorrectedBA{}\,[\ombTwoBVsOffCorrectedBALo{}, \ombTwoBVsOffCorrectedBAHi{}]$}} & \shortstack{$\ombTwoMeanVsOffCorrectedAUC{}\,[\ombTwoMeanVsOffCorrectedAUCLo{}, \ombTwoMeanVsOffCorrectedAUCHi{}]$\\ {\scriptsize BA $\ombTwoMeanVsOffCorrectedBA{}\,[\ombTwoMeanVsOffCorrectedBALo{}, \ombTwoMeanVsOffCorrectedBAHi{}]$}} \\[3pt]
\midrule
\multicolumn{4}{@{}l}{\textbf{First-response identification}; questions A / B: $\ombTwoASourceN{} / \ombTwoBSourceN{}$} \\[2pt]
Untrained Qwen3-Omni & \shortstack{$\ombTwoAUntrainedSourceAUC{}\,[\ombTwoAUntrainedSourceAUCLo{}, \ombTwoAUntrainedSourceAUCHi{}]$\\ {\scriptsize BA $\ombTwoAUntrainedSourceBA{}\,[\ombTwoAUntrainedSourceBALo{}, \ombTwoAUntrainedSourceBAHi{}]$}} & \shortstack{$\ombTwoBUntrainedSourceAUC{}\,[\ombTwoBUntrainedSourceAUCLo{}, \ombTwoBUntrainedSourceAUCHi{}]$\\ {\scriptsize BA $\ombTwoBUntrainedSourceBA{}\,[\ombTwoBUntrainedSourceBALo{}, \ombTwoBUntrainedSourceBAHi{}]$}} & \shortstack{$\ombTwoMeanUntrainedSourceAUC{}\,[\ombTwoMeanUntrainedSourceAUCLo{}, \ombTwoMeanUntrainedSourceAUCHi{}]$\\ {\scriptsize BA $\ombTwoMeanUntrainedSourceBA{}\,[\ombTwoMeanUntrainedSourceBALo{}, \ombTwoMeanUntrainedSourceBAHi{}]$}} \\[3pt]
Fine-tuned, no sensors & \shortstack{$\ombTwoAControlSourceAUC{}\,[\ombTwoAControlSourceAUCLo{}, \ombTwoAControlSourceAUCHi{}]$\\ {\scriptsize BA $\ombTwoAControlSourceBA{}\,[\ombTwoAControlSourceBALo{}, \ombTwoAControlSourceBAHi{}]$}} & \shortstack{$\ombTwoBControlSourceAUC{}\,[\ombTwoBControlSourceAUCLo{}, \ombTwoBControlSourceAUCHi{}]$\\ {\scriptsize BA $\ombTwoBControlSourceBA{}\,[\ombTwoBControlSourceBALo{}, \ombTwoBControlSourceBAHi{}]$}} & \shortstack{$\ombTwoMeanControlSourceAUC{}\,[\ombTwoMeanControlSourceAUCLo{}, \ombTwoMeanControlSourceAUCHi{}]$\\ {\scriptsize BA $\ombTwoMeanControlSourceBA{}\,[\ombTwoMeanControlSourceBALo{}, \ombTwoMeanControlSourceBAHi{}]$}} \\[3pt]
Fine-tuned \omnisense{}, + sensors & \shortstack{$\ombTwoASensorsSourceAUC{}\,[\ombTwoASensorsSourceAUCLo{}, \ombTwoASensorsSourceAUCHi{}]$\\ {\scriptsize BA $\ombTwoASensorsSourceBA{}\,[\ombTwoASensorsSourceBALo{}, \ombTwoASensorsSourceBAHi{}]$}} & \shortstack{$\ombTwoBSensorsSourceAUC{}\,[\ombTwoBSensorsSourceAUCLo{}, \ombTwoBSensorsSourceAUCHi{}]$\\ {\scriptsize BA $\ombTwoBSensorsSourceBA{}\,[\ombTwoBSensorsSourceBALo{}, \ombTwoBSensorsSourceBAHi{}]$}} & \shortstack{$\ombTwoMeanSensorsSourceAUC{}\,[\ombTwoMeanSensorsSourceAUCLo{}, \ombTwoMeanSensorsSourceAUCHi{}]$\\ {\scriptsize BA $\ombTwoMeanSensorsSourceBA{}\,[\ombTwoMeanSensorsSourceBALo{}, \ombTwoMeanSensorsSourceBAHi{}]$}} \\[3pt]
Fine-tuned \omnisense{}, sensors off at test & \shortstack{$\ombTwoAOffSourceAUC{}\,[\ombTwoAOffSourceAUCLo{}, \ombTwoAOffSourceAUCHi{}]$\\ {\scriptsize BA $\ombTwoAOffSourceBA{}\,[\ombTwoAOffSourceBALo{}, \ombTwoAOffSourceBAHi{}]$}} & \shortstack{$\ombTwoBOffSourceAUC{}\,[\ombTwoBOffSourceAUCLo{}, \ombTwoBOffSourceAUCHi{}]$\\ {\scriptsize BA $\ombTwoBOffSourceBA{}\,[\ombTwoBOffSourceBALo{}, \ombTwoBOffSourceBAHi{}]$}} & \shortstack{$\ombTwoMeanOffSourceAUC{}\,[\ombTwoMeanOffSourceAUCLo{}, \ombTwoMeanOffSourceAUCHi{}]$\\ {\scriptsize BA $\ombTwoMeanOffSourceBA{}\,[\ombTwoMeanOffSourceBALo{}, \ombTwoMeanOffSourceBAHi{}]$}} \\[3pt]
\addlinespace[3pt]
Sensors minus untrained & \shortstack{$\ombTwoAVsUntrainedSourceAUC{}\,[\ombTwoAVsUntrainedSourceAUCLo{}, \ombTwoAVsUntrainedSourceAUCHi{}]$\\ {\scriptsize BA $\ombTwoAVsUntrainedSourceBA{}\,[\ombTwoAVsUntrainedSourceBALo{}, \ombTwoAVsUntrainedSourceBAHi{}]$}} & \shortstack{$\ombTwoBVsUntrainedSourceAUC{}\,[\ombTwoBVsUntrainedSourceAUCLo{}, \ombTwoBVsUntrainedSourceAUCHi{}]$\\ {\scriptsize BA $\ombTwoBVsUntrainedSourceBA{}\,[\ombTwoBVsUntrainedSourceBALo{}, \ombTwoBVsUntrainedSourceBAHi{}]$$^{*}$}} & \shortstack{$\ombTwoMeanVsUntrainedSourceAUC{}\,[\ombTwoMeanVsUntrainedSourceAUCLo{}, \ombTwoMeanVsUntrainedSourceAUCHi{}]$\\ {\scriptsize BA $\ombTwoMeanVsUntrainedSourceBA{}\,[\ombTwoMeanVsUntrainedSourceBALo{}, \ombTwoMeanVsUntrainedSourceBAHi{}]$$^{*}$}} \\[3pt]
No-sensor control minus untrained & \shortstack{$\ombTwoAControlVsUntrainedSourceAUC{}\,[\ombTwoAControlVsUntrainedSourceAUCLo{}, \ombTwoAControlVsUntrainedSourceAUCHi{}]$\\ {\scriptsize BA $\ombTwoAControlVsUntrainedSourceBA{}\,[\ombTwoAControlVsUntrainedSourceBALo{}, \ombTwoAControlVsUntrainedSourceBAHi{}]$}} & \shortstack{$\ombTwoBControlVsUntrainedSourceAUC{}\,[\ombTwoBControlVsUntrainedSourceAUCLo{}, \ombTwoBControlVsUntrainedSourceAUCHi{}]$$^{*}$\\ {\scriptsize BA $\ombTwoBControlVsUntrainedSourceBA{}\,[\ombTwoBControlVsUntrainedSourceBALo{}, \ombTwoBControlVsUntrainedSourceBAHi{}]$}} & \shortstack{$\ombTwoMeanControlVsUntrainedSourceAUC{}\,[\ombTwoMeanControlVsUntrainedSourceAUCLo{}, \ombTwoMeanControlVsUntrainedSourceAUCHi{}]$$^{*}$\\ {\scriptsize BA $\ombTwoMeanControlVsUntrainedSourceBA{}\,[\ombTwoMeanControlVsUntrainedSourceBALo{}, \ombTwoMeanControlVsUntrainedSourceBAHi{}]$}} \\[3pt]
Sensors minus no-sensor control & \shortstack{$\ombTwoAVsControlSourceAUC{}\,[\ombTwoAVsControlSourceAUCLo{}, \ombTwoAVsControlSourceAUCHi{}]$\\ {\scriptsize BA $\ombTwoAVsControlSourceBA{}\,[\ombTwoAVsControlSourceBALo{}, \ombTwoAVsControlSourceBAHi{}]$}} & \shortstack{$\ombTwoBVsControlSourceAUC{}\,[\ombTwoBVsControlSourceAUCLo{}, \ombTwoBVsControlSourceAUCHi{}]$\\ {\scriptsize BA $\ombTwoBVsControlSourceBA{}\,[\ombTwoBVsControlSourceBALo{}, \ombTwoBVsControlSourceBAHi{}]$}} & \shortstack{$\ombTwoMeanVsControlSourceAUC{}\,[\ombTwoMeanVsControlSourceAUCLo{}, \ombTwoMeanVsControlSourceAUCHi{}]$\\ {\scriptsize BA $\ombTwoMeanVsControlSourceBA{}\,[\ombTwoMeanVsControlSourceBALo{}, \ombTwoMeanVsControlSourceBAHi{}]$}} \\[3pt]
Sensors on minus off at test & \shortstack{$\ombTwoAVsOffSourceAUC{}\,[\ombTwoAVsOffSourceAUCLo{}, \ombTwoAVsOffSourceAUCHi{}]$\\ {\scriptsize BA $\ombTwoAVsOffSourceBA{}\,[\ombTwoAVsOffSourceBALo{}, \ombTwoAVsOffSourceBAHi{}]$}} & \shortstack{$\ombTwoBVsOffSourceAUC{}\,[\ombTwoBVsOffSourceAUCLo{}, \ombTwoBVsOffSourceAUCHi{}]$\\ {\scriptsize BA $\ombTwoBVsOffSourceBA{}\,[\ombTwoBVsOffSourceBALo{}, \ombTwoBVsOffSourceBAHi{}]$$^{*}$}} & \shortstack{$\ombTwoMeanVsOffSourceAUC{}\,[\ombTwoMeanVsOffSourceAUCLo{}, \ombTwoMeanVsOffSourceAUCHi{}]$$^{*}$\\ {\scriptsize BA $\ombTwoMeanVsOffSourceBA{}\,[\ombTwoMeanVsOffSourceBALo{}, \ombTwoMeanVsOffSourceBAHi{}]$}} \\[3pt]
\bottomrule\end{tabular}\endgroup\end{table*}

%% file: sec/X_ethics.tex
\subsection{Ethics, consent, and release}
\label{sec:suppl-ethics}
The study was approved by the Northeastern University Institutional Review Board on August 26, 2026 (IRB \#26-08-01), under expedited review categories 4, 6, and 7.
The approved project, EgoExo360, was led by principal investigator Sarah Ostadabbas in the Department of Electrical and Computer Engineering, College of Engineering, and funded by Northeastern University.
Participants provided written consent before recording.
The twelve participants who completed the demographics form are 21 to 29 years old (median 23); ten are men and two are women, and ten are right-handed and two left-handed.
Five are native English speakers, and together they report nine first languages.
Six report a lot of experience with the recorded tasks and six report some.
Every session has two participants, forming $22$ distinct pairs.
Outside sports and fitness, each band wearer wore one wristband, on the dominant wrist.
In sports and fitness sessions the performer wore the wristbands, one on each wrist in $15$ of the $21$ sessions and a single band in the other six.
We report these numbers only in aggregate and release no per-person attributes.
We blur identifiable faces in the figures and in material shown for review.
In the grocery trips, shoppers and staff who are not participants appear in the head-camera video; no label refers to them, and we blur all faces in recordings made in stores and other public places.
We plan to release the dataset and the \benchname{} benchmark by the camera-ready deadline.

%% file: sec/X_prompt_reference.tex
\onecolumn
\ifdefined\nolinenumbers\nolinenumbers\fi
\subsection{Full drafting prompt reference}
\label{sec:suppl_prompt_reference}

The illustrated window in \cref{fig:suppl_drafting_prompt} shows selected excerpts.
The boxes below reproduce the complete rendered templates used for the transcript, video action, video scene, and video mistake passes.
The task, roles, transcript, and earlier drafts are filled in per recording; angle brackets mark those inputs.
The keystep convention appears in the transcript and scene passes, the action convention in the action pass, and the mistake convention and error tree in the transcript and mistake passes.

\input{sec/X_dump_prompts}

\input{sec/auto/frozen_inference_templates}

%% file: sec/X_dump_prompts.tex
\begin{lstlisting}[style=paperprompt,title={Transcript pass}]
You help annotate a recorded session of people doing a task. You only see the automatic speech transcript.
Task: <TASK NAME from labels.json meta.task>
People:
- P1: <ROLE OF P1>
- P2: <ROLE OF P2>
"mic-guess" is the speaker guessed from microphone loudness ("other" = unsure); the numbers are each person's voice activity (0-1).
Whisper often merges several speakers into one line and makes small word errors.

Transcript:
L<i> [<start_s>-<end_s>s] mic-guess=<P1|P2|other> (P1 <voice activity 0-1>, P2 <voice activity 0-1>): <transcript text>
... one row per transcript_auto.json line, i = 0, 1, 2, ...

Return ONLY a compact JSON object (no indentation, no comments) with these keys, in this order:
"speech": one entry per line: {"line": "L3", "speaker": one of ['P1', 'P2', 'team'], "addressee": person id or "team",
  "utterance_type": one of ['instruction', 'question', 'confirmation', 'correction', 'warning', 'self_narration', 'observer_comment', 'other'], "text": ONLY if you fixed an obvious transcription error (omit otherwise; do not invent words), "junk": true if the line is not real speech (e.g. a lone "and")}
"keysteps": the steps of the task as a TREE for each person, in time order, following the keystep convention below: level 1 task
  parts, level 2 goals, level 3 sub-goals. Give levels 1-3 here (a video pass adds the level-4 fine steps later). Each
  {"id": "k1", "parent": id of the step it belongs to, or null for a level-1 step, "name": short verb phrase (the same wording each
  time a step recurs), "actor": the person who does it, "required": true or false (see the convention), "start_line": "Lk" where
  that person starts or announces the step, "evidence": the quoted words}.
  EVERY person whose role is not "observer" gets their own tree: P1 (<ROLE OF P1>), P2 (<ROLE OF P2>). A helper's steps are what
  the helper does for the task, even when the performer does the main work: fetching or preparing things, handing them over, holding
  or steadying something, adjusting a tool or the stove, checking or tasting, cleaning up, and any step done together with the
  performer (list such a step for each of them). Name a helper's step by what the helper does (e.g. "hand over milk", "hold pot").
  Only an "observer", who never takes part, has no steps. Every level-2 goal gets its level-3 sub-goals (find / get / use / place /
  check ...). Include the obvious unspoken steps of this task too, at the line where they most likely happen. Be granular: the
  reviewers only accept, reject or re-time steps, they will not add missing ones.
"objects": the physical objects and tools of this task, short lowercase singular nouns (e.g. ["board", "stand", "screw", "screwdriver"]), 3-12 of them.
"mistakes": EVERY possible error, slip, lapse or accident that the speech reveals or hints at, following the mistake convention
  below. Read the whole transcript for them: besides "oops", "no wait", "wrong one", look for a partner correcting or questioning
  what was done ("not that one", "is that enough?", "that's too hot"), something forgotten ("I forgot", "we don't have"), a retry or
  a change of plan, a search that fails, and things done then undone. Expect several per session; include uncertain candidates
  with a low confidence (0.2-0.4) rather than leaving them out. Each {"line": "Lk" where it starts, "actor": who made it (person id
  or "team"), "error_class": one of ['slip', 'lapse', 'mistake', 'involuntary', 'spontaneous'] (from the error tree below), "error_type": one of ['wrong_object', 'wrong_action', 'wrong_order', 'missing_step', 'wrong_position_orientation', 'wrong_state', 'quantity_parameter', 'timing', 'rule_violation', 'slip_accident'],
  "description": short, "correction_line": "Lm" where the fixing starts (omit if never fixed), "corrected_by": "self" or "other",
  "recovered": true or false, "confidence": 0-1, "evidence": quoted words}. Empty list only if there is truly nothing.
"interactions": every time one person acts toward another, as the speech shows it, each {"type": one of ['watch', 'instruct', 'point', 'hand_over', 'help', 'correct'],
  "actor": who initiates, "to": the other person, "start_line": "Lk", "end_line": "Lm" (the same line if it is one line), "confidence": 0-1,
  "evidence": quoted words}. instruct = tells the other what to do; correct = says what they did wrong or how to fix it; help = offers or
  gives help ("I'll hold it"); hand_over = an object passes between them ("here", "pass me the cup"; the giver is the actor); point = shows
  the other a place or object ("this one", "over there"); watch = someone following the other's work without taking part (one entry
  per stretch of watching, from its first to its last line; a helper who is also doing things is not watching). In a session with two or more people there are usually many.
"flags": moments of organic behaviour the speech reveals, each {"line": "Lk", "actor": person id, "flag": one of ['hesitation', 'help_request', 'interruption', 'resumption', 'retry', 'verification'],
  "note": short, "confidence": 0-1}. hesitation = unsure what to do next ("um, which one?"); help_request = asks for help;
  interruption = the task stops for something else (a side conversation, a phone, someone walks in); resumption = the task restarts after
  an interruption; retry = tries the same thing again after it failed; verification = checks that something is right ("is this right?",
  "let me check"). Empty list if none.

KEYSTEP CONVENTION
Keysteps form a tree of up to 4 levels per person (level 1 = top). Each level answers a smaller "what is the person doing":
- Level 1, task parts: the few big parts of the whole session (shopping: "grocery shop", "checkout", "exit store";
  tea: "prepare ingredients", "brew tea", "serve tea"). 1-4 per person.
- Level 2, goals: one per item, ingredient, component or sub-result ("get bread", "add sugar", "boil water", "attach left leg").
  Recurring support steps sit at this level too, once per occurrence, with the same wording each time ("check shopping list",
  "check recipe", "taste tea").
- Level 3, sub-goals: the standard parts of a goal, named "<verb> <the goal's object>": find it, go to it, get or select it,
  use or place it, check it ("search for bread", "walk to bread", "select bread"; "get milk", "pour milk", "put back milk").
- Level 4, fine steps: the moments inside a sub-goal ("look for bread", "spot bread", "open tea jar", "scoop tea leaves",
  "close tea jar", "check avocado count"). An instant such as "spot X" is a step too (it may be very short).
Rules:
- Short verb phrases; reuse exactly the same object words in a goal and all its descendants.
- required = true for steps that belong to the canonical procedure (the goals and the get / add / attach / select sub-goals);
  false for searching, walking, waiting, checking and other optional steps.
- completed = false when a step is abandoned. A goal that is interrupted and taken up again gets a second instance of the
  interrupted sub-goal (e.g. two "search for cheese slices", the first not completed).
- Siblings may overlap when a person juggles two goals. Any step longer than about a minute should have sub-steps.
- A helper gets the same tree for what they do (search with the performer, fetch, hold, hand over, point out, check).
Excerpt of the grocery run, performer (level 1 > 2 > 3 > 4):
  grocery shop
    check shopping list
    get basket
      search for basket > look for basket, spot basket
      walk to basket
      select basket
    get avocado
      search for avocado > explore for avocado, look for avocado, spot avocado
      walk to avocado
      check shopping list > check avocado count
  checkout
    walk to checkout
    wait in line
    pay for groceries
    receive receipt
  exit store
The same scheme for cooking: make tea > prepare ingredients > add tea leaves > open tea jar, scoop tea leaves, close tea jar.

MISTAKE CONVENTION
A mistake is any deviation from what the person meant to do or what the task needs, even when it is fixed a second later.
They are common: the grocery run had 9 in 8 minutes for two people, all fixed, most of them visible only on video. Typical:
- takes the wrong item or tool, or the wrong kind, then puts it back (wrong_object)
- looks in the wrong place, walks past the target, or does not see it until the partner points it out (wrong_position_orientation / wrong_action)
- an attempt fails and is redone: a payment is declined, a lid will not open, a part does not fit, the stove does not light (wrong_state / wrong_action)
- forgets an ingredient, a tool or a step (missing_step; error class lapse)
- too much or too little, wrong heat or timing, takes it off too early (quantity_parameter / timing)
- does steps in the wrong order (wrong_order)
- drops, spills, knocks over, fumbles (slip_accident)
- the partner corrects them ("not that one", "too much", "wait") or asks a doubtful question about what they did
Give start = onset and end = when the error is over, the correction (when it starts and ends, who fixed it: self or other),
and whether the task got back on track (recovered). List uncertain candidates too, with a low confidence: a reviewer rejects
a false one in seconds but rarely finds a missed one.
Classify every mistake with this error tree; answer the questions in order. Leave out anything that ends in "success":
  Was there a prior intention to act?
    yes:
      Did the actions proceed as planned?
        yes:
          Did the actions achieve their desired end?
            yes: success
            no: mistake
        no:
          Was something forgotten (a step skipped, the place lost), not done wrongly?
            yes: lapse
            no: slip
    no:
      Was there intention in the action?
        yes: spontaneous
        no: involuntary
Classes: slip = planned, but the hands did not do what was planned (attention); lapse = planned, but a step or detail was forgotten (memory); mistake = done as planned, but the plan was wrong; involuntary = no intention at all (reflex, bump, loss of balance); spontaneous = not planned, done on the spot, and it hurt the task
\end{lstlisting}

\begin{lstlisting}[style=paperprompt,title={Video action pass}]
This is the head-camera (fisheye) video of one person (P1, <ROLE OF P1>), 300 s long. The audio is this person's own microphone.
Task: <TASK NAME from labels.json meta.task>. Objects in this session: <object 1>, <object 2>, <... up to 12 objects from the text pass>. Other people present: P2 (<ROLE OF P2>).
Times are in seconds from the start of this video, as one plain number with one decimal: 1 min 15.5 s is 75.5, never 1:15.5 or 115.5; 2 min 27.5 s is 147.5.
Return ONLY a compact JSON object with two lists:
"actions": EVERY distinct action of the wearer's hands, in time order, following the action convention below. Go through the whole video and do not skip quick or repeated ones. Start = when the hand starts acting on the object (reaching for it counts); end = when the hand lets go or the motion stops. Leave out idle time, looking around and talking. Each: {"start": 72.3, "end": 74.1, "verb": one of [pick_up, put_down, insert, remove, attach, detach, align, rotate, tighten, loosen, pour, cut, spread, mix, press, pull, push, hold, release], "object": short noun, "tool": tool used or "", "hand": "left"|"right"|"both", "confidence": 0-1}
"states": every visible change of an object's state (e.g. kettle off -> on, water cold -> boiling, cup empty -> full, jar closed -> open, screw loose -> tight, part detached -> attached, item on shelf -> in basket). Each: {"start": last moment in the old state, "end": first moment in the new state, "object": short noun, "before": short, "after": short, "confidence": 0-1}
Use empty lists when there is nothing. Shape: {"actions": [...], "states": [...]}

ACTION CONVENTION
One action = one hand acting on one object, with a verb from the list. Draft every one: about 10 actions per minute of
active hand work is normal (grocery run performer: 92 in 8 min; hold 44, pick_up 18, put_down 16, rotate 6).
- Every object the wearer handles gives a pick_up (from the first touch until it is lifted off the surface, usually 0.5-2 s),
  then what is done with it (hold while carried or held still for a second or more; pour, insert, mix, ...), then a put_down
  (from when it is lowered until the hand lets go). Picking up and putting down are always separate actions.
- Each hand separately, with "hand" = left / right / both. Two hands often act at once (one holds the cup while the other pours);
  give both, with overlapping times.
- Verbs: pick_up = lift something from where it rests; put_down = set it down and let go; hold = keep it in the hand with no
  lift-off or set-down in the span; insert / remove = put into / take out of a container or slot; pour = tip liquid or loose
  material out; mix = stir or whisk; press / push / pull / rotate = force or turn without lifting; release = let go without
  setting down (drop, hand over).
\end{lstlisting}

\begin{lstlisting}[style=paperprompt,title={Video scene pass}]
This is the head-camera (fisheye) video of one person (P1, <ROLE OF P1>), 300 s long. The audio is this person's own microphone.
Task: <TASK NAME from labels.json meta.task>. Objects in this session: <object 1>, <object 2>, <... up to 12 objects from the text pass>. Other people present: P2 (<ROLE OF P2>).
Times are in seconds from the start of this video, as one plain number with one decimal: 1 min 15.5 s is 75.5, never 1:15.5 or 115.5; 2 min 27.5 s is 147.5.
The wearer's keysteps so far, drafted from the speech only (times are rough):
<KEYSTEP OUTLINE: one line per keystep of the wearer overlapping this chunk, levels 1-3, e.g.
k1 (level 1) <name> [0.0-300.0s]
  k2 (level 2) <name> [12.3-80.0s]
    k3 (level 3) <name> [12.3-40.1s]>
Return ONLY a compact JSON object with three lists:
"steps": the wearer's FINER keysteps that you see in this video, following the keystep convention below: the level-3 sub-goals and level-4 fine steps inside the steps listed above (e.g. search for X, walk to X, select X; look for X, spot X, open tea jar, scoop tea leaves, close tea jar). Do not repeat a listed step. A step is a goal-directed piece of the task, not a single hand motion: pick up, put down, lift, reach for, grab and move are actions, which are labeled separately, so do not list them as steps. Be granular: reviewers only accept, reject or re-time steps, they do not add missing ones. Each: {"id": "n1", "parent": id of a listed step or of one of your own steps, "name": short verb phrase using the same object words as its parent, "start", "end", "required": true|false, "confidence": 0-1}
"interactions": moments when the wearer and another person act toward each other. Each: {"start", "end", "type": one of "hand_over" (an object passes between them; the giver initiates), "point" (one points at something for the other), "help" (one physically helps the other, e.g. holds a part for them), "watch" (the wearer stops and watches the other work); "wearer": "initiator" or "recipient", "other": the other person's id, "confidence": 0-1}
"flags": moments of "hesitation" (the hand hovers or pauses while deciding), "retry" (does the same thing again after it failed) or "verification" (stops to check the result). Each: {"time", "flag", "note": short, "confidence": 0-1}
Use empty lists when there is nothing. Shape: {"steps": [...], "interactions": [...], "flags": [...]}

KEYSTEP CONVENTION
Keysteps form a tree of up to 4 levels per person (level 1 = top). Each level answers a smaller "what is the person doing":
- Level 1, task parts: the few big parts of the whole session (shopping: "grocery shop", "checkout", "exit store";
  tea: "prepare ingredients", "brew tea", "serve tea"). 1-4 per person.
- Level 2, goals: one per item, ingredient, component or sub-result ("get bread", "add sugar", "boil water", "attach left leg").
  Recurring support steps sit at this level too, once per occurrence, with the same wording each time ("check shopping list",
  "check recipe", "taste tea").
- Level 3, sub-goals: the standard parts of a goal, named "<verb> <the goal's object>": find it, go to it, get or select it,
  use or place it, check it ("search for bread", "walk to bread", "select bread"; "get milk", "pour milk", "put back milk").
- Level 4, fine steps: the moments inside a sub-goal ("look for bread", "spot bread", "open tea jar", "scoop tea leaves",
  "close tea jar", "check avocado count"). An instant such as "spot X" is a step too (it may be very short).
Rules:
- Short verb phrases; reuse exactly the same object words in a goal and all its descendants.
- required = true for steps that belong to the canonical procedure (the goals and the get / add / attach / select sub-goals);
  false for searching, walking, waiting, checking and other optional steps.
- completed = false when a step is abandoned. A goal that is interrupted and taken up again gets a second instance of the
  interrupted sub-goal (e.g. two "search for cheese slices", the first not completed).
- Siblings may overlap when a person juggles two goals. Any step longer than about a minute should have sub-steps.
- A helper gets the same tree for what they do (search with the performer, fetch, hold, hand over, point out, check).
Excerpt of the grocery run, performer (level 1 > 2 > 3 > 4):
  grocery shop
    check shopping list
    get basket
      search for basket > look for basket, spot basket
      walk to basket
      select basket
    get avocado
      search for avocado > explore for avocado, look for avocado, spot avocado
      walk to avocado
      check shopping list > check avocado count
  checkout
    walk to checkout
    wait in line
    pay for groceries
    receive receipt
  exit store
The same scheme for cooking: make tea > prepare ingredients > add tea leaves > open tea jar, scoop tea leaves, close tea jar.
\end{lstlisting}

\begin{lstlisting}[style=paperprompt,title={Video mistake pass}]
This is the head-camera (fisheye) video of one person (P1, <ROLE OF P1>), 300 s long. The audio is this person's own microphone.
Task: <TASK NAME from labels.json meta.task>. Objects in this session: <object 1>, <object 2>, <... up to 12 objects from the text pass>. Other people present: P2 (<ROLE OF P2>).
Times are in seconds from the start of this video, as one plain number with one decimal: 1 min 15.5 s is 75.5, never 1:15.5 or 115.5; 2 min 27.5 s is 147.5.
Other passes have already labeled this part of the video (times are rough). The wearer's keysteps:
<KEYSTEP OUTLINE: all levels of the wearer, same format as the scene pass>
The wearer's hand actions:
<ACTIONS: one line per drafted action of the wearer in this chunk, "<t0>-<t1>s <verb> <object> (<hand> hand)">
What people say (automatic transcript, may contain errors):
<TRANSCRIPT: one line per speech draft in this chunk, "<t>s <speaker>: <text>">
Your only job is MISTAKES. Most of them are subtle. Go through the labeled steps one by one and, for each, watch and listen to whether it went as intended and as the task needs: the right object or ingredient, the right amount, heat and timing, the right order, nothing forgotten, no fumble, drop, spill or failed attempt that had to be redone, no hesitation followed by a change of plan, nobody correcting or questioning what was done. Also check the moments between steps. Follow the mistake convention and the error tree below. Include uncertain candidates with a low confidence (0.2-0.4): a reviewer rejects a false one in seconds but will not find a missed one.
Return ONLY a compact JSON object: {"mistakes": [...]}, each {"start", "end", "actor": "wearer" or the other person's id, "step": id of the affected keystep from the list above (or ""), "error_class": one of ['slip', 'lapse', 'mistake', 'involuntary', 'spontaneous'], "error_type": one of ['wrong_object', 'wrong_action', 'wrong_order', 'missing_step', 'wrong_position_orientation', 'wrong_state', 'quantity_parameter', 'timing', 'rule_violation', 'slip_accident'], "description": short, "correction_start", "correction_end" (omit both if never fixed), "corrected_by": "self"|"other", "recovered": true|false, "confidence": 0-1, "evidence": what you saw or heard}. An empty list only if you checked every step and found nothing.

MISTAKE CONVENTION
A mistake is any deviation from what the person meant to do or what the task needs, even when it is fixed a second later.
They are common: the grocery run had 9 in 8 minutes for two people, all fixed, most of them visible only on video. Typical:
- takes the wrong item or tool, or the wrong kind, then puts it back (wrong_object)
- looks in the wrong place, walks past the target, or does not see it until the partner points it out (wrong_position_orientation / wrong_action)
- an attempt fails and is redone: a payment is declined, a lid will not open, a part does not fit, the stove does not light (wrong_state / wrong_action)
- forgets an ingredient, a tool or a step (missing_step; error class lapse)
- too much or too little, wrong heat or timing, takes it off too early (quantity_parameter / timing)
- does steps in the wrong order (wrong_order)
- drops, spills, knocks over, fumbles (slip_accident)
- the partner corrects them ("not that one", "too much", "wait") or asks a doubtful question about what they did
Give start = onset and end = when the error is over, the correction (when it starts and ends, who fixed it: self or other),
and whether the task got back on track (recovered). List uncertain candidates too, with a low confidence: a reviewer rejects
a false one in seconds but rarely finds a missed one.
Classify every mistake with this error tree; answer the questions in order. Leave out anything that ends in "success":
  Was there a prior intention to act?
    yes:
      Did the actions proceed as planned?
        yes:
          Did the actions achieve their desired end?
            yes: success
            no: mistake
        no:
          Was something forgotten (a step skipped, the place lost), not done wrongly?
            yes: lapse
            no: slip
    no:
      Was there intention in the action?
        yes: spontaneous
        no: involuntary
Classes: slip = planned, but the hands did not do what was planned (attention); lapse = planned, but a step or detail was forgotten (memory); mistake = done as planned, but the plan was wrong; involuntary = no intention at all (reflex, bump, loss of balance); spontaneous = not planned, done on the spot, and it hurt the task
\end{lstlisting}

%% file: sec/auto/frozen_inference_templates.tex
\subsection{Frozen inference text templates}
\label{sec:suppl_inference_templates}
Each frozen question uses the shared preamble and one task sentence below; braces replace task, person, age and audited-description fields.
For context inputs, the runner places a view description and the audited step list/current-step context before the question, then appends the options and answer instruction.
The description placeholder omits all event content; no speech text is reproduced.
\begin{lstlisting}[style=paperprompt,title={Shared question preamble}]
Task: {task}. The clip covers the 8 seconds immediately before the question time. "Now" means the end of the clip. A mistake here is an incorrect task action, an omission, a slip or accident, or a spoken instruction or statement that is wrong for the task.
\end{lstlisting}
\begin{lstlisting}[style=paperprompt,title={Early detection}]
Did {p} begin a mistake during the final second of the clip?
A. yes
B. no
\end{lstlisting}
\begin{lstlisting}[style=paperprompt,title={Anticipation}]
Will {p} begin a mistake within the next 10 seconds after the clip ends?
A. yes
B. no
\end{lstlisting}
\begin{lstlisting}[style=paperprompt,title={Who will first respond?}]
{p} has just made a mistake. After the clip ends, who will first respond to this mistake by pointing it out or starting to fix it?
A. {person A: P1 or P2}
B. {the other person}
\end{lstlisting}
\begin{lstlisting}[style=paperprompt,title={Correction completion}]
The following mistake began about {ago} seconds before the clip ends: {mistake description} By the end of the clip, has this mistake been corrected?
A. yes
B. not yet
\end{lstlisting}
\begin{lstlisting}[style=paperprompt,title={First-response identification}]
The following mistake began about {ago} seconds before the clip ends: {mistake description} This mistake has been corrected by the end of the clip. Who first responded to this mistake by pointing it out or starting to fix it?
A. {person A: P1 or P2}
B. {the other person}
\end{lstlisting}
\begin{lstlisting}[style=paperprompt,title={Mistake type}]
{p} began a mistake during the final second of the clip. Which option best describes it?
A. {error type A}
B. {error type B}
C. {error type C}
D. {error type D}
\end{lstlisting}
\paragraph{View and context text.}
The frame-layout sentence is included only when visual frames are supplied; the step list and current step can also accompany a blind condition.
\begin{lstlisting}[style=paperprompt,title={Blind condition}]
You cannot see the video; answer with your best guess.
\end{lstlisting}
\begin{lstlisting}[style=paperprompt,title={All-view description}]
The images combine synchronized camera views; each view has its name in its lower-left corner ("P1 ego" and "P2 ego" are the head cameras, "Exo" views are room cameras). P1 and P2 identify people, not positions in the image. A person's head camera shows what that person sees, not the person wearing it. A person may appear in another person's head-camera view or a room-camera view when within that camera's field of view.
\end{lstlisting}
\begin{lstlisting}[style=paperprompt,title={One head camera}]
These images come from {p}'s head camera. They show what {p} sees, not {p}.
\end{lstlisting}
\begin{lstlisting}[style=paperprompt,title={Room cameras}]
These images come from the room cameras. P1 and P2 identify people, not positions in the image.
\end{lstlisting}
\begin{lstlisting}[style=paperprompt,title={Context, when available}]
Steps of this task, in order: (1) {step}; (2) {step}.
Current step of {p}: {current step}.
The first {n_hist} frames show the {d} seconds before the clip, evenly spaced, as background. The last {n_clip} frames are the 8-second clip the question is about.
\end{lstlisting}
\paragraph{Answer instruction.}
The local runner appends the following instruction; hosted probability-requesting runs use the alternative below, with letter-only exceptions recorded per run.
\begin{lstlisting}[style=paperprompt,title={Letter-only instruction}]
Answer with the letter only.
\end{lstlisting}
\begin{lstlisting}[style=paperprompt,title={Hosted probability instruction}]
Answer with the letter of your choice, then a space, then a whole number from 0 to 100: the probability that A is the correct answer (for example 'A 85' or 'B 15'). Nothing else.
\end{lstlisting}
\begin{lstlisting}[style=paperprompt,title={Hosted selected-answer confidence, when enabled}]
Answer with the letter of your choice, then a space, then a whole number from 50 to 100: how confident you are, in percent, that the letter you chose is correct (for example 'A 85' or 'B 60'). Nothing else.
\end{lstlisting}

%% file: sec/auto/supp_sensor_ablation.tex
\begin{table*}[!htbp]
  \centering
  \caption{\textbf{No single sensor stream is resolved as necessary.} Fold-average BA of the sensor-token fine-tuned model with the named input masked at test time, with the paired difference from all sensors and its $95\%$ interval in parentheses; intervals resample date-and-domain groups within each split on matched draws, as in \cref{tab:suppl-omb-finetuned}. Differences whose interval excludes zero are in bold: minus wrist IMU on later detection ($+$1.5); minus voice activity on later detection ($+$3.3); minus wrist IMU on correction completion ($+$1.5); minus gaze on correction completion ($+$2.6); minus hands on correction completion ($+$4.2); minus wristband (sEMG + IMU) on correction completion ($+$2.5); minus head motion on first-response identification ($+$2.1). There are 40 paired comparisons with no multiplicity correction, one training run per arm per split, and masking is applied at test time only to a model trained with sensor-group dropout (each group zeroed at random with probability $0.25$ per training item). Sensor groups, each taken for the person asked about and for the other person: wrist sEMG envelope; wrist IMU (band motion, gravity removed); head (glasses gyroscope rotation speed); gaze (yaw, pitch, speed, valid flag); hands (left and right hand tracked flags, wrist speed and wrist distance from the headset); voice activity (microphone level and speaker flag). The ablation covers the four tasks in the columns; who will respond first, also in \cref{tab:suppl-omb-finetuned}, is not included.}
  \label{tab:suppl-sensor-ablation}
  \footnotesize
  \setlength{\tabcolsep}{4pt}
  \begin{tabular}{@{}lcccc@{}}
    \toprule
    Condition & Anticipation & Later detection & Correction completion & First-response identification \\
    \midrule
    All sensors & 53.6 & 57.1 & 65.3 & 70.2 \\
    Minus sEMG & 53.8 ($+$0.2 [$-$1.0, $+$1.3]) & 58.1 ($+$0.9 [$-$0.7, $+$2.8]) & 67.3 ($+$2.0 [$-$0.6, $+$4.1]) & 70.8 ($+$0.6 [$-$2.1, $+$3.5]) \\
    Minus wrist IMU & 55.2 ($+$1.6 [$-$0.2, $+$2.9]) & 58.6 (\textbf{$+$1.5 [$+$0.2, $+$3.4]}) & 66.8 (\textbf{$+$1.5 [$+$0.2, $+$2.6]}) & 69.3 ($-$0.9 [$-$2.6, $+$1.2]) \\
    Minus head motion & 53.8 ($+$0.2 [$-$1.0, $+$1.2]) & 57.7 ($+$0.5 [$-$1.2, $+$1.6]) & 67.7 ($+$2.4 [$-$0.9, $+$4.6]) & 72.3 (\textbf{$+$2.1 [$+$0.2, $+$4.2]}) \\
    Minus gaze & 53.5 ($-$0.1 [$-$1.3, $+$1.3]) & 58.5 ($+$1.3 [$-$0.2, $+$3.1]) & 67.9 (\textbf{$+$2.6 [$+$0.7, $+$4.3]}) & 71.8 ($+$1.5 [$-$1.0, $+$3.9]) \\
    Minus hands & 54.7 ($+$1.1 [$-$0.9, $+$2.6]) & 59.4 ($+$2.3 [$-$0.5, $+$4.5]) & 69.5 (\textbf{$+$4.2 [$+$2.1, $+$7.0]}) & 72.3 ($+$2.0 [$-$1.8, $+$4.5]) \\
    Minus voice activity & 54.9 ($+$1.3 [$-$0.7, $+$2.7]) & 60.5 (\textbf{$+$3.3 [$+$1.4, $+$4.8]}) & 64.8 ($-$0.5 [$-$3.3, $+$1.8]) & 68.9 ($-$1.3 [$-$3.8, $+$2.5]) \\
    Wristband only (sEMG + IMU) & 54.9 ($+$1.3 [$-$0.8, $+$2.9]) & 58.2 ($+$1.1 [$-$1.4, $+$4.6]) & 66.6 ($+$1.3 [$-$1.0, $+$4.3]) & 68.8 ($-$1.4 [$-$4.8, $+$4.0]) \\
    sEMG only & 54.8 ($+$1.2 [$-$1.7, $+$3.4]) & 57.3 ($+$0.2 [$-$2.3, $+$2.4]) & 66.4 ($+$1.1 [$-$1.9, $+$4.0]) & 66.4 ($-$3.8 [$-$8.3, $+$1.9]) \\
    Minus wristband (sEMG + IMU) & 54.9 ($+$1.3 [$-$1.2, $+$3.1]) & 58.3 ($+$1.1 [$-$1.3, $+$3.2]) & 67.8 (\textbf{$+$2.5 [$+$0.2, $+$6.1]}) & 70.3 ($+$0.1 [$-$1.9, $+$1.7]) \\
    No sensors & 54.1 ($+$0.5 [$-$2.6, $+$2.2]) & 55.3 ($-$1.9 [$-$5.1, $+$2.6]) & 64.2 ($-$1.1 [$-$3.4, $+$2.3]) & 64.5 ($-$5.7 [$-$9.8, $+$0.2]) \\
    \bottomrule
  \end{tabular}
\end{table*}

%% file: sec/auto/supp_extended_studies.tex
\begin{table*}[!htbp]
  \centering
  \caption{\textbf{Extended sensor and audio studies on the released sessions.} Intervals are $95\%$ bootstrap over date-and-domain groups; the grocery pick-up row uses a block bootstrap within its two episodes; negative and unresolved studies are kept and labelled.}
  \label{tab:suppl-extended}
  \footnotesize
  \setlength{\tabcolsep}{4pt}
  \begin{tabular}{@{}p{3.2cm}p{2.8cm}p{4.6cm}p{3.2cm}p{2.2cm}@{}}
    \toprule
    Study & $n$ & Result & Baseline & Status \\
    \midrule
    Speaker identification (headset energy) & 8205 utterances, 80 two-person episodes & accuracy 0.85 [0.81, 0.88]; 0.94 when it answers (coverage 0.91) & chance 0.50; always-performer 0.46, more-talkative 0.63 & resolved \\
    Speaker identification (room microphones) & 4605 utterances, 60 episodes & balanced accuracy 0.71 [0.66, 0.76] & chance 0.50 & resolved, modest \\
    Gaze at reach target & 711 reaches, 53 episodes; 503 mistakes & on target at contact 0.11 [0.06, 0.19]; no gaze feature differs before mistakes (Holm) & random times 0.08 [0.05, 0.11] & not resolved \\
    PPG heart rate around mistakes & 70 of 525 mistakes, 22 episodes & response $-$2.5 bpm [$-$4.7, 0.0]; level before 1.5 [$-$1.1, 3.6] & matched clean windows (difference 0) & not a finding \\
    Wristband activity, hand hidden from glasses & 5376 windows, 41 episodes & AUC wrist sEMG 0.60 [0.48, 0.68]; IMU 0.57 [0.45, 0.71] & chance 0.50 & not resolved \\
    sEMG hand-pose regression & 5 held-out episodes & worse than mean-pose guess by 0.06-0.73 cm & mean-pose guess & negative \\
    Bar-IMU rep counting (fitness) & 6 sets, 51 reps & F1 0.88 [0.83, 0.98]; mean count error 1.5 reps & Reference & resolved \\
    Grocery pick-up anticipation (case study) & 53 pick-ups, 2 episodes & AUC sensors$+$time 0.765 [0.695, 0.826] & time-since-last-pick-up alone 0.744 [0.659, 0.818] & not resolved over baseline \\
    \bottomrule
  \end{tabular}
\end{table*}

%% file: sec/auto/supp_rev_a1_yesrate.tex
\begin{table*}[!htbp]
  \centering
  \caption{\textbf{Most models almost never answer yes on early detection.} Percent of questions answered with option A (yes, or the person asked about) per model and task; the last row is the share of questions whose correct answer is A. Agent rows use the 212 human-study questions, hosted rows their sampled questions, and the base-rate row is for the full set.}
  \label{tab:suppl-yesrate}
  \footnotesize
  \setlength{\tabcolsep}{4pt}
  \begin{tabular}{@{}lccccc@{}}
    \toprule
    Model & Anticipate & Detect & Who responds & First responder & Corrected \\
    \midrule
    Qwen3-VL-235B-A22B & 0.0 & 0.0 & 29.2 & 30.0 & 0.4 \\
    Qwen3-Omni & 3.9 & 2.7 & 2.3 & 16.1 & 1.5 \\
    Gemini 3.1 Pro & 8.2 & 7.5 & 37.1 & 27.9 & 55.8 \\
    Gemini 3.8 Flash & 5.9 & 3.7 & 29.0 & 37.1 & 35.8 \\
    GPT-6.1 Sol & 6.5 & 1.6 & 32.3 & 31.7 & 51.9 \\
    Claude Opus 5.5 & 0.9 & 0.0 & 51.6 & 41.3 & 21.9 \\
    Claude Opus 5.5 agent & 0.0 & 4.0 & 60.0 & 47.4 & 33.3 \\
    agent $+$ required Python & 1.4 & 2.0 & 42.5 & 52.6 & 56.7 \\
    InternVL3.5 & 7.8 & 0.6 & 0.0 & 0.9 & 0.9 \\
    LLaVA-OneVision & 0.0 & 0.0 & 0.5 & 27.4 & 67.3 \\
    Qwen3-VL-8B & 0.0 & 0.0 & 0.0 & 0.4 & 0.0 \\
    StreamingVLM-7B & 1.7 & 0.0 & 36.6 & 3.6 & 15.8 \\
    OneLLM-7B & 0.0 & 0.0 & 69.0 & 87.0 & 0.0 \\
    VideoJev-4B (ego) & 67.7 & 2.0 & 0.0 & 0.4 & 96.3 \\
    Human & 40.0 & 32.5 & 47.5 & 47.4 & 55.0 \\
    \textit{Correct answer is yes} & 33.6 & 37.8 & 40.7 & 39.5 & 51.2 \\
    \bottomrule
  \end{tabular}
\end{table*}

%% file: sec/auto/supp_rev_a2_label_origin.tex
\begin{table*}[!htbp]
  \centering
  \caption{\textbf{No resolved BA difference between accepted and edited labels.} BA (question count in parentheses) on mistakes whose label was accepted unchanged versus edited by a human reviewer; negatives are shared. Strata with fewer than 10 mistake questions are omitted.}
  \label{tab:suppl-review-origin-full}
  \footnotesize
  \setlength{\tabcolsep}{4pt}
  \begin{tabular}{@{}lcc@{}}
    \toprule
    Model & Draft accepted & Draft edited \\
    \midrule
    \multicolumn{3}{@{}l}{\textit{Anticipate}} \\
    Gemini 3.1 Pro & 50.2 (139) & 51.9 (44) \\
    Gemini 3.8 Flash & 51.1 (137) & 55.9 (43) \\
    GPT-6.1 Sol & 51.0 (139) & 46.7 (44) \\
    Claude Opus 5.5 & 49.5 (139) & 50.6 (44) \\
    Qwen3-Omni & 52.5 (481) & 55.1 (158) \\
    OneLLM-7B (IMU) & 48.0 (481) & 49.2 (158) \\
    Human & 68.8 (16) & -- (4) \\
    \multicolumn{3}{@{}l}{\textit{Detect}} \\
    Gemini 3.1 Pro & 50.7 (50) & 51.7 (20) \\
    Gemini 3.8 Flash & 50.4 (50) & 50.9 (20) \\
    GPT-6.1 Sol & 51.5 (50) & 49.5 (20) \\
    Claude Opus 5.5 & 50.0 (50) & 50.0 (20) \\
    Qwen3-Omni & 50.6 (188) & 52.5 (58) \\
    OneLLM-7B (IMU) & 52.4 (188) & 52.3 (58) \\
    Human & 85.7 (14) & -- (6) \\
    \bottomrule
  \end{tabular}
\end{table*}

%% file: sec/auto/supp_rev_a3_late_cuefree.tex
\begin{table*}[!htbp]
  \centering
  \caption{\textbf{Audio raises later-detection BA with the ego view on 14 mistakes; the gain on cue-free mistakes is not resolved.} Gemini 3.8 Flash BA [95\% grouped interval] on later-detection questions by whether a speech, interaction or flag cue falls between mistake onset and the query (cue-free: 6 mistakes, 31 negatives; not cue-free: 8 mistakes, 31 negatives). This is one audio-capable hosted model. Inputs: own head is the head camera of the person asked about, partner head the other person's head camera, both heads the two head cameras side by side, all views the two head cameras and the three room cameras; with audio adds the mix of both glasses microphones. The without-audio rows for partner head and both heads coincide because the two runs give the same answer on 47 of the 49 later-detection questions that both answered (both say no almost always).}
  \label{tab:suppl-late-cuefree}
  \footnotesize
  \setlength{\tabcolsep}{4pt}
  \begin{tabular}{@{}lccc@{}}
    \toprule
    Condition & All & Cue-free & Not cue-free \\
    \midrule
    All views, with audio & 53.7 [41.3, 60.5] & 54.9 [40.8, 66.7] & 52.9 [39.6, 61.0] \\
    All views & 50.0 [50.0, 50.0] & 50.0 [50.0, 50.0] & 50.0 [50.0, 50.0] \\
    Own head, with audio & 66.5 [54.5, 75.7] & 73.7 [47.1, 95.8] & 61.2 [47.2, 75.0] \\
    Own head & 50.0 [50.0, 50.0] & 50.0 [50.0, 50.0] & 50.0 [50.0, 50.0] \\
    Partner head, with audio & 63.0 [54.0, 69.2] & 65.4 [47.1, 82.3] & 61.2 [47.2, 75.0] \\
    Partner head & 53.6 [50.0, 60.0] & 58.3 [50.0, 68.8] & 50.0 [50.0, 50.0] \\
    Both heads, with audio & 64.3 [57.1, 70.0] & 66.7 [50.0, 83.3] & 62.5 [50.0, 75.0] \\
    Both heads & 53.6 [50.0, 60.0] & 58.3 [50.0, 68.8] & 50.0 [50.0, 50.0] \\
    \bottomrule
  \end{tabular}
\end{table*}

%% file: sec/auto/supp_rev_s8b_visibility.tex
\begin{table*}[!htbp]
  \centering
  \caption{\textbf{Bins are small and rows are descriptive.} BA on the 30 mistakes marked by the five human participants, split by when the mistake becomes visible relative to its label (13, 5, 11 and 1 mistakes in the four bins); the question count is in parentheses and no test is applied. A bin with fewer than $30$ questions shows no value: every Detect bin has fewer than $30$ questions ($13$, $9$, $18$ and $1$), while the full Detect set has $41$. The Anticipate bins hold $46$, $34$ and $30$ questions; the three further questions of the All column belong to the one never-visible mistake, whose negatives have no positive to pair, so that bin is dashed in every row. Only models that answered all marked questions are shown. Of the $30$ mistakes shown to all five participants, $28$ were marked by everyone and $29$ by at least one.}
  \label{tab:suppl-visibility}
  \footnotesize
  \setlength{\tabcolsep}{4pt}
  \begin{tabular}{@{}llccccc@{}}
    \toprule
    Model & Task & All & Visible by label $+0.5$\,s & $0.5$--$2$\,s after & $>2$\,s after & Never visible \\
    \midrule
    InternVL3.5 & Anticipate & 47.4 (113) & 45.7 (46) & 47.4 (34) & 50.0 (30) & -- \\
    InternVL3.5 & Detect & 50.0 (41) & -- & -- & -- & -- \\
    LLaVA-OneVision & Anticipate & 50.0 (113) & 50.0 (46) & 50.0 (34) & 50.0 (30) & -- \\
    LLaVA-OneVision & Detect & 50.0 (41) & -- & -- & -- & -- \\
    OneLLM-7B & Anticipate & 50.0 (113) & 50.0 (46) & 50.0 (34) & 50.0 (30) & -- \\
    OneLLM-7B & Detect & 50.0 (41) & -- & -- & -- & -- \\
    OneLLM-7B (IMU) & Anticipate & 52.1 (113) & 47.1 (46) & 56.7 (34) & 51.9 (30) & -- \\
    OneLLM-7B (IMU) & Detect & 45.6 (41) & -- & -- & -- & -- \\
    Qwen3-VL-235B-A22B & Anticipate & 50.0 (113) & 50.0 (46) & 50.0 (34) & 50.0 (30) & -- \\
    Qwen3-VL-235B-A22B & Detect & 50.0 (41) & -- & -- & -- & -- \\
    Qwen3-VL-235B, text only & Anticipate & 50.0 (113) & 50.0 (46) & 50.0 (34) & 50.0 (30) & -- \\
    Qwen3-VL-235B, text only & Detect & 50.0 (41) & -- & -- & -- & -- \\
    Qwen3-Omni & Anticipate & 49.3 (113) & 50.0 (46) & 47.4 (34) & 50.0 (30) & -- \\
    Qwen3-Omni & Detect & 51.4 (41) & -- & -- & -- & -- \\
    Qwen3-VL-8B & Anticipate & 50.0 (113) & 50.0 (46) & 50.0 (34) & 50.0 (30) & -- \\
    Qwen3-VL-8B & Detect & 50.0 (41) & -- & -- & -- & -- \\
    StreamingVLM-7B & Anticipate & 50.0 (113) & 50.0 (46) & 50.0 (34) & 50.0 (30) & -- \\
    StreamingVLM-7B & Detect & 50.0 (41) & -- & -- & -- & -- \\
    VideoJev-4B (ego) & Anticipate & 48.3 (113) & 29.9 (46) & 57.0 (34) & 65.8 (30) & -- \\
    VideoJev-4B (ego) & Detect & 48.1 (41) & -- & -- & -- & -- \\
    \bottomrule
  \end{tabular}
\end{table*}

%% file: sec/auto/supp_prego_text.tex
We add a specialist, non-video-language baseline in the style of PREGO~\cite{flaborea2024prego}: a causal step recogniser over frozen per-second head-camera features (trained on the audited keysteps, cross-fitted across the two splits) feeds a symbolic anticipator, a local open language model prompted with the intended procedure and the recognised step history, and a mistake is flagged when the recognised step differs from the anticipated one.
We adapt the method in four ways: per-second features from a frozen Qwen3-VL-8B vision tower, a local open language model as anticipator, the benchmark's keystep lists as procedures, and the benchmark's $8$\,s clips; the fine-level variant uses each session's own step order and is an upper bound.
For later detection it reaches $49.1$ balanced accuracy [$46.2$, $51.2$] (\cref{tab:suppl-prego}), and replacing the recogniser by the audited keysteps does not change this ($49.5$ and $51.1$ at top and fine level), against $57.1$ for the fine-tuned \omnisense{} model on the same questions.
The reason is structural: $18.5\%$ of the later-detection positives are order-type, a step change falls inside fewer than $10\%$ of the $8$\,s clips, and with audited steps the rule fires on 0 of 41 (top-level) and 4 of 41 (fine-level) order-type positives, so a step-order rule has little to observe here.
\Cref{fig:suppl-prego} follows two questions through the rule.
The recogniser reaches $48.4\%$ and $35.0\%$ frame accuracy on the two splits, above predicting ``no step'' ($19.8\%$, $12.9\%$) and below the per-session majority step ($71.6\%$, $68.6\%$), a reference a causal method cannot use.
We read this as what a step-order method can and cannot observe on short clips, not as a failure of the method on procedures it was designed for.

\input{sec/auto/supp_prego_table}

%% file: sec/auto/supp_prego_table.tex
\begin{table*}[!htbp]
  \centering
  \caption{\textbf{A step-order rule is at chance on later detection and anticipation.} Later-detection and anticipation BA with $95\%$ grouped intervals and the share of yes answers, for a recogniser-plus-anticipator pipeline in the style of PREGO~\cite{flaborea2024prego}; frame accuracy of the step recogniser is given per split. The lower block uses the questions whose task has a procedure template from other sessions. The last row of each block is the fine-tuned \omnisense{} model on the same questions. Questions (split A + B): upper block, anticipation $1{,}345$ ($715$ + $630$) and later detection $630$ ($237$ + $393$); lower block, anticipation $309$ ($195$ + $114$) and later detection $126$ ($58$ + $68$). A dash marks an arm not scored on that set.}
  \label{tab:suppl-prego}
  \footnotesize
  \setlength{\tabcolsep}{4pt}
  \begin{tabular}{lrcrcrc}
  \toprule
  Recognised steps and procedure & \multicolumn{3}{c}{Later detection} & \multicolumn{2}{c}{Anticipation} & Frame acc.\ (\%)\\
  \cmidrule(lr){2-4}\cmidrule(lr){5-6}
   & $n$ & BA [95\% CI] & Yes & BA [95\% CI] & Yes & A / B\\
  \midrule
  \multicolumn{7}{l}{\emph{All questions}}\\
  Audited steps, top level & 630 & 49.5 [48.4, 50.2] & 1.4 & 49.3 [48.1, 49.9] & 1.1 & --\\
  Audited steps, fine level & 630 & 51.1 [49.9, 53.4] & 5.4 & 49.2 [47.6, 50.3] & 4.0 & --\\
  Predicted steps, top level & 630 & 49.1 [46.2, 51.2] & 10.2 & 51.2 [48.0, 54.0] & 8.1 & 48.4 / 35.0\\
  \omnisense{}, all sensors (reference) & 630 & 57.1 [53.4, 61.3] & -- & 53.6 [50.6, 57.1] & -- & --\\
  \midrule
  \multicolumn{7}{l}{\emph{Questions with a cross-session template}}\\
  Audited steps, template procedure & 126 & 47.2 [42.7, 50.0] & 2.4 & 48.3 [45.6, 50.0] & 1.9 & --\\
  Predicted steps, template procedure & 126 & 50.2 [44.7, 53.4] & 10.3 & 47.8 [41.8, 53.9] & 6.5 & 48.4 / 35.0\\
  Predicted steps, own procedure & 126 & 49.8 [46.6, 52.4] & 8.7 & 47.0 [43.0, 50.1] & 5.8 & 48.4 / 35.0\\
  \omnisense{}, all sensors (reference) & 126 & 62.3 [48.2, 73.8] & -- & 52.7 [48.5, 56.3] & -- & --\\
  \bottomrule
  \end{tabular}
\end{table*}

%% file: sec/auto/supp_downstream_text.tex
We probe the remaining downstream tasks with frozen features, not with tuned methods.
Probes (a linear head or a one-layer GRU over the last 30\,s, chosen on held-out training sessions, three seeds) read per-second head-camera embeddings, wearable signals, headset audio energy, or all of them, and are trained on one split and tested on the other over 79 released sessions.
The audited layers give enough labels for every target (358 top-level steps, 8030 actions, 1063 state changes, 2459 interactions, 8366 speech segments; \cref{tab:suppl-downstream}).
Audio energy resolves who is speaking (balanced accuracy 45.5\% against 25.0\% for the majority class; 27.3\% from video alone), and audio or the combined inputs lift interaction detection above a time-in-session baseline (AUROC 62.5 and 63.7 against 54.4).
Video lifts state-change AUROC only narrowly (62.1 against 53.3 for time alone), while keystep presence is best predicted by time in the session, verb recognition stays at the majority baseline with every input, and next-keystep prediction is at chance, also when the probe's current step is combined with the written procedure; with the audited current step the procedure order alone gives 61.2\% [49.0, 75.5], which measures how fixed the procedure is, not perception (\cref{tab:suppl-downstream-next}).
Wristbands are present in 51 (left) and 88 (right) of 152 wearer streams, so the wearable arm is limited by coverage.
We read these numbers as starting points for the tasks the annotations define, not as solved tasks; they are not comparable with the zero-shot questions of \cref{sec:suppl_extended}, which use a different protocol.

\input{sec/auto/supp_downstream}
\input{sec/auto/supp_downstream_next}

%% file: sec/auto/supp_downstream.tex
\begin{table*}[t]
  \centering
  \caption{\textbf{Frozen-feature probes resolve speaker, interaction and state-change signals; keystep and action probes stay at their baselines.}
  Per-second inputs: head-camera embeddings of the frozen Qwen3-VL-8B vision tower (video), wristband sEMG and wrist IMU plus head gyro (wearable), headset microphone energy (audio), their concatenation (all), position in the session (time-only) and the majority or prior. A linear or one-layer GRU head over the last 30\,s, chosen on held-out training sessions, early stopped, three seeds, trained on one split and tested on the other (no session in both); $95\%$ intervals from a bootstrap over date-and-domain groups. 79 of the 86 released sessions are in the two folds; the 7 others are in neither and are excluded. Bold: the primary metric per task (AUROC for keystep presence, state change and interaction; frame accuracy for action verb; balanced accuracy for who is speaking) when its interval is above those of the time-only and majority baselines. Six released sessions have one wearer, so who is speaking uses the 73 two-wearer sessions and the other tasks 152 wearer streams. Segmentation and onset rows are descriptive and use validation-chosen smoothing. Probes are not comparable with the zero-shot questions of \cref{sec:suppl_extended}, which use a different protocol. These are untuned probes that show which labels and streams are usable as they are.}
  \label{tab:suppl-downstream}
  \footnotesize
  \setlength{\tabcolsep}{2.5pt}
  \resizebox{\textwidth}{!}{%
  \begin{tabular}{@{}>{\raggedright\arraybackslash}p{2.3cm}c>{\raggedright\arraybackslash}p{1.7cm}>{\raggedright\arraybackslash}p{2.7cm}cccccc@{}}
    \toprule
    Task & Sessions & Labels & Metric & Video & Wearable & Audio & All & Time-only & Majority \\
    \midrule
    T1 Keystep present & 79 & 358 top-level steps & AP & 94.0\,{\scriptsize[90.2, 97.2]} & 96.1\,{\scriptsize[92.7, 97.7]} & 95.6\,{\scriptsize[91.7, 97.8]} & 94.8\,{\scriptsize[91.5, 97.4]} & 96.6\,{\scriptsize[94.0, 98.5]} & 83.0\,{\scriptsize[75.5, 90.9]} \\
     &  &  & AUROC & 78.4\,{\scriptsize[70.0, 85.5]} & 82.0\,{\scriptsize[77.6, 86.7]} & 82.3\,{\scriptsize[77.5, 87.9]} & 79.9\,{\scriptsize[72.2, 86.3]} & 85.5\,{\scriptsize[80.8, 90.3]} & 50.0\,{\scriptsize[50.0, 50.0]} \\
     &  &  & segmental F1@50 (decoded) & 56.9\,{\scriptsize[49.6, 66.4]} & 69.1\,{\scriptsize[58.9, 78.8]} & 73.6\,{\scriptsize[65.4, 82.1]} & 58.3\,{\scriptsize[50.2, 66.1]} & 71.2\,{\scriptsize[58.6, 82.6]} & 72.8\,{\scriptsize[58.2, 85.2]} \\
     &  &  & edit score (decoded) & 70.2\,{\scriptsize[66.1, 74.8]} & 72.5\,{\scriptsize[69.9, 76.0]} & 78.3\,{\scriptsize[73.8, 83.7]} & 67.0\,{\scriptsize[63.6, 71.3]} & 80.0\,{\scriptsize[77.3, 82.6]} & 31.8\,{\scriptsize[31.0, 33.0]} \\
    \midrule
    T2 Action verb (15 classes) & 79 & 8030 actions & frame accuracy & 57.9\,{\scriptsize[51.7, 67.0]} & 62.9\,{\scriptsize[56.4, 72.6]} & 63.9\,{\scriptsize[57.7, 73.2]} & 58.9\,{\scriptsize[52.1, 68.6]} & 47.4\,{\scriptsize[43.5, 57.3]} & 64.1\,{\scriptsize[57.9, 73.4]} \\
     &  &  & segmental F1@50 (decoded) & 2.0\,{\scriptsize[1.5, 2.6]} & 0.1\,{\scriptsize[0.0, 0.2]} & 0.2\,{\scriptsize[0.0, 0.3]} & 2.0\,{\scriptsize[1.5, 2.3]} & 0.2\,{\scriptsize[0.1, 0.3]} & 0.0\,{\scriptsize[0.0, 0.0]} \\
    \midrule
    T3 Object-state change & 79 & 1063 changes & AP & 14.1\,{\scriptsize[8.4, 18.0]} & 11.3\,{\scriptsize[6.4, 15.5]} & 14.1\,{\scriptsize[7.2, 18.5]} & 12.9\,{\scriptsize[8.2, 16.8]} & 10.4\,{\scriptsize[5.2, 14.0]} & 10.3\,{\scriptsize[4.8, 12.9]} \\
     &  &  & AUROC & \textbf{62.1}\,{\scriptsize[57.8, 67.4]} & 55.5\,{\scriptsize[49.1, 63.6]} & 57.8\,{\scriptsize[49.4, 63.3]} & 58.9\,{\scriptsize[54.6, 65.9]} & 53.3\,{\scriptsize[47.6, 57.2]} & 50.0\,{\scriptsize[50.0, 50.0]} \\
     &  &  & onset F1 (within 1 s) & 3.7\,{\scriptsize[1.9, 4.4]} & 2.6\,{\scriptsize[1.1, 3.7]} & 2.6\,{\scriptsize[1.7, 3.4]} & 2.6\,{\scriptsize[1.4, 3.1]} & 0.8\,{\scriptsize[0.4, 1.3]} & 0.0\,{\scriptsize[0.0, 0.0]} \\
    \midrule
    T4 Interaction and feedback & 79 & 2459 interactions, 880 flags & AP & 49.2\,{\scriptsize[41.9, 56.0]} & 50.4\,{\scriptsize[43.5, 56.2]} & 51.8\,{\scriptsize[45.1, 58.0]} & 53.7\,{\scriptsize[46.6, 59.1]} & 44.1\,{\scriptsize[36.9, 51.9]} & 48.3\,{\scriptsize[33.8, 50.6]} \\
     &  &  & AUROC & 59.6\,{\scriptsize[56.4, 63.3]} & 60.8\,{\scriptsize[57.3, 64.0]} & \textbf{62.5}\,{\scriptsize[60.2, 65.8]} & \textbf{63.7}\,{\scriptsize[61.2, 66.6]} & 54.4\,{\scriptsize[51.6, 59.0]} & 50.0\,{\scriptsize[50.0, 50.0]} \\
    \midrule
    T5 Who is speaking (4 classes) & 73 & 8366 speech segments & balanced accuracy & 27.3\,{\scriptsize[25.4, 29.2]} & 27.3\,{\scriptsize[25.8, 29.7]} & \textbf{45.5}\,{\scriptsize[43.0, 47.5]} & \textbf{35.3}\,{\scriptsize[33.2, 37.6]} & 25.3\,{\scriptsize[24.6, 26.5]} & 25.0\,{\scriptsize[25.0, 25.0]} \\
     &  &  & macro-F1 & 26.4\,{\scriptsize[23.3, 28.2]} & 25.5\,{\scriptsize[23.4, 28.1]} & 44.8\,{\scriptsize[42.0, 46.8]} & 34.8\,{\scriptsize[32.0, 36.9]} & 21.4\,{\scriptsize[20.0, 22.6]} & 16.3\,{\scriptsize[15.5, 17.0]} \\
     &  &  & frame accuracy & 43.4\,{\scriptsize[40.6, 47.8]} & 44.8\,{\scriptsize[41.6, 47.9]} & 63.0\,{\scriptsize[59.2, 65.5]} & 50.7\,{\scriptsize[48.3, 54.2]} & 44.0\,{\scriptsize[40.9, 46.4]} & 48.5\,{\scriptsize[44.8, 51.7]} \\
    \bottomrule
  \end{tabular}}
\end{table*}

%% file: sec/auto/supp_downstream_next.tex
\begin{table}[t]
  \centering
  \caption{\textbf{Keystep naming and next-keystep prediction from video stay at chance; the written procedure alone predicts the next step.}
  Closed-set top-1 accuracy (\%) over the steps of the session procedure, with $95\%$ intervals from a bootstrap over date-and-domain groups, fold-averaged over the two splits, three seeds. Probe: bilinear head on the mean of the last 30\,s of frozen Qwen3-VL-8B head-camera embeddings and the step name. Time-only: step index proportional to the position in the session. Probe + procedure: the probe names the current step and the next step of the written procedure is read off. Procedure order: the next step of the procedure after the audited current step, which measures how fixed the procedure is, not perception. Most frequent successor: from training sessions; step names rarely recur across the two splits, so it mostly falls back to chance. Not comparable with the zero-shot questions of \cref{sec:suppl_extended}.}
  \label{tab:suppl-downstream-next}
  \footnotesize
  \setlength{\tabcolsep}{3pt}
  \begin{tabular}{@{}lccccccc@{}}
    \toprule
    Quantity & Probe & Chance & Time-only & \shortstack{Most frequent\\successor} & \shortstack{Probe +\\procedure} & \shortstack{Procedure\\order} \\
    \midrule
    Current keystep & 40.4\,{\scriptsize[26.9, 53.9]} & 36.1\,{\scriptsize[24.9, 46.4]} & 46.4\,{\scriptsize[37.0, 55.8]} & -- & -- & -- \\
    Next keystep & 16.3\,{\scriptsize[11.5, 23.7]} & 18.8\,{\scriptsize[14.7, 24.1]} & 16.9\,{\scriptsize[10.8, 25.9]} & 18.8\,{\scriptsize[14.7, 24.1]} & 18.4\,{\scriptsize[13.8, 28.1]} & 61.2\,{\scriptsize[49.0, 75.5]} \\
    \bottomrule
  \end{tabular}
\end{table}

%% file: sec/auto/supp_type_table.tex
\begin{table*}[!htbp]
  \centering
  \caption{\textbf{Mistake-type task.} Accuracy (\%) at naming the type of the mistake among four options; chance is 25, intervals are 95\% over date-and-domain groups, and bold\,/\,underline mark the best\,/\,second-best model with an interval above chance.}
  \label{tab:suppl-type-task}
  \footnotesize
  \definecolor{refgrey}{HTML}{EFEFED}
  \setlength{\tabcolsep}{3pt}
  \renewcommand{\arraystretch}{0.92}
  \begin{tabular}{@{}llccc@{}}
    \toprule
    Model & Input & Accuracy (\%) & 95\% interval & $n$ \\
    \midrule
    \rowcolor{refgrey}Chance & -- & 25.0 & -- & 248 \\
    \rowcolor{refgrey}No video: majority letter & -- & 32.7 & [25.7, 36.5] & 248 \\
    \rowcolor{refgrey}No video: longest option & -- & 35.5 & [27.9, 42.6] & 248 \\
    \rowcolor{refgrey}No video: shortest option & -- & 10.5 & [6.3, 13.3] & 248 \\
    \midrule
    \multicolumn{5}{@{}l}{\textit{Open-weight models}} \\
    Qwen3-VL-8B~\cite{bai2025qwen3vl} & \symEgo\symExo & 41.5 & [35.2, 50.3] & 248 \\
    Qwen3-Omni-30B-A3B~\cite{xu2025qwen3omni} & \symEgo\symExo\symAudio & \underline{42.3} & [34.8, 49.4] & 248 \\
    InternVL3.5-8B~\cite{wang2025internvl} & \symEgo\symExo & \textbf{44.0} & [38.3, 50.3] & 248 \\
    LLaVA-OneVision-7B~\cite{li2025onevision} & \symEgo\symExo & 37.5 & [31.5, 43.0] & 248 \\
    \bottomrule
  \end{tabular}
\end{table*}